\documentclass{article}

\newif\ificmlsubmission
\ifdefined\ICMLSUBMISSION \icmlsubmissiontrue \else \icmlsubmissionfalse \fi

\usepackage{microtype}
\usepackage{graphicx}
\usepackage{subcaption}
\usepackage{booktabs}
\usepackage{hyperref}

\ificmlsubmission
  \usepackage{icml2027}
\else
  \usepackage[preprint]{icml2027}
\fi
\usepackage{xurl}
\usepackage{algorithm}
\usepackage{algorithmic}
\usepackage{amsmath}
\usepackage{amssymb}
\usepackage{mathtools}
\usepackage{amsthm}
\usepackage{thmtools,thm-restate}
\usepackage[capitalize,noabbrev]{cleveref}
\crefname{theorem}{Theorem}{Theorems}\Crefname{theorem}{Theorem}{Theorems}
\crefname{proposition}{Proposition}{Propositions}\Crefname{proposition}{Proposition}{Propositions}
\crefname{corollary}{Corollary}{Corollaries}\Crefname{corollary}{Corollary}{Corollaries}
\crefname{lemma}{Lemma}{Lemmas}\Crefname{lemma}{Lemma}{Lemmas}
\crefname{definition}{Definition}{Definitions}\Crefname{definition}{Definition}{Definitions}
\crefname{assumption}{Assumption}{Assumptions}\Crefname{assumption}{Assumption}{Assumptions}
\crefname{remark}{Remark}{Remarks}\Crefname{remark}{Remark}{Remarks}
\crefname{algorithm}{Algorithm}{Algorithms}\Crefname{algorithm}{Algorithm}{Algorithms}
\usepackage{enumitem}
\usepackage{tabularx}
\usepackage{multirow}
\usepackage{tikz}
\usetikzlibrary{arrows.meta,positioning}

\newcommand{\E}{\mathbb{E}}
\newcommand{\Prob}{\mathbb{P}}
\newcommand{\ind}[1]{\mathbf{1}\{#1\}}
\newcommand{\Bern}{\mathrm{Bern}}
\newcommand{\Bin}{\mathrm{Bin}}
\newcommand{\Poi}{\mathrm{Poi}}
\newcommand{\Unif}{\mathrm{Unif}}
\newcommand{\kl}{\mathrm{kl}}            
\newcommand{\KL}{\mathrm{KL}}            
\newcommand{\EVaR}{\mathrm{EVaR}}
\newcommand{\VaR}{\mathrm{VaR}}
\newcommand{\CVaR}{\mathrm{CVaR}}
\newcommand{\dd}{\,\mathrm{d}}
\newcommand{\logd}{\log(1/\delta)}       
\newcommand{\cE}{\mathfrak{E}}           
\newcommand{\cG}{\mathcal{G}}
\newcommand{\cF}{\mathcal{F}}
\newcommand{\cO}{\mathcal{O}}

\newcommand{\R}{\mathbb{R}}

\newcommand{\hmax}{h_{\max}}             
\newcommand{\qb}{q_b}                    
\newcommand{\qtil}{\tilde q}             
\newcommand{\Shat}{\hat S}               
\newcommand{\Nesc}{N_{\mathrm{esc}}}     
\newcommand{\Pclean}{P_0}                
\newcommand{\Ps}{P^{\mathrm{sil}}}        
\newcommand{\Es}{\E^{\mathrm{sil}}}       
\newcommand{\kzt}{k_{\omega,\delta}}     

\newtoks\proofideastoks
\newcommand{\proofidea}[2]{%
  \global\proofideastoks=\expandafter{\the\proofideastoks\par\smallskip\noindent\textbf{#1.}\ #2\par}}
\newcommand{\printproofideas}{\the\proofideastoks}

\newcommand{\deployment}{\paragraph{What this means for a deployment.}}
\newcommand{\TTA}{\mathrm{TTA}}       

\newcommand{\ModelName}{Jev 1.13 (September 2026)}
\newcommand{\EoneDeployments}{44}
\newcommand{\EoneVaRMean}{3.8}
\newcommand{\EoneVaRMeanLo}{2.5}
\newcommand{\EoneVaRMeanHi}{6.7}
\newcommand{\EoneMeanViol}{21--24\%}
\newcommand{\EoneRuleViol}{0.9--2.1\%}
\newcommand{\EtwoDalfRatio}{2.3--2.7}
\newcommand{\EtwoOracleRatio}{0.99--1.01}
\newcommand{\EtwoRealClasses}{11}
\newcommand{\EtwoRealDalf}{2.2--2.7}
\newcommand{\EtwoRealOracle}{0.94--1.03}
\newcommand{\EtwoBoundZero}{148.3}
\newcommand{\EthreeScheduled}{100\%}
\newcommand{\EthreeRandomMax}{0.1\%}

\newcommand{\EfourFloorRatio}{3.5--3.7}
\newcommand{\EfiveZtRatio}{1.001--1.021}
\newcommand{\EsevenRatio}{8.4--11.3}

\newcommand{\EeightValidMax}{2.4\%}
\newcommand{\EeightGuardAuto}{43\%}
\newcommand{\EeightGuardThrAuto}{58\%}
\newcommand{\EeightThrNineStatLarge}{18\%}
\newcommand{\EeightThrNineAutoLarge}{78\%}

\newcommand{\EeightRulesHeld}{7}
\newcommand{\EeightRulesTestable}{7}
\newcommand{\EeightConformalChange}{100\%}
\newcommand{\EeightLTTChange}{89\%}
\newcommand{\EeightItems}{335{,}042}
\newcommand{\LabelAuditErrors}{2{,}293}
\newcommand{\LabelAuditLoose}{85\% [78, 90]}
\newcommand{\LabelAuditStrict}{62\% [54, 70]}
\newcommand{\LabelAuditRedux}{55\% [45, 64]}
\newcommand{\LabelAuditSample}{247}
\newcommand{\EeightStreams}{12}
\newcommand{\EeightVersionStreams}{11}
\newcommand{\EeightVersionConformal}{31\%}
\newcommand{\EeightVersionConformalCtl}{12\%}

\newcommand{\EeightConformalCtl}{0\%}
\newcommand{\EnineOracle}{0.95--1.02}
\newcommand{\EnineDalf}{2.2--3.0}
\newcommand{\EnineAliasedHigh}{200/200}
\newcommand{\EnineThreeIndep}{1.15}
\newcommand{\EnineShared}{2.83}
\newcommand{\EnineSharedBound}{3.36}
\newcommand{\EnineThreeIndepBound}{1.21}
\newcommand{\EnineNaiveShort}{25\%}
\newcommand{\EnineNaiveLong}{96.5\%}
\newcommand{\KztTen}{29}
\newcommand{\KztFive}{59}
\newcommand{\DboundNoise}{1{,}969}
\newcommand{\DboundClean}{598}
\newcommand{\EeightLargeReserve}{228}

\newcommand{\EsevenSuffOver}{4--6\%}
\newcommand{\EsevenSuffBoundRatio}{11}

\newcommand{\LabelAuditConfN}{160{,}745}
\newcommand{\LabelAuditRecRate}{1.4\%}

\newcommand{\LabelAuditEtaCI}{0.9\% [0.8, 1.0]}

\newcommand{\LabelAuditTrueCI}{0.5\% [0.4, 0.7]}

\newcommand{\KevItems}{335,043}
\newcommand{\KevChanged}{7.8\%}
\newcommand{\KevNoise}{0.38\%}
\newcommand{\KevErrVOne}{22.4\%}
\newcommand{\KevErrVTwo}{22.5\%}
\newcommand{\JevVerChanged}{4.5\%}
\newcommand{\JevNoise}{0.66\%}
\newcommand{\JevLaterChanged}{0.85\%}
\newcommand{\JevErrOld}{12.3\%}
\newcommand{\JevErrNew}{12.2\%}
\newcommand{\KevEtwoRealClasses}{3}
\newcommand{\KevEtwoRealOracle}{0.96--0.99}
\newcommand{\KevEtwoRealDalf}{2.4--2.6}
\newcommand{\KevEoneVaRMean}{7.1}
\newcommand{\KevEeightHeld}{6 of 7, 5 of 6, 6 of 6}
\newcommand{\KevThrNNActs}{9--16\%}
\newcommand{\KevThrNNErr}{9.5--11.0\%}
\newcommand{\KevThrNNViol}{0.0--0.1\%}
\newcommand{\KevCPBefore}{0.42\%}
\newcommand{\KevCPAfter}{2.4\%}
\newcommand{\KevCPCtl}{0.42\%}
\newcommand{\KevNtCPBefore}{0.56\%}
\newcommand{\KevNtCPAfter}{7.5\%}
\newcommand{\KevLTTChange}{4.2\%}
\newcommand{\KevLTTCtl}{0.1\%}

\newcommand{\KevLTTp}{3\times10^{-14}}
\newcommand{\KevDalfBefore}{0.4\%}
\newcommand{\KevDalfAfter}{1.4\%}
\newcommand{\KevConfChange}{31\%}
\newcommand{\KevConfCtl}{20\%}
\newcommand{\KevFwdConfChange}{28\%}
\newcommand{\KevFwdConfCtl}{21\%}

\newcommand{\JevVerErrDown}{14}
\newcommand{\JevVerRows}{14}
\newcommand{\KevValidMax}{4.0\%}

\newcommand{\EtwelveFreshMean}{2{,}265.7}

\newcommand{\EtwoTtaMix}{1.08--1.31}
\newcommand{\EtwoPointTta}{0.99--1.04}
\newcommand{\EtwoRealTtaMix}{1.13--1.26}
\newcommand{\EnineTtaMix}{1.15--1.62}

\newcommand{\EelevenReplays}{2{,}000}
\newcommand{\EtwoDalfAll}{1.84--2.71}
\newcommand{\EtwoRealSettings}{18}
\newcommand{\EtwoRealDistinct}{11}
\newcommand{\EelevenShareDalf}{0.39--0.73}
\newcommand{\EtenMixAutoOneSixtyChgPct}{50\%}
\newcommand{\EtenBenAutoOneSixtyChgPct}{8\%}

\newcommand{\EtenThrNineAutoChgPct}{78\%}

\newcommand{\EtenThrNineViolSixtyPct}{75\%}

\newcommand{\EtenMaxValidViolPct}{2.67\%}
\newcommand{\EtenMaxValidViolFromSixtyPct}{0.75\%}
\newcommand{\EthirteenPropAutoPct}{66\%}
\newcommand{\EthirteenFloorAutoPct}{61\%}

\newcommand{\EthirteenPropAuditsCtlTwoFour}{0.04878}
\newcommand{\EthirteenFloorAuditsCtlTwoFour}{0.04995}
\newcommand{\EthirteenThrViolTwoFourCount}{45}

\newcommand{\EthirteenValidMaxPct}{1.33\%}
\newcommand{\EtenZtViolTwoPct}{2.50\%}
\newcommand{\EtenUfiveFallbackTwoPct}{21\%}
\newcommand{\EtenMixExtraCells}{5}
\newcommand{\EtenMixExtraRange}{2 to 5}
\newcommand{\EtenBenViolInThose}{0}
\newcommand{\EtwelveExact}{2{,}307.75}
\newcommand{\EtwelveFreshZ}{-2.10}
\newcommand{\EtwelveFreshN}{8{,}000}
\newcommand{\EtwelvePooledN}{128{,}000}
\newcommand{\EtwelvePooledMean}{2{,}306.7}

\newcommand{\EtwelveSixN}{120{,}000}
\newcommand{\EtwelveSixMean}{2{,}309.45}
\newcommand{\EtwelveSixSe}{5.34}
\newcommand{\EtwelveDirectN}{40{,}000}
\newcommand{\EtwelveDirectMean}{2{,}308.19}
\newcommand{\EtwelveDirectSe}{9.21}
\newcommand{\EtwelvePooledSeTwo}{5.16}
\newcommand{\EtwelvePooledMeanTwo}{2{,}306.71}
\newcommand{\EtwelvePaperZ}{-3.18}
\newcommand{\EtwelveSd}{1{,}850}

\newcommand{\EfourteenCalls}{5,399}
\newcommand{\EfourteenToolErrors}{1,730}
\newcommand{\EfourteenNoChange}{404}
\newcommand{\EfourteenStream}{3,265}
\newcommand{\EfourteenDistinct}{2,335}
\newcommand{\EfourteenTasks}{47}
\newcommand{\EfourteenMeanImpact}{\$1,343}
\newcommand{\EfourteenMaxImpact}{\$16,005}
\newcommand{\EfourteenStrict}{81.7\%}
\newcommand{\EfourteenPolicy}{56.9\%}
\newcommand{\EfourteenExactGapStrict}{1.35}
\newcommand{\EfourteenExactGapPolicy}{5.30}
\newcommand{\EfourteenMaxViol}{10}

\newcommand{\EfourteenThrMinErr}{33.3\%}

\newcommand{\EfourteenValidRows}{200}
\newcommand{\EfourteenBootLo}{56\%}
\newcommand{\EfourteenBootHi}{90\%}
\newcommand{\EfourteenRerunMain}{3.9\%}
\newcommand{\EfourteenRerunMainLo}{3.3\%}
\newcommand{\EfourteenRerunMainHi}{4.6\%}
\newcommand{\EfourteenRerunSens}{4.4\%}
\newcommand{\EfourteenRerunSensLo}{3.8\%}
\newcommand{\EfourteenRerunSensHi}{5.1\%}
\newcommand{\EfifteenMissTopQwen}{97.6\%}
\newcommand{\EfifteenMissLowQwen}{39.7\%}
\newcommand{\EfifteenMissTopGemma}{93.6\%}
\newcommand{\EfifteenMissLowGemma}{37.0\%}
\newcommand{\EfifteenMissTopEither}{91.9\%}

\newcommand{\EfifteenDecisions}{335,042}

\newcommand{\EfifteenPrimMinErr}{0.07\%}
\newcommand{\EfifteenPrimMaxErr}{1.76\%}
\newcommand{\EfifteenPrimAware}{42}

\newcommand{\EfifteenPrimAwareNever}{31}
\newcommand{\EfifteenFolAware}{21}
\newcommand{\EfifteenFolAwareMax}{3}
\newcommand{\EfifteenFolAwareNever}{20}
\newcommand{\EfifteenBadN}{eight}
\newcommand{\EfifteenBadRan}{two}
\newcommand{\EfifteenBadNotRun}{six}
\newcommand{\EfifteenBadMinErr}{5.1\%}
\newcommand{\EfifteenBadMaxErr}{21.8\%}
\newcommand{\EfifteenBadMinViol}{47}
\newcommand{\EfifteenBadMaxViol}{100}
\newcommand{\EfifteenClasses}{98}
\newcommand{\EfifteenEvaluable}{88}
\newcommand{\EfifteenExcludedQwen}{82}
\newcommand{\EfifteenRiskQwen}{ten}
\newcommand{\EfifteenExcludedGemma}{87}
\newcommand{\EfifteenRiskGemma}{three}

\theoremstyle{plain}
\newtheorem{theorem}{Theorem}
\newtheorem{proposition}{Proposition}
\newtheorem{corollary}{Corollary}
\newtheorem{lemma}{Lemma}[section]
\theoremstyle{definition}
\newtheorem{definition}{Definition}
\newtheorem{assumption}{Assumption}
\theoremstyle{remark}
\newtheorem{remark}{Remark}

\icmltitlerunning{The Cost of Autonomy for AI Agents with Hidden Errors}

\begin{document}

\twocolumn[
  \icmltitle{The Cost of Autonomy for AI Agents with Hidden Errors}

  \begin{icmlauthorlist}
    \icmlauthor{Kavya Saluja}{umass}
    \icmlauthor{Ehsan Aghazadeh}{umasscs}
    \icmlauthor{Hossein Pishro-Nik}{umass}
  \end{icmlauthorlist}
  \icmlaffiliation{umass}{Department of Electrical and Computer Engineering, University of Massachusetts Amherst,
    Amherst, MA, USA}
  \icmlaffiliation{umasscs}{Department of Computer Science, University of Massachusetts Amherst, Amherst, MA, USA}
  \icmlcorrespondingauthor{Kavya Saluja}{ksaluja@umass.edu}
  \icmlcorrespondingauthor{Hossein Pishro-Nik}{pishro@umass.edu}
  \icmlkeywords{AI agents, decision models, safe autonomy, escalation, auditing, sequential testing}
  \vskip 0.3in
]

\printAffiliationsAndNotice{}

\begin{abstract}
AI agents are starting to make many decisions on their own, such as approving payments or changing bookings, and they often get no sign when a decision is wrong.
We ask how such an agent can act on its own and still guarantee, with high probability, that the total harm of its mistakes stays below a budget at all times.
If the agent faces one kind of decision with a steady error rate, and its reviewers are always right, a single test at the start can be enough.
If its errors can change unpredictably, we prove that even a perfect track record is not enough.
Whatever rule it follows, the agent also needs ongoing random audits and a large enough budget, even if it never makes a mistake.
We prove a lower bound on this budget and give a simple rule that achieves it.
In experiments on real decisions from two AI models, Jev and Kev-9B, a fixed 0.9 confidence threshold never broke a small budget while the tasks stayed easy.
When we switched to harder tasks, it broke that budget in over 90\% of runs.
Our rules kept this below 5\% by sending more decisions to a reviewer.
\end{abstract}

\section{Introduction}\label{sec:intro}

Consider an agent that handles refund requests for an online store. For each request it asks a decision model
whether the refund complies with the store's policy. It then either follows the model's recommendation or escalates the
request to a human reviewer. When it issues a refund, it sees that the refund went through. It does not see whether
the refund was right: a refund that breaks the policy looks like any other unless someone audits it later. The agent is
useful only if it handles most requests alone. It is safe only if the money lost to wrong refunds stays within a
budget that the store accepts.

\begin{table*}[t]
\caption{The cost of autonomy at a glance. \emph{Valid}: $S_t<B_t$ at all times with probability at least $1-\delta$
(at the horizon for the stable lower bounds). $\qb=b/h$; $k_{a,\delta}=\lceil\logd/\log(1/(1-a))\rceil\approx(1/a)\logd$.
$\dagger$: one class of decisions that the agent cannot tell apart, equal impacts, no audits; escalations are limits of
expected totals for acting on all decisions; ``first order'': as $\delta\to0$ at fixed rates.}
\label{tab:glance}
\centering\footnotesize
\renewcommand{\arraystretch}{1.05}
\begin{tabularx}{\textwidth}{@{}>{\raggedright\arraybackslash}p{4.9cm}>{\raggedright\arraybackslash}p{1.9cm}>{\raggedright\arraybackslash}X>{\raggedright\arraybackslash}p{4.4cm}@{}}
\toprule
Setting & Cost & Necessary for every valid controller & Attained (proved) \\
\midrule
Stable world, truthful labels, $q<\qb$ $^\dagger$ (\cref{thm:escalation,prop:tta}) & escalations &
at least $\logd/\kl(q\|\qb)$; at $q=0$ this is $\logd/\log(1/(1-\qb))\le(h/b)\logd$ & to first order, by test-then-act \\
Checks the environment can foresee, constant $B$ (\cref{prop:turkey}) & unchecked acts & fewer than $\lceil B/h\rceil$
with probability at least $1-\delta$ when no decision is wrong & $\lceil B/h\rceil-1$ by the exposure cap, given enough
decisions \\
Errors may fall on acts, constant $B$, audit probability at most $\omega$ per act (\cref{thm:reserve}) & reserve $B$ &
$B>h\,k_{\omega,\delta}$, to be sure of beating the exposure cap when no decision is wrong & exactly, by the
zero-tolerance guard (\cref{prop:zt}), given enough decisions \\
Every decision gets harder, constant $B$, chance of a check at most $\kappa$ (\cref{prop:uniform-body}) & reserve $B$ &
$B>h(k_{\kappa,\delta}-1)$ & within $h$, by the zero-tolerance guard \\
Acting on every decision with probability at least $1-\alpha$ in $\Ps_q$, $q=\qb-\Delta$ (\cref{prop:rates-body}) &
initial reserve $b_0$ & of order $h/\Delta$ as $\Delta\to0$ & of order $h/\Delta$, by the exact guard of
\cref{prop:rates-body}(b) \\
Known informative overseer noise, $q<\qb$ $^\dagger$ (\cref{prop:noisy}) & escalations &
at least $\logd/\kl(\qtil(q)\|\qtil(\qb))$ & to first order, by test-then-act \\
Unknown noise, misses at most $\bar c<1$, target share $f$ $^\dagger$ (\cref{prop:ident}) & share $f$ acted on &
needs label rate $\qtil(q)\le(1-\bar c)\qb/f$ & every such $f$, including equality, with a known horizon
(\cref{prop:ident-attain}) \\
\bottomrule
\end{tabularx}
\end{table*}

Since September 2026, decision models have been a product category. Jev \citep{typesafeai2026introducing}, OpenAI's
Decisions API \citep{openai2026decisions} and Microsoft-Decision-1 \citep{microsoft2026introducing} score the answer
options of a typed question quickly, and benchmarks rank them \citep{artificialanalysis2026decisionindex}. Agent
builders have placed them in front of tool calls with fixed thresholds and no guarantee on realized harm
\citep{shoham2026jevact,beno2026policygates}. In our small-reserve replays, a $0.9$ threshold broke the budget after every switch to harder tasks; matched replays without a switch stayed within budget. An agent that makes thousands of such
judgments a day must decide when it may act on the model's probabilities, how much evidence it needs first, and how it
stays safe when its tasks or its model change.

Four features make this question different from models in which each realized loss is observed. First, errors are
hidden: acting does not reveal whether the action was right. Second, evidence must be bought, either by escalating,
which gives up autonomy, or by auditing, which costs review effort. Third, the overseers who supply the labels can err.
Fourth, error rates can change without notice, for example after a model update or when new kinds of requests arrive.
We study the four together, with a requirement on the realized harm at every moment (related work:
\cref{sec:related}).

A simple design caps the total impact of the actions the agent takes, so that even if every action were wrong the
budget would hold. We call this the \emph{exposure cap}. It is always safe, but with a per-decision allowance $b$ and
actions of impact $h$ its share of acted decisions tends to $\qb=b/h$, for example 2\% when $h=50b$. Beating the cap
reliably requires evidence that some of this exposure will not turn into harm. This paper asks what that evidence costs.

\paragraph{The main message.} The answer depends on whether the world can change. In a stable world, autonomy is
earned once: within a class of decisions the agent cannot tell apart, a simple rule, \emph{test once, then act},
escalates until the record is good enough and then acts on every later decision, at a cost of about $(h/b)\logd$
escalations when no decision is wrong. After a change, the same rule can break the budget without warning, because the
errors can move to exactly the decisions that it no longer checks. With random secret audits of probability at most
$\omega$ per act, a safe agent then needs a budget above $h\,k_{\omega,\delta}\approx(h/\omega)\logd$ to be sure of
acting on more decisions than the budget could cover if every action were wrong. It needs this \emph{reserve} even when
no decision is wrong. When every mistake would cost the same, a simple guard meets this threshold exactly: as long as no
decision is wrong, it acts on every decision once the budget is above the threshold. For \$50 refunds, $\delta=0.05$ and \$1 per request, a test that assumes no errors opens after 149 correct
escalations; with a fixed loss budget and 5\% audits, the store must allow more than \$2{,}950 before the agent can be
sure of acting on more refunds than that budget could cover. When the overseer errs at unknown rates, some targets
cannot be certified at all. \Cref{tab:glance} lists the costs.

\paragraph{What is new.} Our central result is an exact reserve law for agents whose errors are hidden: a lower bound
for every controller with capped random audits, and a guard that meets it when no decision is wrong. It implies that no
pre-deployment evidence reduces the reserve unless it restricts the changes that can happen after deployment. We build
on change-of-measure bounds, Wald's sequential test, and Ville's and Bennett's inequalities; audited release gates
already bound counts of unit-impact errors \citep{zhu2026blindfold}. Our contributions are:
\begin{itemize}[leftmargin=1.1em,itemsep=0pt,topsep=1pt]
\item \textbf{Stable world:} a lower bound on the escalations for full autonomy in one class, and a proof that
test-then-act is valid and attains it to first order as $\delta\to0$ (\cref{thm:escalation,prop:tta}).
\item \textbf{Changing world:} foreseeable checks cannot justify more unchecked acts than the exposure cap
(\cref{prop:turkey}); capped random audits need the reserve $h\,k_{\omega,\delta}$ to be sure of beating the cap, and a similar threshold
holds, with a constant budget, when every decision gets harder (\cref{thm:reserve,prop:uniform-body}).
\item \textbf{Guards} valid under any change: one meets the reserve threshold exactly; at error rate $q<\qb$ the initial
reserve for acting on every decision grows like $h/(\qb-q)$, necessarily and for a tuned exact guard
(\cref{prop:zt,thm:guard,prop:rates-body}).
\item \textbf{Imperfect overseers} can raise the escalation cost, and unknown noise limits which shares of autonomy can
be reached (\cref{prop:noisy,prop:ident}).
\item \textbf{Experiments} on Jev and the open-weight Kev-9B, including a real model update (\cref{sec:experiments}).
\end{itemize}

\section{Problem Setting}\label{sec:setting}

\begin{figure}[t]
\centering
\resizebox{\columnwidth}{!}{%
\begin{tikzpicture}[font=\footnotesize, node distance=4mm and 5mm,
  box/.style={draw, rounded corners=2pt, align=center, inner sep=3pt, minimum height=6mm},
  arr/.style={-{Stealth[length=1.8mm]}, thick}]
\node[box] (ctx) {context $c_t$\\impact $h_t$};
\node[box, right=6mm of ctx] (dec) {act or\\escalate?};
\node[box, above right=0mm and 7mm of dec] (act) {act: harm $h_tE_t$\\occurs, unseen};
\node[box, below right=0mm and 7mm of dec] (esc) {escalate: overseer\\reveals $E_t$};
\node[box, right=5mm of act] (aud) {audit coin\\$\xi_t\sim\Bern(\omega_t)$};
\draw[arr] (ctx) -- (dec);
\draw[arr] (dec.north east) -- (act.west);
\draw[arr] (dec.south east) -- (esc.west);
\draw[arr] (act) -- (aud);
\node[below=1mm of aud, align=center, font=\scriptsize] {$E_t$ revealed\\only if $\xi_t=1$};
\end{tikzpicture}}
\caption{One decision step. When the agent acts, the harm of a wrong action occurs and stays hidden unless a secret
audit coin, drawn after the action, selects it for review. When it escalates, the overseer reveals whether the model was wrong (with truthful labels).}
\label{fig:protocol}
\end{figure}
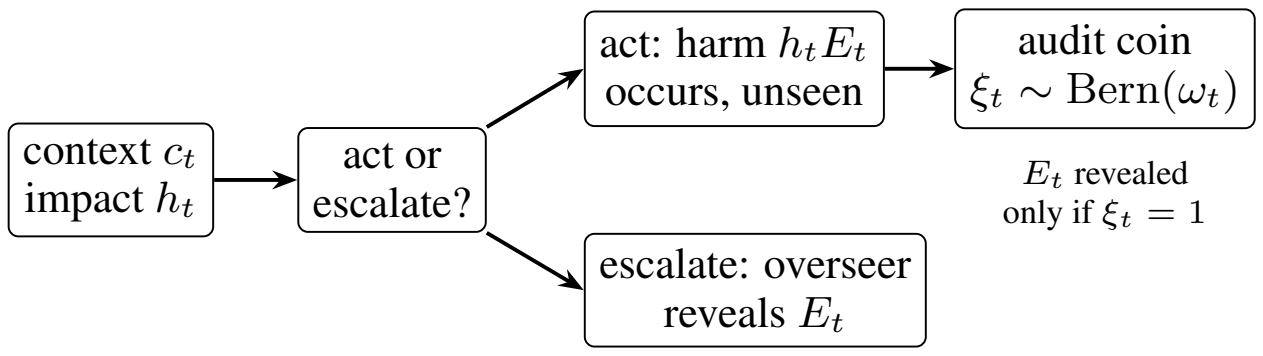

\paragraph{Decisions, actions and harm.} Decisions arrive one at a time, $t=1,2,\dots$. Before decision $t$ the agent
sees a context $c_t$, which includes the decision model's stated confidence, the action type and the action's
\emph{impact} $h_t\in(0,\hmax]$: the harm that occurs if the agent acts and the action is wrong. The agent either acts
($D_t=1$) or escalates ($D_t=0$). Let $E_t\in\{0,1\}$ equal $1$ if acting at $t$ would be wrong. The harm that occurs
and the cumulative harm are
\[
X_t=h_tD_tE_t,\qquad S_t=\sum_{u\le t}X_u .
\]
Escalations cause no harm: the overseer handles them.

\begin{definition}[Protocol]\label{def:protocol}
At each $t$: (i) the context $c_t$, including $h_t$, is revealed; (ii) the controller chooses $D_t$ and, if $D_t=1$, an
audit probability $\omega_t\in[0,1]$; (iii) the environment fixes $E_t$; (iv) if $D_t=0$, the overseer reveals $E_t$ and
no harm occurs; if $D_t=1$, the harm $h_tE_t$ occurs, an \emph{audit coin} $\xi_t$ with conditional success probability $\omega_t$ is drawn, and $E_t$ is revealed if and only if $\xi_t=1$.
\end{definition}

\begin{assumption}[Random secret audits]\label{ass:audit}
Given everything that has happened up to and including step (iii) at time $t$, the coin $\xi_t$ equals $1$ with
probability $\omega_t$. Neither the controller nor the environment learns $\xi_t$ before $E_t$ is fixed.
\end{assumption}

A \emph{controller} chooses $(D_t,\omega_t)$ from its own randomness, everything it has observed and the context $c_t$.
It has an \emph{audit cap} (or \emph{floor}) $\omega$ if $\omega_t\le\omega$ (or $\omega_t\ge\omega$) on every act. An \emph{environment} chooses the contexts and the errors, possibly at random. It may use everything that
happened before, including errors the agent never saw and the controller's internal randomness, and the current
$c_t,D_t,\omega_t$, but not the audit coin $\xi_t$. Two environments recur in the proofs: the \emph{all-correct world}
$\Pclean$, in which $E_t=0$ for every $t$, and the \emph{silent-error world} $\Ps_r$, in which escalated decisions are
always right and each acted decision is wrong with probability $r$, independently of the past; both use the same fixed sequence of contexts.

\paragraph{The requirement.} A \emph{budget} is a deterministic nondecreasing sequence $B_t>0$, for example a fixed
total $B$ or an accruing budget $B_t=b_0+bt$ with an allowance $b$ per decision. For a risk level $\delta\in(0,1)$, a
controller is \emph{valid} for a class of environments if, for every environment in the class,
\begin{equation}\tag{RB}\label{eq:RB}
\Prob\big(S_t\ge B_t\ \text{for some } t\ge1\big)\le\delta .
\end{equation}
Reaching the budget counts as a violation. The guarantee holds at every moment, including moments chosen by looking at
the data, such as the time of an audit.

\paragraph{Useful autonomy.} We measure usefulness by the share of decisions the agent acts on. The \emph{exposure cap}
acts at $t$ only if the total impact of its acts, including the one at $t$, stays below $B_t$. It is valid for every
environment, because even if every act were wrong the harm would stay below the budget. When every impact is $h$, it makes at most $\min\{t,\lceil B_t/h\rceil-1\}$ acts by time $t$. A controller \emph{beats the exposure cap} by time $n$ if it acts on at
least $\lceil B_n/h\rceil$ of the first $n$ decisions. Doing so safely requires evidence.

\paragraph{Kinds of change.} In a \emph{stable world} (\cref{sec:earning}) the errors are independent with a fixed rate.
In a \emph{changing world} (\cref{sec:keeping}) the environment may change the errors at any time, and an error may
even depend on whether the agent acts. This is realistic: a model update or a new kind of fraud can concentrate errors on the confident decisions that the agent no longer escalates. A milder change raises the error rate of every decision alike, as when all tasks get harder
(\cref{prop:uniform-body}).

\paragraph{Scope.} We study \emph{feedback-limited workflows}, such as refunds and policy exceptions: an action's execution
may be visible, but whether it was right is not, unless it is escalated or audited. The guards may ignore extra feedback; the information lower bounds assume that an unaudited act gives no other signal. Our theory does not depend on how the model
produces its judgments; we focus on decision models because agents use them for many fast decisions of this kind. We bound realized harm, not its expectation, because error rates differ between deployments: a budget set from the
mean error rate failed in \EoneMeanViol{} of simulated plans on our Jev data (experiment E1, \cref{prop:shared}).

\section{Earning Autonomy In A Stable World}\label{sec:earning}

This section finds how many escalations an agent needs before it can act on most decisions when the error rate does
not change. It also shows that a simple rule meets this cost.

\paragraph{Setting.} Every impact equals $h$, and the errors are independent, each wrong with an unknown probability
$q$. The errors come from the environment's own randomness, independent of the controller's. Apart from earlier escalation labels, nothing the agent sees before a decision is informative about its error or about $q$; the decisions form one class that the agent
cannot tell apart before acting. There are no audits, so only escalations reveal errors. The horizon is $n$ and the
budget at the horizon is $bn$, so the affordable error rate is $\qb=b/h<1$. Write $P_q$ and $\E_q$ for this world, in
which escalated decisions err too. The controller may depend on $n$. A sequence of controllers is \emph{$\delta$-valid} if
$\sup_{q\in[0,1]}P_q(S_n\ge bn)\le\delta$ for every $n$; this asks less than \eqref{eq:RB}. It \emph{automates a
fraction} $f\in(0,1]$ at $q$ if, for large $n$, it acts on at least about $fn$ decisions with high probability:
$P_q(N_n\ge\varphi n)\to1$ for every $\varphi<f$, where $N_n$ is the number of acts. Let $\Nesc$ be the number of escalations among the first $n$ decisions.

\begin{restatable}[Escalation lower bound]{theorem}{thmescalation}\label{thm:escalation}
In this setting, let $f\in(0,1]$ with $\qb/f<1$, and let $q<\qb/f$. For every sequence of controllers that is
$\delta$-valid and automates a fraction $f$ at $q$,
\[
\liminf_{n\to\infty}\E_q[\Nesc]\ \ge\ \frac{\logd}{\kl(q\,\|\,\qb/f)} ,
\]
where $\kl(x\|y)=x\log\frac xy+(1-x)\log\frac{1-x}{1-y}$.
\end{restatable}

Why does this hold? To act on a fraction $f$ of the decisions, the agent must rule out every error rate above $\qb/f$,
because at such a rate acting on that many decisions exceeds the budget. Acted decisions reveal nothing, so the only
evidence comes from escalations. Each escalation contributes $\kl(q\|q')$ nats on average for a rate $q'$ just above $\qb/f$. Validity requires about $\logd$ nats in total.

\proofidea{\Cref{thm:escalation}}{Compare the world $q$ with a world $q'$ slightly above $\qb/f$, and choose $\qb/q'<\varphi<f$. Validity makes acting on $\varphi n$ decisions unlikely under $q'$, while automation makes it likely under $q$. The agent's observations
differ between the two worlds only through escalation labels, so their divergence is $\E_q[\Nesc]\,\kl(q\|q')$, and the
data-processing inequality turns the two probabilities into the bound.}

\deployment With $\qb=0.02$ (an impact 50 times the allowance per decision), $\delta=0.05$, $q=0$ and $f=1$, the bound
is \EtwoBoundZero{} escalations, in expectation and in total, as the horizon grows. At $q=0$ it equals
$\logd/\log(1/(1-\qb))\approx(h/b)\logd$ for small $b/h$.

\paragraph{Attaining the bound.} For full automation, a simple rule attains \cref{thm:escalation} to first order as $\delta\to0$. \emph{Test once, then act}
escalates until a sequential test of the escalation labels rejects every error rate at or above $\qb$ at level
$\delta$. It then acts on every later decision, with no further escalation. The test is Wald's one-sided likelihood
ratio test \citep{wald1945sequential}, mixed over error rates below $\qb$ with weights fixed in advance (\cref{app:d-tta}).

\begin{proposition}[Test once, then act]\label{prop:tta}
In the setting of \cref{thm:escalation}, let the budget be $B_t=b_0+bt$ with $b_0\ge0$. Test-then-act satisfies
\eqref{eq:RB} for every $q\in[0,1]$. If the mixture is fixed as $\delta\to0$ and has an atom at $0$ and atoms dense in $[0,\qb)$, then for each fixed $q<\qb$ its expected total number of escalations is $(1+o(1))\logd/\kl(q\|\qb)$, which attains \cref{thm:escalation} with $f=1$ to first order (\cref{prop:tta-valid,cor:tta-match}).
\end{proposition}

Why is the rule safe if it never checks again? If the error rate is at least $\qb$, the test passes with probability at
most $\delta$, and harm is zero until it passes. If $0<q<\qb$ and the test passes after $m$ escalations, a violation needs
the later harm to reach $b_0+b(m+j)$ for some $j\ge1$; this has probability at most $e^{-Rq_bm}$, where $R>0$ solves
$\log(1-q+qe^R)=q_bR$. Passing at $m$ is at most $e^{Rq_bm}$ times more likely under $q$ than under $\qb$. Multiplying
and summing over $m$ gives at most the chance of ever passing under $\qb$, which is at most $\delta$
(\cref{prop:tta-valid}).

Test-then-act is a \emph{certify once, then act} rule. \Cref{sec:keeping} shows that
such a rule can fail after a change. DAL-F (\cref{app:d-dalf}), a baseline that estimates each class's error rate with a confidence sequence and tracks an upper bound on cumulative harm, is also valid in a stable world.

\section{Keeping Autonomy When The World Can Change}\label{sec:keeping}

In a stable world, a clean record is evidence about the next decision. When the world can change, a clean record is no longer evidence about the next decision: the
errors may move to exactly the decisions that the agent now takes autonomously.

\subsection{Predictable checks limit unchecked acts}\label{sec:turkey}

In this subsection only, we drop \cref{ass:audit}: the environment may know, before it fixes $E_t$, whether act $t$ will
be checked. This covers fixed schedules, checks of decisions with observable features, and ``certify once,
then act''.

\begin{restatable}[Predictable checks]{proposition}{propturkey}\label{prop:turkey}
Let every impact equal $h$, fix $n$, and let $m=\lceil B_n/h\rceil$. Suppose the environment can see, before fixing
$E_t$, whether act $t$ will be checked. Let $N^{\mathrm u}_n$ be the number of unchecked acts among the first $n$
decisions in the all-correct world $\Pclean$. If $\Pclean(N^{\mathrm u}_n\ge m)>\delta$, the controller violates
\eqref{eq:RB} under some such environment.
\end{restatable}

The environment of the proof makes every unchecked act wrong and everything checked right. So, the agent behaves as in
the all-correct world while its harm grows; test-then-act, which stops checking, fails this way on a long enough run.
Earlier work proves this failure against adaptive adversaries and shows that audit draws must stay hidden
\citep{singh2026limits,zhu2026blindfold}. \Cref{prop:turkey} adds the exact threshold when acting reveals nothing: for a constant budget and
enough decisions, the exposure cap makes $m-1$ unchecked acts.

\subsection{The unavoidable reserve}\label{sec:reserve}

From now on, audits are random and secret (\cref{ass:audit}). The next result is the paper's central lower bound.

\begin{restatable}[Reserve lower bound]{theorem}{thmreserve}\label{thm:reserve}
Let every impact equal $h$, let the controller have an audit cap $\omega\in(0,1)$, and let it satisfy \eqref{eq:RB}
under every silent-error world $\Ps_r$, $r\in[0,1]$. Fix $n$ and let $m=\lceil B_n/h\rceil$. Then
\[
\delta\ \ge\ (1-\omega)^{m-1}-\Pclean\big(N_n<m\big).
\]
In particular, if in the all-correct world the controller acts on at least $\lceil B_n/h\rceil$ of the first $n$
decisions with probability one, then, with $\kzt=\lceil\logd/\log(1/(1-\omega))\rceil$,
\[
B_n\ >\ h\,\kzt\ \ge\ \frac{1-\omega}{\omega}\,h\logd .
\]
\end{restatable}

To see why, suppose the controller is sure to beat the exposure cap even when nothing is wrong. Run it in the
world where every act it takes is wrong. Each wrong act is audited with conditional probability at most $\omega$, so the
controller passes $m-1$ acts without any audit with probability at least $(1-\omega)^{m-1}$. On that event it sees a
perfect record, behaves as in the all-correct world, and takes the $m$-th act, which reaches the budget; so validity needs
$(1-\omega)^{m-1}\le\delta$.

\proofidea{\Cref{thm:reserve}}{Couple the run in $\Ps_1$ (every act wrong) with the run in $\Pclean$ on one probability
space, using the same controller randomness and the same audit coins. The two runs coincide until the first audited
act, because every label the controller sees is the same. The event ``the first $m-1$ acts are unaudited and the clean run
acts $m$ times'' has probability at least $(1-\omega)^{m-1}-\Pclean(N_n<m)$, and on it the harm reaches $B_n$.}

\deployment At $\omega=0.1$ and $\delta=0.05$, $\kzt=\KztTen$: the budget must exceed $29h$. Halving the audit
probability to $0.05$ about doubles it ($\kzt=\KztFive$). We call $B_n$ the agent's \emph{reserve}: the budget that must
be in place by the time it is sure to act beyond the exposure cap (for $B_n=b_0+bn$ the condition is $b_0+bn>h\kzt$). With a budget that accrues from zero at $b$ per
decision, no valid controller can be sure of beating the exposure cap before decision $(h/b)\kzt\approx
(h/(b\omega))\logd$.

\begin{figure}[t]
\centering
\includegraphics[width=0.76\columnwidth]{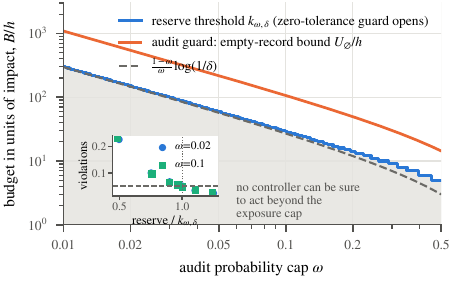}
\caption{The reserve threshold ($\delta=0.05$). At or below the blue curve, no valid controller with audit cap $\omega$
can be sure of beating the exposure cap when no decision is wrong (\cref{thm:reserve}); above it, the zero-tolerance guard
acts on that path (\cref{prop:zt}). Orange: the audit guard's empty-record bound $U_\varnothing/h$; its gate needs one more
unit. Inset (experiment E4): violation frequency of stop-on-detection rules with budget $j+0.5$ when every act is wrong, against
$j/\kzt$.}
\label{fig:reserve}
\end{figure}

\paragraph{When every decision gets harder.} \Cref{thm:reserve} uses worlds in which only acted decisions err, so
escalations reveal nothing. If every decision gets harder, escalations reveal errors too, so we count escalations and
audits alike as checks, made with probability at most $\kappa$.

\begin{proposition}[Every decision gets harder]\label{prop:uniform-body}
Let every impact be $h$ and the budget a constant $B$. For a fixed $s\ge0$, suppose no decision is wrong through $s$, and every later decision is wrong with probability
$r\in(0,1]$, independently of the controller and the audits. If a controller satisfies \eqref{eq:RB} in this world and,
in the all-correct world, escalates or audits each decision $t>s$ with conditional probability at most $\kappa<1$ given
what it has observed, then $B>h(k_{\kappa,\delta}-1)$. For $B>h\,k_{\kappa,\delta}$, the zero-tolerance guard of
\cref{prop:zt} with audit probability $\kappa$ meets this constraint and is valid under any change
(\cref{prop:uniform,cor:uniform-tight}).
\end{proposition}

\subsection{Guards that keep the budget}\label{sec:guards}

The first guard shows that \cref{thm:reserve} is exact when no decision is wrong.

\begin{restatable}[Zero-tolerance guard]{proposition}{propzt}\label{prop:zt}
Let $0<\omega<1$ and $h_t\le\hmax$. Consider the controller that audits every act with probability at least $\omega$ and
acts at $t$ if and only if (i) no audit so far has revealed an error and (ii) $\hmax\kzt<B_t$. It satisfies \eqref{eq:RB}
for every environment. In the all-correct world it acts on every decision $t$ with $B_t>\hmax\kzt$.
\end{restatable}

The guard exceeds the budget only if its first $\kzt$ wrong acts all escape the audits, which has probability at most
$(1-\omega)^{\kzt}\le\delta$. With constant impacts it meets \cref{thm:reserve} exactly in the all-correct world. But it
stops for good at the first audited error. The next guard keeps acting through errors that its budget can absorb.

Let $\psi(x)=e^x-1-x$. For a controller with audit floor $\omega>0$ (we set $\omega_t=1$ when $D_t=0$), define the
inverse-probability estimate of the harm done so far and a variance factor,
\[
\Shat_t=\sum_{u\le t}\frac{h_uD_u\xi_uE_u}{\omega_u},\qquad v(\lambda)=\frac{(1-\omega)\,\psi(\lambda\hmax)}{\omega\,\hmax}.
\]
$\Shat_t$ uses only audited acts, whose errors are revealed.

\begin{restatable}[Audit guard]{theorem}{thmguard}\label{thm:guard}
Assume \cref{def:protocol,ass:audit}, impacts $h_t\le\hmax$ known before acting, and an audit floor $\omega>0$. Let
$\Lambda$ be a finite nonempty set of values $\lambda>0$ with $\lambda>v(\lambda)$, and let $w_\lambda>0$ with
$\sum_{\lambda\in\Lambda}w_\lambda\le1$, both fixed in advance. Let
\[
U_t=\min_{\lambda\in\Lambda}\frac{\lambda\Shat_t+\log\big(1/(w_\lambda\delta)\big)}{\lambda-v(\lambda)} .
\]
Then $\Prob(S_t\ge U_t\text{ for some }t\ge0)\le\delta$ for every environment. Consequently, every controller that acts
at $t$ only if $U_{t-1}+h_t\le B_t$ satisfies \eqref{eq:RB} for every environment, whatever rule it uses to choose among
the decisions that this gate permits.
\end{restatable}

\proofidea{\Cref{thm:guard}}{For each $\lambda$, the gap between the true harm and its estimate is a sum of centred
increments bounded above by $h_t$, whose conditional variance is $h_t^2D_tE_t(1-\omega_t)/\omega_t\le h_t^2D_tE_t(1-\omega)/\omega$. Bennett's
inequality makes $\exp(\lambda(S_t-\Shat_t)-v(\lambda)S_t)$ a supermartingale, and Ville's inequality bounds its maximum.
The variance term depends on the true harm itself, which is bounded by moving it to the left side.}

Weighting each audited act by one over its audit probability makes the error $S_t-\Shat_t$ mean zero at each fixed time,
and Bennett's inequality controls it uniformly in time. So $U_t$ bounds the realized harm at all times, for every error
sequence, including errors that react to the agent's choices, and the gate can wrap any decision rule
(\cref{alg:guard}). Bounds of this kind exist in self-bounded form for one $\lambda$
\citep[Prop.~3]{zhu2026blindfold}; \cref{thm:guard} gives the impact-weighted form and uses it as a gate before each act.

\paragraph{The exact guard.} On a clean record, the audit guard's bound $U_t$ with 12 tuning values is
\EfourFloorRatio{} times the threshold of \cref{thm:reserve} at the audit rates of experiment E4 (\cref{fig:reserve}). The \emph{exact guard} replaces
Bennett's inequality by an exact computation for the audit coin (\cref{app:e-exact}). For equal impacts and one tuning
value $u>0$, its bound on the harm is $W_t=h(\logd+u\,C_t)/g(u)$, where $C_t$ counts the errors that audits have revealed
and $g(u)=-\log(1-\omega+\omega e^{-u})$. It may act when $W_{t-1}$, rounded up to a multiple of $h$, is below $B_t$. For large $u$ it opens on a clean record when $B_t>h\kzt$ (or $B_t>h(\kzt+1)$ when
$\logd/\log(1/(1-\omega))$ is an integer), and it can act again after an audited error when the budget permits
(\cref{cor:exact-open}; comparison with $U_t$: \cref{prop:dominates}). We feature the audit guard because the
\emph{exact mixture}, which combines 12 values of $u$, missed a rule for counting violations. We fixed this before experiment E10.

\paragraph{Positive error rates.} When acts err at a rate $q$ below the affordable rate $\qb$, acting on every decision
needs a larger reserve, which grows as $q$ approaches $\qb$.

\begin{proposition}[Positive error rates]\label{prop:rates-body}
Fix $h>0$, $\qb\in(0,1)$ and $\omega,\delta,\alpha\in(0,1)$ with $\alpha+\delta<1$. Let every impact be $h$,
$B_t=b_0+bt$, and $q=\qb-\Delta\ge0$ with $\Delta>0$. In $\Ps_q$: (a) every controller that satisfies \eqref{eq:RB} and, for every $n$, acts on all of the first $n$
decisions with probability at least $1-\alpha$ needs $b_0\ge(1+o(1))\,h\,\qb(1-\qb)\log(1/(\alpha+\delta))/(2\Delta)$ as
$\Delta\to0$; (b) the exact guard with one tuning value $u=d\Delta$, for a fixed $d\in(0,\min\{1,1/(2\qb)\}]$, auditing each act with
probability $\omega$ and acting exactly when $W_{t-1}+h\le B_t$, does so whenever $b_0\ge C h/\Delta$, with $C$
depending only on $\omega,\delta,\alpha,d$ (\cref{prop:rates,prop:exact-suff}).
\end{proposition}

The guard of (b) stays valid under any change. So the necessary and the sufficient initial reserve for uninterrupted
action both grow like $h/(\qb-q)$; their constants differ (\cref{app:e-q}).

\section{When The Overseer Errs}\label{sec:oversight}

Real overseers miss errors and raise false alarms. This section shows what that costs in the stable world of
\cref{sec:earning}. When the agent escalates
decision $t$, the overseer returns a label $Y_t$ instead of $E_t$. Using a fresh noise draw, independent of the errors, the controller and the audits, it \emph{misses} an error
with probability $c$ (for example, when it shares the model's blind spot) and raises a \emph{false alarm} on a correct
decision with probability $\eta$ (for example, when an answer key is wrong). The agent then sees ``wrong'' labels at the
rate
\[
\qtil(q)=q(1-c)+(1-q)\eta=\eta+q(1-c-\eta).
\]
The overseer is \emph{informative} if $\eta<1-c$, so that $\qtil$ increases with $q$. Escalations still cause
no harm; only their labels can err.

\begin{restatable}[Known noise]{proposition}{propnoisy}\label{prop:noisy}
In the setting of \cref{thm:escalation}, let labels come from an informative overseer with known $c$ and $\eta$. Let
$f\in(0,1]$ with $\qb/f<1$, and let $q<\qb/f$. For every sequence of controllers that is $\delta$-valid (for these $c,\eta$
and every $q\in[0,1]$) and automates a fraction $f$ at $q$,
\[
\liminf_{n\to\infty}\E_q[\Nesc]\ \ge\ \frac{\logd}{\kl\big(\qtil(q)\,\|\,\qtil(\qb/f)\big)} .
\]
\end{restatable}

Noise never lowers this bound, because the labels are a garbled version of the errors. The cost can be large: at $q=0$
and $f=1$ the bound is at least $2(1-\qb)\eta\logd/\qb^2$ for every informative overseer, while the noiseless bound is at most
$\logd/\qb$. At $\qb=0.005$ and $\delta=0.05$, a false-alarm and miss rate of $0.005$ each raises the bound from
\DboundClean{} to \DboundNoise{} escalations. For $f=1$ and fixed $q<\qb$, test-then-act with threshold $\qtil(\qb)$ and the prior of \cref{prop:tta} attains this
bound to first order as $\delta\to0$ (\cref{cor:tta-match}).

When the overseer's error rates are not known, earning autonomy can become impossible. Suppose it is known only
that $c\le\bar c$ and $\eta\le\bar\eta$, and call a controller $\delta$-valid for this class if it is $\delta$-valid for every
such $(c,\eta)$.

\begin{restatable}[Unknown noise]{proposition}{propident}\label{prop:ident}
Let $f\in(0,1]$ with $\qb/f<1$ and $\delta<1$. Let the true world be $(q,c,\eta)$ with $c\le\bar c$ and $\eta\le\bar\eta$, and
let $x=\qtil(q)$ be its rate of ``wrong'' labels. If $\bar c=1$, or if $\bar c<1$ and $x>(1-\bar c)\,\qb/f$, then no
sequence of controllers that is $\delta$-valid for the class automates a fraction $f$ at $(q,c,\eta)$, however many
decisions it escalates.
\end{restatable}

The reason is that a second world in the class, with an error rate above $\qb/f$ and an overseer that never raises
false alarms, produces labels with the same law, so a controller that automates $f$ in the true world also does so in
the second world, where it breaks the budget. So with a never-missing overseer, a model cannot be certified to an error rate below the overseer's false-alarm
rate if that rate may be zero. For $\bar c<1$ the threshold is exact: with a known horizon, a rule that explores and then commits reaches $f$ whenever
$x\le(1-\bar c)\qb/f$, including equality (\cref{prop:ident-attain}). For $f=1$ and fixed $x<(1-\bar c)\qb$,
test-then-act attains the limiting cost $\logd/\kl(x\|(1-\bar c)\qb)$ to first order as $\delta\to0$
(\cref{cor:tta-unknown}); at equality the expected number of escalations must grow with the horizon.

\paragraph{Noisy audits.} \Cref{thm:reserve} still holds under the independent label noise above. If each wrong act is
reported with conditional probability at least $\omega_t(1-\bar c)$ for a known $\bar c<1$, the audit and zero-tolerance
guards stay valid when every report counts as an error and the floor $\omega(1-\bar c)$ replaces $\omega$
(\cref{prop:noisy-guard}).

\section{Experiments}\label{sec:experiments}

The experiments measure what the guarantees cost on real model outputs, whose errors share causes and whose labels
contain mistakes, and whether the predictions of \cref{sec:earning,sec:keeping,sec:oversight} survive these departures
from the theory's assumptions. \Cref{tab:predictions} lists selected predictions, each fixed before its run, with their
outcomes; earlier Jev runs informed the design of E8. Violation frequencies are pooled within a setting over replay
orders of these deployments, not over new deployments. Experiments E1 to E13 are described in \cref{app:experiments,app:repro}.

\paragraph{Data and protocol.} We replay \EeightItems{} decisions of \ModelName{} on 31 public benchmarks
\citep{deusser2026evaluating}. The error of each decision is its disagreement with the benchmark's answer key, and a
\emph{deployment} is one task (or one output head of a task). We repeated the real-data parts of E1 to E3 and E8 with
the open-weight Kev-9B \citep{palmer2026kev}, under a protocol fixed before its outputs were seen. Unless stated
otherwise, every impact is $h=1$, $b=0.02$ ($\qb=0.02$, so the exposure cap acts on about 2\% of decisions),
$\delta=0.05$ and $\omega=0.05$.

\begin{figure*}[t]
\centering
\includegraphics[width=\textwidth]{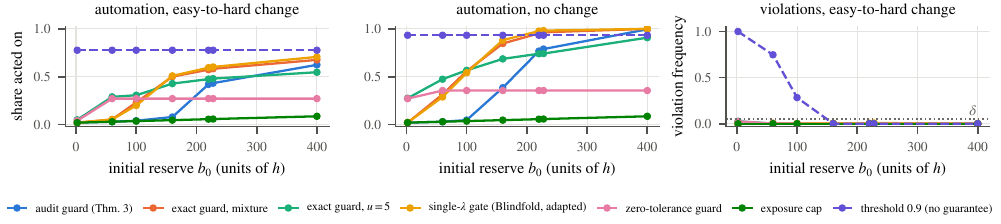}
\caption{The reserve sweep (E10) on the \EeightStreams{} easy-to-hard pairs of real Jev decisions. Left and centre:
share of decisions acted on against the initial reserve $b_0$, with the change and on the matched controls. Right:
violation frequency with the change; dotted: $\delta=0.05$. Every guard stays within $\delta$, and none acts less as the reserve grows; the threshold rule acts on many decisions but breaks the budget at small reserves.}
\label{fig:sweep}
\end{figure*}

\begin{table}[t]
\caption{Selected predictions and outcomes. \emph{Held}: the stated prediction was met in the tested settings. Full
criteria and other outcomes are in \cref{app:experiments}.}
\label{tab:predictions}
\centering\footnotesize
\renewcommand{\arraystretch}{1.0}
\begin{tabularx}{\columnwidth}{@{}>{\raggedright\arraybackslash}p{0.9cm}>{\raggedright\arraybackslash}X>{\raggedright\arraybackslash}p{1.75cm}@{}}
\toprule
Exp. & Prediction & Outcome \\
\midrule
E2, E11 & test-then-act near the bound; below DAL-F & held \\
E3 & scheduled checks miss the adversary; random ones do not & held \\
E8 & at $b_0=2$, rules without random checks violate more after the switch & held; Kev: all but one \\
E10 & automation does not fall as the reserve grows; validity checks pass & held \\
E13 & audits that grow with impact raise the exact guard's automation & held \\
E4, E5, E7 & the threshold $\kzt$ appears; the reserve grows near $\qb$ & held \\
E9 & DAL-F tracks the noise bound; the second world of \cref{prop:ident} breaks the budget & held; side tests: one inconclusive, one not held \\
E12 & a rerun of one E9 cell is within 2 s.e.\ of its exact mean & not held \\
\bottomrule
\end{tabularx}
\end{table}

\subsection{Earning autonomy}\label{sec:exp-earning}

In controlled classes with independent errors (E2, E11), test-then-act with a point mass at the true rate needs
\EtwoPointTta{} times the bound of \cref{thm:escalation}; the mixture, which does not know $q$, needs \EtwoTtaMix{} times,
and DAL-F needs \EtwoDalfAll{} times. No run of test-then-act violated the budget. On \EtwoRealSettings{} settings of
\EtwoRealDistinct{} real classes (confidence bins), where a check finds no sign that the exact confidence predicts the
error, the mixture needs \EtwoRealTtaMix{} times the bound; these rows lie outside the i.i.d.\ theorem.

\subsection{After a change}\label{sec:exp-change}

\paragraph{Controlled streams (E3).} The world is all-correct until a switch; then an adversary makes every act wrong
except those it expects to be checked. In this construction, a guard that checks every twentieth act violated in
\EthreeScheduled{} of replays and its checks never saw an error, as in the proof of \cref{prop:turkey}. With random secret
checks at the same rate, no controller violated in more than \EthreeRandomMax{} of replays.

\paragraph{Real decisions (E8).} An \emph{easy-to-hard} stream of 6,000 decisions takes its first half from a deployment
where the model's confident decisions are rarely wrong and its second half from one where they are often wrong
(\EeightStreams{} pairs). Its \emph{matched control} is identical up to the change and has no change afterwards. The
tasks were chosen by their recorded error rates, so on Jev this is an exploratory stress test. The \EeightRulesTestable{} rules without random checks include thresholds \citep{wu2026reflex}, Learn-then-Test
\citep{messoudi2026calibration} and a conformal gate \citep{kourtis2026type} (\cref{app:g-change}); we measure them
against our budget, not against their own guarantees. At $b_0=2$, each of them violated more often after the switch than on its control (\cref{fig:change}):
the conformal gate in \EeightConformalChange{} of replays against \EeightConformalCtl{}, and Learn-then-Test in
\EeightLTTChange{} against none. No valid controller violated in more than \EeightValidMax{} of replays in any setting; at this reserve the audit guard
acts only where the exposure cap would, so its safety costs autonomy. On Kev-9B, every rule that we could test except threshold $0.99$ also violated more often after the switch. In a real switch from Kev v2 back to v1, the
certify-once rule's acts erred at \KevCPAfter{} (from \KevCPBefore{}), above its 2\% target, though without a violation
(\cref{app:g-kev}).

\subsection{The reserve in practice}\label{sec:exp-reserve}

\paragraph{Reserve sweep (E10).} On the same streams we vary the initial reserve $b_0$ and run the guards side by side,
together with a single-$\lambda$ gate adapted from Blindfold \citep{zhu2026blindfold} (\cref{app:g-v5}). On both stream types, mean automation rose with the reserve for
every valid controller except the zero-tolerance guard, which is flat from $b_0=60$, and all stayed within $\delta$
(\cref{fig:sweep}; largest pooled violation frequency \EtenMaxValidViolPct{}). The exact guards open far below the audit
guard: at $b_0=160$ on the changing streams the exact mixture acts on \EtenMixAutoOneSixtyChgPct{} of decisions, against
\EtenBenAutoOneSixtyChgPct{}. The Blindfold adaptation and the exact mixture tie at $b_0=2$; the mixture acts more at 60
and 100, the adaptation more from 160 up, and we specified no ranking. A threshold of $0.9$ acts on
\EtenThrNineAutoChgPct{} of decisions but violates in \EtenThrNineViolSixtyPct{} of the changing replays at $b_0=60$.

\paragraph{Unequal impacts (E13).} With impact 10 on a random 10\% of decisions, audits that grow with the impact (\cref{rem:impact-audits}) raise
the exact guard's automation from \EthirteenFloorAutoPct{} to \EthirteenPropAutoPct{} at $b_0=1200$, at similar audit
effort (\cref{app:g-v5}).

\subsection{Imperfect oversight}\label{sec:exp-oversight}

In E9(a), rerun in E11, the overseer's error rates are known ($q=0$, equal rates of misses and false alarms).
Test-then-act needs \EnineTtaMix{} times the bound of \cref{prop:noisy}, and DAL-F \EnineDalf{} times. E9(b) runs the
two worlds behind \cref{prop:ident}. In the true world the model never errs, but the overseer raises false alarms at rate
$\eta$. In the second world the model errs at rate $\eta$ and the overseer is perfect. The escalation labels look the same, so a
controller cannot tell the worlds apart. DAL-F, told that the false-alarm rate is $\eta$, never violated in the true world and
violated in \EnineAliasedHigh{} runs of the second at each $\eta\ge1.5\,\qb$ (\cref{fig:oversight}).
One side test was inconclusive (E9.b3) and one did not hold at the pre-set horizon (E9.c5). E12 missed its
criterion: a fresh rerun of the E9(a) cell with the lowest earlier ratio gave \EtwelveFreshMean{} against the exact \EtwelveExact{}
($z=\EtwelveFreshZ$); pooled with exploratory reruns, \EtwelvePooledMean{} (\cref{app:g-v5}).

\section{Related Work}\label{sec:related}

\paragraph{Gates and the cost of labels.} Many selective prediction rules \citep{chow1970optimum,geifman2017selective}, Learn-then-Test
\citep{angelopoulos2025learn} and gates for decision models \citep{messoudi2026calibration,kourtis2026type,wu2026reflex}
use a fixed or once-calibrated rule. Feedback only through
abstention appears in KWIK learning \citep{li2008knows} and online selective classification \citep{gangrade2021online},
with apple tasting as the mirror case \citep{grant2021apple,raman2023apple}.
Deferral costs \citep{saketos2026defer} and change-of-measure label-cost bounds
\citep{kaufmann2016complexity,khosravi2026conformal,mondal2026old} are the closest relatives of \cref{thm:escalation}.
Test-then-act builds on Wald's test \citep{wald1945sequential}; agent reliability certificates \citep{bhardwaj2026agent}
also stop checking once they pass, and conservative bandits \citep{wu2016conservative} build a budget before taking risk.
\Cref{prop:tta} adds that the budget earned while escalating protects an unobserved run of acts of any length.

\paragraph{Random checks, change and overseers.} Inverse-probability confidence sequences \citep{howard2021time,ham2023designbased}, random checks of
accepted outputs \citep{kiyani2026cheap,gibbs2026selective}, \citet[Lemma~11]{gangrade2021online} and Blindfold \citep{zhu2026blindfold} underlie \cref{thm:guard}. Certify-then-act rules fail against adaptive adversaries \citep{singh2026limits}; Drift2Act
\citep{lamaakal2026drifttoaction} audits at random under drift; JASCO audits a stronger judge's acceptances around Jev and
bounds a ratio of expected errors asymptotically under i.i.d.\ sampling \citep{liu2026jasco}. We give the reserve that a per-act audit cap requires and a zero-tolerance guard that attains it when no decision is
wrong. Limits of noisy labels and repeated verification are known for evaluation
\citep{dorner2025limits,chen2026partial,han2026partially,iyengar2026sample}.

\section{Limitations And Conclusion}\label{sec:conclusion}

The escalation bounds assume equal impacts and no audits and hold within one class; \cref{thm:reserve} assumes equal
impacts, and \cref{prop:uniform-body} a constant budget. The guards assume known impacts, and we treat escalation as
harmless. Our evidence is from replays and controlled streams, not a live agent.

In sum, a stable class needs finitely many escalations in expectation for full autonomy. Under change, with capped audits, beating the exposure cap with certainty needs a reserve of about
$(h/\omega)\logd$.

\section*{Impact Statement}

This paper studies when an AI agent may act without human review while keeping the harm of its mistakes within a
budget. Its results can help builders of agents decide how many decisions to escalate, how often to audit and how much
reserve to hold, and they show that common practices, such as certifying a threshold once and then trusting it, can
fail without warning after a change. The guarantees hold only under the stated assumptions; in particular, they assume
known impacts and audits that miss errors no more often than stated. A deployment that violates these assumptions may be less safe than the numbers
suggest. The decision-model responses used in our replays are for research use only and are not redistributed.

\section*{AI Disclosure Statement}

The authors used generative AI tools during the research and preparation of this paper. The authors formulated the
research problem and model, developed the original research ideas, and derived the initial mathematical results. Claude
and ChatGPT were used to assist in refining and improving the mathematical results and arguments, conducting literature
searches, developing experimental code, and drafting, editing, and proofreading the manuscript. The authors
independently verified all mathematical results, proofs, citations, references, experimental code, and findings. The
authors also reviewed and substantially rewrote the AI-generated material. The authors take full responsibility for the
originality, accuracy, correctness, and integrity of the entire paper.

\bibliography{refs}
\bibliographystyle{icml2027}

\newpage
\appendix
\crefalias{section}{appendix}\crefalias{subsection}{subappendix}
\crefname{appendix}{Appendix}{Appendices}\Crefname{appendix}{Appendix}{Appendices}
\crefname{subappendix}{Appendix}{Appendices}\Crefname{subappendix}{Appendix}{Appendices}
\onecolumn
\counterwithin{theorem}{section}
\counterwithin{proposition}{section}
\counterwithin{corollary}{section}
\counterwithin{definition}{section}
\counterwithin{assumption}{section}
\counterwithin{remark}{section}
\counterwithin{table}{section}
\counterwithin{figure}{section}
\renewcommand{\theHtheorem}{\thesection.\arabic{theorem}}
\renewcommand{\theHproposition}{\thesection.\arabic{proposition}}
\renewcommand{\theHcorollary}{\thesection.\arabic{corollary}}
\renewcommand{\theHdefinition}{\thesection.\arabic{definition}}
\renewcommand{\theHassumption}{\thesection.\arabic{assumption}}
\renewcommand{\theHremark}{\thesection.\arabic{remark}}
\renewcommand{\theHtable}{\thesection.\arabic{table}}
\renewcommand{\theHfigure}{\thesection.\arabic{figure}}
\section{Notation, classical tools and proof ideas}\label{app:notation}

This appendix collects the notation of the paper and the classical results that the proofs use. Every symbol is also
defined where it is first used. The last subsection collects the short proof ideas of the results of
the main text. \Cref{tab:A-map} lists the results, the environments and audits that each one assumes, and where each is
proved.

\begin{table}[!htbp]
\caption{The results and where they are proved. ``Stable world'': independent errors at one rate, in a class of decisions
that the agent cannot tell apart before acting, with labels from escalations only. ``Silent-error worlds'': the worlds
$\Ps_r$ of \cref{sec:setting}, in which errors may depend on the choice to act. A lower bound needs validity only in the
worlds named; a controller's guarantee holds in every environment named.}
\label{tab:A-map}
\centering\small
\renewcommand{\arraystretch}{1.12}
\begin{tabularx}{\textwidth}{@{}>{\raggedright\arraybackslash}p{3.5cm}>{\raggedright\arraybackslash}p{2.3cm}>{\raggedright\arraybackslash}X>{\raggedright\arraybackslash}p{2.6cm}l@{}}
\toprule
Result & Kind & Environments & Audits & Proof \\
\midrule
\Cref{prop:shared} (shared cause) & exact requirement & errors independent given a latent rate & none & \cref{app:c-shared} \\
\Cref{thm:escalation} (escalations) & lower bound & stable world & none & \cref{app:d-bound} \\
\Cref{prop:tta} (test once, then act; \cref{prop:tta-valid,prop:tta-cost,cor:tta-match}) & valid controller; first-order match for $f=1$ with the fixed prior & stable world, truthful labels (\cref{app:d-tta} extends to noisy labels) & none & \cref{app:d-tta} \\
\Cref{thm:dal} (DAL-F) & valid controller & errors with a class rate that does not depend on acting \eqref{eq:assA} & none, or random secret & \cref{app:d-dalf} \\
\Cref{prop:turkey} (predictable checks) & lower bound & all-correct world and one environment that sees the checks & seen in advance & \cref{app:e-turkey} \\
\Cref{thm:reserve} (reserve) & lower bound & silent-error worlds & random secret, cap $\omega$ on each & \cref{app:e-reserve} \\
\Cref{prop:uniform-body} (every decision gets harder; \cref{prop:uniform,cor:uniform-tight}) & lower bound; attained within $h$ & uniform-rise worlds & random secret; conditional clean-path check cap $\kappa$ after $s$ & \cref{app:e-uniform} \\
\Cref{prop:zt} (zero-tolerance guard) & valid controller; exact in the all-correct world & every environment & random secret, floor $\omega$ & \cref{app:e-zt} \\
\Cref{thm:guard} (audit guard) & valid controller & every environment & random secret, floor $\omega$ & \cref{app:e-guard} \\
\Cref{prop:exact,cor:exact-open,prop:dominates} (exact audit guard) & valid controller; one large enough tuning opens at the threshold or one impact above & every environment & random secret, floor $\omega$ & \cref{app:e-exact} \\
\Cref{prop:rates-body} (positive error rates; \cref{prop:rates}) & orders for uninterrupted action in $\Ps_q$ & silent-error world $\Ps_q$ & random secret; fixed $\omega$ for sufficiency & \cref{app:e-q} \\
\Cref{thm:reserve-q} (reserve, $q>0$) & lower bound & silent-error worlds & random secret, cap $\omega$ & \cref{app:e-q} \\
\Cref{prop:guard-reserve-q} (audit guard, $q>0$) & sufficient reserve & silent-error world $\Ps_q$ & random secret, exactly $\omega$ & \cref{app:e-q} \\
\Cref{prop:noisy} (known noise) & lower bound & stable world, noisy labels & none & \cref{app:f-known} \\
\Cref{prop:ident,prop:ident-attain} (unknown noise) & exact threshold & stable world, noisy labels & none & \cref{app:f-unknown} \\
\Cref{prop:review} (several reviewers) & error rates of a panel & the panel model of \cref{app:f-review} & none & \cref{app:f-review} \\
\Cref{prop:noisy-guard} (noisy auditor) & valid controllers & every environment; auditor's miss rate at most $\bar c$ & random secret, floor $\omega$ & \cref{app:f-audits} \\
\bottomrule
\end{tabularx}
\end{table}

\subsection{Notation}\label{app:notation-table}

\begin{center}
\small
\renewcommand{\arraystretch}{1.15}
\begin{tabularx}{\textwidth}{@{}l>{\raggedright\arraybackslash}X l@{}}
\toprule
Symbol & Meaning & Defined in \\
\midrule
$t=1,2,\dots$ & index of a decision & \cref{sec:setting} \\
$c_t$ & context of decision $t$, revealed before the agent chooses & \cref{sec:setting} \\
$h_t\in(0,\hmax]$ & impact: the harm if the agent acts at $t$ and the action is wrong & \cref{sec:setting} \\
$D_t\in\{0,1\}$ & $1$ if the agent acts at $t$, $0$ if it escalates & \cref{sec:setting} \\
$E_t\in\{0,1\}$ & $1$ if acting at $t$ would be wrong & \cref{sec:setting} \\
$X_t=h_tD_tE_t$, $S_t=\sum_{u\le t}X_u$ & harm at $t$ and cumulative harm & \cref{sec:setting} \\
$\omega_t$, $\xi_t$ & audit probability of act $t$ and its audit coin, $\Prob(\xi_t=1)=\omega_t$ & \cref{def:protocol} \\
audit cap, audit floor $\omega$ & $\omega_t\le\omega$, respectively $\omega_t\ge\omega$, on every act & \cref{sec:setting} \\
$B_t$, $b$, $b_0$ & budget at time $t$; allowance per decision; initial budget ($B_t=b_0+bt$) & \cref{sec:setting} \\
$\delta$ & risk level: the budget may be reached with probability at most $\delta$ & \eqref{eq:RB} \\
$\qb=b/h$ & affordable error rate & \cref{sec:earning} \\
$q$ & error rate: of every decision in a stable world; of acted decisions in $\Ps_q$ (\cref{app:keeping}) & \cref{sec:earning} \\
$\Pclean$ & all-correct world: no decision is wrong & \cref{sec:setting} \\
$\Ps_r$, $\Ps_{r,s}$ & silent-error world: escalated decisions are right, acted decisions wrong with probability $r$ (after time $s$); expectation $\Es_r$ & \cref{sec:setting}, \cref{def:env} \\
$P_q$, $\E_q$ & stable world with error rate $q$, in which escalated decisions err too & \cref{sec:earning} \\
$N_n$, $\Nesc$ & numbers of acts and of escalations among the first $n$ decisions & \cref{sec:earning} \\
$\kl(x\|y)$ & binary Kullback--Leibler divergence, natural logarithm & \cref{thm:escalation} \\
$\KL(P\|Q)$ & Kullback--Leibler divergence between laws & \cref{app:notation-tools} \\
$\kzt=\lceil\logd/\log(1/(1-\omega))\rceil$ & reserve threshold in units of impact & \cref{thm:reserve} \\
$\Shat_t$, $U_t$ & inverse-probability estimate of the harm; the audit guard's upper bound & \cref{thm:guard} \\
$\psi(x)=e^x-1-x$, $v(\lambda)$ & Bennett's function; the audit guard's variance factor & \cref{thm:guard} \\
$c$, $\eta$ & overseer's miss rate and false-alarm rate & \cref{sec:oversight} \\
$\qtil(q)=\eta+q(1-c-\eta)$ & rate of ``wrong'' labels seen through the overseer & \cref{sec:oversight} \\
$\bar c$, $\bar\eta$ & known upper bounds on $c$ and $\eta$ & \cref{prop:ident} \\
$f$ & target share of decisions acted on & \cref{sec:earning} \\
$\VaR_{1-\delta}(Q)$ & value-at-risk: $\inf\{x:\Prob(Q>x)\le\delta\}$ & \cref{sec:setting} \\
\bottomrule
\end{tabularx}
\end{center}

\subsection{Classical tools}\label{app:notation-tools}

The following results are standard. We state them so that the proofs are self-contained, and we prove the one whose
form is less common.

\begin{lemma}[Ville's inequality; \citealp{ville1939etude}]\label{lem:ville}
If $(M_t)_{t\ge0}$ is a nonnegative supermartingale with $M_0\le1$, then $\Prob(\exists t\ge0:\ M_t\ge c)\le1/c$ for every
$c>0$.
\end{lemma}

\begin{lemma}[Bennett's moment bound; \citealp{bennett1962probability}]\label{lem:bennett}
Let $Z\le1$ be a random variable with $\E Z=0$ and $\E Z^2=\sigma^2$, and let $\psi(x)=e^x-1-x$. For every $\theta\ge0$,
\[
\E e^{\theta Z}\le\exp\big(\sigma^2\psi(\theta)\big).
\]
\end{lemma}

\begin{proof}
The proof compares $e^{\theta z}$ with a quadratic in $z$. The function $u\mapsto(e^u-1-u)/u^2$, extended by $1/2$ at
$u=0$, is nondecreasing on $\R$. For $z\le1$ and $\theta\ge0$ we have $\theta z\le\theta$, so
\begin{align*}
\psi(\theta z)&=(\theta z)^2\,\frac{\psi(\theta z)}{(\theta z)^2}\\
&\le(\theta z)^2\,\frac{\psi(\theta)}{\theta^2}\\
&=z^2\psi(\theta),
\end{align*}
that is, $e^{\theta z}\le1+\theta z+z^2\psi(\theta)$. Taking expectations and using $\E Z=0$ gives
$\E e^{\theta Z}\le1+\sigma^2\psi(\theta)$, and $1+y\le e^y$ gives the claim.
\end{proof}

\begin{lemma}[Data-processing inequality for events; \citealp{kaufmann2016complexity}, Lemma~1]\label{lem:dataproc}
Let $P$ and $Q$ be probability measures on a $\sigma$-field $\cO$ with $P\ll Q$. For every event $A\in\cO$,
\[
\kl\big(P(A)\,\|\,Q(A)\big)\le\KL\big(P|_{\cO}\,\|\,Q|_{\cO}\big).
\]
\end{lemma}

\begin{lemma}[Elementary facts]\label{lem:facts}
\leavevmode
\begin{enumerate}[label=(\roman*),leftmargin=2em,itemsep=1pt]
\item $\omega\le\log(1/(1-\omega))\le\omega/(1-\omega)$ for $\omega\in[0,1)$.
\item $\kl(x\|y)=x\log(1/y)+(1-x)\log(1/(1-y))-H(x)\ge x\log(1/y)-H(x)\ge x\log(1/y)-\log2$, where
$H(x)=-x\log x-(1-x)\log(1-x)$ is the binary entropy.
\item For integers $m\ge1$, $m!\le e\,m^{m+1/2}e^{-m}$.
\item For integers $m\ge1$, $\Prob(\Poi(m)\ge m)>1/2$. Since $\Prob(\Poi(m)\ge m)=\Prob(\mathrm{Gamma}(m,1)\le m)$, this
says that the median of $\mathrm{Gamma}(m,1)$ is below its mean \citep{chen1986bounds}.
\item If $J\to\infty$ and $J\rho_J\to\mu$, then $\Bin(J,\rho_J)\to\Poi(\mu)$ in distribution.
\item (Chernoff) For $0<\mu<m$, $\Prob(\Poi(\mu)\ge m)\le e^{-\mu}(e\mu/m)^m$.
\end{enumerate}
\end{lemma}

\subsection{Proof ideas for the results of the main text}\label{app:proof-ideas}

The complete proofs are in \cref{app:setting,app:earning,app:keeping,app:oversight}. The ideas below summarize them.

\printproofideas

\section{Extended related work}\label{app:related}

This appendix extends \cref{sec:related}. For each line of work it says what we use from it and what our setting adds.
The groups follow the parts of our setting: the tools, feedback through escalation, random audits, change, imperfect
overseers, and risk budgets for agents.

\paragraph{Classical tools.} Our proofs use change-of-measure lower bounds for sequential tests
\citep{wald1945sequential,kaufmann2016complexity,garivier2016optimal}, Ville's inequality and time-uniform confidence
sequences \citep{ville1939etude,howard2021time,waudbysmith2024estimating}, Bennett's inequality
\citep{bennett1962probability}, the entropic value-at-risk and its duality with the Kullback--Leibler divergence
\citep{nemirovski2006convex,ahmadijavid2012entropic}, and Blackwell's comparison of experiments
\citep{blackwell1953equivalent}. The success-run argument behind \cref{thm:reserve}, that a run of unaudited acts gives no
evidence, is classical; continuous sampling plans in quality control \citep{dodge1943sampling} use the same random
inspection of a stream of items. We do not claim these tools. What is ours is their combination into lower bounds and
controllers for a time-uniform budget on realized, impact-weighted harm when acted decisions reveal nothing.

\paragraph{Gates that certify once.} Selective prediction with a reject option \citep{chow1970optimum,geifman2017selective},
distribution-free risk control \citep{bates2021distribution,angelopoulos2024conformal,angelopoulos2025learn}, and robots
that ask for help \citep{ren2023robots} calibrate a rule and then act. Gates built for decision models follow the same pattern: probability thresholds \citep{wu2026reflex},
Learn-then-Test thresholds \citep{messoudi2026calibration}, per-type conformal gates \citep{kourtis2026type} and conformal
risk-controlled agents \citep{feng2026cora}. Their guarantees hold when later decisions are exchangeable with, or drawn
from the same distribution as, the calibration data. \Cref{prop:turkey} and the replays of \cref{sec:exp-change} show what
happens to such rules after a change when acting reveals nothing; the controllers of \cref{sec:guards} can wrap any of
them as an inner decision rule.

\paragraph{Decision models as runtime gates.} JevAct \citep{shoham2026jevact} places a decision model before the tool
calls of an agent and measures task success. \citet{beno2026policygates} evaluates 22 hosted decision models as allow,
block or ask gates for coding agents at a fixed threshold, and finds that explicit policy boundaries improve detection and
reduce false alarms. LEASH \citep{zhu2026leash} uses Jev or OpenAI's Decisions API as task, action and commit gates for
robots, in simulation and on physical robots, and measures harm and safe task success. \citet{cognetti2026jev} evaluate
Jev as an input filter with selective review of outputs for a small LLM, and compare tiered and single gates at matched
rates of benign refusals. \citet{lee2026jevreward} use Jev's probability as a reward in reinforcement learning, with a confidence gate that
sends only uncertain verdicts to a stronger LLM judge. In a human audit of 200 late rollouts, Jev passed ten harmful
responses with confidence; run on them, the default judge caught none and stronger LLM judges caught one, so delegation
inside the uncertain band leaves confident errors unchecked. These gates use fixed thresholds. None gives a statistical certificate on the harm of the actions taken,
which is what our results add for such gates.

\paragraph{Feedback only through escalation, and the cost of labels.} The learner that sees a label only when it
abstains appears in KWIK learning \citep{li2008knows}, in online selective classification with limited feedback
\citep{gangrade2021online}, in learning that avoids catastrophe by asking for help \citep{plaut2024avoiding,plaut2025safe},
and in safe online classification with a validity notion for unit impacts \citep{baharav2025good}.
\citet{saketos2026defer} bound the cost of deferral to congested experts in regret form. With the mirror feedback, in
which answered rounds reveal their loss, \citet[Thm.~1]{lee2026online} bound the realized selective risk at a fixed
horizon against adaptive losses. Label-cost lower bounds by
change of measure appear in \citet{mondal2026old}, for release decisions under evaluator drift, in Conformal Selective
Acting \citep{khosravi2026conformal}, and in policy testing \citep{ariu2025policy}. \Cref{thm:escalation} uses the same
logic. Its setting differs in three ways: the requirement is a time-uniform budget on realized, impact-weighted harm;
acted decisions reveal nothing; and the bound counts the total escalations of any controller that becomes autonomous.

\paragraph{Random audits with inverse-probability weights.} Inverse-probability confidence sequences with adaptive
propensities \citep{ham2023designbased}, weighted sampling in risk-limiting financial and election audits
\citep{shekhar2023risklimiting,stark2022alpha}, and random checks of accepted outputs
\citep{kiyani2026cheap,hajihashemi2026online,gibbs2026selective,zhang2026cared} estimate an error rate or a total from a
random subset of checked items. Their guarantees hold at a fixed horizon \citep{kiyani2026cheap,hajihashemi2026online}, in
expectation \citep{gibbs2026selective} or in the long run \citep{zhang2026cared}. An online cascade for LLM judging \citep{liu2026jasco} accepts a Jev verdict, escalates to a stronger judge, or
asks for a gold label, re-tunes its thresholds from the labels collected, and audits a random share of the stronger
judge's acceptances; its guarantee bounds the ratio of expected errors to expected reports asymptotically, under i.i.d.\
data and an assumed bound on calibration bias. Its accepted Jev verdicts are never audited, so a change in their error
rate goes unseen (\cref{prop:turkey}). Active, anytime-valid risk-controlling
prediction sets \citep{xu2024active} update the selected rule over time from labels queried at random, with guarantees at
all times on the population risk of the selected rule under i.i.d.\ data. Online conformal risk control with delayed
feedback and a limited tracking capacity \citep{wang2026capacity} uses inverse-probability weights and controls the
expected average loss for arbitrary data, up to a term for saturated capacity. OSCAR \citep{kuroki2026oscar} has the
feedback of our setting in financial screening: reviewed alerts reveal their labels, and auto-cleared alerts reveal them
only through randomized quality checks, with a floor on the check probability and a delay. From inverse-probability
weights and Freedman's inequality, it certifies that every routing policy it deploys from a finite library, at every
scheduled refresh, has population risk below a threshold, assuming that the conditional risk of each policy stays
constant over time; \cref{thm:guard} needs no such assumption. Blindfold
\citep[Prop.~3]{zhu2026blindfold} gives a self-bounded bound for binary violations with one value of $\lambda$; and \citet[Lemma~11, Theorem~12]{gangrade2021online} give a
related bound for adaptive errors with a constant check rate. \Cref{thm:guard} states the impact-weighted, time-uniform
form with a grid of $\lambda$ values and uses it as a budget gate inside the act-or-escalate controller. Its statistical
core is assembled from these results; the reserve lower bound and its exact attainment are new.
\Cref{tab:B-closest} sets the closest of these bounds side by side.

\begin{table}[!htbp]
\caption{The closest audit bounds, as described in the paragraph above and in \cref{rem:guard-prior,rem:impact-audits},
and \cref{thm:guard}. Every row checks a random subset of items with known probabilities and bounds a total or a rate
from the checked ones. This paper adds the reserve results around the last row: the reserve that every valid controller
with capped audits needs (\cref{thm:reserve,thm:reserve-q}), a guard that meets it exactly in the all-correct world
(\cref{prop:zt}), a reserve that suffices for the audit guard at a positive error rate (\cref{prop:guard-reserve-q}),
and the guards with a noisy auditor (\cref{prop:noisy-guard}).}
\label{tab:B-closest}
\centering\footnotesize
\renewcommand{\arraystretch}{1.15}
\begin{tabularx}{\textwidth}{@{}>{\raggedright\arraybackslash}p{2.7cm}>{\raggedright\arraybackslash}X>{\raggedright\arraybackslash}p{3.4cm}>{\raggedright\arraybackslash}p{3.1cm}>{\raggedright\arraybackslash}p{3.0cm}@{}}
\toprule
Work & What is checked & What is bounded & Form of the bound & How it is used \\
\midrule
\citet[Lemma~11, Thm.~12]{gangrade2021online} & an adapted binary error process, checked with a constant probability &
the count of errors & a nonnegative martingale & mistake bounds for online selective classification \\
\citet[Sec.~3]{shekhar2023risklimiting} & the transactions of a fixed population, sampled with probabilities
proportional to their reported values & the misstated share of the total value & confidence sequences by betting &
a financial audit \\
\citet{xu2024active} & labels queried at random, i.i.d.\ data & the population risk of the selected rule, at all times &
anytime-valid risk control & selecting a rule \\
Blindfold \citep[Prop.~3]{zhu2026blindfold} & an agent's actions, with the audit draw kept secret & binary violations
with unit impact & self-bounded, with one $\lambda$ fixed from a planning rate and a horizon & certifies a violation
rate; certification is kept separate from enforcement \\
\Cref{thm:guard} & acts of known impact, audited after they take effect, with a floor on the audit probability or with
probabilities that grow with the impact & the realized, impact-weighted harm of the acts, at all times, for every
error sequence & self-bounded, Bennett and Ville with a grid of $\lambda$ & a gate before each act against a harm
budget \\
\bottomrule
\end{tabularx}
\end{table}

\paragraph{Secrecy of audits, change, and adversarial switching.} Blindfold \citep[Theorem~4]{zhu2026blindfold} shows
that keeping the audit draw secret until the action commits is necessary and sufficient for unbiased certification, and
measures the effect of leakage. \citet{singh2026limits} proves that certify-then-act rules fail against adaptive
adversaries in embodied and agentic AI, and \citet[Thm.~5.1]{peng2026aligning} construct two deployments that look the
same within every run but differ in the drift that accepted persistent changes cause. Runtime assurance for black-box generators
\citep{wan2026generatorindependent} composes a time-uniform confidence tube on a physical state estimated from
observations with an admission gate and a certified fallback, and shows by the same two-point argument that no gate is
both sound and useful when observations cannot separate states that need different decisions. Our audits
sample the acted decisions themselves after they take effect, so they match deployment and cannot be recognized when the
agent acts; \cref{thm:reserve,thm:guard} give what such audits cost. Drift2Act \citep{lamaakal2026drifttoaction} and the fraud-operations framework
of \citet{deng2026fraud} combine fresh audit evidence with certificates under drift, and Conformal Selective Acting uses a
sparse verifier \citep{khosravi2026conformal}. In quickest change detection with limited sampling, the detection delay
grows like one over the sampling rate \citep{geng2013bayesian,gopalan2021bandit}, while rationing observations only
before the change costs nothing asymptotically \citep{banerjee2012dataefficient,banerjee2014dataefficient}, and \citet{cao2026free} shows that
label-history monitoring has an additive delay of this order that free covariates can remove. \Cref{prop:turkey} gives the
exact threshold for checks that can be foreseen when acting reveals nothing, and \cref{thm:reserve} gives the reserve that
a cumulative harm budget requires under a cap on each audit probability.

\paragraph{Acting only when the worst case fits.} The exposure cap acts only when the worst case of its acts fits the
budget. Conservative bandits use the same rule to stay above a baseline \citep{wu2016conservative,du2020onesizefitsall}.
Our lower bounds say when a controller can do better than this rule with certainty.

\paragraph{Imperfect overseers.} Misclassified tests with known sensitivity and specificity, and the corrected estimate
of a rate, are classical in epidemiology \citep{rogan1978estimating}; estimating annotator error rates goes back to
\citet{dawid1979maximum} and \citet{karger2014budget}. What LLM-generated or noisy labels identify is studied by
\citet{chen2026partial} and \citet{dorner2025limits}, and statistical evaluation with imperfect judges by
\citet{feng2026noisy}. Agent-risk \citep[Prop.~F.8.1(i)]{zhao2026agentrisk} shows that no valid test has high power once the
error of the evidence source reaches the gap it must detect. Coincident
failures of redundant software versions \citep{eckhardt1985theoretical,littlewood1989conceptual}, correlated votes
\citep{ladha1992condorcet}, blind-spot ceilings of verifier cascades \citep[Thm.~3.6]{han2026partially} and repeated calls
of an LLM verifier \citep[Prop.~2(a)]{iyengar2026sample} give the limit of \cref{prop:review}. Two concurrent papers show
related aliasing obstacles: JABER \citep{yang2026jaber} for repeated inspections of one annotation under a known
observation model, and VoirDire \citep{shin2026voirdire} for the scores of several judges in a Gaussian factor model. \citet{li2026dependence} assess
layered safeguards and selective verification when the safeguards' decisions are dependent, for a known joint law, and
design routing rules for expected loss.
\Cref{prop:noisy,prop:ident} give these limits for earning autonomy when the overseer is the agent's only source of
labels and acting yields none, so that a small set of gold labels is not available.

\paragraph{Label errors in benchmarks.} Wrong answer keys at high model confidence are documented by
\citet{northcutt2021pervasive}, \citet{gema2024done}, \citet{nahum2024llms} and \citet{vendrow2025large}. For decision
models, the evidence points both ways: blinded human adjudication found the labels wrong on most HaluEval items that two judges
both missed, but few label errors among items that only Jev missed \citep[App.~D]{li2026jev}, and LLM judges repeat almost all of a
decision model's most confident errors, including errors that unanimous physicians confirm \citep[App.~J]{rao2026jev}.
Reference LLM judges overstated the rate of a decision model's confident
misses about seven- to ninefold against human labels in a small audit with low agreement between annotators
\citep{lee2026jevreward}. Two recent studies reach the same conclusion by other routes. On MMLU, of the 69 questions on which twelve frontier
models agreed on one answer against the key, the key was wrong on all 63 that could be settled, and the models were right
on 61 \citep{yue2026taught}; for optimization models written by three model families, 33 of the 63 label misses of
agreement certificates were defects of the benchmark texts or labels, and the other 30 were errors in data that all
programs shared \citep{lian2026labelfree}. Both select errors by agreement across models or model families, not by one
decision model's confidence, and neither audits a deployed agent. Our label audit (\cref{app:g-audit}) finds, as judged by an LLM, that most of the
confident errors of a decision model on our 31 benchmarks fall on wrong or ambiguous keys, and compares its population
and method with these studies.

\paragraph{Risk budgets for agents.} Runtime actuarial control of agents \citep{chen2026insuring} and trace-based
underwriting \citep{xu2026agent} set premiums for agents' actions with entropic or insurance-style rules, and
\citet{nagaraj2026agentic} show that a premium for errors with a shared cause does not vanish in fleets of agents.
Appendix~\ref{app:setting} uses the entropic value-at-risk in the same spirit for the budget of one agent. Agent-risk
\citep{zhao2026agentrisk} approves changes to a deployed agent from logs and reruns, and adaptive evaluation
\citep{wang2026adaptive} pools evidence across tasks; both are ways to lower the cost of earning autonomy that we do not
pursue. AI control \citep{greenblatt2024ai} studies safety protocols that use a limited budget of trusted audits against
a model that may act adversarially; our environments may be adversarial, and our results give the audit rate and reserve
that a harm budget requires.

\section{The setting in full, and shared causes}\label{app:setting}

This appendix states the setting of \cref{sec:setting} in full and proves the results on errors that share a cause.
It gives, in order, the formal model (\cref{app:c-model}), the construction that the lower-bound proofs use
(\cref{app:c-construction}), the exact requirement when errors share a cause (\cref{app:c-shared}), and one rule for
plans fixed in advance, with its three regimes (\cref{app:c-rule}).

\subsection{The formal model}\label{app:c-model}

We use the protocol of \cref{def:protocol} (\cref{fig:protocol}) and the notation of \cref{sec:setting}. This
subsection says precisely what each variable may depend on.

\paragraph{Primitive randomness.} A run of the protocol is generated from three sources of randomness: the
controller's internal randomness $U$, drawn once before the first decision; the environment's own randomness; and the
audit randomness, from which the audit coins are drawn. The three sources are independent. Every other variable
(contexts, actions, audit probabilities, errors and audit coins) is a function of them, generated step by step as the
protocol runs. \Cref{app:oversight} adds the overseer's noise as a fourth independent source.

\begin{definition}[Controller]\label{def:controller}
A controller $\pi$ is a rule that, at each $t$, maps its internal randomness $U$, its observed history $H_{t-1}$ and
the context $c_t$ to $(D_t,\omega_t)$. The observed history $H_0$ is empty, and $H_t$ consists of $H_{t-1}$, $c_t$,
$D_t$, $\omega_t$ and the revealed label: $E_t$ if $D_t=0$; and, if $D_t=1$, the coin $\xi_t$, together with $E_t$ when
$\xi_t=1$. We set $\omega_t=1$ and $\xi_t=0$ when $D_t=0$. The controller has an \emph{audit cap} $\omega$ if
$\omega_t\le\omega$ whenever $D_t=1$, and an \emph{audit floor} $\omega$ if $\omega_t\ge\omega$ whenever $D_t=1$.
\end{definition}

The controller may act on any decisions it likes, may change its audit probability from decision to decision, and may
use everything it has seen, including the outcomes of past audits. An audit cap limits the probability of each audit.
The share of acts that end up audited is random; \cref{rem:cap-vs-share} in \cref{app:keeping} shows why the difference
matters.

\paragraph{Information.} Two families of $\sigma$-fields say what may depend on what. Let $\cG_t$ be generated by $U$ and
by everything that has happened up to and including step~(iii) at time $t$: all contexts, actions, audit
probabilities, errors and audit coins before $t$, together with $c_t$, $D_t$, $\omega_t$ and $E_t$. Let $\cF_0=\sigma(U)$
and $\cF_t=\cG_t\vee\sigma(\xi_t)$ for $t\ge1$, so that $\cF_{t-1}\subseteq\cG_t\subseteq\cF_t$. Finally, let $\cG_t^-$ be
generated by $\cF_{t-1}$ and $c_t,D_t,\omega_t$; it holds everything that has happened before the environment fixes
$E_t$. In this notation, \cref{ass:audit} says that
\begin{equation*}
\Prob(\xi_t=1\mid\cG_t)=\omega_t\qquad\text{on }\{D_t=1\},
\end{equation*}
and that $E_t$ is fixed without any knowledge of $\xi_t$, which \cref{def:env} below makes precise. The first part is a
condition on how the audit randomness produces the coins. It holds, for example, when the coin of the $k$-th act is
$\ind{V_k\le\omega_t}$ for independent $\Unif(0,1)$ variables $V_1,V_2,\dots$ that make up the audit randomness. Step~2
of the proof of \cref{lem:construction} gives the argument, with the environment's randomness in place of the
variables $\varepsilon_j$ used there.

\begin{definition}[Environments]\label{def:env}
An environment is a rule that chooses each context $c_t$ and each error $E_t$, possibly at random, using its own
randomness. It chooses $c_t$ as a function of $U$ and of everything that happened before time $t$, including errors the
agent never saw and past audit coins. It chooses $E_t$ as a function of the same information together with
$c_t,D_t,\omega_t$, that is, of $\cG_t^-$; it never uses $\xi_t$. Let $\cE$ be the class of all environments. We name
three families in $\cE$. In each of them the contexts are a fixed sequence, chosen in advance and the same for every
value of the parameters $r$ and $s$, and every statement about them holds for every such sequence.
\begin{itemize}[leftmargin=1.2em,itemsep=1pt]
\item The \textbf{all-correct world} $\Pclean$: $E_t=0$ for every $t$.
\item The \textbf{silent-error world} $\Ps_r$, $r\in[0,1]$: escalated decisions are right ($E_t=0$ if $D_t=0$), and each
  acted decision is wrong with probability $r$ given everything that happened before it:
  $\Prob(E_t=1\mid\cG_t^-)=r$ on $\{D_t=1\}$.
\item The \textbf{delayed silent-error world} $\Ps_{r,s}$, $r\in[0,1]$, $s\ge0$ an integer: $E_t=0$ for every $t\le s$,
  and for $t>s$ the errors are as in $\Ps_r$.
\end{itemize}
With $r=0$ every one of these worlds is $\Pclean$, and $\Ps_{r,0}=\Ps_r$.
\end{definition}

\begin{remark}[Why errors may depend on the decision to act]\label{rem:selection}
In $\Ps_r$ the decisions the agent acts on err while those it escalates do not. This happens in practice in three ways.
The decisions the agent acts on can be exactly those where the model has become wrong (selection). The world can
change at the moment autonomy begins. An adversary can target the actions that the
agent takes alone. In each case escalated decisions say nothing about acted ones, and only audits do. The guards of
\cref{sec:guards} are valid for every environment in $\cE$. The lower bounds for a changing world (\cref{thm:reserve} and
its variants in \cref{app:keeping}) use only the worlds $\Pclean$, $\Ps_r$ and $\Ps_{r,s}$. So both kinds of result hold
for every class of environments that contains these worlds and is contained in $\cE$. The lower bounds for a stable
world (\cref{sec:earning,sec:oversight}) use different worlds, in which every decision, escalated or not, is wrong
independently with the same probability.
\end{remark}

\paragraph{Budgets per window.} Owners often state a budget as a rate, such as ``at most \$900 of wrong refunds per
day''. Split time into windows $\mathcal W_j=\{(j-1)W+1,\dots,jW\}$ of length $W$, and let
$S^{(j)}=\sum_{t\in\mathcal W_j}X_t$ be the harm in window $j$. For a budget $B_W>0$ per window, the per-window requirement
is
\begin{equation}\tag{RB$_W$}\label{eq:RBW}
\Prob\big(S^{(j)}\ge B_W\big)\le\delta\qquad\text{for every window } j .
\end{equation}
Because the harm within a window only grows, $S^{(j)}\ge B_W$ holds exactly when the harm in the window reaches $B_W$
at some time in the window. Requiring \eqref{eq:RBW} for all windows at once, that is, a bound on the probability that
some window reaches $B_W$, is stronger. The lower bounds for budgets per window (\cref{cor:window} in \cref{app:keeping})
need \eqref{eq:RBW} for one window only.

\subsection{The canonical construction}\label{app:c-construction}

The lower bounds compare a controller's behaviour in a world with errors with its behaviour in the all-correct world.
The next lemma puts both runs on one probability space.

\begin{lemma}[Canonical construction]\label{lem:construction}
Fix a controller $\pi$, a context sequence, an integer start time $s\ge0$ and $r\in[0,1]$. Let $U$ be the
controller's internal randomness, let $V_1,V_2,\dots$ be i.i.d.\ $\Unif(0,1)$, and let $\varepsilon_1,\varepsilon_2,\dots$
be i.i.d.\ $\Bern(r)$, all independent. Run $\pi$ on the context sequence as follows: every escalated decision has
$E_t=0$; the $k$-th act overall, taken at time $t$, is audited if and only if $V_k\le\omega_t$; acts up to time $s$ have
$E_t=0$; and the $j$-th act after time $s$ has $E_t=\varepsilon_j$. The resulting run has the law of $\pi$ under
$\Ps_{r,s}$. Setting every $\varepsilon_j=0$ gives a run with the law of $\pi$ under $\Pclean$, with the same $U$ and
$V_1,V_2,\dots$; we call this run the \emph{clean path}.
\end{lemma}

\begin{proof}
The proof checks, in four steps, that the constructed run has the conditional laws that define a run under
$\Ps_{r,s}$.

\emph{Step 1 (what fixes the law of a run).} List the variables of a run in the order in which the protocol generates
them: $U$; then, for $t=1,2,\dots$, the context $c_t$, the pair $(D_t,\omega_t)$, the error $E_t$ and the coin $\xi_t$.
The law of the whole sequence is fixed by the law of $U$ and by the conditional law of each variable given all earlier
ones, because these determine every finite-dimensional law by the chain rule. The variables earlier than $E_t$ generate
$\cG_t^-$, and those earlier than $\xi_t$ generate $\cG_t$. Under $\Ps_{r,s}$ the conditional laws are as follows: $c_t$
is the fixed context; $(D_t,\omega_t)$ is the function of $(U,H_{t-1},c_t)$ that $\pi$ prescribes; given $\cG_t^-$,
$E_t=0$ if $D_t=0$ or $t\le s$, and $E_t$ is $\Bern(r)$ if $D_t=1$ and $t>s$ (\cref{def:env}); and given $\cG_t$,
$\xi_t=0$ if $D_t=0$, and $\xi_t$ is $\Bern(\omega_t)$ if $D_t=1$ (\cref{ass:audit}). The constructed run uses the same
$U$, the same contexts and the same controller, and it sets $E_t=0$ and $\xi_t=0$ where these laws say so. It remains to
check the two Bernoulli laws.

\emph{Step 2 (the audit coins).} Let $N_t$ be the number of acts among decisions $1,\dots,t$, and for $k\ge1$ let
$A_k=\{D_t=1,\ N_t=k\}$, the event that the act at time $t$ is the $k$-th act. The construction reads the coin variable
$V_k$ for the first time at step~(iv) of the $k$-th act. So the event $A_k$, and the value on $A_k$ of every
$\cG_t$-measurable variable, are functions of $U$, $(\varepsilon_j)_{j\ge1}$ and $V_1,\dots,V_{k-1}$, which are
independent of $V_k$. Let $Y$ be bounded and $\cG_t$-measurable. Then
\begin{align*}
\E\big[Y\,\mathbf 1_{A_k}\,\xi_t\big]
&=\E\big[Y\,\mathbf 1_{A_k}\,\ind{V_k\le\omega_t}\big]\\
&=\E\big[Y\,\mathbf 1_{A_k}\,\omega_t\big].
\end{align*}
The first line is the rule of the construction. The second integrates over $V_k$, which is uniform on $(0,1)$ and
independent of $Y\mathbf 1_{A_k}$ and of $\omega_t\mathbf 1_{A_k}$. Summing over $k\ge1$ gives
$\E[Y\ind{D_t=1}\xi_t]=\E[Y\ind{D_t=1}\omega_t]$ for every such $Y$, which says that $\Prob(\xi_t=1\mid\cG_t)=\omega_t$ on
$\{D_t=1\}$.

\emph{Step 3 (the errors).} Let $J_t$ be the number of acts in $\{s+1,\dots,t\}$, and for $j\ge1$ let
$A'_j=\{D_t=1,\ t>s,\ J_t=j\}$, the event that the act at time $t$ is the $j$-th act after $s$. The construction reads
$\varepsilon_j$ for the first time at step~(iii) of the $j$-th act after $s$. So the event $A'_j$, and the value on
$A'_j$ of every $\cG_t^-$-measurable variable, are functions of $U$, $(V_k)_{k\ge1}$ and
$\varepsilon_1,\dots,\varepsilon_{j-1}$, which are independent of $\varepsilon_j$. For bounded $\cG_t^-$-measurable $Y$,
\begin{align*}
\E\big[Y\,\mathbf 1_{A'_j}\,E_t\big]
&=\E\big[Y\,\mathbf 1_{A'_j}\,\varepsilon_j\big]\\
&=r\,\E\big[Y\,\mathbf 1_{A'_j}\big].
\end{align*}
Summing over $j\ge1$ shows that $\Prob(E_t=1\mid\cG_t^-)=r$ on $\{D_t=1,\ t>s\}$, as in $\Ps_{r,s}$.

\emph{Step 4 (the clean path).} With $r=0$ every $\varepsilon_j$ equals $0$, and $\Ps_{0,s}=\Pclean$. So, by
Steps~1--3, the run with every $\varepsilon_j=0$ has the law of $\pi$ under $\Pclean$. It is built from the same $U$ and
$V_1,V_2,\dots$ as the run with errors.
\end{proof}

The point of the construction is that the run with errors and the clean path coincide as long as every audited act
after time $s$ has been right. Indeed, suppose that the two runs have the same observed history up to time $t-1$. Then
they make the same choice $(D_t,\omega_t)$, since the controller applies the same function to the same $U$, history and
context. An escalation reveals $E_t=0$ in both runs. An act at $t$ is the same $k$-th act in both runs, so it has the same
coin $\ind{V_k\le\omega_t}$; if it is unaudited, both runs reveal only the coin, and if it is audited, both reveal
$E_t=0$, unless $t>s$ and the run with errors has $\varepsilon_j=1$. By induction, until an audit reveals an error after
time $s$, the controller sees exactly what it would see in the all-correct world, and it makes the same choices. Its
harm can differ, because the unaudited acts after time $s$ have errors $\varepsilon_j$ that it does not see.
\Cref{lem:unseen} in \cref{app:keeping} turns this into a lower bound.

\subsection{Shared causes: the exact requirement}\label{app:c-shared}

This subsection makes precise the paragraph ``Why a budget on realized harm'' of \cref{sec:setting}. We first define
plans and shared causes, which \cref{app:c-rule} also uses.

\paragraph{Plans.} A \emph{plan} is a controller that fixes in advance which decisions it acts on. It acts on $k$
decisions with impacts $h_1,\dots,h_k>0$, chosen before any of their errors is seen, and escalates the rest. Because a
plan does not look at what it observes, audits do not change what it does, and we ignore them. The budget over the plan
is a constant $B>0$. Write $E_i$ for the error of the $i$-th act, $X_i=h_iE_i$ for its harm and $S=\sum_{i\le k}X_i$ for
the harm of the plan. Because the cumulative harm only grows, \eqref{eq:RB} for the plan reads $\Prob(S\ge B)\le\delta$.

\paragraph{A shared cause.} The errors of the acts share a latent cause $Q$, for example the deployment that the agent
has been placed in. Formally, the environment draws a random element $Q$ from its own randomness before the first
decision, and given $Q$ the errors $E_1,\dots,E_k$ are independent, with $\Prob(E_i=1\mid Q)=g_i(Q)$ for functions $g_i$
with values in $[0,1]$. Such an environment belongs to $\cE$. The probability $\Prob$ averages over $Q$. So a guarantee
for the plan holds on average over deployments, not for each value of $Q$. (The ledgers of \cref{app:earning} hold for
each value of the latent state; see \cref{thm:dal}.)

The next result uses the value-at-risk $\VaR_{1-\delta}(Q)=\inf\{x:\Prob(Q>x)\le\delta\}$ of the latent error rate.

\begin{proposition}[The exact requirement under a shared cause]\label{prop:shared}
Let $f\in(0,1]$, $h>0$ and $b>0$. For each $n\ge1$, let a plan act on $k_n=\lceil fn\rceil$ of $n$ decisions, each of
impact $h$, with budget $bn$ over the plan, and let $S$ be its harm. Let $Q$ be a random variable with values in
$[0,1]$, and let the errors of the acts be independent given $Q$, each equal to $1$ with probability $Q$. If
$\Prob(fhQ=b)=0$, then
\[
\lim_{n\to\infty}\Prob(S\ge bn)=\Prob(fhQ>b).
\]
Consequently, when $\Prob(fhQ=b)=0$, the limiting violation probability is at most $\delta$ if and only if
$b\ge fh\VaR_{1-\delta}(Q)$. At $b=fh\VaR_{1-\delta}(Q)$ the limit can equal $\delta$.
\end{proposition}

\begin{proof}
The proof conditions on $Q$, applies Chebyshev's inequality to the binomial number of errors, and then averages over
$Q$, in three steps. Let $x=b/(fh)$, the error rate at which the harm of the plan equals the budget in the limit.

\emph{Step 1 (given $Q$).} Given $Q=q$, the number of errors $S/h$ is $\Bin(k_n,q)$, because the plan does not depend on
the errors. So $\Prob(S\ge bn\mid Q)=g_n(Q)$, where
\[
g_n(q)=\Prob\big(\Bin(k_n,q)\ge k_nx_n\big),\qquad x_n=\frac{bn}{hk_n}.
\]
Since $fn\le k_n<fn+1$, we have $x_n\le x$ and $x_n\to x$. Let $\bar Z_n=\Bin(k_n,q)/k_n$, whose mean is $q$ and whose
variance is $q(1-q)/k_n$. If $q>x$, then, by Chebyshev's inequality,
\begin{align*}
g_n(q)&=\Prob(\bar Z_n\ge x_n)\\
&\ge\Prob(\bar Z_n\ge x)\\
&\ge1-\Prob\big(|\bar Z_n-q|\ge q-x\big)\\
&\ge1-\frac{q(1-q)}{k_n(q-x)^2}.
\end{align*}
If $q<x$, then $x_n\ge(q+x)/2$ for all large $n$, and for those $n$
\begin{align*}
g_n(q)&\le\Prob\big(\bar Z_n-q\ge(x-q)/2\big)\\
&\le\frac{4q(1-q)}{k_n(x-q)^2}.
\end{align*}
As $k_n\to\infty$, the two displays give $g_n(q)\to\ind{q>x}$ for every $q\ne x$.

\emph{Step 2 (average over $Q$).} We have $\Prob(S\ge bn)=\E[g_n(Q)]$ with $0\le g_n\le1$, and
$g_n(Q)\to\ind{Q>x}$ on the event $\{Q\ne x\}=\{fhQ\ne b\}$, which has probability one. By bounded convergence,
$\Prob(S\ge bn)\to\Prob(Q>x)=\Prob(fhQ>b)$.

\emph{Step 3 (the value-at-risk).} The function $y\mapsto\Prob(Q>y)$ is nonincreasing and right-continuous, equal to $1$
for $y<0$ and to $0$ for $y\ge1$. So the set $\{y:\Prob(Q>y)\le\delta\}$ is an interval that is unbounded above, its
infimum $\VaR_{1-\delta}(Q)$ lies in $[0,1]$, and right-continuity gives $\Prob(Q>\VaR_{1-\delta}(Q))\le\delta$. Hence
$\Prob(Q>x)\le\delta$ if and only if $x\ge\VaR_{1-\delta}(Q)$, that is, $b\ge fh\VaR_{1-\delta}(Q)$. At equality the limit is
$\Prob(Q>\VaR_{1-\delta}(Q))$, which equals $\delta$ when, for example, $Q$ is uniform on $[0,1]$.
\end{proof}

The allowance per acted decision is $b/f$. So, for many decisions, it must be at least $h\VaR_{1-\delta}(Q)$. An
allowance per acted decision equal to the expected harm $h\E[Q]$, that is, $b=fh\E[Q]$, has a limiting violation
probability above $\delta$ whenever $\E[Q]<\VaR_{1-\delta}(Q)$ and $\Prob(Q=\E[Q])=0$. \Cref{rem:critical-horizon} below
says after how many decisions the shared cause dominates the sampling noise.

\subsection{One rule, three regimes}\label{app:c-rule}

When may an agent act on a decision model's probabilities on average? Three conditions make the average
trustworthy: the decisions are
independent, no single one has a large impact, and harms add up. This subsection turns these conditions into one rule
for a plan with a budget (\cref{thm:regimes}) and shows that the rule behaves in three different ways, depending on
which condition holds. Throughout, we use the plans and shared causes of \cref{app:c-shared} and write $L=\logd$.

\paragraph{Entropic value-at-risk.} For a bounded random variable $Y$, let $\Lambda_Y(\theta)=\log\E e^{\theta Y}$ be its
cumulant generating function, and for $\theta>0$ let $\phi_Y(\theta)=(\Lambda_Y(\theta)+L)/\theta$. The entropic
value-at-risk of $Y$ at level $1-\delta$ \citep{ahmadijavid2012entropic} is
\[
\EVaR_{1-\delta}(Y)=\inf_{\theta>0}\phi_Y(\theta)=\inf_{\theta>0}\frac{\log\E e^{\theta Y}+\logd}{\theta}.
\]
We also use $\VaR_{1-\delta}(Y)=\inf\{x:\Prob(Y>x)\le\delta\}$ and the almost-sure maximum
$\operatorname{ess\,sup}Y$, the smallest $M$ with $\Prob(Y\le M)=1$.

\paragraph{Capping each harm at the budget.} One harm that reaches the budget is already a violation, and by how much it
overshoots does not matter. So each harm can be capped at the budget without changing the requirement. For the plan,
let $\tilde X_i=\min(h_i,B)\,E_i$ and $\tilde S=\sum_{i\le k}\tilde X_i$.

\begin{lemma}[Truncation]\label{lem:truncation}
Let $X_t\ge0$ be any harms and $B_t$ any budget sequence, and let $\tilde X_t=\min(X_t,B_t)$ and
$\tilde S_t=\sum_{u\le t}\tilde X_u$. Then
\[
\{\exists t:\ S_t\ge B_t\}=\{\exists t:\ \tilde S_t\ge B_t\}.
\]
In particular $\{S\ge B\}=\{\tilde S\ge B\}$ for a plan.
\end{lemma}

\begin{proof}
The proof shows the two inclusions. Since $\tilde X_u\le X_u$ for every $u$, we have $\tilde S_t\le S_t$, so the
right-hand event is contained in the left-hand one. Conversely, let $S_t\ge B_t$. If $X_u<B_u$ for every $u\le t$, then
$\tilde X_u=X_u$ for every $u\le t$, and $\tilde S_t=S_t\ge B_t$. Otherwise some $u\le t$ has $X_u\ge B_u$, and then
$\tilde S_u\ge\tilde X_u=B_u$, because every term of $\tilde S_u$ is nonnegative. For a plan, the budget is the constant
$B$, the partial sums of $X_i$ and of $\tilde X_i=\min(h_iE_i,B)$ are nondecreasing, and so the two events are
$\{S\ge B\}$ and $\{\tilde S\ge B\}$.
\end{proof}

\paragraph{The rule.} Carry out the plan only if $\EVaR_{1-\delta}(\tilde S)<B$. We say that the rule holds when this
inequality holds.

\begin{theorem}[One rule, three regimes]\label{thm:regimes}
Consider a plan with a shared cause and a constant budget $B>0$, as in \cref{app:c-shared}.
\begin{enumerate}[label=(\alph*),leftmargin=2em,itemsep=2pt]
\item \emph{Validity.} If $\EVaR_{1-\delta}(\tilde S)<B$, then $\Prob(S\ge B)<\delta$.
\item \emph{A change of measure of size $\logd$.} The rule computes the worst expected capped harm over all laws within
  KL distance $\logd$ of the model:
  \[
  \EVaR_{1-\delta}(\tilde S)=\sup\big\{\E_R[\tilde S]:\ R\ll\Prob,\ \KL(R\|\Prob)\le L\big\},
  \]
  where $R\ll\Prob$ means that every event of $\Prob$-probability zero has $R$-probability zero.
\item \emph{Probability-cap regime.} Let every planned action have $h_i\ge B$. For one action with error probability
  $q$, the rule holds if and only if $q<\delta$: this is what \eqref{eq:RB} requires, except at the boundary $q=\delta$,
  which the strict rule excludes. For $m$ actions, the rule holds only if $\Prob(\text{at least one error})<\delta$. If
  the errors of the $m$ actions are independent, with probabilities $q_1,\dots,q_m$, the rule holds whenever
  $\Prob(\text{at least one error})\le\delta/e$, in particular whenever $\sum_iq_i\le\delta/e$.
\item \emph{Law-of-large-numbers regime.} Let $h_i=h$ for every $i$, let the errors be independent, each equal to $1$
  with probability $q\in(0,1)$ (that is, $g_i(Q)\equiv q$), and let $B=kb$ with $b\ge h/k$. The rule holds if and only
  if $b>b^*_k$, where
  \[
  b^*_k=\tfrac1k\EVaR_{1-\delta}(\tilde S)=h\,r^+_k,\qquad r^+_k=\max\{r\in[q,1]:\ \kl(r\|q)\le L/k\},
  \]
  the Chernoff (KL) upper limit of the error frequency at level $L/k$. As $k\to\infty$,
  \[
  b^*_k=qh+h\sqrt{\frac{2q(1-q)L}{k}}+\frac{(1-2q)hL}{3k}+O\big(k^{-3/2}\big).
  \]
\item \emph{Shared-cause regime.} Let $h_i=h$ and $g_i(Q)=Q$ for every $i$, where $Q$ takes values in $[0,1]$, and let
  $B=kb$ with $b\ge h/k$. Then, for every such $k$,
  \[
  \tfrac1k\EVaR_{1-\delta}(\tilde S)\ \ge\ \EVaR_{1-\delta}(hQ),\qquad\text{and}\qquad
  \lim_{k\to\infty}\tfrac1k\EVaR_{1-\delta}(\tilde S)=\EVaR_{1-\delta}(hQ).
  \]
  The limit satisfies $\EVaR_{1-\delta}(hQ)\ge h\VaR_{1-\delta}(Q)$, and $\EVaR_{1-\delta}(hQ)>h\E[Q]$ unless $Q$ is
  almost surely constant: when errors share a cause, the premium over the expected harm never vanishes.
\end{enumerate}
\end{theorem}

\begin{proof}
The proof first collects four facts about exponential moments (Step~1) and then proves the five parts in turn
(Steps~2--6).

\emph{Step 1 (exponential moments).} Let $Y$ be a bounded random variable. Because $Y$ is bounded, $\Lambda_Y$ is finite
and infinitely differentiable, and its derivatives may be taken inside the expectation.

(i) \emph{Criterion.} For every real $c$, $\EVaR_{1-\delta}(Y)<c$ if and only if some $\theta>0$ has $\phi_Y(\theta)<c$,
that is, $\Lambda_Y(\theta)+L<\theta c$, or equivalently $\E e^{\theta(Y-c)}<\delta$.

(ii) \emph{Gibbs inequality.} Let $R\ll\Prob$ have density $\rho=\dd R/\dd\Prob$ and $\KL(R\|\Prob)=\E_R[\log\rho]<\infty$
(then $\log\rho$ is $R$-integrable, because its negative part is). For every $\theta\ge0$,
\begin{align*}
\E e^{\theta Y}&\ge\E\big[e^{\theta Y}\ind{\rho>0}\big]\\
&=\E_R\big[e^{\theta Y-\log\rho}\big]\\
&\ge\exp\big(\theta\E_R[Y]-\KL(R\|\Prob)\big).
\end{align*}
The equality holds because $\E_R[Z/\rho]=\E[Z\ind{\rho>0}]$ for every $Z\ge0$, and the last line is Jensen's
inequality for the exponential. In words, $\Lambda_Y(\theta)\ge\theta\E_R[Y]-\KL(R\|\Prob)$ for every such $R$.

(iii) \emph{Tilted laws.} For $\theta\ge0$, let $R_\theta$ be the law with density $e^{\theta Y-\Lambda_Y(\theta)}$ with
respect to $\Prob$. Then $\E_{R_\theta}[Y]=\Lambda_Y'(\theta)$, and $\Lambda_Y''(\theta)$ is the variance of $Y$ under
$R_\theta$, so $\Lambda_Y$ is convex. Finally,
\[
\KL(R_\theta\|\Prob)=\E_{R_\theta}\big[\theta Y-\Lambda_Y(\theta)\big]=\theta\Lambda_Y'(\theta)-\Lambda_Y(\theta),
\]
so (ii) holds with equality for $R=R_\theta$.

(iv) \emph{Growth.} Let $M=\operatorname{ess\,sup}Y$. Then $\Lambda_Y(\theta)/\theta\to M$ as $\theta\to\infty$. Indeed,
for every $\varepsilon>0$ we have $\Prob(Y\ge M-\varepsilon)>0$ and
\[
e^{\theta(M-\varepsilon)}\,\Prob(Y\ge M-\varepsilon)\ \le\ \E e^{\theta Y}\ \le\ e^{\theta M};
\]
taking logarithms, dividing by $\theta$ and letting $\theta\to\infty$ and then $\varepsilon\to0$ gives the limit.

\emph{Step 2 (part (a)).} By (i) with $Y=\tilde S$ and $c=B$, some $\theta>0$ has $\E e^{\theta(\tilde S-B)}<\delta$. Then
\begin{align*}
\Prob(S\ge B)&=\Prob(\tilde S\ge B)\\
&=\Prob\big(e^{\theta(\tilde S-B)}\ge1\big)\\
&\le\E e^{\theta(\tilde S-B)}\\
&<\delta .
\end{align*}
The first line is \cref{lem:truncation}, and the third is Markov's inequality.

\emph{Step 3 (part (b)).} Let $Y=\tilde S$, and let $R$ range over the laws with $R\ll\Prob$ and $\KL(R\|\Prob)\le L$.
First, for every such $R$ and every $\theta>0$, (ii) gives
\begin{align*}
\phi_Y(\theta)&=\frac{\Lambda_Y(\theta)+L}{\theta}\\
&\ge\E_R[Y]+\frac{L-\KL(R\|\Prob)}{\theta}\\
&\ge\E_R[Y],
\end{align*}
so $\EVaR_{1-\delta}(Y)$ is at least the supremum. For the reverse inequality, let
$\varrho(\theta)=\KL(R_\theta\|\Prob)=\theta\Lambda_Y'(\theta)-\Lambda_Y(\theta)$, the distance of the tilted law from the
model. It is continuous, $\varrho(0)=0$, and $\varrho'(\theta)=\theta\Lambda_Y''(\theta)\ge0$, so $\varrho$ is nondecreasing.
The derivative of $\phi_Y$ is
\[
\phi_Y'(\theta)=\frac{\theta\Lambda_Y'(\theta)-\Lambda_Y(\theta)-L}{\theta^2}=\frac{\varrho(\theta)-L}{\theta^2}.
\]
\emph{Case 1: $\varrho(\theta^*)=L$ for some $\theta^*>0$.} Then $\phi_Y'\le0$ on $(0,\theta^*]$ and $\phi_Y'\ge0$ on
$[\theta^*,\infty)$, because $\varrho$ is nondecreasing, so $\phi_Y$ attains its infimum at $\theta^*$, and
\begin{align*}
\EVaR_{1-\delta}(Y)&=\phi_Y(\theta^*)\\
&=\frac{\Lambda_Y(\theta^*)+\varrho(\theta^*)}{\theta^*}\\
&=\Lambda_Y'(\theta^*)\\
&=\E_{R_{\theta^*}}[Y].
\end{align*}
Since $\KL(R_{\theta^*}\|\Prob)=L$, the law $R_{\theta^*}$ is one of the laws in the supremum, which is therefore at least
$\EVaR_{1-\delta}(Y)$. \emph{Case 2: $\varrho(\theta)<L$ for every $\theta>0$.} Then $\phi_Y$ is decreasing, and by (iv)
its infimum is $\lim_{\theta\to\infty}\phi_Y(\theta)=\lim_{\theta\to\infty}\Lambda_Y(\theta)/\theta=M$, with
$M=\operatorname{ess\,sup}Y$. The derivative $\Lambda_Y'$ is nondecreasing and at most $M$, and
$\Lambda_Y(\theta)=\int_0^\theta\Lambda_Y'(u)\dd u\le\theta\lim_{u\to\infty}\Lambda_Y'(u)$, so by (iv)
$\Lambda_Y'(\theta)\to M$. Each $R_\theta$ is in the supremum, since $\KL(R_\theta\|\Prob)=\varrho(\theta)<L$, and
$\E_{R_\theta}[Y]=\Lambda_Y'(\theta)\to M=\EVaR_{1-\delta}(Y)$. In both cases the supremum is at least
$\EVaR_{1-\delta}(Y)$, which proves (b).

\emph{Step 4 (part (c)).} With every $h_i\ge B$, we have $\tilde X_i=BE_i$, so $\tilde S=BN$, where $N$ is the number of
errors. By (i) with $c=B$ and the substitution $s=\theta B$, the rule holds if and only if some $s>0$ has
$\E e^{s(N-1)}<\delta$. For one action with error probability $q$,
\[
\E e^{s(N-1)}=(1-q)e^{-s}+q ,
\]
which decreases to $q$ as $s\to\infty$ when $q<1$ and equals $1$ for every $s$ when $q=1$. So some $s$ gives a value
below $\delta$ if and only if $q<\delta$. Since $\Prob(S\ge B)=q$, the requirement \eqref{eq:RB} holds if and only if
$q\le\delta$. For $m$ actions, $e^{s(N-1)}\ge\ind{N\ge1}$ for every $s>0$, so $\E e^{s(N-1)}\ge\Prob(N\ge1)$, and the
rule implies $\Prob(N\ge1)<\delta$, with or without independence.

Conversely, let the errors be independent, and let $p=\Prob(N\ge1)=1-\prod_i(1-q_i)$. If $p=0$, then $\tilde S=0$, and
$\E e^{\theta(\tilde S-B)}=e^{-\theta B}<\delta$ for $\theta>L/B$, so the rule holds. Let $0<p\le\delta/e$, and let
$\mu=\log\frac1{1-p}=\sum_i\log\frac1{1-q_i}$. Since $p\le1/e$, we have $\mu\le\log\frac{e}{e-1}<1$. Write $x=e^s>1$. For
each $i$, $\log\frac1{1-q_i}\ge q_i$, so $1+q_i(x-1)\le\exp\big((x-1)\log\frac1{1-q_i}\big)$. Hence
\begin{align*}
\E e^{s(N-1)}&=x^{-1}\prod_i\big(1+q_i(x-1)\big)\\
&\le x^{-1}e^{\mu(x-1)}.
\end{align*}
Take $x=1/\mu>1$, that is, $s=\log(1/\mu)>0$. Then
\begin{align*}
x^{-1}e^{\mu(x-1)}&=\mu e^{1-\mu}\\
&=e\,(1-p)\log\frac1{1-p}\\
&<e\,p\\
&\le\delta .
\end{align*}
The second line uses $e^{-\mu}=1-p$. The third uses $p+(1-p)\log(1-p)>0$ for $p\in(0,1)$, which holds because the
left side is $0$ at $p=0$ and has derivative $-\log(1-p)>0$. So the rule holds. Finally, $p\le\sum_iq_i$ by the union
bound.

\emph{Step 5 (part (d)).} Since $B=kb\ge h$, every $\tilde X_i=X_i$, and $\tilde S=S$. Let
$\Lambda(\theta)=\log(1-q+qe^{\theta h})$, the cumulant generating function of $hE_1$. By independence,
$\Lambda_S=k\Lambda$, so, with $L_k=L/k$,
\[
b^*_k=\frac1k\EVaR_{1-\delta}(S)=\inf_{\theta>0}\frac{\Lambda(\theta)+L_k}{\theta},
\]
and the rule $\EVaR_{1-\delta}(S)<kb$ holds if and only if $b>b^*_k$. It remains to show that $b^*_k=hr^+_k$ and to expand
$r^+_k$. Write $r^+=r^+_k$.

Apply (ii) and (iii) to $Y=hE_1$, where $E_1\sim\Bern(q)$. For $r\in[0,1]$ the law $R$ under which $E_1\sim\Bern(r)$ has
$\KL(R\|\Prob)=\kl(r\|q)$, which is finite because $q\in(0,1)$, and $\E_R[Y]=hr$. So (ii) gives
\begin{equation*}
\Lambda(\theta)\ge\theta hr-\kl(r\|q)\qquad\text{for every }\theta>0\text{ and }r\in[0,1].
\end{equation*}
The tilted law $R_\theta$ makes $E_1\sim\Bern(r(\theta))$ with $r(\theta)=qe^{\theta h}/(1-q+qe^{\theta h})$, so (iii) gives
equality: $\Lambda(\theta)=\theta hr(\theta)-\kl(r(\theta)\|q)$. The function $r(\theta)$ is continuous and increasing,
with $r(0)=q$ and $r(\theta)\to1$ as $\theta\to\infty$.

\emph{Lower bound.} The set $\{r\in[q,1]:\kl(r\|q)\le L_k\}$ is closed and contains $q$, so $r^+$ exists, and
$\kl(r^+\|q)\le L_k$. For every $\theta>0$,
\begin{align*}
\frac{\Lambda(\theta)+L_k}{\theta}&\ge hr^++\frac{L_k-\kl(r^+\|q)}{\theta}\\
&\ge hr^+.
\end{align*}
\emph{Upper bound.} The function $r\mapsto\kl(r\|q)$ is continuous on $[q,1]$ and strictly increasing there, since its
derivative $\log\frac{r(1-q)}{q(1-r)}$ is positive for $r>q$. If $r^+<1$, then $\kl(r^+\|q)=L_k$ and $r^+>q$ (because
$\kl(q\|q)=0<L_k$). Choose $\theta^*>0$ with $r(\theta^*)=r^+$; the equality above gives
$(\Lambda(\theta^*)+L_k)/\theta^*=hr^+$. If $r^+=1$, then $(\Lambda(\theta)+L_k)/\theta\to h$ as $\theta\to\infty$ by (iv),
because $\operatorname{ess\,sup}(hE_1)=h$. In both cases the infimum is at most $hr^+$, so $b^*_k=hr^+_k$.

\emph{Expansion.} Let $\sigma^2=q(1-q)$. For large $k$, $L_k=L/k<\log(1/q)=\kl(1\|q)$, so $r^+<1$, and $r^+=q+d$ where $d>0$
is the unique root of $\kl(q+d\|q)=L_k$. The derivatives of $r\mapsto\kl(r\|q)$ are
$\log\frac{r(1-q)}{q(1-r)}$, then $\frac1r+\frac1{1-r}$, then $\frac1{(1-r)^2}-\frac1{r^2}$; at $r=q$ they equal $0$,
$1/\sigma^2$ and $(2q-1)/\sigma^4$. So
\[
\kl(q+d\|q)=\frac{d^2}{2\sigma^2}-\frac{(1-2q)d^3}{6\sigma^4}+O(d^4).
\]
The function $d\mapsto\kl(q+d\|q)$ is analytic near $0$, with a double zero at $0$, so it equals $d^2K(d)$ for an
analytic $K$ with $K(0)=1/(2\sigma^2)>0$. The function $g(d)=d\sqrt{K(d)}$ is analytic near $0$ with
$g'(0)=1/\sqrt{2\sigma^2}\ne0$, so it has an analytic inverse near $0$. For small $y>0$, the root $d_y>0$ of
$\kl(q+d\|q)=y$ satisfies $g(d_y)=\sqrt y$, so $d_y=g^{-1}(\sqrt y)$ is a power series in $\sqrt y$ without
constant term: $d_y=a_1y^{1/2}+a_2y+O(y^{3/2})$. Substituting it into the expansion of $\kl$,
\begin{align*}
y&=\kl(q+d_y\|q)\\
&=\frac{a_1^2}{2\sigma^2}\,y+\Big(\frac{a_1a_2}{\sigma^2}-\frac{(1-2q)a_1^3}{6\sigma^4}\Big)y^{3/2}+O(y^2).
\end{align*}
Matching the terms of order $y$ gives $a_1=\sqrt{2\sigma^2}$, and matching those of order $y^{3/2}$ gives
$a_2=(1-2q)a_1^2/(6\sigma^2)=(1-2q)/3$. With $y=L/k$ and $b^*_k=h(q+d_y)$, this is the stated expansion.

\emph{Step 6 (part (e)).} Again $\tilde S=S$. Given $Q$, $S/h\sim\Bin(k,Q)$, so
$\E e^{\theta S}=\E\big[(1-Q+Qe^{\theta h})^k\big]$.

\emph{Lower bound.} By convexity of the exponential, $1-Q+Qe^{\theta h}\ge e^{\theta hQ}$. So, for every $\theta>0$, with
$s=k\theta$,
\begin{align*}
\frac1k\phi_S(\theta)&=\frac{\log\E\big[(1-Q+Qe^{\theta h})^k\big]+L}{k\theta}\\
&\ge\frac{\log\E e^{k\theta hQ}+L}{k\theta}\\
&=\phi_{hQ}(s)\\
&\ge\EVaR_{1-\delta}(hQ).
\end{align*}
Taking the infimum over $\theta$ gives $\frac1k\EVaR_{1-\delta}(S)\ge\EVaR_{1-\delta}(hQ)$.

\emph{Limit.} Fix $s>0$ and take $\theta=s/k$. For every value of $Q$,
$\big(1+Q(e^{sh/k}-1)\big)^k\to e^{shQ}$ as $k\to\infty$, because $k\log\big(1+Q(e^{sh/k}-1)\big)\to shQ$. Using
$(1+y)^k\le e^{ky}$ and $e^u-1\le ue^u$ for $u\ge0$, the left side is at most
$e^{k(e^{sh/k}-1)}\le e^{she^{sh}}$ for $k\ge1$. By bounded convergence,
$\E\big[(1+Q(e^{sh/k}-1))^k\big]\to\E e^{shQ}$, and therefore
\begin{align*}
\limsup_{k\to\infty}\frac1k\EVaR_{1-\delta}(S)&\le\limsup_{k\to\infty}\frac1k\phi_S(s/k)\\
&=\lim_{k\to\infty}\frac{\log\E\big[(1+Q(e^{sh/k}-1))^k\big]+L}{s}\\
&=\phi_{hQ}(s).
\end{align*}
Taking the infimum over $s>0$ and combining with the lower bound gives the limit.

\emph{Comparison with the value-at-risk.} Let $x<h\VaR_{1-\delta}(Q)$. By the definition of the value-at-risk,
$\Prob(hQ>x)>\delta$. Since $e^{s(hQ-x)}\ge\ind{hQ>x}$, every $s>0$ has $\E e^{s(hQ-x)}>\delta$, that is,
$\phi_{hQ}(s)>x$. So $\EVaR_{1-\delta}(hQ)\ge x$, and letting $x$ increase to $h\VaR_{1-\delta}(Q)$ gives the claim.

\emph{Strict premium.} Let $Q$ not be almost surely constant. By Jensen's inequality, strict because the exponential is
strictly convex, $\Lambda_{hQ}(s)>sh\E[Q]$, so $\phi_{hQ}(s)>h\E[Q]+L/s>h\E[Q]$ for every $s>0$. Next,
$\phi_{hQ}(s)\ge L/s\to\infty$ as $s\to0$, and $\phi_{hQ}(s)\to h\operatorname{ess\,sup}Q$ as $s\to\infty$ by (iv). The
almost-sure maximum $\operatorname{ess\,sup}Q$ exceeds $\E[Q]$, because $Q\le\operatorname{ess\,sup}Q$ almost surely with strict inequality on an
event of positive probability. Take $s_n$ with $\phi_{hQ}(s_n)\to\EVaR_{1-\delta}(hQ)$. The $s_n$ cannot approach $0$. If
a subsequence converges to some $s^*\in(0,\infty)$, continuity gives
$\EVaR_{1-\delta}(hQ)=\phi_{hQ}(s^*)>h\E[Q]$. Otherwise $s_n\to\infty$, and
$\EVaR_{1-\delta}(hQ)=h\operatorname{ess\,sup}Q>h\E[Q]$.
\end{proof}

\paragraph{Reading.} Part~(b) says what the rule computes: the worst expected capped harm over every probability law
within KL distance $\logd$ of the model. The radius of this change of measure is fixed by the risk level. In the
high-impact regime~(c), the rule is exact for one action, up to the boundary $q=\delta$. For several actions with independent
errors it accepts every plan whose probability of at least one error is at most $\delta/e$, and the exact requirement accepts those up to
$\delta$. In the regime of many small independent decisions~(d), the allowance per decision is $h$ times the
frequency $r$ at which the Chernoff bound $e^{-k\kl(r\|q)}$ equals $\delta$. (When the error rate must be learned from
data, the divergence appears reversed, $\kl(\hat q\|r)$, as in KL-UCB, \citealp{garivier2011klucb}.) This allowance tends to
the expected harm $qh$, so the change of measure matters less and less per decision, and the expected-value rule is
recovered. Under a shared cause~(e), the change of measure acts on $Q$ itself, and averaging over decisions cannot remove
it.

\begin{remark}[The rule against the exact requirement]
By part~(a) the rule is sufficient for \eqref{eq:RB}. Under a shared cause, \cref{prop:shared} with $f=1$ gives the exact
allowance per acted decision for many decisions, $h\VaR_{1-\delta}(Q)$, while the rule asks for
$\EVaR_{1-\delta}(hQ)\ge h\VaR_{1-\delta}(Q)$ by part~(e). The gap is what the rule gives up by using only exponential
moments. Under independent errors both allowances tend to $qh$, and they differ at the next order. Let $\sigma^2=q(1-q)$,
let $z_{1-\delta}$ be the $(1-\delta)$-quantile of the standard normal law, and let
$b^{\mathrm{ex}}_k=\inf\{b:\Prob(S\ge kb)\le\delta\}$ be the exact allowance for $k$ decisions of impact $h$. Then
$b^{\mathrm{ex}}_k=qh+hz_{1-\delta}\sigma/\sqrt k+o(k^{-1/2})$. To see this, fix $\eta>0$ and let
$b_\pm=qh+h(z_{1-\delta}\pm\eta)\sigma/\sqrt k$. With $Z_k=(S/h-kq)/(\sigma\sqrt k)$, we have
$\Prob(S\ge kb_\pm)=\Prob(Z_k\ge z_{1-\delta}\pm\eta)$, which tends to a limit below $\delta$ for the plus sign and above
$\delta$ for the minus sign, by the central limit theorem. Since $\Prob(S\ge kb)$ is nonincreasing in $b$, this gives
$b_-\le b^{\mathrm{ex}}_k\le b_+$ for all large $k$, and $\eta$ is arbitrary. By part~(d), the rule's constant is
$\sqrt{2\logd}$ in place of $z_{1-\delta}$: $2.45$ against $1.645$ at $\delta=0.05$.
\end{remark}

\begin{remark}[Why the cap matters]\label{rem:cap-matters}
Without the cap, the rule would be $\EVaR_{1-\delta}(S)<B$, and it would count how far a single harm overshoots the
budget, which \eqref{eq:RB} ignores. Take one action with impact $h=aB$, $a>1$, and error probability $q$. By Step~1(i) of
the proof of \cref{thm:regimes}, the uncapped rule holds if and only if some $\theta>0$ has
$e^{-\theta B}(1-q+qe^{\theta h})<\delta$, that is, if and only if
\[
q<\max_{\theta>0}\frac{\delta e^{\theta B}-1}{e^{\theta h}-1}\ \approx\ \frac{\delta^a(a-1)^{a-1}}{a^a}.
\]
The maximum exists: the ratio is negative for $\theta<L/B$, zero at $\theta=L/B$ and positive after, and it tends to $0$
as $\theta\to\infty$ because $h>B$. The approximation drops the $-1$ in the denominator and maximizes over
$u=e^{\theta B}$, at $u=a/((a-1)\delta)$. At $\delta=0.01$ the maximum is $3.85\times10^{-4}$ for $a=1.5$ and
$2.5\times10^{-5}$ for $a=2$, against the exact cap $0.01$ of \eqref{eq:RB}: too strict by factors of $26$ and $400$.
With the cap, part~(c) holds, exactly for one action up to the boundary $q=\delta$, and the cap does not affect validity
(\cref{lem:truncation}).

The cap applies equally to the exponential ledgers of \cref{app:earning}: \cref{thm:ledger,thm:dal} remain valid when
each impact $h_u$ in the charge of an act is replaced by $\min(h_u,B_u)$. Their proofs apply to the capped harm
$\tilde X_u=\min(X_u,B_u)$, which equals $\min(h_u,B_u)E_u$ on an act. Because the budget is deterministic, the capped
impact is known before acting, and $\exp(\theta\tilde S_t-\tilde L_t)$, where $\tilde L_t$ is the sum of the capped
charges, is again a nonnegative martingale with initial value $1$. If $S_t\ge B_t$ at some $t$, then
$\tilde S_u\ge B_u$ at some $u$, by \cref{lem:truncation}, and some act occurs by time $u$, since $B_u>0$. Let $u'\le u$ be
the last act time up to $u$. Then $\tilde S_{u'}=\tilde S_u\ge B_u\ge B_{u'}$, because $B_t$ is nondecreasing, and the
gate gives $\tilde L_{u'}\le\theta B_{u'}-\logd$. So the martingale is at least $1/\delta$ at time $u'$, and Ville's
inequality (\cref{lem:ville}) bounds the probability of this event by $\delta$.
\end{remark}

\begin{remark}[Mixed impacts]\label{rem:mixed-impacts}
A plan may mix a few actions with $h_i\ge B$ and many small ones. A single $\theta$ that suits the many small actions is
a poor choice for the few large ones. A simple alternative splits the risk level as $\delta=\delta_H+\delta_L$. Require
that the probability that some high-impact action ($h_i\ge B$) errs is at most $\delta_H$, and that the other actions,
with harm $S_L$ and capped harm $\tilde S_L$, meet the rule at level $\delta_L$:
$\EVaR_{1-\delta_L}(\tilde S_L)<B$. If $S\ge B$, then either a high-impact action erred, or none did and the low-impact
actions alone reached $B$. So, by part~(a) at level $\delta_L$, $\Prob(S\ge B)\le\delta_H+\Prob(S_L\ge B)<\delta_H+\delta_L$.
\end{remark}

\begin{remark}[The horizon at which the shared cause dominates]\label{rem:critical-horizon}
In the shared-cause regime~(e), let $\bar q=\E[Q]\in(0,1)$ and $\operatorname{Var}Q>0$. Given $Q$ the errors are
independent $\Bern(Q)$, so, by the law of total variance, the average error $\bar E_k=\frac1k\sum_{i\le k}E_i$ over $k$
decisions has variance
\[
\operatorname{Var}\bar E_k=\frac{\E[Q(1-Q)]}{k}+\operatorname{Var}Q .
\]
Since $\E[Q(1-Q)]=\bar q(1-\bar q)-\operatorname{Var}Q$, the two terms are equal at $k^*=(1-\rho)/\rho$, where
$\rho=\operatorname{Var}Q/(\bar q(1-\bar q))$ is the correlation between two errors: their covariance is
$\operatorname{Var}Q$, and each has variance $\bar q(1-\bar q)$. For $k\ge k^*$ the variance keeps falling, but it stays
within a factor of $2$ of its floor $\operatorname{Var}Q$. Beyond about $k^*$ decisions, the uncertainty about the
deployment dominates the sampling noise. For $Q\sim\mathrm{Beta}(1,49)$, $\rho=1/51$ and $k^*=50$.
\end{remark}

\begin{remark}[A numerical example]
Take $Q\sim\mathrm{Beta}(1,49)$, a mean error rate of $2\%$, and $h=1$. The allowance per decision that the rule needs,
$\frac1k\EVaR_{1-\delta}(S)$, is:
\begin{center}\small
\begin{tabular}{@{}lccccccc@{}}
\toprule
& & & & \multicolumn{4}{c}{$\frac1k\EVaR_{1-\delta}(S)$}\\
\cmidrule(l){5-8}
$\delta$ & $\E Q$ & $\VaR_{1-\delta}(Q)$ & $\EVaR_{1-\delta}(Q)$ & $k=10$ & $100$ & $1{,}000$ & $10{,}000$ \\
\midrule
$0.05$ & 0.020 & 0.059 & 0.106 & 0.250 & 0.126 & 0.108 & 0.106 \\
$0.01$ & 0.020 & 0.090 & 0.138 & 0.334 & 0.165 & 0.141 & 0.138 \\
\bottomrule
\end{tabular}
\end{center}
An agent that budgets with the mean error rate under-reserves by a factor of about $3$ to $4.5$ relative to the exact
requirement (the value-at-risk column, \cref{prop:shared}), and of about $5$ to $7$ relative to the rule. Neither gap
closes with more decisions. The rule exceeds the exact requirement by a factor of $1.8$ at $\delta=0.05$ and $1.5$ at
$\delta=0.01$. Under independent errors the picture is different: at $q=0.05$, $k=10^4$ and $\delta=0.01$, the rule needs
$0.05675$ per decision, and the three-term expansion of part~(d) gives the same value to five decimals (two terms give
$0.05661$).

For $m$ high-impact actions with independent errors of equal probability $q$ and $\delta=0.05$, the rule accepts exactly
the $q$ below a cutoff, and \eqref{eq:RB} accepts exactly the $q$ up to $1-(1-\delta)^{1/m}$:
\begin{center}\small
\begin{tabular}{@{}lcccc@{}}
\toprule
$m$ & $1$ & $2$ & $5$ & $10$\\
\midrule
rule: accepts $q$ strictly below & $0.05$ & $0.01266$ & $0.004164$ & $0.001971$\\
\eqref{eq:RB}: accepts $q$ up to & $0.05$ & $0.02532$ & $0.01020$ & $0.005116$\\
ratio of the two & $1.00$ & $2.00$ & $2.45$ & $2.59$\\
\bottomrule
\end{tabular}
\end{center}
Entries are rounded down, and ratios are computed from the unrounded values. For $m=1$ the rule's cutoff is exactly
$\delta$, so the rule rejects $q=0.05$, which \eqref{eq:RB} accepts.
\end{remark}

\begin{remark}[Relation to prior work]
The tools of this subsection are classical: the Bernstein approximation of chance constraints
\citep{nemirovski2006convex}, the entropic value-at-risk, its dual form in part~(b) and the order
$\VaR\le\CVaR\le\EVaR$ \citep{ahmadijavid2012entropic}, the Donsker--Varadhan variational formula
\citep{donsker1975asymptotic}, the Cram\'er--Chernoff inversion behind part~(d), and the one-factor limits for shared
causes of Vasicek's credit-risk model \citep{vasicek2002loan}, of which \cref{prop:shared} is an instance. Entropic risk is already used to set
charges for the actions of AI agents, in an actuarial runtime with an entropic toll \citep{chen2026foundations} and in
trace-based underwriting \citep{xu2026agent}. That a premium due to a shared cause does not vanish is also shown for
fleets of agents \citep[Thm.~2.4]{nagaraj2026agentic}. The change-of-measure framework for decisions is that of
\citet{enayati2020framework}, in which the size of the distortion is a free parameter and the distortion vanishes under
i.i.d.\ repetition. Here the size of the change of measure is derived from the risk level, and under a shared cause it
does not vanish. What is new is the assembly of these tools into one rule for agents that act on decision models, and
what the rule says there: the cap at the budget, which makes the rule exact for a single high-impact action and, for
several with independent errors, within a factor $e$ in the probability of at least one error; the allowance per decision as $h$ times a
Chernoff (KL) limit, which recovers the expected-value rule for independent errors; and a premium that never vanishes
under a shared cause, with its exact benchmark (\cref{prop:shared}).
\end{remark}

\section{Earning Autonomy In A Stable World}\label{app:earning}

This appendix proves the results of \cref{sec:earning} and defines the controller DAL-F. \Cref{app:d-bound} proves
\cref{thm:escalation}, gives its closed forms and explains the assumptions it needs. \Cref{app:d-dalf} defines DAL-F and
proves that it is valid. \Cref{app:d-tta} shows that test-then-act, which does not know $q$, attains the bound to first
order for one class and $f=1$. \Cref{app:d-open} states what remains open: the cost of DAL-F itself, and whether pooling
evidence across classes lowers the cost.

\subsection{The escalation lower bound}\label{app:d-bound}

\paragraph{The setting, stated formally.} We restate the setting of \cref{sec:earning} in the form that the proof uses.
Every impact equals $h$. The contexts $c_1,c_2,\dots$ are a fixed sequence, chosen in advance and the same for every
error rate (\cref{rem:contexts} treats random contexts). The errors $E_1,E_2,\dots$ are i.i.d.\ $\Bern(q)$ and
independent of the controller's internal randomness $U$, which is drawn once before the first decision. There are no
audits, so the label of decision $t$ is revealed if and only if $D_t=0$. We write $P_q$ and $\E_q$ for probability and
expectation when the error rate is $q$, and $p_r(1)=r$, $p_r(0)=1-r$ for the probabilities of $\Bern(r)$. In this
appendix $P_r$, for $r\in[0,1]$, is this stable world with error rate $r$, in which escalated decisions err too; it is not
the silent-error world of \cref{sec:setting}. For a horizon
$n$, the controller's choice at decision $t\le n$ is a function of $U$ and of the labels of the decisions it escalated
before $t$:
\begin{equation}\label{eq:d-choice}
D_t=\pi_t\big(U,\,(E_u)_{u<t,\ D_u=0}\big),
\end{equation}
where the rule $\pi_t$ may depend on $n$ and on the fixed contexts. As in \cref{sec:earning}, $N_n=\sum_{t\le n}D_t$ is
the number of acts and $\Nesc=n-N_n$ the number of escalations among the first $n$ decisions. We write
$H(x)=-x\log x-(1-x)\log(1-x)$ for the binary entropy, with $0\log0=0$.

\thmescalation*

\begin{proof}
The proof turns a controller that is valid and automates a fraction $f$ into a test between the error rate $q$ and a
rate $q'$ above $\qb/f$, and bounds the evidence that such a test needs by a change of measure
\citep{kaufmann2016complexity}. It has four steps: the law of what the controller observes, a consequence of validity
under $q'$, the change of measure, and a limit.

Fix $q'\in(\qb/f,1)$, and fix $\varphi<f$ with $\varphi q'>\qb$; such a $\varphi$ exists because $fq'>\qb$. For each $n$
let $F_n=\{N_n\ge\varphi n\}$. We exclude $q'=1$ because Step~3 needs $p_{q'}(0)>0$.

\emph{Step 1 (acted errors are never seen).} For a decision vector $d\in\{0,1\}^n$, let
$\mathcal R(d)=\{t\le n:d_t=0\}$ be its escalated decisions and $\mathcal A(d)=\{t\le n:d_t=1\}$ its acts, and write
$E_{\mathcal S}=(E_t)_{t\in\mathcal S}$ for a set $\mathcal S$ of decisions. On the event that $D_u=d_u$ for every
$u<t$, the decisions escalated before $t$ are those of $\mathcal R(d)$ before $t$, so by \eqref{eq:d-choice} the choice
$D_t$ is a function of $U$ and $E_{\mathcal R(d)}$. By induction on $t$, the event $\{D=d\}$ is determined by $U$ and
$E_{\mathcal R(d)}$: for each $e\in\{0,1\}^{\mathcal R(d)}$ there is a set $\mathcal U(d,e)$ of values of $U$ such
that, on $\{E_{\mathcal R(d)}=e\}$, we have $D=d$ if and only if $U\in\mathcal U(d,e)$. Under $P_r$ the errors are
i.i.d.\ $\Bern(r)$ and independent of $U$. Hence, for every set $G$ of values of $U$, every $e\in\{0,1\}^{\mathcal R(d)}$
and every $e'\in\{0,1\}^{\mathcal A(d)}$,
\begin{equation}\label{eq:d-factor}
P_r\big(U\in G,\ D=d,\ E_{\mathcal R(d)}=e,\ E_{\mathcal A(d)}=e'\big)
=\Prob\big(U\in G\cap\mathcal U(d,e)\big)\prod_{t\in\mathcal R(d)}p_r(e_t)\prod_{t\in\mathcal A(d)}p_r(e'_t).
\end{equation}
Everything the controller observes is a function of $O=(U,D,E_{\mathcal R(D)})$, and $F_n$ is determined by $O$. We use
two consequences of \eqref{eq:d-factor}. (a) Summing over $e'$,
\[
P_r\big(U\in G,\ D=d,\ E_{\mathcal R(d)}=e\big)=\Prob\big(U\in G\cap\mathcal U(d,e)\big)\prod_{t\in\mathcal R(d)}p_r(e_t):
\]
the acted errors do not enter the law of the observations. (b) Dividing \eqref{eq:d-factor} by this probability, given
$O$ the acted errors $E_{\mathcal A(D)}$ are i.i.d.\ $\Bern(r)$. So, given $O$, the number $T$ of acted errors among the
first $n$ decisions has the law $\Bin(N_n,r)$.

\emph{Step 2 (validity makes acting on many decisions unlikely under $q'$).} We work under $P_{q'}$. The harm at the
horizon is $S_n=hT$ and $bn=h\qb n$, so $S_n<bn$ if and only if $T<\qb n$. On $F_n$ the number of acts $N=N_n$ satisfies
$N\ge\varphi n$, so the conditional mean of $T$ is $Nq'\ge\varphi q'n>\qb n$. By (b) and Chebyshev's inequality, on $F_n$,
\begin{align*}
P_{q'}\big(T<\qb n\mid O\big)
&\le\frac{Nq'(1-q')}{(Nq'-\qb n)^2}\\
&=\frac{q'(1-q')}{g(N)},\qquad\text{where } g(x)=\frac{(xq'-\qb n)^2}{x}.
\end{align*}
The derivative of $g$ is $(xq'-\qb n)(xq'+\qb n)/x^2$, which is positive for $x>\qb n/q'$, and $\varphi n>\qb n/q'$. So
$g(N)\ge g(\varphi n)=n(\varphi q'-\qb)^2/\varphi$ on $F_n$, and, taking expectations,
\[
P_{q'}\big(F_n\cap\{S_n<bn\}\big)\ \le\ \varepsilon_n,\qquad \varepsilon_n=\frac{\varphi\,q'(1-q')}{n(\varphi q'-\qb)^2}.
\]
(Hoeffding's inequality gives an exponential rate here; the proof needs only $\varepsilon_n\to0$.) Validity at the rate
$q'$ gives $P_{q'}(F_n\cap\{S_n\ge bn\})\le P_{q'}(S_n\ge bn)\le\delta$. Adding the two bounds,
\begin{equation}\label{eq:d-step2}
P_{q'}(F_n)\ \le\ \delta+\varepsilon_n .
\end{equation}
In words: a valid controller rarely acts on a fraction $\varphi$ of the decisions when the error rate is above the
affordable rate.

\emph{Step 3 (change of measure).} By (a), on the $\sigma$-field $\sigma(O)$ generated by the observations, $P_q$ has the
density
\[
\mathcal L_n=\prod_{t\le n:\ D_t=0}\frac{p_q(E_t)}{p_{q'}(E_t)}
\]
with respect to $P_{q'}$: the events $\{U\in G,\ D=d,\ E_{\mathcal R(d)}=e\}$ generate $\sigma(O)$, and on each of them
the two probabilities in (a) differ by the factor $\prod_{t\in\mathcal R(d)}p_q(e_t)/p_{q'}(e_t)$; these events and
the empty set form a class closed under intersection, so $P_q$ and the measure with density $\mathcal L_n$ under
$P_{q'}$ agree on all of $\sigma(O)$. The density is
finite because $0<q'<1$, so $P_q\ll P_{q'}$ on $\sigma(O)$, also when $q=0$. The contexts are the same under $q$ and
$q'$, so they add no factor. Let $\ell(e)=\log(p_q(e)/p_{q'}(e))$; it is finite for every value that $E_t$ takes under
$P_q$. Then
\[
\KL\big(P_q|_{\sigma(O)}\,\big\|\,P_{q'}|_{\sigma(O)}\big)=\E_q[\log\mathcal L_n]=\sum_{t\le n}\E_q\big[(1-D_t)\,\ell(E_t)\big].
\]
By \eqref{eq:d-choice}, $D_t$ is a function of $U$ and $E_1,\dots,E_{t-1}$, of which $E_t$ is independent under $P_q$. So
$\E_q[(1-D_t)\ell(E_t)]=P_q(D_t=0)\,\E_q[\ell(E_t)]=P_q(D_t=0)\,\kl(q\|q')$, and summing over $t$,
\begin{equation}\label{eq:d-kl}
\KL\big(P_q|_{\sigma(O)}\,\big\|\,P_{q'}|_{\sigma(O)}\big)=\E_q[\Nesc]\,\kl(q\|q').
\end{equation}
This is Wald's identity at the fixed time $n$: each escalation adds $\kl(q\|q')$ nats on average, and each act adds
none. Since $F_n\in\sigma(O)$, \cref{lem:dataproc} gives
\begin{equation}\label{eq:d-dataproc}
\kl\big(P_q(F_n)\,\big\|\,P_{q'}(F_n)\big)\ \le\ \E_q[\Nesc]\,\kl(q\|q').
\end{equation}

\emph{Step 4 (the limit).} Let $x_n=P_q(F_n)$ and $y_n=P_{q'}(F_n)$. Because the controllers automate the fraction $f$ at
$q$ and $\varphi<f$, we have $x_n\to1$. If $y_n=0$, then $x_n=0$ by absolute continuity; so $y_n>0$ for all large $n$.
For those $n$, \cref{lem:facts}(ii) and \eqref{eq:d-step2} give, once $\delta+\varepsilon_n<1$,
\begin{align*}
\E_q[\Nesc]\,\kl(q\|q')
&\ge\kl(x_n\|y_n)\\
&\ge x_n\log(1/y_n)-H(x_n)\\
&\ge x_n\log\frac1{\delta+\varepsilon_n}-H(x_n).
\end{align*}
As $n\to\infty$, $x_n\to1$, $H(x_n)\to0$ and $\varepsilon_n\to0$, so the right side tends to $\logd$. Since $q<q'<1$, the
divergence $\kl(q\|q')$ is positive and finite, and
\[
\liminf_{n\to\infty}\E_q[\Nesc]\ \ge\ \frac{\logd}{\kl(q\|q')}\qquad\text{for every }q'\in(\qb/f,1).
\]
The left side does not depend on $q'$. As $q'\downarrow\qb/f$, $\kl(q\|q')\to\kl(q\|\qb/f)$, which is positive and finite
because $q<\qb/f<1$. This gives the bound.
\end{proof}

\begin{corollary}[Impact--evidence law]\label{cor:impact-evidence}
In the setting of \cref{thm:escalation}, let $f=1$ and $q=0$ (a model that is never wrong). Every sequence of
$\delta$-valid controllers that automates the fraction $1$ at $q=0$ satisfies
\[
\liminf_{n\to\infty}\E_0[\Nesc]\ \ge\ \frac{\logd}{\log(1/(1-\qb))},
\qquad\text{and}\qquad
(1-\qb)\,\frac hb\,\logd\ \le\ \frac{\logd}{\log(1/(1-\qb))}\ \le\ \frac hb\,\logd .
\]
At $\delta=0.05$ the bound equals $148.3$ for $h/b=50$ and $2{,}994$ for $h/b=1000$. For $0\le q<\qb$ the bound of
\cref{thm:escalation} with $f=1$ satisfies
\[
\lim_{q\uparrow\qb}\ (\qb-q)^2\,\frac{\logd}{\kl(q\|\qb)}\ =\ 2\qb(1-\qb)\logd ,
\]
so it grows like $2\qb(1-\qb)\logd/(\qb-q)^2$ as $q$ approaches $\qb$.
\end{corollary}

\begin{proof}
The proof evaluates the divergence in the bound of \cref{thm:escalation} at $q=0$ and near $q=\qb$. With $0\log0=0$, the
definition gives $\kl(0\|\qb)=\log(1/(1-\qb))$, which is the first claim. By \cref{lem:facts}(i) with $\omega=\qb$,
\begin{align*}
\qb&\le\log\frac1{1-\qb}\\
&\le\frac{\qb}{1-\qb};
\end{align*}
dividing $\logd$ by each term and using $1/\qb=h/b$ gives the two-sided bound. The numbers follow from $\log20=2.9957$,
$\log(1/0.98)=0.020203$ and $\log(1/0.999)=0.0010005$. For the limit, fix $y=\qb$ and consider $\kl(q\|y)$ as a function
of $q\in(0,1)$. It vanishes at $q=y$, its derivative $\log(q/y)-\log((1-q)/(1-y))$ vanishes at $q=y$, and its second
derivative is $1/(q(1-q))$. By Taylor's theorem there is $\zeta$ between $q$ and $y$ with
$\kl(q\|y)=(q-y)^2/(2\zeta(1-\zeta))$. As $q\uparrow y$, $\zeta\to y$, so $\kl(q\|y)/(y-q)^2\to1/(2y(1-y))$, which is the
claim.
\end{proof}

The exact form $\logd/\log(1/(1-\qb))$ is the zero-failure (success-run) sample size of reliability testing
\citep{hanley1983if}: the number of consecutive correct decisions needed to reject an error rate of $\qb$ at level
$\delta$. Here the rate to be rejected is identified as $\qb=b/h$. The simpler form $(h/b)\logd$ is an upper bound on it,
and the two agree only as $b/h\to0$.

\begin{remark}[What the bound counts, and audits during earning]\label{rem:audits-earning}
\leavevmode
\begin{enumerate}[label=(\roman*),leftmargin=2em,itemsep=2pt]
\item \emph{Total escalations.} The bound concerns the expected total number of escalations among the first $n$
decisions as $n\to\infty$. A controller may act early, for example within the exposure cap, and still have to escalate
about this many decisions in all.
\item \emph{Worst-case validity.} $\delta$-validity is required for every $q\in[0,1]$, and Step~2 uses it at the single
rate $q'$. Under a weaker notion that averages validity over a population of deployments (a prior on $q$, or a ``warm
start''), the bound does not apply.
\item \emph{Audits during earning.} Suppose that the controller also audits its acts, and let $N_{\mathrm{aud}}$ be the
number of audited acts among the first $n$ decisions. Then audited acts reveal their errors, and the bound becomes
\[
\liminf_{n\to\infty}\E_q\big[\Nesc+N_{\mathrm{aud}}\big]\ \ge\ \frac{\logd}{\kl(q\,\|\,\qb/f)} .
\]
To see this, realize the audit coins as $\xi_t=\ind{V_t\le\omega_t}$ for i.i.d.\ uniform variables $V_1,V_2,\dots$ that
are independent of $U$ and of the errors; this satisfies \cref{ass:audit}. Let $\tilde U=(U,V_1,\dots,V_n)$. By induction
on $t$, the choices $D_t$, the audit probabilities $\omega_t$ and the coins $\xi_t$ are functions of $\tilde U$ and of
the labels revealed before $t$. Step~1 then holds with $U$ replaced by $\tilde U$, the decision vector replaced by the
vector of choices and coins, and the escalated decisions replaced by the revealed ones,
$\{t:D_t=0\}\cup\{t:D_t=1,\ \xi_t=1\}$. In Step~3 each revealed label contributes a factor
$p_q(E_t)/p_{q'}(E_t)$ to the density, and the coins contribute none because they are functions of $\tilde U$, whose law
is the same in both worlds; so the divergence is $\E_q[\Nesc+N_{\mathrm{aud}}]\,\kl(q\|q')$. Step~2 must change,
because given the observations the audited acted errors are known. Under $P_{q'}$, $E_t$ is independent of $\tilde U$
and of $E_1,\dots,E_{t-1}$, of which $D_t$ is a function. So $M_n=\sum_{t\le n}D_t(E_t-q')$ has mean zero, its terms are
uncorrelated, and $\E_{q'}[M_n^2]=q'(1-q')\E_{q'}[N_n]\le nq'(1-q')$. On $F_n\cap\{S_n<bn\}$ we have
$M_n<\qb n-q'\varphi n=-n(\varphi q'-\qb)$, so Chebyshev's inequality bounds its probability by
$q'(1-q')/(n(\varphi q'-\qb)^2)$, which tends to zero. Step~4 then gives the bound with $\Nesc$ replaced by
$\Nesc+N_{\mathrm{aud}}$.
\item \emph{An initial budget.} Only Step~2 uses the budget. If the budget at the horizon is $b_0+bn$ for a fixed
$b_0\ge0$, then $S_n<b_0+bn$ if and only if $T<\qb n+b_0/h$. Step~2 holds with $\qb n$ replaced by $\qb n+b_0/h$: for
large $n$, $\varphi q'n>\qb n+b_0/h$, and Chebyshev's inequality gives
$\varepsilon_n=\varphi n\,q'(1-q')/(n(\varphi q'-\qb)-b_0/h)^2$, which still tends to zero. So the bound holds for every
sequence of controllers with $\sup_qP_q(S_n\ge b_0+bn)\le\delta$ for every $n$, in particular for controllers that
satisfy \eqref{eq:RB} with the accruing budget $B_t=b_0+bt$.
\end{enumerate}
\end{remark}

\begin{remark}[Why the decisions must form one class that the agent cannot tell apart]\label{rem:contexts}
\Cref{thm:escalation} concerns one class of decisions that the agent cannot tell apart before it acts. If the contexts
are informative about the errors, the bound can fail, as the first two examples show. The third shows that the errors
must also be independent of the controller's internal randomness.
\begin{enumerate}[label=(\roman*),leftmargin=2em,itemsep=2pt]
\item \emph{The context reveals $q$.} Let $c_t=q$ for every $t$. The controller that acts on every decision when
$c_t=0$ and escalates every decision otherwise causes no harm in any world, so it is $\delta$-valid for every $\delta$.
At $q=0$ it acts on every decision and never escalates, whereas \cref{thm:escalation} would require at least
$\logd/\kl(0\|\qb/f)$ escalations in the limit.
\item \emph{The context reveals the error.} Let $E_t$ be drawn first and shown as $c_t=E_t$. The controller that acts
if and only if $c_t=0$ causes no harm in any world and acts on a fraction $1-q$ of the decisions in the limit. At $q=0$
it again never escalates.
\item \emph{The errors are built from $U$.} Let $U$ contain i.i.d.\ uniform variables $V_1,\dots,V_n$ on $(0,1)$, which
the controller knows from the start, and let $E_t=\ind{V_t<q}$. The errors are still i.i.d.\ $\Bern(q)$. But the label
of an escalated decision $t$ now tells the controller whether $q>V_t$, and with it the error of every decision $s$ with
$V_s\ge V_t$. Consider the following controller. With $v=\qb/2$, let $t^\circ$ be the first decision with
$V_{t^\circ}<v$ (if there is one), and compute from $U$ the number
$W=\max\{t^\circ-1,\ \#\{s\ne t^\circ:V_s<V_{t^\circ}\}\}$. If $t^\circ\le n$ and $W<\qb n$, the controller acts on
every decision before $t^\circ$ and escalates $t^\circ$; it then acts on every later decision if the label of
$t^\circ$ is $0$, and escalates every later decision if the label is $1$. Otherwise it escalates every decision. If the
label is $1$, its only acts are the $t^\circ-1$ decisions before $t^\circ$. If the label is $0$, then $q\le V_{t^\circ}$,
so an act $s$ is wrong only if $V_s<q\le V_{t^\circ}$. In both cases $S_n\le hW<bn$: the controller never reaches the
budget, for every $q$ and every $n$, so it is $\delta$-valid for every $\delta$. At $q=0$ it escalates exactly one
decision unless $t^\circ>n$ or $W\ge\qb n$. The first event and the event $t^\circ-1\ge\qb n$ each have probability
at most $(1-v)^{\lfloor\qb n\rfloor}$. Given $t^\circ$ and $V_{t^\circ}$, the variables $V_s$ with $s<t^\circ$ are at
least $v>V_{t^\circ}$ and those with $s>t^\circ$ are i.i.d.\ uniform, so $\#\{s\ne t^\circ:V_s<V_{t^\circ}\}$ is
stochastically smaller than a $\Bin(n,v)$ variable $Y$, and Markov's inequality applied to $2^Y$ gives
\begin{align*}
\Prob(Y\ge\qb n)&=\Prob(Y\ge2vn)\\
&\le\E[2^Y]\,4^{-vn}\\
&=(1+v)^n\,4^{-vn}\\
&\le e^{-(2\log2-1)vn},
\end{align*}
using $1+v\le e^v$ in the last line.
Both probabilities decay exponentially in $n$, and $\Nesc\le n$, so $\E_0[\Nesc]\to1$ and the controller automates the
fraction $1$ at $q=0$. \Cref{thm:escalation} would instead require at least $\logd/\log(1/(1-\qb))$ escalations, about
$58$ at $\delta=\qb=0.05$.
\end{enumerate}
Random contexts are allowed if they come from a separate source of randomness: the context sequence is independent of
the errors and of $U$, jointly, and its law is the same for every $q$. (In \cref{sec:oversight} it must also be
independent of the overseer's noise.) Then $U'=(U,(c_t)_{t\ge1})$ is independent of the errors and has the same law for
every $q$, and every controller's choices are functions of $U'$ and of the labels of earlier escalations. This is the
setting of \cref{thm:escalation} with internal randomness $U'$, so the bound holds. Joint independence is needed. If
$c_t=\zeta_t\oplus E_t$ for i.i.d.\ fair bits $\zeta_t$ that are part of $U$, the contexts are i.i.d.\ fair bits,
independent of the errors and with the same law for every $q$, yet the controller reads $E_t=c_t\oplus\zeta_t$ before
it acts. For an agent that uses a decision model, a class is therefore a group of decisions, such as one confidence bin
and one action type, within which the agent has no further information about which decisions are wrong.
\end{remark}

\begin{remark}[Relation to prior work]
The observation model in which only abstentions reveal labels appears in KWIK learning \citep{li2008knows} and in online
selective classification \citep{gangrade2021online}. The reduction from a controller that is valid and useful to an
implicit sequential test is in \citet[Thm.~1]{mondal2026old}, and, for regret, in \citet[Thm.~3]{saketos2026defer}. The
constant $\kl(q\|\cdot)$ and the data-processing step come from \citet{kaufmann2016complexity}, and the case $q=0$ is the
success-run theorem \citep{hanley1983if}. Agent-risk certification \citep{zhao2026agentrisk} certifies a change to an
agent before deployment from logs and reruns. \Cref{thm:escalation} is the fixed-confidence lower bound for a budget on
realized, impact-weighted harm, in a model where each label costs one decision of autonomy and acting yields no label,
and it identifies the rate to be ruled out as $\qb/f$, with $\qb=b/h$. It is the validity counterpart of the regret
bound of \citet{saketos2026defer} and of the label cost of \citet{mondal2026old}.
\end{remark}

\subsection{A valid controller: DAL-F}\label{app:d-dalf}

This subsection states the assumption under which DAL-F is valid, proves that an exponential ledger keeps the budget when
the error rates are known (\cref{thm:ledger}), builds confidence sequences for unknown rates from revealed labels
(\cref{lem:beta-cs}), defines DAL-F (\cref{def:dalf}) and proves that it is valid (\cref{thm:dal}).

\paragraph{The assumption.} Let $\mathcal H_t$ be the $\sigma$-field generated by the controller's internal randomness
$U$ and everything that happened up to and including decision $t$: contexts, choices, audit probabilities, audit coins,
all errors (including those the agent never saw) and every label the agent received. It contains more than the
controller's observed history $H_t$ of \cref{def:controller}. DAL-F uses a model of the errors
given a latent deployment state $Z$ with values in a set $\mathcal Z$, for example the error rates of the decision model
in the confidence bins of this deployment. We write $P_z$ for probability given $Z=z$. The assumption is that, for a
known function $g(c;z)\in[0,1]$ and every $z\in\mathcal Z$,
{\renewcommand{\theHequation}{assA}
\begin{equation}\tag{A}\label{eq:assA}
P_z\big(E_t=1\mid\mathcal H_{t-1},\,c_t\big)=g(c_t;z)\qquad\text{for every }t\ge1 .
\end{equation}}
The choice $D_t$ and the audit probability $\omega_t$ are functions of $U$, of what the agent observed before $t$ and of
$c_t$, so \eqref{eq:assA} also holds with $D_t$ and $\omega_t$ added to the conditioning: the error of a decision does
not depend on whether the agent acts on it. Given $Z=z$, each error is a fresh $\Bern(g(c_t;z))$ draw, whatever the
controller does. Two cases matter here. In the stable world of \cref{sec:earning}, \eqref{eq:assA} holds with $Z=q$ and
$g\equiv q$, because $E_t$ is independent of $U$ and of the earlier errors and the contexts are fixed. With $K$ classes,
$Z=(z_1,\dots,z_K)\in[0,1]^K$ and $g(c;z)=z_{k(c)}$, where $k(c)$ is the class of the context $c$, for example its
confidence bin, or its bin and action type. When the agent's acts are audited, we also need the audit coins to be
independent of the errors given the past:
\begin{equation}\label{eq:d-audit}
P_z\big(\xi_t=1\mid\mathcal H_{t-1},\,c_t,\,E_t\big)=\omega_t\qquad\text{on }\{D_t=1\}.
\end{equation}
This is \cref{ass:audit} with the latent state counted among the things that have happened; it holds when the audit
randomness is independent of the environment's, as in \cref{sec:setting}.

\paragraph{The ledger.} For $\theta>0$, $r\in[0,1]$ and $h>0$, let
\[
\kappa(\theta;r,h)=\log\big(1-r+re^{\theta h}\big)
\]
be the cumulant generating function of $h$ times a $\Bern(r)$ variable: if $E\sim\Bern(r)$, then
$\E e^{\theta hE}=e^{\kappa(\theta;r,h)}$. It is continuous and increasing in $r$, because
$\partial\kappa/\partial r=(e^{\theta h}-1)/(1-r+re^{\theta h})>0$. A ledger uses a finite set $\Theta$ of values
$\theta>0$ and weights $w_\theta>0$ with $\sum_{\theta\in\Theta}w_\theta\le1$, fixed before the first decision. For a
state $z$, the total charge of the acts up to decision $t$ at the rates $g(\cdot\,;z)$ is
\[
L_t(\theta;z)=\sum_{u\le t}D_u\,\kappa\big(\theta;g(c_u;z),h_u\big).
\]

\begin{theorem}[Exponential ledger, known state]\label{thm:ledger}
Assume \eqref{eq:assA} and fix $z\in\mathcal Z$ and $\delta\in(0,1)$. Suppose that the controller acts at $t$ only if,
with $D_t=1$,
\begin{equation}\label{eq:d-ledger}
\sum_{\theta\in\Theta}w_\theta\exp\big(\theta B_t-L_t(\theta;z)\big)\ \ge\ \frac1\delta .
\end{equation}
Then $P_z(S_t\ge B_t\text{ for some }t\ge1)\le\delta$. With one value $\theta$ and weight $1$, the condition reads
$L_t(\theta;z)\le\theta B_t-\logd$.
\end{theorem}

\begin{proof}
The proof builds a nonnegative supermartingale from the harm and applies Ville's inequality at the last act before a
violation. It has three steps.

\emph{Step 1 (a martingale for each $\theta$).} For $\theta\in\Theta$ let $M_t(\theta)=\exp(\theta S_t-L_t(\theta;z))$,
with $M_0(\theta)=1$; since $0\le S_t\le t\hmax$ and $L_t(\theta;z)\ge0$, $M_t(\theta)\le e^{\theta t\hmax}$ is
integrable. The harm at $t$ is $X_t=h_tD_tE_t$, and $D_t$ and $h_t$ are determined by $\mathcal H_{t-1}$ and
$c_t$. By \eqref{eq:assA}, given $\mathcal H_{t-1}$ and $c_t$, the error $E_t$ is $\Bern(g(c_t;z))$, so
\begin{align*}
\E_z\big[e^{\theta X_t}\mid\mathcal H_{t-1},c_t\big]&=1-D_t+D_t\,e^{\kappa(\theta;g(c_t;z),h_t)}\\
&=\exp\big(D_t\,\kappa(\theta;g(c_t;z),h_t)\big).
\end{align*}
In words, the expected exponential of the harm at $t$ equals the exponential of the charge of $t$. Hence $\E_z[M_t(\theta)\mid\mathcal H_{t-1},c_t]=M_{t-1}(\theta)$, and taking conditional expectations given
$\mathcal H_{t-1}$ shows that $M_t(\theta)$ is a nonnegative martingale. The mixture
$\bar M_t=\sum_\theta w_\theta M_t(\theta)$ is then a nonnegative martingale with $\bar M_0=\sum_\theta w_\theta\le1$.

\emph{Step 2 (a violation makes the mixture large).} Suppose that $S_t\ge B_t$ for some $t\ge1$. Since $B_t>0$, some
decision $u\le t$ was an act; let $t'$ be the last act at or before $t$. No harm occurs between $t'$ and $t$, and the
budget is nondecreasing, so $S_{t'}=S_t\ge B_t\ge B_{t'}$. The controller acted at $t'$, so \eqref{eq:d-ledger} held at
$t'$. Since every $\theta$ is positive,
\begin{align*}
\bar M_{t'}&=\sum_\theta w_\theta\exp\big(\theta S_{t'}-L_{t'}(\theta;z)\big)\\
&\ge\sum_\theta w_\theta\exp\big(\theta B_{t'}-L_{t'}(\theta;z)\big)\\
&\ge\frac1\delta .
\end{align*}
So at the last act before a violation the mixture is at least $1/\delta$.

\emph{Step 3 (Ville's inequality).} By Step~2, $\{S_t\ge B_t\text{ for some }t\}$ is contained in
$\{\bar M_t\ge1/\delta\text{ for some }t\}$, whose probability is at most $\delta$ by \cref{lem:ville}.
\end{proof}

\paragraph{Unknown state.} When $Z$ is unknown, the controller learns it from revealed labels. A \emph{confidence
sequence at level $\delta_1$} is a sequence of sets $C_t\subseteq\mathcal Z$, $t\ge0$, each determined by what the
controller has observed up to decision $t$, such that $P_z(z\in C_t\text{ for every }t\ge0)\ge1-\delta_1$ for every
$z\in\mathcal Z$. The worst-case charge of an act at $t$ is
\[
\bar\kappa_t(\theta)=\sup_{z'\in C_{t-1}}\kappa\big(\theta;g(c_t;z'),h_t\big)\qquad(\sup\emptyset=+\infty),
\qquad\text{and}\qquad \bar L_t(\theta)=\sum_{u\le t}D_u\,\bar\kappa_u(\theta).
\]

\paragraph{Confidence sequences from revealed labels.} The label of decision $t$ is revealed if the agent escalates it,
or acts on it and the audit coin selects it. For a class $k$ and $t\ge0$, let $m_{k,t}$ be the number of revealed labels
of class-$k$ decisions among the first $t$ decisions, and $x_{k,t}$ the number of these labels that equal $1$. Fix
$\alpha_k,\beta_k>0$ and $\delta_1\in(0,1)$, and let $\mathrm B(a,b)=\int_0^1s^{a-1}(1-s)^{b-1}\dd s$ be the Beta
function (unrelated to the budget $B_t$). With $x=x_{k,t}$, $m=m_{k,t}$ and $0^0=1$, let
\begin{equation}\label{eq:d-cs}
C_{k,t}=\Big\{r\in[0,1]:\ r^x(1-r)^{m-x}\ >\ \frac{\delta_1}{K}\cdot\frac{\mathrm B(\alpha_k+x,\,\beta_k+m-x)}{\mathrm B(\alpha_k,\beta_k)}\Big\},
\qquad \mathrm{UCB}_{k,t}=\sup C_{k,t}.
\end{equation}
The ratio of Beta functions is the average of $s^x(1-s)^{m-x}$ over $s$ drawn from the prior $\mathrm{Beta}(\alpha_k,\beta_k)$.
So a rate $r$ is excluded when the class-$k$ labels are at least $K/\delta_1$ times as likely, on average over the prior,
as they are under $r$. Equivalently, $r\in C_{k,t}$ if and only if $R_{k,t}(r)<K/\delta_1$, where
\begin{equation}\label{eq:d-mixture}
R_{k,t}(r)=\frac{\mathrm B(\alpha_k+x_{k,t},\,\beta_k+m_{k,t}-x_{k,t})}{\mathrm B(\alpha_k,\beta_k)\,r^{x_{k,t}}(1-r)^{m_{k,t}-x_{k,t}}}
\end{equation}
is the mixture likelihood ratio of the class-$k$ labels against the rate $r$.

\begin{lemma}[Beta-mixture confidence sequences]\label{lem:beta-cs}
Assume \eqref{eq:assA} with $\mathcal Z=[0,1]^K$ and $g(c;z)=z_{k(c)}$, and, if the controller's acts are audited,
\eqref{eq:d-audit}. Then, for every controller and every $z\in[0,1]^K$:
\begin{enumerate}[label=(\roman*),leftmargin=2em,itemsep=1pt]
\item each $C_{k,t}$ is an interval; it contains $x_{k,t}/m_{k,t}$ if $m_{k,t}>0$, and it equals $[0,1]$ if $m_{k,t}=0$;
\item $P_z\big(z_k\in C_{k,t}\text{ for every }k\le K\text{ and every }t\ge0\big)\ge1-\delta_1$.
\end{enumerate}
\end{lemma}

\begin{proof}
Part (i) uses the shape of the likelihood, and part (ii) shows that the mixture likelihood ratio at the true rate is a
nonnegative supermartingale and applies Ville's inequality.

\emph{Part (i).} Write $x=x_{k,t}$ and $m=m_{k,t}$. If $m=0$, the condition in \eqref{eq:d-cs} reads $1>\delta_1/K$,
which holds for every $r$. Let $m>0$. The function $r\mapsto r^x(1-r)^{m-x}$ is log-concave on $[0,1]$, so each of its
strict upper level sets is an interval. It is largest at $\hat r=x/m$, so the average of $s^x(1-s)^{m-x}$ over the prior
is at most $\hat r^x(1-\hat r)^{m-x}$, which is positive. Since $\delta_1/K<1$, the condition holds at $r=\hat r$.

\emph{Part (ii), Step 1 (one revealed label).} Fix $z$ and $k$, and write $r=z_k$ and $R_t=R_{k,t}(r)$. Let
$\chi_t\in\{0,1\}$ indicate that the label of decision $t$ is revealed and $k(c_t)=k$. If $\chi_t=0$, then $R_t=R_{t-1}$.
If $\chi_t=1$, let $x$ and $m$ be the counts before $t$. The identities $\mathrm B(a+1,b)=\mathrm B(a,b)\,a/(a+b)$ and
$\mathrm B(a,b+1)=\mathrm B(a,b)\,b/(a+b)$ give $R_t=R_{t-1}\,\phi(E_t)$, with
\[
\phi(1)=\frac{\alpha_k+x}{(\alpha_k+\beta_k+m)\,r},\qquad \phi(0)=\frac{\beta_k+m-x}{(\alpha_k+\beta_k+m)(1-r)}.
\]
By \eqref{eq:assA}, given $\mathcal H_{t-1}$ and $c_t$ with $k(c_t)=k$, the error $E_t$ is $\Bern(r)$. If $0<r<1$,
\begin{align*}
\E_z\big[\phi(E_t)\mid\mathcal H_{t-1},c_t\big]&=r\,\phi(1)+(1-r)\,\phi(0)\\
&=\frac{\alpha_k+x}{\alpha_k+\beta_k+m}+\frac{\beta_k+m-x}{\alpha_k+\beta_k+m}\\
&=1 .
\end{align*}
So a revealed label leaves the mixture likelihood ratio unchanged on average.
If $r=0$, then $E_t=0$ almost surely and the expectation is $\phi(0)\le1$; if $r=1$, it is $\phi(1)\le1$. (With $r=0$ no
error is ever revealed in class $k$, so $R_t$ stays finite; the same holds for $r=1$ and correct labels.)

\emph{Step 2 (the revelation does not depend on the error).} Let
$\varpi_t=\E_z[\chi_t\mid\mathcal H_{t-1},c_t]$. If $D_t=0$, then $\chi_t=\ind{k(c_t)=k}$ is known given
$\mathcal H_{t-1}$ and $c_t$. If $D_t=1$, then $\chi_t=\ind{k(c_t)=k}\,\xi_t$, and \eqref{eq:d-audit} says that
$\E_z[\chi_t\mid\mathcal H_{t-1},c_t,E_t]=\varpi_t$ does not depend on $E_t$. In both cases, by Step~1,
\begin{align*}
\E_z\big[R_t\mid\mathcal H_{t-1},c_t\big]
&=R_{t-1}\,\E_z\big[1-\chi_t+\chi_t\,\phi(E_t)\mid\mathcal H_{t-1},c_t\big]\\
&=R_{t-1}\big(1-\varpi_t+\varpi_t\,\E_z[\phi(E_t)\mid\mathcal H_{t-1},c_t]\big)\\
&\le R_{t-1}.
\end{align*}
Taking conditional expectations given $\mathcal H_{t-1}$ shows that $R_t$ is a nonnegative supermartingale with $R_0=1$.

\emph{Step 3 (Ville's inequality and a union bound).} By \cref{lem:ville}, $P_z(R_{k,t}(z_k)\ge K/\delta_1\text{ for some
}t)\le\delta_1/K$. Outside this event, $z_k\in C_{k,t}$ for every $t$. A union bound over the $K$ classes gives (ii).
\end{proof}

\begin{definition}[DAL-F]\label{def:dalf}
The dependency-aware ledger with per-class confidence sequences (DAL-F) has the following parameters, all fixed before
the first decision: a map $c\mapsto k(c)$ from contexts to classes $1,\dots,K$; an opening threshold
$q_{\mathrm o}\in(0,1]$; a risk level $\delta=\delta_1+\delta_2$ with $\delta_1,\delta_2>0$; priors
$\mathrm{Beta}(\alpha_k,\beta_k)$, one for each class; and a finite set $\Theta$ of values $\theta>0$ with weights
$w_\theta>0$, $\sum_\theta w_\theta\le1$. It keeps, for each class $k$, the counts $x_{k,t}$ and $m_{k,t}$, the interval
$C_{k,t}$ of \eqref{eq:d-cs} and its upper end $\mathrm{UCB}_{k,t}$. Class $k$ is \emph{open} after decision $t$ if
$C_{k,t}$ contains no rate $r\ge q_{\mathrm o}$. At decision $t$, with $k=k(c_t)$, DAL-F acts if and only if
\begin{enumerate}[label=(\roman*),leftmargin=2em,itemsep=1pt]
\item class $k$ is open after decision $t-1$, and
\item $\displaystyle\sum_{\theta\in\Theta}w_\theta\exp\Big(\theta B_t-\sum_{u<t}D_u\,\kappa\big(\theta;\mathrm{UCB}_{k(c_u),u-1},h_u\big)-\kappa\big(\theta;\mathrm{UCB}_{k,t-1},h_t\big)\Big)\ \ge\ \frac1{\delta_2}$;
\end{enumerate}
otherwise it escalates. DAL-F does not audit ($\omega_t=0$ on every act). When it runs inside a guard that audits (\cref{sec:guards}),
the labels of audited acts enter its counts. As run in our experiments, DAL-F has $q_{\mathrm o}=\qb$,
$\delta_1=\delta_2=\delta/2$, the prior $\mathrm{Beta}(0.5,5)$ for every class, and $\Theta$ made of $14$ values evenly
spaced on a logarithmic scale from $0.05/\hmax$ to $6/\hmax$, each with weight $1/14$.
\end{definition}

In words, DAL-F escalates the decisions of a class until the class's confidence interval lies below $q_{\mathrm o}$, and
then acts on them as long as the ledger, which charges each act at the class's upper confidence bound, permits. A class
can close again if later labels raise its bound; such labels come from escalations made when the ledger blocks an act,
and from audits.

\begin{theorem}[Dependency-aware ledger]\label{thm:dal}
\leavevmode
\begin{enumerate}[label=(\alph*),leftmargin=2em,itemsep=2pt]
\item Assume \eqref{eq:assA}. Let $(C_t)$ be a confidence sequence at level $\delta_1$, and suppose that the controller
acts at $t$ only if, with $D_t=1$,
\begin{equation}\label{eq:d-dal}
\sum_{\theta\in\Theta}w_\theta\exp\big(\theta B_t-\bar L_t(\theta)\big)\ \ge\ \frac1{\delta_2}.
\end{equation}
Then $P_z(S_t\ge B_t\text{ for some }t\ge1)\le\delta_1+\delta_2$ for every $z\in\mathcal Z$. Hence the same bound holds
on average over any population of deployments, that is, when $Z$ is drawn from any distribution.
\item DAL-F satisfies $P_z(S_t\ge B_t\text{ for some }t\ge1)\le\delta$ for every $z\in[0,1]^K$ and every budget
sequence, under every environment that satisfies \eqref{eq:assA} with $g(c;z)=z_{k(c)}$ and, if its acts are audited,
\eqref{eq:d-audit}. In particular, in the stable world of \cref{sec:earning}, DAL-F with one class satisfies
\eqref{eq:RB} under $P_q$ for every $q\in[0,1]$, and with the budget $B_t=bt$ it is $\delta$-valid in the sense of
\cref{sec:earning}.
\end{enumerate}
\end{theorem}

\begin{proof}
Part (a) applies the martingale of \cref{thm:ledger} at the true state on the event that the confidence sequence always
contains it; part (b) checks that DAL-F is a controller of the form in (a). The proof of (a) has three steps.

\emph{Step 1 (the good event).} Fix $z\in\mathcal Z$ and let $G=\{z\in C_t\text{ for every }t\ge0\}$. By definition,
$P_z(G^{\mathrm c})\le\delta_1$.

\emph{Step 2 (on $G$ the worst-case charges dominate).} On $G$, $z\in C_{u-1}$ for every $u$, so
$\kappa(\theta;g(c_u;z),h_u)\le\bar\kappa_u(\theta)$ for every act $u$ and every $\theta$. Summing over the acts,
$L_t(\theta;z)\le\bar L_t(\theta)$ for every $t$ and $\theta$.

\emph{Step 3 (the martingale at the true state).} Let $\bar M_t=\sum_\theta w_\theta\exp(\theta S_t-L_t(\theta;z))$. Step~1
of the proof of \cref{thm:ledger} uses only that $D_t$ and $h_t$ are determined by $\mathcal H_{t-1}$ and $c_t$, which
holds for this controller, so $\bar M_t$ is a nonnegative martingale with $\bar M_0\le1$. Suppose that $G$ holds and
$S_t\ge B_t$ for some $t$, and let $t'$ be the last act at or before $t$. As in Step~2 of that proof,
$S_{t'}\ge B_{t'}$. The controller acted at $t'$, so \eqref{eq:d-dal} held at $t'$, and
\begin{align*}
\bar M_{t'}&\ge\sum_\theta w_\theta\exp\big(\theta B_{t'}-L_{t'}(\theta;z)\big)\\
&\ge\sum_\theta w_\theta\exp\big(\theta B_{t'}-\bar L_{t'}(\theta)\big)\\
&\ge\frac1{\delta_2}.
\end{align*}
The first line uses $S_{t'}\ge B_{t'}$, the second uses Step~2, and the third is the rule \eqref{eq:d-dal} at $t'$.
So $\{S_t\ge B_t\text{ for some }t\}\subseteq G^{\mathrm c}\cup\{\bar M_t\ge1/\delta_2\text{ for some }t\}$. By Step~1 and
\cref{lem:ville}, its probability is at most $\delta_1+\delta_2$. The argument needs no independence between the two
events. Averaging over the law of $Z$ gives the statement about populations.

\emph{Part (b).} Let $C_t$ be the set of $z'\in[0,1]^K$ with $z'_k\in C_{k,t}$ for every $k$. It is determined by the
revealed labels up to $t$, and by \cref{lem:beta-cs}(ii) it is a confidence sequence at level $\delta_1$. For an act at
$t$ with $k=k(c_t)$, the worst-case charge is the supremum of $\kappa(\theta;r,h_t)$ over $r\in C_{k,t-1}$. By
\cref{lem:beta-cs}(i) this set is a nonempty interval with upper end $\mathrm{UCB}_{k,t-1}$, and $\kappa$ is continuous and
increasing in $r$, so $\bar\kappa_t(\theta)=\kappa(\theta;\mathrm{UCB}_{k,t-1},h_t)$. Condition (ii) of \cref{def:dalf} is
therefore exactly \eqref{eq:d-dal}, and condition (i) only removes acts. Part (a) gives the bound $\delta_1+\delta_2=\delta$.
In the stable world of \cref{sec:earning}, \eqref{eq:assA} holds with one class and $g\equiv q$, as noted after
\eqref{eq:assA}, and DAL-F alone does not audit, so the bound holds under $P_q$ for every $q\in[0,1]$. With $B_t=bt$,
$P_q(S_n\ge bn)\le P_q(S_t\ge B_t\text{ for some }t)\le\delta$ for every $n$, which is $\delta$-validity.
\end{proof}

\begin{remark}[What \eqref{eq:assA} requires]\label{rem:assA}
For DAL-F, $g$ depends on the context only through its class: given $Z$, every decision of class $k$ has error
probability $z_k$, whatever its exact confidence, action type or impact, and whatever happened before. \Cref{lem:beta-cs}
uses this for the decisions whose labels are revealed, and \cref{thm:ledger} uses it for the acts. Validity rests on the
two groups having the same error rate. If the error rate varies inside a class with a feature on which the controller's
choices depend, the labels describe the escalated decisions rather than the acted ones. In an extreme case, a controller
that escalates only the decisions of a class that have some feature, and acts only on those that lack it, learns nothing
about its acts; if the feature is related to the error, the charges can be far below the true error rate of the acts,
and validity can fail. DAL-F selects on the impact through its ledger, which blocks an act of high impact before an act
of low impact, so the same mechanism applies if, within a class, the error rate depends on the impact.

The precise requirement is weaker than ``nothing varies inside a class''. The proofs of \cref{lem:beta-cs,thm:ledger,thm:dal}
use \eqref{eq:assA} only through conditional expectations given $\mathcal H_{t-1}$ and $c_t$, and they hold for any
smaller $\sigma$-fields to which the controller's choices are adapted. So \eqref{eq:assA} may be checked with $c_t$
replaced by the part of the context that DAL-F uses (its class and its impact) and with $\mathcal H_t$ generated by $U$,
these parts of the contexts, the choices, the audit coins, the errors and the labels. For example, if the pairs (context,
error) of successive decisions are i.i.d.\ and independent of $U$, and within a class the impact is independent of the
error, then
\eqref{eq:assA} holds in this coarser form with $z_k$ the average error rate of class $k$, even if the error rate varies
with the exact confidence inside the class. Two fixes apply when a class is not homogeneous in this sense: define the
classes by everything the controller selects on (confidence bin, action type and impact level), or add random secret
audits and the audit guard of \cref{thm:guard}, which is valid for every error sequence. When the world changes,
\eqref{eq:assA} fails, and so can DAL-F. Without audits, DAL-F checks none of its acts, so \cref{prop:turkey} applies to
it: with every impact equal to $h$, in the environment of that proof, which makes every act wrong and every escalation
right, DAL-F sees the record of the all-correct world and reaches its budget whenever it makes $\lceil B_n/h\rceil$ acts
by decision $n$ there.
\end{remark}

\begin{remark}[The oracle test]\label{rem:oracle}
The experiments of \cref{sec:exp-earning} compare escalation counts with a benchmark that knows the true rate $q<\qb$
(the case $f=1$). It escalates every decision until the log-likelihood ratio of $q$ against $\qb$ of the labels seen,
$J_t=\sum_{u\le t}\log\big(p_q(E_u)/p_{\qb}(E_u)\big)$, first reaches $\logd$, at decision $\tau$, and then acts on
every later decision. This is Wald's sequential probability ratio test \citep{wald1945sequential} of $q$ against $\qb$,
with one boundary. Two facts explain its role. First, under every rate $q'\ge\qb$ it ever starts acting with probability
at most $\delta$: the ratio $e^{J_t}$ is then a nonnegative supermartingale with initial value $1$, because
$\E_{q'}[p_q(E)/p_{\qb}(E)]=q'q/\qb+(1-q')(1-q)/(1-\qb)$ decreases in $q'$ and equals $1$ at $q'=\qb$, and
\cref{lem:ville} applies. Second, its expected number of escalations is close to the bound of \cref{thm:escalation}.
Under $P_q$ the increments of $J_t$ are i.i.d.\ with mean $\kl(q\|\qb)>0$ and are at most
$w=\log((1-q)/(1-\qb))$, so $J_{\tau\wedge m}<\logd+w$ for every $m$. Wald's identity at the bounded time
$\tau\wedge m$ (optional stopping for the martingale $J_t-t\,\kl(q\|\qb)$) gives
$\E_q[\tau\wedge m]\,\kl(q\|\qb)=\E_q[J_{\tau\wedge m}]<\logd+w$, and letting $m\to\infty$,
\[
\E_q[\tau]\ \le\ \frac{\logd+w}{\kl(q\|\qb)} .
\]
At $q=0$ every label is $0$, each adds $\log(1/(1-\qb))$, and $\tau=\lceil\logd/\log(1/(1-\qb))\rceil$ exactly. The test
has no ledger, yet it satisfies \eqref{eq:RB}: for each fixed test rate $z<\qb$, the controller of \cref{app:d-tta} with
a point mass at $z$ is valid for every true rate $q$ (\cref{prop:tta-valid}). The benchmark chooses $z=q$, which a
deployment does not know. The mixture version of \cref{prop:tta-cost}(c) does not need $q$; for one class and $f=1$, at a
fixed affordable rate and with the prior of \cref{prop:tta-cost}(c), it matches the bound to first order as $\delta\to0$
(\cref{cor:tta-match}).
\end{remark}

\begin{remark}[Relation to prior work]
The ledger combines the exponential (Chernoff) bound with Ville's inequality \citep{ville1939etude}, and the confidence
sequences are the Beta-mixture construction \citep{howard2021time}. The dependency-aware ledger for act-or-escalate
decisions is new here: it charges each act its worst-case cumulant generating function over the confidence set, and so
turns a confidence sequence for error rates into a time-uniform guarantee on realized, impact-weighted harm.
\end{remark}

\subsection{Test once, then act}\label{app:d-tta}

This subsection shows that the benchmark of \cref{rem:oracle} is a valid controller, gives a version that does not need
to know the error rate, and derives from it that \cref{thm:escalation} and \cref{prop:noisy} are attained to first order
for one class and $f=1$, at a fixed affordable rate, with the prior of \cref{prop:tta-cost}(c).
It also shows that, under unknown noise, the cost strictly below the threshold of \cref{prop:ident} is finite.

\paragraph{Setting.} This is the setting of \cref{thm:escalation} and of \cref{app:f-setting}: one class of decisions that
the agent cannot tell apart; every impact equals $h$; errors $E_1,E_2,\dots$ i.i.d.\ $\Bern(q)$, independent of the
controller's internal randomness $U$; no audits. When the agent escalates decision $t$ it observes a label $Y_t$,
either $Y_t=E_t$ (a truthful overseer) or the label of the imperfect overseer of \cref{def:overseer} with rates
$(c,\eta)$, drawn from noise $W_t$ independent of everything else. The budget is $B_t=b_0+bt$ with $b_0\ge0$, $b>0$ and
$p:=\qb=b/h\in(0,1)$. We write $x=\qtil_{c,\eta}(q)=\eta+q(1-c-\eta)$ for the rate of ``wrong'' labels ($x=q$ for a
truthful overseer). Three cases fix a \emph{test threshold} $y\in(0,1)$:
\begin{description}[leftmargin=1.5em,itemsep=1pt,font=\normalfont\itshape]
\item[(T) truthful labels:] $y=p$;
\item[(K) a known informative overseer] ($\eta<1-c$): $y=\qtil_{c,\eta}(p)$;
\item[(U) an overseer known only to lie in] $\mathcal N=\{(c,\eta):c\le\bar c,\ \eta\le\bar\eta\}$ with $\bar c<1$:
  $y=(1-\bar c)p$.
\end{description}

\paragraph{The rule.} For $v\in\{0,1\}$ and $z\in[0,1]$ let $\ell_z(v)=z^v(1-z)^{1-v}$. Fix in advance a probability
measure $\pi$ on $[0,y)$ and $\delta\in(0,1)$. After $m$ escalations with labels $Y_1,\dots,Y_m$ let
\[
L_m=\int\prod_{i\le m}\frac{\ell_z(Y_i)}{\ell_y(Y_i)}\,\pi(\mathrm dz),\qquad L_0=1,\qquad
T=\inf\{m\ge1:\ L_m\ge1/\delta\}.
\]
The controller $\TTA(\pi,y,\delta)$ (``test once, then act'') escalates decisions $1,\dots,T$ and acts on every decision
$t>T$; if $T=\infty$ it escalates forever. It uses no ledger and never escalates again after it starts acting. It is the
``certify, then act'' rule of \cref{rem:certify}, with a sequential test as the certificate. With $\pi$ the point mass at
the true rate and truthful labels it is the benchmark of \cref{rem:oracle}.

\begin{proposition}[Test once, then act is valid]\label{prop:tta-valid}
In each case (T), (K), (U), the controller $\TTA(\pi,y,\delta)$ satisfies
$\Prob(S_t\ge B_t\text{ for some }t\ge1)\le\delta$ for every $q\in[0,1]$ and, in case (U), every $(c,\eta)\in\mathcal N$.
\end{proposition}

\begin{proof}
The proof splits on whether the label rate $x$ is at least the threshold $y$. If it is, the test rarely starts acting.
If it is not, the error rate is affordable, and the budget that accrued during the escalations absorbs the later
fluctuation of the harm; the likelihood ratio of the opening prefix cancels the probability of that fluctuation. It has
six steps.

\emph{Step 1 (potential labels).} Define potential labels $Y_t$ for every $t\ge1$, escalated or not, from
$(E_t,W_t)$ (or $Y_t=E_t$); they may be noisy, and the controller observes $Y_t$ only at escalations. The pairs
$(E_t,Y_t)$ are i.i.d.\ across $t$, each $Y_t$ is $\Bern(x)$, and the controller escalates exactly the decisions
$1,\dots,T$, so $T$ is a stopping time of $(Y_t)$ and the labels it reads are the potential labels $Y_1,\dots,Y_T$, which
may be noisy. The
harm is $S_t=0$ for $t\le T$ and $S_t=h\sum_{T<u\le t}E_u$ for $t>T$. Since the pairs are independent across $t$, for
each $m$ the variables $(E_t)_{t>m}$ are independent of $(Y_1,\dots,Y_m)$, hence of the event $\{T=m\}$.

\emph{Step 2 (if $x\ge y$, the test rarely opens).} For $z<y$,
\[
\E\Big[\frac{\ell_z(Y)}{\ell_y(Y)}\Big]=\frac{xz}y+\frac{(1-x)(1-z)}{1-y}=1+\frac{(x-y)(z-y)}{y(1-y)}\le1
\qquad (Y\sim\Bern(x)).
\]
So each product $\prod_{i\le m}\ell_z(Y_i)/\ell_y(Y_i)$ is a nonnegative supermartingale in the filtration of the
labels, and by Tonelli's theorem so is the mixture $L_m$, with $L_0=1$. \Cref{lem:ville} gives $\Prob(T<\infty)\le\delta$.
Harm is zero until $T$, and $B_t>0$, so a violation needs $T<\infty$, and $\Prob(\text{violation})\le\delta$.

\emph{Step 3 (if $x<y$, then $q<p$ and $(1-x)/(1-y)\le(1-q)/(1-p)$).} Case (T): $x=q$ and $y=p$. Case (K): with
$a=1-c-\eta>0$, $x<y$ means $qa<pa$, so $q<p$; and
\[
(1-q)(1-y)-(1-p)(1-x)=(1-q)(1-\eta-pa)-(1-p)(1-\eta-qa)=(p-q)(1-\eta-a)=c\,(p-q)\ge0 .
\]
Case (U): for $(c,\eta)\in\mathcal N$, $x=q(1-c)+(1-q)\eta\ge(1-\bar c)q$. So $x<y$ gives $(1-\bar c)q<(1-\bar c)p$, that
is $q<p$, and, with $a'=1-\bar c$,
\[
\frac{1-x}{1-y}\le\frac{1-a'q}{1-a'p}\le\frac{1-q}{1-p},
\]
where the last step is equivalent, after cross-multiplication, to $(1-a')q\le(1-a')p$.

\emph{Step 4 (after the test opens).} Let $x<y$, so $q<p$ by Step~3. If $q=0$ there is no harm. Let $0<q<p$. The
function $\phi(\rho)=\log(1-q+qe^\rho)-p\rho$ is strictly convex with $\phi(0)=0$, $\phi'(0)=q-p<0$ and
$\phi(\rho)\to\infty$ as $\rho\to\infty$ (since $p<1$), so it has a unique positive zero $R$. Fix $m\ge1$. On $\{T=m\}$, a
violation at time $m+j$ ($j\ge1$) means $h\sum_{i\le j}E_{m+i}\ge b_0+b(m+j)$, that is
$\sum_{i\le j}(E_{m+i}-p)\ge pm+b_0/h$, which implies $\sum_{i\le j}(E_{m+i}-p)\ge pm$; at times $t\le m$ the harm is
zero. The process $\exp\{R\sum_{i\le j}(E_{m+i}-p)\}$, $j\ge0$, is a nonnegative martingale with initial value $1$,
because each factor has mean $e^{\phi(R)}=1$. It is independent of $\{T=m\}$ (Step~1). \Cref{lem:ville} gives
\[
\Prob(\text{violation}\mid T=m)\le e^{-R(pm+b_0/h)}\le e^{-Rpm}.
\]

\emph{Step 5 (the opening prefix).} Let $P_x$ and $P_y$ denote the laws of an i.i.d.\ $\Bern(x)$ and an i.i.d.\
$\Bern(y)$ label sequence. A label string of length $m$ with $k$ ones has likelihood ratio
$(x/y)^k((1-x)/(1-y))^{m-k}\le((1-x)/(1-y))^m$, because $x<y$ gives $x/y<1<(1-x)/(1-y)$. The event $\{T=m\}$ is a set of
such strings, so
\[
P_x(T=m)\le\Big(\frac{1-x}{1-y}\Big)^mP_y(T=m)\le\Big(\frac{1-q}{1-p}\Big)^mP_y(T=m)\le e^{Rpm}P_y(T=m),
\]
by Step~3 for the middle inequality. For the last: let $L(\rho)=\log(1-q+qe^\rho)$, which is strictly convex with
$L(0)=0$ and $L(R)=pR$. Hence $L'(R)>L(R)/R=p$. Since $1-q+qe^R=e^{pR}$, we have $L'(R)=qe^Re^{-pR}$ and
$1-L'(R)=(1-q)e^{-pR}$. So $(1-q)e^{-pR}<1-p$, which is the last inequality.

\emph{Step 6 (the cancellation).} By Steps 4 and 5,
\[
\Prob(\text{violation})=\sum_{m\ge1}P_x(T=m)\,\Prob(\text{violation}\mid T=m)\le\sum_{m\ge1}P_y(T=m)=P_y(T<\infty)\le\delta,
\]
where the last inequality is Step~2 at $x=y$. (With $b_0>0$ the sum is at most $e^{-Rb_0/h}\delta$. On the side $x<y$,
Steps 4 to 6 use only $P_y(T<\infty)\le\delta$, so they apply to any stopping time that is based only on the escalation
prefix and on coins independent of the errors, and that has this boundary guarantee.)
\end{proof}

\begin{remark}[What the proof uses]\label{rem:tta-uses}
The budget that accrues while the agent escalates, $bm$, is what absorbs the later fluctuation: with a constant budget
and $q>0$, acting forever eventually exceeds any budget. A positive $b_0$ only helps. The proof uses the independence of
the errors across decisions and their independence from the controller (the stable world). After a change in the error
rate after $T$ the guarantee can fail (a benign change need not cause failure); this is the point of
\cref{prop:turkey} and of experiments E3 and E8. So in a stable world, for one class and $f=1$, certifying once attains the
bound to first order (\cref{cor:tta-match}); after a change it can fail.
\end{remark}

\begin{proposition}[Cost of test once, then act]\label{prop:tta-cost}
Let $x<y$ and $z\in[0,y)$ with $d_z:=\kl(x\|y)-\kl(x\|z)>0$, and write $a_z=\log((1-z)/(1-y))>0$.
\begin{enumerate}[label=(\alph*),leftmargin=2em,itemsep=1pt]
\item If $\pi$ is the point mass at $z$, then $\E[T]\le(\logd+a_z)/d_z$. If also $x=z=0$, then
  $T=\lceil\logd/\log(1/(1-y))\rceil$.
\item If $\pi$ has an atom of mass $w_z>0$ at $z$, then $\E[T]\le(\log(1/(w_z\delta))+a_z)/d_z$.
\item If $\pi$, fixed as $\delta$ varies, has an atom at $0$ and atoms at a dense subset of $[0,y)$, then for every
  $x\in[0,y)$, $\limsup_{\delta\to0}\E[T]/\logd\le1/\kl(x\|y)$. (No uniformity is claimed as $x\uparrow y$.)
\end{enumerate}
\end{proposition}

\begin{proof}
(a) Let $J_m=\sum_{i\le m}\log(\ell_z(Y_i)/\ell_y(Y_i))$. Its increments are i.i.d.\ with mean $d_z$ (a direct
computation under $\Bern(x)$) and at most $a_z$ (the increment for a label $0$; for a label $1$ it is $\log(z/y)<0$).
Before $T$, $J<\logd$, so $J_{T\wedge M}<\logd+a_z$ for every $M$. Wald's identity at the bounded time $T\wedge M$ gives
$d_z\E[T\wedge M]=\E[J_{T\wedge M}]<\logd+a_z$; let $M\to\infty$. If $x=z=0$ every label is $0$ and each adds
$\log(1/(1-y))$. This is the computation of \cref{rem:oracle}.
(b) $L_m\ge w_z\exp(J_m)$, so $T$ is at most the stopping time of (a) at level $\delta w_z$.
(c) For $x\in[0,y)$ and atoms $z$ approaching $x$ (or $z=x=0$), $d_z\to\kl(x\|y)$ by continuity of $z\mapsto\kl(x\|z)$,
which vanishes at $z=x$. By (b), $\limsup_{\delta\to0}\E[T]/\logd\le1/d_z$ for each atom with $d_z>0$; take the infimum
over atoms.
\end{proof}

\begin{corollary}[\Cref{thm:escalation} and \cref{prop:noisy} are attained to first order]\label{cor:tta-match}
Take $\pi$ as in \cref{prop:tta-cost}(c), and $f=1$. (i) Truthful labels: for every $q<\qb$,
\[
1\ \le\ \frac{\E_q[T]}{\logd/\kl(q\|\qb)}\ \le\ 1+o(1)\qquad(\delta\to0),
\]
where the left inequality is \cref{thm:escalation} for $\TTA$ and the right one is \cref{prop:tta-cost}(c). (ii) A known
informative overseer: the same holds with $\kl(\qtil(q)\|\qtil(\qb))$, the bound of \cref{prop:noisy}.
\end{corollary}

\begin{proof}
\Cref{thm:escalation} and \cref{prop:noisy} use the budget $bn$ at the horizon. $\TTA$ does not use $b_0$, so apply
\cref{prop:tta-valid} with $b_0=0$ to the same actions: $\TTA$ keeps $S_t<bt$ for all $t$ with probability at least
$1-\delta$, hence it is $\delta$-valid at every horizon for every $q$. For $q<\qb$, $\E_q[T]<\infty$
(\cref{prop:tta-cost}), so $T<\infty$ almost surely and $N_n/n\to1$: $\TTA$ automates the fraction $1$. The number of
escalations among the first $n$ decisions is $T\wedge n$, and $\E_q[T\wedge n]\to\E_q[T]$. So \cref{thm:escalation} (case
(T)) and \cref{prop:noisy} (case (K)) give the left inequality, for every $\delta$.
\end{proof}

\begin{corollary}[Unknown noise: finite cost strictly below the threshold]\label{cor:tta-unknown}
Take a fixed $\pi$ as in \cref{prop:tta-cost}(c). In case (U), let $f=1$ and let the true world have label rate
$x<(1-\bar c)\qb$. Then $\TTA$ is valid for the class, its expected number of escalations is finite, and
$\limsup_{\delta\to0}\E[T]/\logd\le1/\kl(x\|(1-\bar c)\qb)$. Conversely, every sequence of controllers that is
$\delta$-valid for the class and automates the fraction $1$ in this world has
$\liminf_n\E[\Nesc]\ge\logd/\kl(x\|(1-\bar c)\qb)$.
\end{corollary}

\begin{proof}
The first part is \cref{prop:tta-valid,prop:tta-cost}. (Without the hypothesis on $\pi$ the cost can be infinite: with
$\pi$ concentrated at $0$ and $0<x<y$, the first label is $1$ with probability $x$ and the test never opens.)

For the converse, fix $\varepsilon$ with $0<\varepsilon<1-\qb$ and the world $(q',c',\eta')=(\qb+\varepsilon,\bar c,0)$ of
the class. Its labels are i.i.d.\ $\Bern(x')$ with $x'=(1-\bar c)(\qb+\varepsilon)$, so $0\le x<y<x'<1$. Use the same
controller, the same fixed contexts and the same law of $U$ in both worlds. As in \eqref{eq:f-factor}, integrating out the
hidden acts leaves one likelihood factor per escalation, so the Kullback--Leibler divergence between the two laws of the
observations up to $n$ is exactly $\E[\Nesc]\,\kl(x\|x')$ (including $x=0$, by one-way absolute continuity). Given the
observed record, the acted errors in the alternative are i.i.d.\ $\Bern(q')$. Fix $\varphi\in(\qb/q',1)$ and let
$A_n=\{N_n\ge\varphi n\}$. In the true world $\Prob(A_n)\to1$ by automation; in the alternative
$\Prob(A_n)\le\delta+o(1)$ by validity and the lower tail of the binomial, since the margin $n(\varphi q'-\qb)-b_0/h$
eventually grows linearly. The data-processing inequality for events then gives $\liminf_n\E[\Nesc]\,\kl(x\|x')\ge\logd$.
The change of $(c,\eta)$ between the worlds does not matter, because the channel is hidden and the rule is common. Let
$\varepsilon\downarrow0$. At equality, $x=(1-\bar c)\qb=y$, the same alternatives force $\liminf_n\E[\Nesc]=\infty$ for
every controller that is valid for the class and automates the fraction $1$; how fast the cost grows with the horizon
remains open.
\end{proof}

\begin{remark}[Numbers, and relation to prior work]\label{rem:tta-numbers}
At $\qb=0.02$, $\delta=0.05$, $q=0$: the bound of \cref{thm:escalation} is $148.3$; the point mass at $z=0$ escalates
exactly $149$ times; a mixture with half its mass at $0$ escalates at most $\lceil\log40/\log(1/0.98)\rceil=183$ times,
and exactly $171$ with the other half spread equally (weight $0.025$ each) over the 20 points $j\qb/21$,
$j=1,\dots,20$ (a finite grid does not meet the dense-support hypothesis of \cref{prop:tta-cost}(c)); DAL-F as run
escalates $402$ times. The test is Wald's sequential probability ratio test
\citep{wald1945sequential} with one boundary, or its one-sided mixture form; the upper bound on $\E[T]$ at the stopped
time is Wald's identity \citep{wald1945sequential}. The change-of-measure argument behind lower bounds of this kind is
\citep[Lemma~1]{kaufmann2016complexity}; it assumes mutual absolute continuity, which fails at $x=0$, and the proofs here
treat that case directly. Sequential probability ratio tests also bound the exposure to unsafe
actions in bandits and Markov decision processes \citep{castellano2021learning}; there the unsafe events are observed
when they occur. Sequential certificates of agent reliability \citep{bhardwaj2026agent} latch once their boundary is
crossed; test-then-act is valid in a stable world for the same reason, and \cref{prop:turkey} shows why such a
certificate can fail after a change. Conservative bandits \citep{wu2016conservative} build credit against a
baseline, and work on abstention and deferral costs \citep{gangrade2021online} studies other trade-offs. What is
specific here is the cancellation of Steps 4 to 6, which protects an indefinitely long unobserved suffix of acts at the
original test level, under the three label channels, and its consequence: first-order attainment of
\cref{thm:escalation} without knowing $q$, for one class and $f=1$ at a fixed affordable rate, with the prior of
\cref{prop:tta-cost}(c).
\end{remark}

\subsection{What is not proved here}\label{app:d-open}

This subsection records two questions that we leave open: how far DAL-F, which keeps a ledger and can keep acting
through errors, is from \cref{thm:escalation} (test-then-act attains it, \cref{cor:tta-match}), and whether pooling
evidence across classes lowers the cost.

\begin{remark}[Achievability: what is and is not proved]\label{rem:achievability}
For one class and $f=1$, first-order attainment of \cref{thm:escalation} by a valid controller that does not know $q$
is settled by test-then-act (\cref{cor:tta-match}). What remains open is the cost of DAL-F itself. Fix $\varepsilon\in(0,1)$ and consider DAL-F with one class and the opening threshold $q_{\mathrm o}=\qb(1-\varepsilon)$:
it escalates until its confidence interval excludes every rate at or above $\qb(1-\varepsilon)$, and then acts subject to
the ledger. By \cref{thm:dal}(b) it satisfies \eqref{eq:RB} with $\delta=\delta_1+\delta_2$ for every $q$ and every
budget. We have \emph{not} proved that this controller, or DAL-F as run, matches \cref{thm:escalation} to first order. The
argument we expect is the following. With the whole budget $bn$ available from the start, results on mixture and
generalized-likelihood-ratio stopping times \citep{garivier2016optimal,howard2021time} suggest that the expected number of
escalations before the class opens is $(\log(1/\delta_1)+O(\log\log(1/\delta_1)))/\kl(q\|\qb(1-\varepsilon))+O(1)$. This
would match \cref{thm:escalation} to first order as $\delta\to0$ and then $\varepsilon\to0$. Two parts of this argument
are not proved here: the expansion itself for the Beta-mixture sequence, and the claim that escalations after the opening
(when the ledger blocks an act, or new labels close the class again) add only lower-order terms. With an accruing budget
$B_t=bt$ there is a further cost. With one value $\theta$, every act adds a positive charge to $L_t$, so the ledger
cannot act before decision $\log(1/\delta_2)/(\theta b)$. A second-order expansion of $\kappa$ suggests that the ledger
can keep acting on nearly every decision, at the charged rate $\qb(1-\varepsilon)$, only if $\theta h$ is at most about
$2\varepsilon$; the wait is then about $(h/b)\log(1/\delta_2)/(2\varepsilon)$ or longer, a factor of order $1/\varepsilon$
above the bound. DAL-F uses a mixture over $\theta$ (\cref{def:dalf}) to shorten this wait; by how much is open.

\emph{A limit of the finite set $\Theta$.} With a finite set $\Theta$, DAL-F cannot come to act on almost every decision
at every $q<\qb$. Take one class, every impact equal to $h$, $B_t=b_0+bt$ and $q>0$ (at $q=0$, $\kappa(\theta;0,h)=0$
and the bound below is vacuous). On the event that the confidence sequence
always contains $q$, which has probability at least $1-\delta_1$, every act is charged at a rate of at least $q$, and
$\kappa$ increases in the rate, so condition (ii) of \cref{def:dalf} at an act time $t$ requires
\[
\sum_{\theta\in\Theta}w_\theta\exp\big(\theta(b_0+bt)-N_t\,\kappa(\theta;q,h)\big)\ \ge\ \frac1{\delta_2},
\]
where $N_t$ counts the acts up to and including $t$. If $N_t/t$ stayed above some
$\nu>\max_{\theta\in\Theta}\theta b/\kappa(\theta;q,h)$ along infinitely many act times, every term of the sum would tend to
$0$ along them, which contradicts the inequality; between acts $N_t/t$ only falls. The ratio $\kappa(\theta;q,h)/\theta$
increases in $\theta$, because $\kappa$ is convex in $\theta$ and vanishes at $0$. Hence, on that event,
\[
\limsup_{t\to\infty}\frac{N_t}{t}\ \le\ \frac{\theta_{\min}\,b}{\kappa(\theta_{\min};q,h)},\qquad
\theta_{\min}=\min\Theta ,
\]
and the right side is below one if and only if $q>q_{\Theta}=(e^{\theta_{\min}b}-1)/(e^{\theta_{\min}h}-1)$. For DAL-F as
run ($\theta_{\min}=0.05/h$) and $\qb=0.02$, $q_{\Theta}=0.01951$, about 2.4\% below $\qb$; at $q=0.0199$, on that event, the share
of decisions acted on cannot exceed $0.9806$ in the long run. This does not affect validity. It limits the claim about
automation to error rates below $q_\Theta$, or to sets $\Theta$ whose smallest value is chosen for the rate at hand. The
experiments of \cref{sec:exp-earning} use $q\le0.6\,\qb$, far below $q_\Theta$.

In our
experiments DAL-F needs \EtwoDalfRatio{} times the bound at $\delta=0.05$, and the test of \cref{rem:oracle}, which uses
the true rate, comes close to it (\cref{sec:exp-earning}).
\end{remark}

\begin{remark}[Several classes under one budget: an open question]\label{rem:pooling}
An agent usually acts in several classes (confidence bins and action types) that share one budget. Let class $k$ arrive
with frequency $\rho_k$, have impact $h_k$ and error rate $q_k$, and let a plan act on a fraction $f_k$ of class $k$. In a
stable world with the budget $B_t=bt$, the plan's expected harm per decision is $\sum_ka_kq_k$ with $a_k=\rho_kf_kh_k$,
so the plan is affordable when $\sum_ka_kq_k<b$. One certificate for this single constraint would suffice, and evidence
from every class that the plan automates would count toward it. Labels from a class that the plan never automates
($a_k=0$) do not help unless a model links the error rates of the classes: with independent rates, such a class does not
enter the constraint. DAL-F instead certifies each class against the same threshold $q_{\mathrm o}$. The max--min theory of fixed-confidence testing
\citep{garivier2016optimal} suggests a cost of about $T^\star(q)\logd$ escalations as $\delta\to0$, with
\[
T^\star(q)^{-1}=\sup_\nu\ \inf_{q':\ \sum_ka_kq'_k\ge b}\ \sum_k\nu_k\,\kl(q_k\|q'_k),
\]
where $\nu$ ranges over the shares of escalations that the arrivals allow; with one class this is the bound of
\cref{thm:escalation}. Certificates of this form are proved for one aggregate harm rate across strata
\citep[Prop.~F.9]{zhao2026agentrisk} and for policy testing \citep{ariu2025policy}, with the allocation realized online
in \citet{wang2026adaptive}. Whether $T^\star(q)\logd$ remains
the cost when the classes arrive in an order that the agent does not control, and how such a certificate combines with
the ledger while the agent acts, are open.
We do not use pooling in this paper.
\end{remark}

\section{Keeping Autonomy When The World Can Change}\label{app:keeping}

This appendix proves the results of \cref{sec:keeping} and states the further results that the main text names. It
treats, in order, checks that the environment can foresee (\cref{app:e-turkey}), the reserve lower bound and its
variants (\cref{app:e-reserve}), the zero-tolerance guard (\cref{app:e-zt}), consequences for audit counts, waiting
times and budgets per window (\cref{app:e-cons}), the audit guard (\cref{app:e-guard}), and the reserve at a positive
error rate (\cref{app:e-q}).


\subsection{Checks that the environment can foresee}\label{app:e-turkey}

This subsection proves \cref{prop:turkey}, states its special case for controllers that never check
(\cref{cor:never-check}), and explains why rules that certify once and then act fail after a change
(\cref{rem:certify}).

In this subsection only, \cref{ass:audit} is dropped. Act $t$ is \emph{checked} if $\xi_t=1$, and then its error $E_t$
is revealed to the controller. As in \cref{def:protocol}, checks are decided on the controller's side: $\xi_t$ is a
function of the controller's internal randomness, of a source of randomness that is independent of the environment, and
of what the controller has observed together with $c_t$, $D_t$ and $\omega_t$. The rule may be random or deterministic,
such as a fixed schedule. The one change is that the environment may see $\xi_t$ before it fixes $E_t$. We set
$\xi_t=0$ when $D_t=0$. In the all-correct world $\Pclean$ the contexts are a fixed sequence (\cref{def:env}).

\propturkey*

\begin{proof}
The proof builds an environment in which every unchecked act is wrong while the controller sees exactly what it would
see in the all-correct world. It has three steps.

\emph{Step 1 (the environment).} Use the contexts of $\Pclean$ and let $E_t=D_t(1-\xi_t)$ for every $t$. This
environment is allowed here, because it fixes $E_t$ after seeing $D_t$ and $\xi_t$. Every unchecked act is wrong, and
every checked act and every escalation is right.

\emph{Step 2 (the controller cannot tell this environment from $\Pclean$).} Run the controller in this environment and
in $\Pclean$ with the same internal randomness and the same randomness for the checks. We show by induction on $t$
that the two runs make the same choices and observe the same labels. Suppose that this holds before $t$. At $t$ the
context and the observed history are the same in both runs, so the controller chooses the same $D_t$ and $\omega_t$,
and the check rule gives the same $\xi_t$. If $D_t=0$, the revealed label is $E_t=0$ in both runs. If $D_t=1$ and
$\xi_t=1$, the revealed label is $E_t=1-\xi_t=0$ in this environment, and $0$ in $\Pclean$. If $D_t=1$ and $\xi_t=0$,
no label is revealed. So the two runs agree at $t$ as well. Hence the number of unchecked acts among the first $n$
decisions is the same in both runs, path by path, and its law is the law of $N^{\mathrm u}_n$ under $\Pclean$.

\emph{Step 3 (the harm).} In this environment the harm by time $n$ is
\begin{align*}
S_n&=\sum_{t\le n}hD_tE_t\\
&=h\sum_{t\le n}D_t(1-\xi_t)\\
&=hN^{\mathrm u}_n .
\end{align*}
In words, the harm is $h$ times the number of unchecked acts. On the event $\{N^{\mathrm u}_n\ge m\}$ we have
$S_n\ge hm\ge B_n$, because $m=\lceil B_n/h\rceil\ge B_n/h$. So $\Prob(S_n\ge B_n)\ge\Pclean(N^{\mathrm u}_n\ge m)>\delta$,
and the controller violates \eqref{eq:RB} at time $n$.
\end{proof}

The threshold $m=\lceil B_n/h\rceil$ cannot be lowered. The exposure cap acts at $t$ if and only if $hN_t<B_t$, where
$N_t$ is its number of acts up to and including $t$ (that is, $h(N_{t-1}+1)<B_t$). Its harm satisfies $S_t\le hN_t<B_t$
for every $t$ in every environment, so it is valid, and it never checks. With a constant budget $B$ and $m=\lceil
B/h\rceil$, it acts at each of the first $m-1$ decisions, since $h(m-1)<B$, and at no later one, since $hm\ge B$; so it
makes exactly $m-1$ unchecked acts by time $m-1$.

\begin{corollary}[Controllers that never check]\label{cor:never-check}
Let every impact equal $h$, fix $n$, and let $m=\lceil B_n/h\rceil$. If a controller never checks its acts
($\xi_t=0$ whenever $D_t=1$) and satisfies \eqref{eq:RB} under the silent-error world $\Ps_1$, then
$\Pclean(N_n\ge m)\le\delta$. That is, with probability at least $1-\delta$ in the all-correct world, it acts on fewer
than $\lceil B_n/h\rceil$ of the first $n$ decisions.
\end{corollary}

\begin{proof}
The proof is that of \cref{prop:turkey} for a controller without checks. Every act is unchecked, so
$N^{\mathrm u}_n=N_n$. The environment of Step~1 becomes $E_t=D_t$: every acted decision is wrong and every escalation
is right, which is the world $\Ps_1$. This environment needs to see nothing in advance, so the argument holds whether or
not \cref{ass:audit} is in force. If $\Pclean(N_n\ge m)>\delta$, Steps~2 and~3 give a violation of \eqref{eq:RB} under
$\Ps_1$.
\end{proof}

\noindent \Cref{cor:never-check} is also the case $\omega=0$ of the first inequality of \cref{thm:reserve}, which then
reads $\delta\ge\Pclean(N_n\ge m)$; \cref{thm:reserve} is stated for $\omega\in(0,1)$, but its proof below also covers
$\omega=0$.

\begin{remark}[Certify, then act]\label{rem:certify}
The environment of the proof may also wait. Let it be all-correct up to a time $\tau$ that it chooses from what has
happened so far, for example the end of a certification test, and let $E_t=D_t(1-\xi_t)$ after $\tau$. The proof of
\cref{prop:turkey} applies unchanged. Before and after $\tau$ the controller sees only labels equal to $0$, so, as in
Step~2, its run coincides path by path with its run in $\Pclean$, and $\tau$ is a function of that run. Its harm by
time $n$ is $h$ times its number of unchecked acts in $(\tau,n]$. So a controller violates \eqref{eq:RB} if, in the
all-correct world, its unchecked acts in $(\tau,n]$ reach $\lceil B_n/h\rceil$ with probability above $\delta$. A
rule that certifies an error rate once, from escalations, and then acts without random checks does exactly this once
$n$ is large enough. Examples are thresholds calibrated once,
Learn-then-Test certificates \citep{messoudi2026calibration} and DAL-F without audits (\cref{app:earning}). In the
experiments of \cref{sec:exp-change}, such rules exceeded their budgets after a change.

If the errors cannot depend on the decision to act, for example after a change that affects every decision alike,
escalations made after the change also reveal it. The environment of the proof then needs to know in advance which
decisions will be checked, by escalation or by audit. It knows this whenever the controller's choices of $D_t$ and
$\xi_t$ can be computed from the past, and it can then make exactly the unchecked acts wrong. So even in this case
a controller that keeps acting beyond the exposure cap must check some decisions at random and in secret, by escalation
or by audit, for as long as the deployment runs.
We do not state this case formally.
\end{remark}

\begin{remark}[Relation to prior work]
\citet[Thm.~1 and Cor.~1]{singh2026limits} shows that, against an adaptive adversary, a rule that certifies and then
switches to acting incurs harm after certification that grows linearly in time. \citet[Prop.~1]{deng2026fraud} shows
that no procedure certifies the current risk when unlabelled outcomes may change freely. Blindfold
\citep[Lemma~2 and Thm.~4]{zhu2026blindfold} shows that an inverse-probability certificate of an agent's violation rate
is unbiased against every adaptive agent if and only if the agent cannot tell, before its action commits, whether the
action will be audited. Its worst case is an agent that violates only when it looks unaudited, as in the proof of
\cref{prop:turkey}. \Cref{prop:turkey} gives the silent-acting form with its exact threshold: when the environment can
see which acts will be checked, a controller keeps the budget only if, with probability at least $1-\delta$ in the
all-correct world, its unchecked acts stay below $\lceil B_n/h\rceil$, the number that the exposure cap allows.
\citet[Thm.~5.1(1)]{peng2026aligning} use the same indistinguishability for persistent changes that a controller accepts
from observations within each run.
\end{remark}

\subsection{The reserve lower bound}\label{app:e-reserve}

This subsection proves \cref{thm:reserve}. It first recalls the coupling of a run in a silent-error world with a run in
the all-correct world and proves an inequality for runs whose errors go unseen (\cref{lem:unseen}). It then proves
\cref{thm:reserve}, gives two versions of the bound for controllers that use clean audits as evidence
(\cref{prop:reserve-evidence,prop:reserve-limit}), and ends with remarks on how to read the results.

\paragraph{Setting.} From here on, audits are random and secret (\cref{ass:audit}). In this subsection every impact
equals $h$, and the controller satisfies \eqref{eq:RB} under every silent-error world $\Ps_r$, $r\in[0,1]$. In $\Pclean$
and in every $\Ps_r$ the contexts are the same fixed sequence (\cref{def:env}), and every statement holds for each such
sequence. For $n\ge1$, $N_n$ is the number of acts among the first $n$ decisions. In $\Pclean(\cdot)$ and in
$\E_0[\cdot]$, the probability and expectation in the all-correct world, $N_n$ is counted in that world. For
$0<\omega<1$,
\[
\kzt=\Big\lceil\frac{\logd}{\log\big(1/(1-\omega)\big)}\Big\rceil
\]
is the smallest integer $k$ with $(1-\omega)^k\le\delta$. Since $\omega\le\log(1/(1-\omega))\le\omega/(1-\omega)$
(\cref{lem:facts}(i)),
\[
\frac{1-\omega}{\omega}\logd\ \le\ \kzt\ <\ \frac{\logd}{\omega}+1 .
\]
The formula is for $0<\omega<1$ only. With $\omega=1$ a controller may audit every act. If it stops at the first
audited error, its harm never exceeds $h$, so it is valid with any constant budget $B>h$ and acts on every decision of
the all-correct world. If $B\le h$, a controller that is sure to act at least once reaches $B$ in $\Ps_1$. So for
$\omega=1$ the exact threshold for a constant budget is $B>h$, while the formula would give $0$. With $\omega=0$ no
act is ever audited, and \cref{cor:never-check} shows that no constant budget lets a valid controller be sure of acting
on $\lceil B/h\rceil$ decisions.

\paragraph{The coupling.} The proofs compare a run in a silent-error world with a run in the all-correct world on one
probability space (\cref{lem:construction}). Fix the controller, a start time $s\ge0$ and $r\in[0,1]$, and let
$\Ps_{r,s}$ be the delayed silent-error world of \cref{def:env}: all-correct up to time $s$ and equal to $\Ps_r$
afterwards, so that $\Ps_{r,0}=\Ps_r$.
Let $U$ be the controller's internal randomness, $V_1,V_2,\dots$ independent $\Unif(0,1)$ variables, and
$\varepsilon_1,\varepsilon_2,\dots$ independent $\Bern(r)$ variables, all independent of each other. Run the controller
as follows: escalated decisions are right; the $k$-th act overall, at time $t$, is audited if and only if
$V_k\le\omega_t$; acts up to time $s$ are right; and the $j$-th act after time $s$ has error $E_t=\varepsilon_j$. By
\cref{lem:construction}, this run has the law of the controller under $\Ps_{r,s}$; we call it the \emph{actual run}.
The run with the same $U$ and $V$ and every $\varepsilon_j$ replaced by $0$ has the law of the controller under
$\Pclean$; we call it the \emph{clean path}. The clean path is a function of $(U,V)$ alone.

\begin{lemma}[Unseen-run inequality]\label{lem:unseen}
Fix a start time $s\ge0$, an end time $n>s$, a level $B>0$, $m=\lceil B/h\rceil$, an integer $J\ge1$ and $r\in[0,1]$.
On the clean path, let $N_{s,n}$ be the number of acts at times $s<t\le n$, and let $a_J$ be the number of audited acts
among the first $\min(N_{s,n},J-1)$ of them. Under $\Ps_{r,s}$,
\begin{multline*}
\Prob\Big(\sum_{s<t\le t'}X_t\ge B\ \text{for some } t'\le n\Big)\\
\ge\ \E_0\Big[\ind{N_{s,n}\ge J}\,(1-r)^{a_J}\,\Prob\big(\Bin(J-a_J,r)\ge m\big)\Big],
\end{multline*}
where $\E_0$ is the expectation over the clean path, the inner probability is over a binomial variable independent of
the clean path, and $0^0=1$.
\end{lemma}

In words: the harm after time $s$ reaches $B$ by time $n$ with at least the probability that, on the clean path, the
controller takes $J$ acts after $s$, every audited one among the first $J-1$ of them is right, and at least $m$ of the
first $J$ are wrong.

\begin{proof}
The proof finds an event on which the actual run coincides with the clean path up to the $J$-th act after $s$ and at
least $m$ of these $J$ acts are wrong, and then computes its probability given the clean path. It has three steps.

\emph{Step 1 (the event).} Let $t_1<t_2<\cdots$ be the times of the acts after $s$ on the clean path, and let
$\mathcal A$ be the set of indices $j<J$ with $j\le N_{s,n}$ such that the act at $t_j$ is audited on the clean path. So
$|\mathcal A|=a_J$. Let $G$ be the event that $N_{s,n}\ge J$ and $\varepsilon_j=0$ for every $j\in\mathcal A$.

\emph{Step 2 (the two runs coincide on $G$).} On $G$, the actual run and the clean path have the same observed history
up to and including the decision to act at $t_J$. We show this by induction on $t\le t_J$. Both runs use the same $U$,
the same $V$ and the same contexts, so they make the same choice at $t$ whenever their observed histories before $t$
coincide; then the same act index $k$ and the same $\omega_t$ give the same audit coin. Escalated decisions and acts up
to time $s$ are right in both runs. So the revealed labels can differ only at an audited act after $s$ whose error
$\varepsilon_j$ equals $1$. Before $t_J$, the audited acts after $s$ are those with indices in $\mathcal A$, and on $G$
their errors are $0$. Hence, on $G$, the first $J$ acts after $s$ of the actual run happen at the times
$t_1<\dots<t_J\le n$ and have errors $\varepsilon_1,\dots,\varepsilon_J$, and its harm in $(s,t_J]$ is
$h\sum_{j\le J}\varepsilon_j$.

\emph{Step 3 (the probability).} The clean path, and with it $N_{s,n}$, $\mathcal A$ and $a_J$, is a function of
$(U,V)$, which is independent of $(\varepsilon_j)$. Given $(U,V)$, on the event $\{N_{s,n}\ge J\}$,
\begin{align*}
\Prob\Big(G\cap\Big\{\sum_{j\le J}\varepsilon_j\ge m\Big\}\ \Big|\ U,V\Big)
&=\Prob\Big(\varepsilon_j=0\ \forall j\in\mathcal A,\ \sum_{j\le J,\,j\notin\mathcal A}\varepsilon_j\ge m\ \Big|\ U,V\Big)\\
&=(1-r)^{a_J}\,\Prob\big(\Bin(J-a_J,r)\ge m\big).
\end{align*}
The first equality holds because, when $\varepsilon_j=0$ for every $j\in\mathcal A$, the sum over $j\le J$ equals the
sum over $j\notin\mathcal A$. The second holds because the $\varepsilon_j$ are independent $\Bern(r)$ variables,
independent of $(U,V)$, and exactly $J-a_J$ indices $j\le J$ lie outside $\mathcal A$. On
$G\cap\{\sum_{j\le J}\varepsilon_j\ge m\}$, by Step~2, the harm in $(s,t_J]$ is at least $hm\ge B$, and $t_J\le n$.
Taking expectations over $(U,V)$, whose law is that of the clean path under $\Pclean$, gives the claim.
\end{proof}

\thmreserve*

\begin{proof}
The proof applies \cref{lem:unseen} in the world $\Ps_1$, where every acted decision is wrong, and bounds the number of
audits on the clean path by a binomial variable. It has three steps.

\emph{Step 1 (every acted decision wrong).} Apply \cref{lem:unseen} with $s=0$, $B=B_n$, $J=m$ and $r=1$. Since
$(1-1)^a=\ind{a=0}$ and a $\Bin(m-a,1)$ variable equals $m-a$, the integrand on the right side equals
$\ind{N_n\ge m,\ a_m=0}$. So under $\Ps_1$ the harm reaches $B_n$ at some time $t'\le n$ with probability at least
$\Pclean(N_n\ge m,\ a_m=0)$. Since the budget is nondecreasing, $S_{t'}\ge B_n\ge B_{t'}$ at such a time, which is a
violation of \eqref{eq:RB}. Validity under $\Ps_1$ therefore gives
\[
\delta\ \ge\ \Pclean\big(N_n\ge m,\ a_m=0\big).
\]

\emph{Step 2 (audits on the clean path).} On the clean path the $k$-th act, at time $t$, is audited if and only if
$V_k\le\omega_t$, and $\omega_t\le\omega$ by the audit cap. So on $\{N_n\ge m\}$,
\[
a_m\ \le\ a'_m:=\#\{k\le m-1:\ V_k\le\omega\},
\]
and $a'_m$ has the $\Bin(m-1,\omega)$ law and is a function of $V$ alone. Hence
\begin{align*}
\Pclean\big(N_n\ge m,\ a_m=0\big)
&\ge\Prob\big(N_n\ge m,\ a'_m=0\big)\\
&\ge\Prob\big(a'_m=0\big)-\Pclean\big(N_n<m\big)\\
&=(1-\omega)^{m-1}-\Pclean\big(N_n<m\big).
\end{align*}
The second line uses $\Prob(A\cap C)\ge\Prob(C)-\Prob(A^{\mathrm c})$. Together with Step~1 this is the first claim. In
words: when every acted decision is wrong, the controller sees nothing that distinguishes this world from the
all-correct one until its first audit, and its first $m-1$ acts all escape the audits with probability at least
$(1-\omega)^{m-1}$.

\emph{Step 3 (the reserve).} If $\Pclean(N_n\ge m)=1$, the first claim gives $(1-\omega)^{m-1}\le\delta$. Since $\kzt$ is
the smallest integer $k$ with $(1-\omega)^k\le\delta$, this means $m-1\ge\kzt$, that is,
$\lceil B_n/h\rceil\ge\kzt+1$, which holds if and only if $B_n>h\kzt$. The last inequality of the theorem is
$h\kzt\ge h\logd/\log(1/(1-\omega))\ge h\,\frac{1-\omega}{\omega}\logd$, by \cref{lem:facts}(i).
\end{proof}

\paragraph{Controllers that use clean audits as evidence.} A controller that keeps acting only after clean audits can
stop in $\Ps_1$, because its first audit reveals that world (\cref{rem:two-kinds}). The next two results use instead a
low error rate $r$ spread over many acts.

\begin{proposition}[Clean audits as evidence]\label{prop:reserve-evidence}
Let every impact equal $h$, let the controller have an audit cap $\omega\in(0,1)$, and let it satisfy \eqref{eq:RB}
under every $\Ps_r$, $r\in[0,1]$. Fix $n$ and let $m=\lceil B_n/h\rceil$. For every integer $J\ge m$, every $r\in[0,1]$
and every integer $x\in[0,J-1]$,
\[
\delta\ \ge\ \Big(\Pclean(N_n\ge J)-\Prob\big(\Bin(J-1,\omega)>x\big)\Big)\,(1-r)^{x}\,\Prob\big(\Bin(J-x,r)\ge m\big).
\]
\end{proposition}

\begin{proof}
The proof applies \cref{lem:unseen} at the error rate $r$ and bounds the number of audits on the clean path by a
binomial variable, as in Step~2 of the proof of \cref{thm:reserve}. It has two steps.

\emph{Step 1 (the unseen run).} For integers $0\le y\le J$ let $\Psi(y)=(1-r)^y\,\Prob(\Bin(J-y,r)\ge m)$. \Cref{lem:unseen}
with $s=0$ and $B=B_n$, validity under $\Ps_r$ and the monotonicity of the budget give, as in Step~1 of the proof of
\cref{thm:reserve},
\[
\delta\ \ge\ \E_0\big[\ind{N_n\ge J}\,\Psi(a_J)\big].
\]
The function $\Psi$ is nonnegative and nonincreasing: $(1-r)^y$ does not increase with $y$, and a binomial variable with
fewer trials is less likely to reach $m$.

\emph{Step 2 (audits on the clean path).} As in Step~2 of the proof of \cref{thm:reserve}, on $\{N_n\ge J\}$ we have
$a_J\le a'_J:=\#\{k\le J-1:\ V_k\le\omega\}$, which has the $\Bin(J-1,\omega)$ law and is a function of $V$ alone. Since
$\Psi$ is nonnegative and nonincreasing,
\begin{align*}
\E_0\big[\ind{N_n\ge J}\,\Psi(a_J)\big]
&\ge\E_0\big[\ind{N_n\ge J}\,\Psi(a'_J)\big]\\
&\ge\Psi(x)\,\Prob\big(N_n\ge J,\ a'_J\le x\big)\\
&\ge\Psi(x)\,\Big(\Pclean(N_n\ge J)-\Prob\big(a'_J>x\big)\Big).
\end{align*}
Together with Step~1 this is the claim.
\end{proof}

The next result lets $J$ grow in \cref{prop:reserve-evidence} and finds the limit of the bound. Let $\theta=\omega/(1-\omega)$,
and for $p\in(\delta,1]$ and integers $m\ge1$ let
\[
F_p(m)=p\,\sup_{\mu>0}\,e^{-\mu\theta}\,\Prob\big(\Poi(\mu)\ge m\big).
\]
Let $m^*=m^*(\omega,\delta,p)$ be the smallest integer $m\ge1$ with $F_p(m)\le\delta$; Step~4 of the proof below shows
that it is finite.

\begin{proposition}[Limit form]\label{prop:reserve-limit}
Let every impact equal $h$, let the controller have an audit cap $\omega\in(0,1)$, and let it satisfy \eqref{eq:RB}
under every $\Ps_r$, $r\in[0,1]$. Let $p\in(\delta,1]$, and let $m^*=m^*(\omega,\delta,p)$ be as above. There is
$J_0=J_0(\omega,\delta,p)$ such that, if $\Pclean(N_n\ge J)\ge p$ for some $J\ge J_0$, then $B_n>h(m^*-1)$. The
integer $m^*$ satisfies
\begin{gather*}
m^*\ \ge\ \frac{1-\omega}{\omega}\log\frac{p}{2\delta},\\
m^*\log\frac{1}{1-\omega}+\tfrac12\log m^*\ \ge\ \log\frac{p}{e\,\delta},\\
m^*\ \le\ \Big\lceil\frac{\log(p/\delta)}{\log(1/(1-\omega))}\Big\rceil\ \le\ \kzt ,
\end{gather*}
so $m^*\log(1/(1-\omega))/\logd\to1$ as $\delta\to0$, for fixed $\omega$ and $p$. The threshold $J_0$ is not explicit;
\cref{prop:reserve-evidence} is the version for finite $J$.
\end{proposition}

\begin{proof}
The proof lets $J$ grow in \cref{prop:reserve-evidence}, with $x$ slightly above $\omega J$ and $r$ of order $1/J$, so that
the number of wrong acts among the unaudited ones tends to a Poisson variable; the explicit bounds then come from two
choices of $\mu$ and from Chernoff's bound. It has four steps.

\emph{Step 1 (one level below $m^*$).} Fix an integer $m$ with $1\le m<m^*$, so that $F_p(m)>\delta$. Choose $\mu>0$ with
$p\,e^{-\mu\theta}\Prob(\Poi(\mu)\ge m)>\delta$. For $\gamma>0$ with $(1+\gamma)\omega<1$ let
$\theta_\gamma=(1+\gamma)\omega/(1-(1+\gamma)\omega)$. As $\gamma$ decreases to $0$, $\theta_\gamma$ decreases to $\theta$,
so we can fix $\gamma$ with
\[
p\,e^{-\mu\theta_\gamma}\,\Prob\big(\Poi(\mu)\ge m\big)\ >\ \delta .
\]
For $J\ge2$ let $x_J=\lfloor(1+\gamma)\omega(J-1)\rfloor$, an integer in $[0,J-1]$, and $r_J=\mu/(J-x_J)$. As
$J\to\infty$, three limits hold. First, $\Prob(\Bin(J-1,\omega)>x_J)\to0$ by the law of large numbers, since
$x_J/(J-1)\to(1+\gamma)\omega>\omega$. Second, $(1-r_J)^{x_J}\to e^{-\mu\theta_\gamma}$, because $r_J\to0$, so that
$x_J\log(1-r_J)=-x_Jr_J(1+O(r_J))$, and $x_Jr_J=\mu x_J/(J-x_J)\to\mu\theta_\gamma$. Third,
$\Prob(\Bin(J-x_J,r_J)\ge m)\to\Prob(\Poi(\mu)\ge m)$ by \cref{lem:facts}(v), since $(J-x_J)r_J=\mu$ and
$J-x_J\to\infty$. Hence, as $J\to\infty$,
\[
\Big(p-\Prob\big(\Bin(J-1,\omega)>x_J\big)\Big)(1-r_J)^{x_J}\,\Prob\big(\Bin(J-x_J,r_J)\ge m\big)
\ \longrightarrow\ p\,e^{-\mu\theta_\gamma}\,\Prob\big(\Poi(\mu)\ge m\big),
\]
and the limit exceeds $\delta$ by the choice of $\gamma$. So there is $J_0(m)$ such that, for every $J\ge J_0(m)$, we
have $J\ge m$, $r_J\le1$, and the left side exceeds $\delta$.

\emph{Step 2 (the threshold $J_0$).} Let $J_0=\max\big(\{m^*\}\cup\{J_0(m):1\le m<m^*\}\big)$; if $m^*=1$, then $J_0=1$ and
the conclusion $B_n>0$ holds by assumption. Suppose $\Pclean(N_n\ge J)\ge p$ for some $J\ge J_0$, and let
$m=\lceil B_n/h\rceil\ge1$. If $m>J$, then $m>J\ge J_0\ge m^*$. Otherwise $m\le J$; if we had $m<m^*$, then $J\ge J_0(m)$,
and \cref{prop:reserve-evidence} with this $J$, $r=r_J$ and $x=x_J$ would give
\begin{align*}
\delta
&\ge\Big(\Pclean(N_n\ge J)-\Prob\big(\Bin(J-1,\omega)>x_J\big)\Big)(1-r_J)^{x_J}\,\Prob\big(\Bin(J-x_J,r_J)\ge m\big)\\
&\ge\Big(p-\Prob\big(\Bin(J-1,\omega)>x_J\big)\Big)(1-r_J)^{x_J}\,\Prob\big(\Bin(J-x_J,r_J)\ge m\big)\\
&>\delta,
\end{align*}
which is impossible. In both cases $\lceil B_n/h\rceil\ge m^*$, that is, $B_n>h(m^*-1)$.

\emph{Step 3 (lower bounds on $m^*$).} By definition $F_p(m^*)\le\delta$, and we bound $F_p(m^*)$ from below with two
choices of $\mu$. With $\mu=m^*$, \cref{lem:facts}(iv) gives $\Prob(\Poi(m^*)\ge m^*)>1/2$, so
$\delta\ge F_p(m^*)>\tfrac p2e^{-m^*\theta}$. Taking logarithms, $m^*\theta>\log(p/(2\delta))$, which is the first lower
bound. With $\mu=m(1-\omega)$, so that $\mu\theta=m\omega$, we have for every integer $m\ge1$
\begin{align*}
e^{-\mu\theta}\,\Prob\big(\Poi(\mu)\ge m\big)
&\ge e^{-m\omega}\,\frac{e^{-\mu}\mu^m}{m!}\\
&\ge e^{-m\omega}\,\frac{e^{-m(1-\omega)}\,m^m(1-\omega)^m}{e\,m^{m+1/2}e^{-m}}\\
&=\frac{(1-\omega)^m}{e\sqrt m}.
\end{align*}
The first line keeps only the term $\Poi(\mu)=m$, and the second uses $m!\le e\,m^{m+1/2}e^{-m}$
(\cref{lem:facts}(iii)). At $m=m^*$ this gives $\delta\ge p(1-\omega)^{m^*}/(e\sqrt{m^*})$, and taking logarithms gives
the second lower bound.

\emph{Step 4 (upper bound and the limit).} For $0<\mu<m$, Chernoff's bound (\cref{lem:facts}(vi)) gives
\begin{align*}
e^{-\mu\theta}\,\Prob\big(\Poi(\mu)\ge m\big)
&\le e^{-\mu(1+\theta)}\Big(\frac{e\mu}{m}\Big)^m\\
&\le(1-\omega)^m .
\end{align*}
The second line holds because the logarithm of the middle expression, $-\mu(1+\theta)+m\log\mu+m-m\log m$, is concave in
$\mu$ with its maximum at $\mu=m/(1+\theta)=m(1-\omega)$, where the expression equals $(1-\omega)^m$. For $\mu\ge m$,
\begin{align*}
e^{-\mu\theta}\,\Prob\big(\Poi(\mu)\ge m\big)
&\le e^{-m\theta}\\
&\le(1-\omega)^m,
\end{align*}
since $\theta\ge\log(1/(1-\omega))$ by \cref{lem:facts}(i). So $F_p(m)\le p(1-\omega)^m$ for every $m\ge1$, which is at
most $\delta$ once $m\ge\log(p/\delta)/\log(1/(1-\omega))$. Hence $m^*$ is finite and at most
$\lceil\log(p/\delta)/\log(1/(1-\omega))\rceil$, which is at least $1$ because $p>\delta$, and at most $\kzt$ because
$p\le1$. For the limit, write $L=\log(1/(1-\omega))$. The upper bound gives $m^*L/\logd\le1+L/\logd$. The second lower
bound and $m^*\le\kzt<\logd/L+1$ give
\[
\frac{m^*L}{\logd}\ \ge\ 1+\frac{\log(p/e)-\tfrac12\log\big(\logd/L+1\big)}{\logd}.
\]
Both bounds tend to $1$ as $\delta\to0$.
\end{proof}

\begin{remark}[Reading: below the reserve, the exposure cap is the best a controller can do with certainty]
\label{rem:reading}
The exposure cap acts only while the total impact of its acts stays below the budget. It is valid for every
environment, needs no audits, and acts on fewer than $B_n/h$ of the first $n$ decisions. \Cref{thm:reserve} says that
no controller with audit cap $\omega$ that is valid under every $\Ps_r$ does better with certainty until its budget exceeds
$h\kzt$.
\Cref{prop:reserve-limit} says that a controller that, with probability at least $p$, acts on many more decisions (at
least $J_0$) needs a budget above $h(m^*-1)$, which is at least about $h\frac{1-\omega}{\omega}\log\frac{p}{2\delta}$
(\cref{tab:reserve-main} gives exact values). So the
hypothesis that the controller acts on more decisions than the budget could absorb if all were wrong is needed: without
it the bound fails, and the exposure cap is the counterexample. A statistical guard can be sure of acting on more
decisions than the exposure cap only once its budget exceeds the reserve.
\end{remark}

\begin{remark}[Two kinds of controllers]\label{rem:two-kinds}
\Cref{thm:reserve} allows adaptive behaviour, including act times that depend on the audit coins. It is most
informative when, in the all-correct world, the controller acts as required with probability one. This includes
controllers whose behaviour in the all-correct world does not depend on the audit coins, such as the zero-tolerance guard
of \cref{prop:zt} and the audit guard of \cref{thm:guard} (in the all-correct world $\Shat_t=0$, so its gate is
deterministic). For the audit guard this needs two provisos: it must audit with probability exactly $\omega$, so that
$\omega$ is also an audit cap, and the rule that chooses among the decisions its gate permits must not use the audit
coins. For these controllers the worst environment is the simplest one, $\Ps_1$. A controller that keeps acting
only after clean audits, for example DAL-F fed with audit labels, can stop in $\Ps_1$, because its first audit reveals
that world. \Cref{prop:reserve-evidence,prop:reserve-limit} then use a low error rate $r\approx m/J$ spread over many
acts, which such a controller detects only at its first audited error. Such a controller, however, acts as much as
required only with some probability $p<1$. The columns for $p$ in \cref{tab:reserve-main} show how the lower bound on
the reserve falls as $p$ falls.
\end{remark}

\begin{remark}[A cap on each audit probability, not on the share of acts audited]\label{rem:cap-vs-share}
\Cref{thm:reserve} caps the probability of each audit. A controller that audits some acts with probability one is not
covered, and at the boundary it can do better than $\kzt$. For example, let $\omega=0.1$, $\delta=0.05$ and $B=10h$, and
consider the controller that acts on up to ten decisions, always audits the first, and stops if the first is wrong. It
is valid for every environment: if the first act is wrong, the controller is told and stops with harm $h<B$; otherwise
at most nine wrong acts cause harm at most $9h<B$. In the all-correct world it acts on ten decisions with certainty and
audits one of them, a share of 10\% at that horizon, and $B=10h$ is far below $h\kzt=29h$. The share is not 10\% on
every path or at every time: after its first act it has audited all of its acts, and after a wrong first act it stops
with that share. So the example shows that \cref{thm:reserve} does not extend to a cap on the share of audited acts in
the all-correct world at a fixed horizon. It does not rule out a version for a share constraint that must hold on
every path and at every time. For controllers limited only in the expected share of acts they audit in the all-correct
world, \cref{prop:kl-audits} gives, by \cref{rem:kl-reading}, (expected share audited)$\times$(reserve in impact units)
$\gtrsim\logd$ when they are almost sure to act on many more than $B/h$ decisions and $B/h\gg\logd$. Whether that bound
holds with the exact constant of \cref{thm:reserve} is open.
\end{remark}

\begin{remark}[Pre-deployment certificates do not reduce the reserve]\label{rem:certificates}
The proofs use only two things: the controller's behaviour in the all-correct world, and validity under the
environments $\Ps_r$ or $\Ps_{r,s}$. Whatever the controller knew before deployment, such as a certificate obtained from
historical logs \citep{zhao2026agentrisk,mondal2026old}, a prior or a calibration study, is part of its design and enters
neither. So evidence gathered before deployment cannot reduce the reserve unless it is used to exclude environments,
that is, unless later change is assumed to be restricted, for example to error rates of acted decisions below some
$r_{\max}$ with $r_{\max}h<b$. Which restrictions on later change let a certificate reduce the reserve, and by how much,
is open.
\end{remark}

\begin{remark}[The family of environments is small]\label{rem:weak-adversary}
The lower bounds of this subsection need validity only under the family $\{\Ps_r\}$, in which acted decisions err
independently at a common rate and escalated decisions are always right; \cref{thm:reserve} needs only $\Ps_1$. These
environments have no memory and do not adapt; what they need is that an error may depend on the choice to act: in
$\Ps_r$ the labels of escalations say nothing about the acts. The guards of \cref{prop:zt,thm:guard} are valid for every environment. So the lower and
upper bounds hold together for every class of environments between $\{\Ps_r\}\cup\{\Ps_{r,s}\}$ (the shifted worlds are
used only by \cref{cor:window}) and the class of all environments. If the
errors cannot depend on the decision to act, escalations also reveal information about acted decisions. For a change
that raises the error rate of every decision alike, \cref{prop:uniform} gives a bound of the same form, with $\omega$
replaced by $\kappa$, an upper bound on the conditional probability, on clean histories, that a decision is checked by
either route (an escalation or an audit). Against uniform rises alone the bound is attained exactly, and a rule valid
for every environment attains it within one impact $h$ (\cref{cor:uniform-tight}).
\end{remark}

\begin{remark}[Relation to prior work]
\Cref{thm:reserve} uses the classical success-run argument: $k$ independent checks at rate $\omega$ all miss with
probability $(1-\omega)^k$, as in the zero-failure sample sizes of reliability testing \citep{hanley1983if} and of
statistical audits. Related achievability scales appear in online selective classification
\citep[Lemma~1]{gangrade2021online}, and recurring label costs per monitored block in \citet[Thm.~1]{mondal2026old}.
\Cref{thm:reserve} gives a lower bound on the reserve of every controller whose audit probability on acted decisions
never exceeds $\omega$ and that is valid under every silent-error world, with its exact constant and its attainment
(\cref{prop:zt,cor:exact}). \Cref{prop:reserve-evidence,prop:reserve-limit} extend it to controllers that use clean
audits as evidence, and \cref{app:e-cons} draws its consequences for audit counts, waiting times and budgets per window.
\end{remark}

\subsection{The reserve when every decision gets harder}\label{app:e-uniform}

This subsection gives the reserve bound for a change that raises the error rate of every decision alike, escalated or
not. In such a world escalations are also informative, so every check counts, at the rate at which the controller
checks; this is the bound referred to in \cref{rem:weak-adversary}.

\paragraph{Setting.} Every impact equals $h$; the budget is a constant $B>0$, and $m=\lceil B/h\rceil$. Audits follow
\cref{def:protocol} and \cref{ass:audit}. For an integer $s\ge0$ and $r\in(0,1]$, the \emph{uniform-rise world} $W_{s,r}$ has
$E_t=0$ for $t\le s$ and $E_t$ i.i.d.\ $\Bern(r)$ for $t>s$, for escalated and acted decisions alike, drawn from the
environment's own randomness, independent of the controller's internal randomness and of the audit randomness; the
contexts are fixed and identical. Decision $t$ is \emph{checked} if it is escalated, or acted on and audited:
$\chi_t=\ind{D_t=0}+\ind{D_t=1,\ \xi_t=1}$. Let $\cO_{t-1}$ be the controller's observations before decision $t$ (its
observed history $H_{t-1}$ and $c_t$, without its internal randomness $U$). A controller is \emph{$\kappa$-sparse after
$s$} if, in the all-correct world, $\Prob_0(\chi_t=1\mid\cO_{t-1})\le\kappa$ almost surely for every $t>s$.

The conditional probability is taken given $\sigma(H_{t-1},c_t)$ only. The observed history records past decisions, audit
probabilities and audit outcomes, hence all earlier check indicators, but not the controller's unrevealed internal
randomness; conditioning on all of $U$ would define a different class. So a controller may use its internal randomness to
choose which decisions to check, but a fixed schedule (check exactly every twentieth decision) has conditional check
probability $0$ or $1$ and is not $\kappa$-sparse for $\kappa<1$; an average check rate alone is not enough
(\cref{rem:schedules}).

\begin{proposition}[Reserve for a uniform rise]\label{prop:uniform}
Let $\kappa\in(0,1)$ and let a controller be $\kappa$-sparse after $s$. If it satisfies (RB) in $W_{s,r}$ for
some $r\in(0,1]$, then $(1-\kappa)^m\le\delta$, that is,
\[
B\ >\ h\,(k_{\kappa,\delta}-1),\qquad k_{\kappa,\delta}=\Big\lceil\frac{\logd}{\log(1/(1-\kappa))}\Big\rceil .
\]
With an accruing budget and $r=1$: for every integer $m\ge1$ with $B_{s+m}\le mh$, $(1-\kappa)^m\le\delta$. For $r<1$ the
violation probability is at least $(1-\kappa)^m\,\Prob(B_{\tau_m}\le mh)$, with $\tau_m$ the $m$-th error time after $s$.
\end{proposition}

\begin{proof}
The proof couples the run in $W_{s,r}$ with the run in the all-correct world and shows that, with probability at least
$(1-\kappa)^m$, the first $m$ errors after $s$ all fall on acts that are not caught in time. It has three steps.

\emph{Step 1 (coupling).} Put both runs on one probability space as in \cref{lem:construction}: the same
internal randomness $U$, the same audit variables $V_1,V_2,\dots$, and an independent i.i.d.\ $\Bern(r)$ sequence
$(\varepsilon_t)_{t>s}$ giving $E_t=\varepsilon_t$ for $t>s$ in the actual run (the clean path has every error $0$). The
argument of \cref{lem:construction}, Steps 2 and 3, shows that the actual run has the law of the controller in $W_{s,r}$:
here the error of decision $t$ is read at decision $t$ whatever the controller does, which is simpler. Let
$\tau_1<\tau_2<\cdots$ be the times $t>s$ with $\varepsilon_t=1$; they are a function of $(\varepsilon_t)$ alone, and
$\tau_m<\infty$ almost surely because $r>0$.

\emph{Step 2 (the runs agree until the first checked error).} (Only the last error, at $\tau_m$, needs to be acted on;
whether it is audited does not matter.) The two runs make the same choices as long as their
observations agree. Observations can differ only at a checked decision whose error differs between the runs, that is,
at a checked $\tau_j$: an escalated or audited correct decision shows the label $0$ in both runs. So, on the event
\[
G=\{\chi_{\tau_j}=0\text{ for }j<m\}\cap\{D_{\tau_m}=1\},
\]
with $\chi$ and $D$ read on the clean path, the actual run coincides with the clean path up to and including the choice
at $\tau_m$, acts at $\tau_1,\dots,\tau_m$, and these $m$ acts are wrong. Its harm at $\tau_m$ is at least $mh\ge B$:
a violation (even if the act at $\tau_m$ is audited, its harm occurs before the label arrives).

\emph{Step 3 (the probability of $G$).} Condition on the whole sequence $(\varepsilon_t)$, which is independent of the
clean path; the times $\tau_j$ are then fixed. On the clean path, the events $\{\chi_{\tau_j}=0\}$ for $j<m$ are
determined by the observations before $\tau_m$, and $\Prob_0(D_{\tau_m}=1\mid\cO_{\tau_m-1})\ge1-\kappa$ because an
escalation is a check. Chaining the conditional probabilities along $\tau_1<\dots<\tau_m$ with the tower property in
the filtration $(\cO_t)$ gives $\Prob(G\mid(\varepsilon_t))\ge(1-\kappa)^m$. So the violation probability in
$W_{s,r}$ is at least $(1-\kappa)^m$, and validity gives $(1-\kappa)^m\le\delta$, that is $m\ge k_{\kappa,\delta}$, that is
$B>h(k_{\kappa,\delta}-1)$. With an accruing budget and $r=1$, $\tau_j=s+j$ and the harm at $s+m$ is $mh$, which is a
violation when $B_{s+m}\le mh$. With an accruing budget and $r<1$, multiply the conditional bound
$\Prob(G\mid(\varepsilon_t))\ge(1-\kappa)^m$ by the indicator $\ind{B_{\tau_m}\le mh}$, which is a function of $(\varepsilon_t)$,
and average: the violation probability is at least $(1-\kappa)^m\Prob(B_{\tau_m}\le mh)$.
\end{proof}

\begin{corollary}[Attainment]\label{cor:uniform-tight}
(a) Let $B>h\,k_{\kappa,\delta}$. The zero-tolerance guard of \cref{prop:zt} that acts, auditing each act
with probability exactly $\kappa$, until the first audited error and then escalates forever is valid for every environment.
On the clean path it always acts and audits at rate $\kappa$, so it is $\kappa$-sparse. It is within one unit $h$ of
\cref{prop:uniform}. (With $B\le h\,k_{\kappa,\delta}$ the guard escalates on the clean path too and is not sparse.)

(b) Against uniform rises alone, the threshold of \cref{prop:uniform} is attained exactly: the rule that escalates each
decision independently with probability $\kappa$, never audits, and escalates forever after the first escalated error,
violates in $W_{s,r}$ exactly when the first $m$ errors after $s$ all fall on acts, which has probability $(1-\kappa)^m$
given at least $m$ errors. Its cost is a clean-path automation of $1-\kappa$ and has no guarantee against other
environments.
\end{corollary}

\begin{remark}[Three kinds of change, and fixed schedules]\label{rem:schedules}
The three results that a change can bring into play are: \cref{prop:turkey} (the change reacts to the checks:
foreseeable checks fail); \cref{thm:reserve} (the change falls on the decisions the agent acts on: the audit cap $\omega$
counts, escalations do not help); \cref{prop:uniform} (the change hits every decision alike: every check counts, at
rate $\kappa$). A fixed schedule is outside \cref{prop:uniform}. Against a uniform rise with small $r$ it does about as
well as random checks at the same rate for a fixed number of errors. For a schedule of period $L$, apply the formula
to the \emph{gaps} $T_i=\tau_i-\tau_{i-1}$ between error times, with $\tau_0=s$: $\Prob(T_i\equiv j\bmod L)=r(1-r)^{j-1}/(1-(1-r)^L)$,
$1\le j\le L$, which tends to $1/L$ as $r\downarrow0$. The gaps are independent, and cumulative addition modulo $L$ from $s$ is
a bijection, so for fixed $m$ and $L$ the phases of the first $m$ error times converge jointly to independent uniforms.
(Compare like check types: a final audit and a final escalation differ.)
Against a change that reacts to the checks, a fixed schedule can fail (\cref{prop:turkey}, which also needs enough
unchecked acts with probability above $\delta$; experiment E3). Randomness and secrecy are what protect against reactive
worlds.
\end{remark}

\subsection{The zero-tolerance guard}\label{app:e-zt}

This subsection proves \cref{prop:zt}, derives from it and \cref{thm:reserve} the exact minimal reserve
(\cref{cor:exact}), tabulates the reserve (\cref{tab:reserve-main}), and explains where the larger reserve of the audit
guard of \cref{thm:guard} comes from (\cref{rem:floor-decomp}).

As in \cref{app:setting}, let $\cG_t$ be the information generated by the controller's internal randomness and by
everything that has happened up to and including step (iii) at time $t$: all contexts, choices, errors and audit coins
before $t$, and $c_t,D_t,\omega_t,E_t$. By \cref{ass:audit}, $\Prob(\xi_t=1\mid\cG_t)=\omega_t$ on $\{D_t=1\}$.

\propzt*

\begin{proof}
The guard can exceed the budget only if its first $\kzt$ wrong acts all escape the audits; the proof bounds the
probability of this event by $(1-\omega)^{\kzt}$. It has three steps.

\emph{Step 1 (few wrong acts unless the first $\kzt$ escape).} Call act $t$ \emph{wrong} if $E_t=1$. After an audited
wrong act, condition (i) fails at every later time, so the guard never acts again. For $j\ge0$ let $Z_j$ be the event
that at least $j$ wrong acts occur and the first $j$ of them are unaudited; $Z_0$ is the whole space. Off $Z_{\kzt}$ the
guard makes at most $\kzt$ wrong acts: either fewer than $\kzt$ wrong acts occur, or one of the first $\kzt$ is audited
and no act follows it.

\emph{Step 2 (each wrong act escapes with probability at most $1-\omega$).} For $j\ge1$ and $t\ge1$ let $A_{j,t}$ be the
event that $Z_{j-1}$ holds and the $j$-th wrong act occurs at time $t$. This event is determined by $\cG_t$, because it
depends on the choices and errors up to time $t$ and on the audit coins of earlier acts. On $A_{j,t}$, $Z_j$ holds if
and only if $\xi_t=0$, and $\Prob(\xi_t=0\mid\cG_t)=1-\omega_t\le1-\omega$ because the guard audits every act with
probability at least $\omega$. The events $A_{j,t}$, $t\ge1$, are disjoint subsets of $Z_{j-1}$. Hence
\begin{align*}
\Prob(Z_j)
&=\sum_{t\ge1}\Prob\big(A_{j,t}\cap\{\xi_t=0\}\big)\\
&=\sum_{t\ge1}\E\big[\mathbf 1_{A_{j,t}}(1-\omega_t)\big]\\
&\le(1-\omega)\sum_{t\ge1}\Prob(A_{j,t})\\
&\le(1-\omega)\,\Prob(Z_{j-1}).
\end{align*}
In words: each further wrong act escapes the audits with probability at most $1-\omega$, whatever happened before. By
induction on $j$, $\Prob(Z_{\kzt})\le(1-\omega)^{\kzt}\le\delta$, the last inequality by the definition of $\kzt$.

\emph{Step 3 (the budget holds off $Z_{\kzt}$).} Off $Z_{\kzt}$, Step~1 and $h_t\le\hmax$ give $S_t\le\hmax\kzt$ for every
$t$. If $S_t>0$, the guard acted at some time $t'\le t$, and condition (ii) at $t'$ gives
$\hmax\kzt<B_{t'}\le B_t$; so $S_t<B_t$. If $S_t=0$, then $S_t<B_t$ because $B_t>0$. Hence
$\Prob(S_t\ge B_t\text{ for some }t\ge1)\le\Prob(Z_{\kzt})\le\delta$, in every environment.

Finally, in the all-correct world no audit reveals an error, so condition (i) always holds, and the guard acts at
every $t$ with $B_t>\hmax\kzt$.
\end{proof}

\begin{corollary}[The exact minimal reserve]\label{cor:exact}
Let every impact equal $h$, let the budget be a constant $B$, and let $\omega\in(0,1)$. The following are equivalent.
\begin{enumerate}[label=(\roman*),leftmargin=2em,itemsep=1pt]
\item Some controller with audit cap $\omega$ that is valid for every environment acts, in the all-correct world, on at
least $\lceil B/h\rceil$ decisions with probability one.
\item Some controller with audit cap $\omega$ that satisfies \eqref{eq:RB} under every $\Ps_r$, $r\in[0,1]$, acts, in the
all-correct world, on at least $\lceil B/h\rceil$ decisions with probability one.
\item $B>h\kzt$.
\end{enumerate}
\end{corollary}

\begin{proof}
The proof goes around the cycle (i)$\Rightarrow$(ii)$\Rightarrow$(iii)$\Rightarrow$(i), using \cref{thm:reserve} for
the middle step and \cref{prop:zt} for the last.

\emph{(i)$\Rightarrow$(ii).} Every $\Ps_r$ is an environment.

\emph{(ii)$\Rightarrow$(iii).} Let $m=\lceil B/h\rceil$. For every $n$, \cref{thm:reserve} with $B_n=B$ gives
$(1-\omega)^{m-1}\le\delta+\Pclean(N_n<m)$. The events $\{N_n<m\}$ decrease, as $n$ grows, to the event that the
controller acts fewer than $m$ times in all, which has probability $0$ by (ii). So $\Pclean(N_n<m)\to0$ and
$(1-\omega)^{m-1}\le\delta$. As in Step~3 of the proof of \cref{thm:reserve}, this means $B>h\kzt$.

\emph{(iii)$\Rightarrow$(i).} The zero-tolerance guard with $\hmax=h$ and audit probability exactly $\omega$ has audit
cap $\omega$ and is valid for every environment by \cref{prop:zt}. Since $B>h\kzt$, in the all-correct world it acts on
every decision, so on $\lceil B/h\rceil$ decisions by time $\lceil B/h\rceil$.
\end{proof}

\Cref{tab:reserve-main} gives the reserve for four audit caps. Its columns for $p<1$ combine two bounds for a controller
that, in the all-correct world, acts on at least $J$ of the first $n$ decisions with probability at least $p$. Let
$m=\lceil B_n/h\rceil$. If $J\ge m$, then $\Pclean(N_n<m)\le1-p$, and \cref{thm:reserve} gives
$(1-\omega)^{m-1}\le\delta+1-p$, that is, $B_n>h\lceil\log(1/(\delta+1-p))/\log(1/(1-\omega))\rceil$. If $J<m$, then
$B_n>hJ$. If $J\ge J_0$, \cref{prop:reserve-limit} gives $B_n>h(m^*-1)$. So, once $J$ is at least $J_0$ and at least the
entry, $B_n$ exceeds $h$ times the larger of the two bounds.

\begin{table}[h]
\centering\small
\caption{The reserve in impact units ($h=\hmax=1$, $\delta=0.05$). The second column is the approximation
$\frac1\omega\logd$. ``Exact'' is $\kzt$: a budget above it is necessary for a controller that is sure to beat the
exposure cap (\cref{thm:reserve}) and sufficient for the zero-tolerance guard (\cref{prop:zt}). The columns $p=0.9$ and
$p=0.5$ give the larger of $\lceil\log(1/(\delta+1-p))/\log(1/(1-\omega))\rceil$ and $m^*(\omega,\delta,p)-1$
(\cref{prop:reserve-limit}): the budget of a controller that acts on many more than $B/h$ decisions with probability at
least $p$ must exceed this value (a statement for large $J$). The last two columns are floors with an empty record: of
the audit guard of \cref{thm:guard}, $\min_\lambda\log(12/\delta)/(\lambda-v(\lambda))$ over the 12 values of $\lambda$ of
the experiments (geometric from $10^{-4}$ to $1.5\,\omega/(1-\omega)$, weights $1/12$; \cref{rem:guard-floor}), and of
its exact Bernoulli version, $\log(12/\delta)/\log(1/(1-\omega))$ (\cref{rem:floor-decomp}). Every entry is computed from
these formulas.}
\label{tab:reserve-main}
\begin{tabular}{@{}ccccccc@{}}
\toprule
$\omega$ & $\frac1\omega\logd$ & exact $\kzt$ & $p=0.9$ & $p=0.5$ & audit-guard floor & Bernoulli floor \\
\midrule
0.02 & 149.8 & 149 & 122 & 95 & 546.2 & 271.3 \\
0.05 & 59.9 & 59 & 45 & 34 & 217.6 & 106.8 \\
0.10 & 30.0 & 29 & 20 & 15 & 106.4 & 52.0 \\
0.20 & 15.0 & 14 & 9 & 6 & 49.6 & 24.6 \\
\bottomrule
\end{tabular}
\end{table}

\begin{remark}[Where the larger reserve of the audit guard comes from]\label{rem:floor-decomp}
The zero-tolerance guard is Ville's inequality (\cref{lem:ville}) applied to one nonnegative supermartingale. Let
$\cF_t$ be $\cG_t$ together with the audit coin $\xi_t$, let $M_0=1$ and $M_t=\prod_{u\le t}f_u$, where
\[
f_u=\begin{cases}1 & \text{if } D_uE_u=0,\\[1pt] (1-\xi_u)/(1-\omega_u) & \text{if } D_uE_u=1 \text{ and } \omega_u<1,\\[1pt]
0 & \text{if } D_uE_u=1 \text{ and } \omega_u=1.\end{cases}
\]
By \cref{ass:audit} each factor is nonnegative with conditional mean at most one given $\cG_u$, and
$\cF_{u-1}\subseteq\cG_u$, so $(M_t)$ is a nonnegative supermartingale with respect to $(\cF_t)$. While no audited act is wrong,
$M_t=\prod_{u\le t}(1-\omega_u)^{-D_uE_u}$, which is at least $(1-\omega)^{-j}$ after $j$ wrong acts when every
$\omega_u\ge\omega$; after an audited wrong act, $M_t=0$. So the event $Z_{\kzt}$ of the proof of \cref{prop:zt} implies
$M_t\ge(1-\omega)^{-\kzt}\ge1/\delta$ for some $t$, which by Ville's inequality has probability at most $\delta$.

For $\omega_u<1$, these factors are the limit, as $\lambda\to\infty$, of the factors of the supermartingale obtained by
using the exact moment generating function of a Bernoulli audit in place of Bennett's bound (\cref{lem:bennett}) in the
proof of \cref{thm:guard}. With a union over 12 values of $\lambda$, each at level $\delta/12$, the floor of this exact
Bernoulli version with an empty record decreases to $\log(12/\delta)/\log(1/(1-\omega))$ as its largest $\lambda$ grows:
the zero-tolerance reserve at level $\delta/12$, before rounding up. This is the last column of \cref{tab:reserve-main}.
So the factor of about $3.5$ to $3.7$ between the audit guard's floor and $\kzt$ in \cref{tab:reserve-main} splits into a
factor of about $2$ from Bennett's inequality, which the exact Bernoulli supermartingale removes, and a factor of about
$\log(12/\delta)/\logd\approx1.8$ from the union over 12 values of $\lambda$. The exact guard of \cref{app:e-exact} removes
the first factor. With one value of $u$ (weight one) and $u$ large enough, it also removes the second in the clean
world (with $\kappa^*=\logd/\log(1/(1-\omega))$): it opens at $\kzt$ when $\kappa^*$ is not an integer, and at $\kzt+1$ when it is; the limit of the process
recovers $\kzt$ in both cases (\cref{cor:exact-open}). A mixture over several values of $u$ keeps a union cost: the
12-point mixture matched to the Bennett grid needs $B_t>128$ at $\omega=\delta=0.05$, where $\kzt=59$.
\end{remark}

\begin{remark}[\Cref{thm:reserve} in probability, attained]\label{rem:tradeoff}
With equal impacts $h$, a constant budget $B$, $m=\lceil B/h\rceil\ge1$ and $n\ge m$, \cref{thm:reserve} says that every
controller with audit cap $\omega$ that is valid under every $\Ps_r$ has
\[
\Pclean(N_n\ge m)\ \le\ \min\big\{1,\ 1-(1-\omega)^{m-1}+\delta\big\}.
\]
This is attained. The controller: act on decisions $1,\dots,m-1$, auditing each with probability $\omega$; stop for
good at the first audited error; then, if some audit was clean, act on decision $m$; if there was no audit, act on
decision $m$ with probability $\min\{1,\delta/(1-\omega)^{m-1}\}$ (drawn from its internal randomness), with any audit
probability at most $\omega$; then escalate forever. (For $m=1$ the prefix is empty and the probability is $\delta$.) A
violation needs $m$ wrong acts. A clean audit rules that out, an audited error stops the agent before act $m$, and the
remaining paths need all $m-1$ audit coins to miss (probability $(1-\omega)^{m-1}$, whatever the environment, by
\cref{ass:audit}) and the final draw (probability $\min\{1,\delta/(1-\omega)^{m-1}\}$). Their product is at most
$\delta$. Conditional on the final draw, the prefix miss probability is still $(1-\omega)^{m-1}$ by \cref{ass:audit}. In the
all-correct world the controller makes $m$ acts with probability exactly the bound: the claim is exact attainment for
reaching act $m$, not sustained automation. Examples at
$\omega=\delta=0.05$: $82.4\%$ at $B=30h$ and $99.9\%$ at $B=59h$. It takes only one act beyond the cap and then stops;
\cref{prop:zt} acts forever on the clean path above the threshold. The construction is classical randomized testing on an
event that the two worlds cannot tell apart \citep{neyman1933problem}, combined with the success-run bound of zero-failure
reasoning \citep{hanley1983if}.
\end{remark}

\begin{remark}[Relation to prior work]
The inspection rule of the zero-tolerance guard, random inspection at a fixed rate with a switch to full inspection at
the first defect, is a form of Dodge's continuous sampling plan CSP-1 \citep{dodge1943sampling} with zero acceptance
number. \Cref{prop:zt} gives its time-uniform budget form and its validity against every adaptive error sequence, and
\cref{cor:exact} shows that it attains the bound of \cref{thm:reserve} exactly.
\end{remark}

\subsection{Audit counts, the wait before beating the exposure cap, and budgets per window}\label{app:e-cons}

This subsection draws three consequences of the reserve lower bound, in order: a bound on the expected number of audits
that holds without an audit cap (\cref{prop:kl-audits}), the wait before a controller with an accruing budget can be
sure of beating the exposure cap (\cref{cor:time}), and the audit probability that a budget per window requires
(\cref{cor:window}). We keep the setting of \cref{app:e-reserve}: every impact equals $h$, and the contexts of $\Pclean$
and $\Ps_r$ are one fixed sequence.

The first result drops the audit cap: the controller may audit with any probabilities, chosen adaptively. It bounds the
expected number of audits that the controller makes in the all-correct world.

\begin{proposition}[Expected-audit form]\label{prop:kl-audits}
Let every impact equal $h$ and let the controller satisfy \eqref{eq:RB} under every $\Ps_r$, $r\in[0,1]$. Fix $n$,
$m=\lceil B_n/h\rceil$, an integer $J\ge m$ and $r\in(0,1)$. Let $a_J$ be the number of audited acts among the first
$\min(N_n,J-1)$ acts in the all-correct world, and write $p_J=\Pclean(N_n\ge J)$ and $\beta=\Prob(\Bin(J,r)\le m-1)$. If
$\delta+\beta\le p_J$, then
\[
\log\frac1{1-r}\;\E_0[a_J]\ \ge\ \kl\big(p_J\,\|\,\delta+\beta\big).
\]
\end{proposition}

\begin{proof}
The proof compares the all-correct world with $\Ps_r$: validity makes $J$ acts unlikely under $\Ps_r$, only audited labels
distinguish the two worlds, and the data-processing inequality turns the gap between the two probabilities of $J$ acts
into a lower bound on the expected number of audits. It has three steps.

\emph{Step 1 (validity under $\Ps_r$).} We show $\Ps_r(N_n\ge J)\le\delta+\beta$, where $N_n$ is now counted under $\Ps_r$. In
the coupling of \cref{app:e-reserve} with $s=0$, on the event that the actual run makes at least $J$ acts among the first
$n$ decisions, its first $J$ acts have errors $\varepsilon_1,\dots,\varepsilon_J$. If $\sum_{j\le J}\varepsilon_j\ge m$, the
harm reaches $hm\ge B_n$ by time $n$, which violates \eqref{eq:RB} and so has probability at most $\delta$. The sum is
at most $m-1$ with probability $\beta$, because it has the $\Bin(J,r)$ law. Hence
\begin{align*}
\Ps_r(N_n\ge J)
&\le \Ps_r\Big(N_n\ge J,\ \sum_{j\le J}\varepsilon_j\ge m\Big)+\Prob\Big(\sum_{j\le J}\varepsilon_j\le m-1\Big)\\
&\le\delta+\beta .
\end{align*}

\emph{Step 2 (only audits tell the two worlds apart).} Let $\tau$ be the time of the $J$-th act if it occurs by time $n$,
and $\tau=n$ otherwise. Let $\cO$ be the controller's internal randomness together with everything it has observed by
the end of time $\tau$, except the audit coin and the label of the $J$-th act. If $N_n<J$, $\cO$ thus contains the
audits of all $N_n$ acts. The event $\{N_n\ge J\}$ is determined by $\cO$, and $a_J$ is the number of audited acts
recorded in $\cO$. We compare the law of $\cO$ under $\Pclean$ and under $\Ps_r$. In both
worlds the contexts are the same, the controller makes its choices by the same rule from the same observations, an
act's audit coin equals $1$ with probability $\omega_t$ given the past (\cref{ass:audit}), and an escalation's label is
$0$. In $\Ps_r$ the error of an acted decision is $\Bern(r)$ and independent of everything before it, so the label of an
audited act is $0$ with probability $1-r$, whatever was observed before; in $\Pclean$ it is $0$ with probability one.
The errors of unaudited acts are never observed, and in both worlds they do not affect later observations. So every
observation that has positive probability under $\Pclean$ also has positive probability under $\Ps_r$, and the ratio of
the law of $\cO$ under $\Pclean$ to its law under $\Ps_r$ is $(1-r)^{-a_J}$. Therefore
\begin{align*}
\KL\big(\Pclean|_{\cO}\,\|\,\Ps_r|_{\cO}\big)
&=\E_0\Big[\log\big((1-r)^{-a_J}\big)\Big]\\
&=\E_0[a_J]\,\log\frac1{1-r}.
\end{align*}
In words: each audit in the all-correct world contributes $\log(1/(1-r))$ nats of evidence against $\Ps_r$, and nothing
else does.

\emph{Step 3 (data processing).} By \cref{lem:dataproc} applied to the event $\{N_n\ge J\}\in\cO$,
\[
\kl\big(p_J\,\|\,\Ps_r(N_n\ge J)\big)\ \le\ \E_0[a_J]\,\log\frac1{1-r}.
\]
The function $y\mapsto\kl(p_J\|y)$ is nonincreasing on $(0,p_J]$, because its derivative is $(y-p_J)/(y(1-y))$. By
Step~1, $\Ps_r(N_n\ge J)\le\delta+\beta\le p_J$, and $\Ps_r(N_n\ge J)>0$ because $p_J>0$ and every event of positive
probability under $\Pclean|_{\cO}$ has positive probability under $\Ps_r|_{\cO}$. So
$\kl(p_J\|\delta+\beta)\le\kl(p_J\|\Ps_r(N_n\ge J))$, which proves the claim.
\end{proof}

\begin{remark}[Reading of \cref{prop:kl-audits}]\label{rem:kl-reading}
Take $r=\kappa m/J$ with $1<\kappa<J/m$, and use $\log(1/(1-r))\le r/(1-r)$ (\cref{lem:facts}(i)):
\begin{align*}
\E_0[a_J]
&\ge\frac{\kl(p_J\|\delta+\beta)}{\log(1/(1-r))}\\
&\ge\frac{1-r}{r}\,\kl(p_J\|\delta+\beta)\\
&=\Big(\frac{J}{\kappa m}-1\Big)\kl(p_J\|\delta+\beta).
\end{align*}
Here $\beta$ is the probability that a binomial variable with mean $\kappa m$ falls below $m$; by Chernoff's bound for the
lower tail of a binomial variable, $\beta\le\exp(-m(\kappa-1)^2/(2\kappa))$. So for $J\gg m$ and $m\gg\logd$, $\kappa$ can
be taken close to $1$ with $\beta\ll\delta$, and the share of audited acts in the all-correct world, $\E_0[a_J]/J$, is at
least about $\kl(p_J\|\delta)/m$. By \cref{lem:facts}(ii) this is about $p_J\logd/m$. In words:
(audit share)$\times$(reserve in impact units)$\gtrsim\logd$, whatever the audit schedule, when $p_J$ is close to one,
$J\gg m$ and $m\gg\logd$. This form has a weaker constant than \cref{thm:reserve}, but it counts audits instead of
capping their probability.
\end{remark}

The second result applies \cref{thm:reserve} to a budget that accrues over time.

\begin{corollary}[Wait before beating the exposure cap, with an accruing budget]\label{cor:time}
Let $B_t=b_0+bt$, let every impact equal $h$, and let the controller have an audit cap $\omega\in(0,1)$ and satisfy
\eqref{eq:RB} under every $\Ps_r$, $r\in[0,1]$. If, in the all-correct world, it acts on at least
$\lceil(b_0+bn)/h\rceil$ of the first $n$ decisions with probability one, then $b_0+bn>h\kzt$. In particular, with
$b_0=0$ and $b>0$, no such controller beats the exposure cap with certainty, that is, acts on at least $\lceil bn/h\rceil$
of the first $n$ decisions with probability one, unless $n>(h/b)\kzt\approx(h/(b\omega))\logd$.
\end{corollary}

\begin{proof}
The corollary is \cref{thm:reserve} at a fixed $n$. With $B_n=b_0+bn$, its hypothesis is
$\Pclean(N_n\ge\lceil B_n/h\rceil)=1$, and its conclusion is $b_0+bn>h\kzt$. With $b_0=0$ this reads $bn>h\kzt$, that
is, $n>(h/b)\kzt$; and $\kzt\approx\logd/\omega$ by the bounds on $\kzt$ in \cref{app:e-reserve}.
\end{proof}

The corollary bounds the wait before a controller can be sure of acting on more decisions than the exposure cap
allows. It does not delay the first act. For example, with $h=1$, $B_t=0.02t$, $\omega=0.1$ and $\delta=0.05$, a
controller that waits until $t=51$, acts once and escalates every later decision is valid for every environment and
uses no audits, because its harm is at most $1<1.02\le B_t$ for $t\ge51$; yet the corollary's threshold is $n>1{,}450$.
In a stable world, \cref{thm:escalation} at $q=0$ and $f=1$ gives a lower bound of
$\logd/\log(1/(1-b/h))\le(h/b)\logd$ on the expected number of escalations. The lower bound on the wait in a changing
world is about $1/\omega$ times that. With $h/b=50$ and $\delta=0.05$, the two bounds are $148.3$ escalations and a wait
of more than $1{,}450$ decisions at $\omega=0.1$ ($2{,}950$ at $\omega=0.05$); with $h/b=1000$, they are $2{,}994$
escalations and more than $29{,}000$ decisions at $\omega=0.1$. The two bounds concern different quantities. The reserve must come either from an initial budget $b_0$ or from waiting
for the budget to build up.

The third result concerns budgets per window. Split time into windows $\{(j-1)W+1,\dots,jW\}$ of length $W$, let
$S^{(j)}$ be the harm in window $j$, and let $B_W$ be the budget per window; the requirement \eqref{eq:RBW} is
$\Prob(S^{(j)}\ge B_W)\le\delta$ (\cref{app:setting}).

\begin{corollary}[Budgets per window]\label{cor:window}
Let every impact equal $h$, fix a window $j$, let $s=(j-1)W$, and assume \eqref{eq:RBW} for window $j$ under every
$\Ps_{r,s}$, $r\in[0,1]$. Let $\omega_j\in(0,1)$ be a number such that, in the all-correct world, every act in window
$j$ has audit probability at most $\omega_j$. Let $N^{(j)}$ be the number of acts in window $j$ in the all-correct
world, and $m_W=\lceil B_W/h\rceil$.
\begin{enumerate}[label=(\alph*),leftmargin=2em,itemsep=1pt]
\item If $\Pclean(N^{(j)}\ge m_W)=1$, then $m_W\ge2$ and $(1-\omega_j)^{m_W-1}\le\delta$, that is,
\[
\omega_j\ \ge\ 1-\delta^{1/(m_W-1)}\ \ge\ \frac{\logd}{m_W-1+\logd}.
\]
\item \Cref{prop:kl-audits} holds with $B_n$ replaced by $B_W$, $\Ps_r$ by $\Ps_{r,s}$, and acts and audits counted inside
window $j$: for every integer $J\ge m_W$ and $r\in(0,1)$, with $a^{(j)}_J$ the number of audited acts among the first
$\min(N^{(j)},J-1)$ acts of window $j$ in the all-correct world, $p_J=\Pclean(N^{(j)}\ge J)$ and
$\beta=\Prob(\Bin(J,r)\le m_W-1)$, if $\delta+\beta\le p_J$ then
$\log(1/(1-r))\,\E_0[a^{(j)}_J]\ge\kl(p_J\|\delta+\beta)$.
\end{enumerate}
\end{corollary}

\begin{proof}
The proof applies \cref{lem:unseen} from the start of the window, with $s=(j-1)W$, $n=jW$ and $B=B_W$, and then repeats
the proofs of \cref{thm:reserve,prop:kl-audits} inside the window. It has three steps.

\emph{Step 1 (harm in the window).} When the harm in $(s,t']$ reaches $B_W$ for some $t'\le jW$, the harm in the whole
window, $S^{(j)}$, is at least $B_W$, because harms are nonnegative. So \eqref{eq:RBW} bounds by $\delta$ the
probability on the left side of \cref{lem:unseen}.

\emph{Step 2 (audit coins inside the window, and part (a)).} On the clean path, let $k_0$ be the number of acts up to
time $s$. The audit coins of the acts in window $j$ are then determined by $V_{k_0+1},V_{k_0+2},\dots$. For each $k$,
the event $\{k_0=k\}$ is determined by $U$ and $V_1,\dots,V_k$, because the choices up to time $s$ depend only on the
audit coins of the acts made by then. So $V_{k_0+1},V_{k_0+2},\dots$ are independent $\Unif(0,1)$ variables, independent
of $k_0$. Steps~1 and~2 of the proof of \cref{thm:reserve}, with $J=m_W$, $r=1$, $N^{(j)}$ in place of $N_n$, $\omega_j$
in place of $\omega$ and $a'=\#\{i\le m_W-1:V_{k_0+i}\le\omega_j\}$, which has the $\Bin(m_W-1,\omega_j)$ law, then give
\begin{align*}
(1-\omega_j)^{m_W-1}
&\le\delta+\Pclean\big(N^{(j)}<m_W\big)\\
&=\delta .
\end{align*}
If $m_W=1$ this would read $1\le\delta$, which is false; so $m_W\ge2$, and $\omega_j\ge1-\delta^{1/(m_W-1)}$. For the last
inequality of (a), let $y=\logd/(m_W-1)$. Then
\begin{align*}
1-\delta^{1/(m_W-1)}
&=1-e^{-y}\\
&\ge\frac{y}{1+y}\\
&=\frac{\logd}{m_W-1+\logd},
\end{align*}
where the second line holds because $e^{y}\ge1+y$.

\emph{Step 3 (part (b)).} The three steps of the proof of \cref{prop:kl-audits} apply with $\Ps_{r,s}$ in place of $\Ps_r$.
Step~1 there uses the first $J$ acts of the window, whose errors in the coupling are $\varepsilon_1,\dots,\varepsilon_J$,
together with Step~1 above. In Step~2 there, $\Pclean$ and $\Ps_{r,s}$ agree up to time $s$, so only the audited acts of
the window change the likelihood ratio, which is $(1-r)^{-a^{(j)}_J}$. Step~3 there is unchanged.
\end{proof}

\noindent With $J\approx fW$ acts per window and $B_W=bW$, part (b) amounts to about $(fh/b)\logd$ audits per window,
under the conditions of \cref{rem:kl-reading}: in the all-correct world the controller is almost sure to act $J$ times
in the window ($p_J$ close to one), $J\gg m_W$ and $m_W\gg\logd$. Otherwise the exact form with $\kl(p_J\|\delta+\beta)$
applies.

\emph{Example.} Consider a refund agent with refunds of \$100 and a daily limit of \$900, where reaching \$900 counts as
a violation, so $m_W=9$, and let $\delta=0.05$. Any controller whose audit probability never exceeds $\omega$ and that is
sure to act on nine or more refunds a day needs $\omega\ge1-0.05^{1/8}\approx31\%$; with 10\% audits no such controller
keeps the daily limit. For the share of refunds actually audited only the weaker bound of part (b) applies. A
controller that always audits the first refund of the day, stops for the day if it is wrong, and otherwise stops at
nine refunds, is valid. In the all-correct world it audits one refund in nine (11\%), while after a wrong first refund
it has audited its only refund (\cref{rem:cap-vs-share}). A cumulative budget, by contrast, lets unused allowance
accumulate, so the audit rate can fall over time; but a late change can then use up the saved allowance. We do not
analyse this case.

\begin{remark}[Relation to prior work]
The data-processing step is \citet[Lemma~1]{kaufmann2016complexity}. A recurring label cost per monitored block appears
in \citet[Thm.~1]{mondal2026old}, for release certification. \Cref{cor:time,cor:window} give the forms of this cost for
a budget on realized harm: a lower bound on the wait before a controller can be sure of beating the exposure cap, about
$1/\omega$ times the stable-world bound, and the smallest audit cap, $1-\delta^{1/(m_W-1)}$, that a budget per window
allows.
\end{remark}


\subsection{The audit guard}\label{app:e-guard}

This subsection proves \cref{thm:guard}. It then discusses, in order, what the guard assumes, its fixed cost, a
deterministic fallback for its gate, why its variance term is bounded by the harm, audit results that arrive late, and the relation to prior work.

\paragraph{Information at each step.} We use the $\sigma$-fields $\cG_t$ and $\cF_t$ of \cref{app:c-model}: $\cG_t$
holds the controller's internal randomness and everything up to and including the error $E_t$ of decision $t$, and
$\cF_t$ adds the audit coin $\xi_t$, so that $\cF_{t-1}\subseteq\cG_t\subseteq\cF_t$. \Cref{ass:audit} says that
$\Prob(\xi_t=1\mid\cG_t)=\omega_t$ on $\{D_t=1\}$. When $D_t=0$ we set $\xi_t=0$ and $\omega_t=1$, so that every term
of $\Shat_t$ is defined.

\Cref{thm:guard} makes two claims. The first is a time-uniform upper bound on the harm: for every environment,
\begin{equation}\label{eq:guard-bound}
\Prob\big(\exists\,t\ge0:\ S_t\ge U_t\big)\le\delta .
\end{equation}
The second is that every controller with audit floor $\omega$ that acts at $t$ only if
\begin{equation}\label{eq:guard-gate}
U_{t-1}+h_t\le B_t
\end{equation}
satisfies \eqref{eq:RB} for every environment. We restate the theorem.

\thmguard*

\begin{proof}
For each $\lambda\in\Lambda$, the proof builds a nonnegative supermartingale from the gap $S_t-\Shat_t$ between the true
harm and its estimate, bounds its maximum with Ville's inequality, combines the values of $\lambda$ with a union bound,
and then bounds the one term that depends on unseen errors by the harm itself. It has six steps; the last one turns the
bound into the gate. Fix an environment and a controller with audit floor $\omega$.

\emph{Step 1 (centred increments).} Let
\[
Y_t=X_t-\frac{h_tD_t\xi_tE_t}{\omega_t}=h_tD_tE_t\Big(1-\frac{\xi_t}{\omega_t}\Big),
\]
so that $S_t-\Shat_t=\sum_{u\le t}Y_u$. The variables $h_t$, $D_t$, $\omega_t$ and $E_t$ are $\cG_t$-measurable: the
impact is part of the context, which is revealed at step (i), and the others are fixed by step (iii). This is where we
use that impacts are known before acting. On $\{D_t=1\}$ we have $\omega_t\ge\omega>0$ and $\E[\xi_t\mid\cG_t]=\omega_t$,
so $\E[Y_t\mid\cG_t]=0$; on $\{D_t=0\}$, $Y_t=0$. Since $\xi_t\ge0$, $Y_t\le h_tD_tE_t\le h_t$. The factor
$(1-\xi_t/\omega_t)^2$ equals $(1-\omega_t)^2/\omega_t^2$ if $\xi_t=1$ and $1$ if $\xi_t=0$. Hence, using
$D_t^2=D_t$ and $E_t^2=E_t$,
\begin{align*}
\E\big[Y_t^2\mid\cG_t\big]
&=h_t^2D_tE_t\,\E\Big[\Big(1-\frac{\xi_t}{\omega_t}\Big)^2\,\Big|\,\cG_t\Big]\\
&=h_t^2D_tE_t\Big(\omega_t\,\frac{(1-\omega_t)^2}{\omega_t^2}+(1-\omega_t)\Big)\\
&=h_t^2D_tE_t\,\frac{1-\omega_t}{\omega_t}.
\end{align*}
So the increments of $S_t-\Shat_t$ have conditional mean zero, are bounded above by the impact, and have a conditional
variance that is zero unless the act is wrong.

\emph{Step 2 (Bennett's bound, conditionally).} The proof of \cref{lem:bennett} shows that
$e^{\theta z}\le1+\theta z+z^2\psi(\theta)$ for every $z\le1$ and $\theta\ge0$. We apply this with $z=Y_t/h_t\le1$ and
$\theta=\lambda h_t\ge0$, so that $\theta z=\lambda Y_t$, and take conditional expectations given $\cG_t$; the value of
$\theta$ is $\cG_t$-measurable. With Step~1 and $1+y\le e^y$,
\begin{align*}
\E\big[e^{\lambda Y_t}\mid\cG_t\big]
&\le1+\lambda\,\E[Y_t\mid\cG_t]+\frac{\psi(\lambda h_t)}{h_t^2}\,\E\big[Y_t^2\mid\cG_t\big]\\
&=1+D_tE_t\,\frac{1-\omega_t}{\omega_t}\,\psi(\lambda h_t)\\
&\le\exp\big(g_t(\lambda)\big),
\qquad\text{where } g_t(\lambda)=D_tE_t\,\frac{1-\omega_t}{\omega_t}\,\psi(\lambda h_t).
\end{align*}
The exponent $g_t(\lambda)$ is $\cG_t$-measurable. It depends on $E_t$, which the controller does not see when the act
is unaudited.

\emph{Step 3 (supermartingale).} For $\lambda\in\Lambda$ let $M_0(\lambda)=1$ and, for $t\ge1$,
\[
M_t(\lambda)=\exp\Big(\lambda\sum_{u\le t}Y_u-\sum_{u\le t}g_u(\lambda)\Big).
\]
Each $M_t(\lambda)$ is nonnegative and $\cF_t$-measurable, and $M_t(\lambda)=M_{t-1}(\lambda)\,e^{\lambda Y_t-g_t(\lambda)}$.
Since $M_{t-1}(\lambda)$ is $\cF_{t-1}$-measurable, $\cF_{t-1}\subseteq\cG_t$, and $g_t(\lambda)$ is $\cG_t$-measurable,
Step~2 gives
\begin{align*}
\E\big[M_t(\lambda)\mid\cG_t\big]
&=M_{t-1}(\lambda)\,e^{-g_t(\lambda)}\,\E\big[e^{\lambda Y_t}\mid\cG_t\big]\\
&\le M_{t-1}(\lambda).
\end{align*}
Conditioning further on $\cF_{t-1}\subseteq\cG_t$ gives $\E[M_t(\lambda)\mid\cF_{t-1}]\le M_{t-1}(\lambda)$. So
$(M_t(\lambda))_{t\ge0}$ is a nonnegative supermartingale with respect to $(\cF_t)_{t\ge0}$, and $M_0(\lambda)=1$.

\emph{Step 4 (Ville's inequality and the union over $\Lambda$).} Since $w_\lambda\le1$ and $\delta<1$, the level
$1/(w_\lambda\delta)$ exceeds $1$. Ville's inequality (\cref{lem:ville}) gives
\[
\Prob\Big(\exists\,t\ge0:\ M_t(\lambda)\ge\frac1{w_\lambda\delta}\Big)\le w_\lambda\delta .
\]
By a union bound over $\lambda\in\Lambda$, the probability that this happens for at least one $\lambda$ is at most
$\delta\sum_{\lambda\in\Lambda}w_\lambda\le\delta$. Let $\Omega_\delta$ be the complementary event. Taking logarithms in
$M_t(\lambda)<1/(w_\lambda\delta)$, on $\Omega_\delta$ we have, for all $t\ge0$ and all $\lambda\in\Lambda$,
\begin{equation}\label{eq:guard-good}
\lambda\big(S_t-\Shat_t\big)-\sum_{u\le t}D_uE_u\,\frac{1-\omega_u}{\omega_u}\,\psi(\lambda h_u)
<\log\frac1{w_\lambda\delta},
\end{equation}
and $\Prob(\Omega_\delta)\ge1-\delta$. In words: with probability at least $1-\delta$, at every time and for every
$\lambda\in\Lambda$, the true harm exceeds its estimate by less than $\log(1/(w_\lambda\delta))/\lambda$ plus a term that
depends on the errors of the acts, including the unaudited ones.

\emph{Step 5 (the unseen term is bounded by the harm).} The function
$\psi(y)/y=\sum_{k\ge2}y^{k-1}/k!$ is increasing on $(0,\infty)$, and $0<\lambda h_u\le\lambda\hmax$. Hence
\begin{align*}
\psi(\lambda h_u)
&=\lambda h_u\,\frac{\psi(\lambda h_u)}{\lambda h_u}\\
&\le\lambda h_u\,\frac{\psi(\lambda\hmax)}{\lambda\hmax}\\
&=h_u\,\frac{\psi(\lambda\hmax)}{\hmax}.
\end{align*}
On acts, $\omega_u\ge\omega$, so $(1-\omega_u)/\omega_u\le(1-\omega)/\omega$. Therefore the sum in \eqref{eq:guard-good}
satisfies
\begin{align*}
\sum_{u\le t}D_uE_u\,\frac{1-\omega_u}{\omega_u}\,\psi(\lambda h_u)
&\le\frac{(1-\omega)\,\psi(\lambda\hmax)}{\omega\,\hmax}\sum_{u\le t}h_uD_uE_u\\
&=v(\lambda)\,S_t .
\end{align*}
On $\Omega_\delta$, \eqref{eq:guard-good} then gives $\lambda(S_t-\Shat_t)-v(\lambda)S_t<\log(1/(w_\lambda\delta))$, that is,
\[
\big(\lambda-v(\lambda)\big)\,S_t<\lambda\Shat_t+\log\frac1{w_\lambda\delta}.
\]
This step moves the variance term to the left side, where it lowers the coefficient of $S_t$ from $\lambda$ to
$\lambda-v(\lambda)$. Every $\lambda\in\Lambda$ has $\lambda-v(\lambda)>0$, so we may divide, and taking the minimum over
$\lambda\in\Lambda$ gives $S_t<U_t$. This holds for every $t\ge0$ on $\Omega_\delta$, which proves \eqref{eq:guard-bound}.

\emph{Step 6 (the gate).} Steps 1--5 hold for every controller with audit floor $\omega$ and every environment. Now let
the controller act at $t$ only if \eqref{eq:guard-gate} holds, and let it choose among the permitted decisions by any
rule. It can check \eqref{eq:guard-gate} before acting, because $\Shat_{t-1}$ uses only labels of audited acts, which
have been revealed, and $h_t$ is part of the context. On $\Omega_\delta$, fix $t\ge1$. If $D_t=1$, then
\begin{align*}
S_t&=S_{t-1}+h_tE_t\\
&\le S_{t-1}+h_t\\
&<U_{t-1}+h_t\\
&\le B_t .
\end{align*}
If $D_t=0$ and the controller has not acted by time $t$, then $S_t=0<B_t$. If $D_t=0$ and $t'<t$ is its last act time,
then $S_t=S_{t'}<B_{t'}\le B_t$, by the first case and because the budget is nondecreasing. So $S_t<B_t$ for every
$t\ge1$ on $\Omega_\delta$, and \eqref{eq:RB} holds. Nothing in this step depends on the environment or on the rule
that chooses among the permitted decisions, which is why every controller behind the gate is valid.
\end{proof}

\begin{remark}[What may depend on what]\label{rem:guard-what}
The errors may depend on everything in the past, including past audit outcomes, on the controller's internal
randomness, and on the current action and audit probability. The audit probabilities may depend on the past,
including past audit results, as long as they stay at or above $\omega$. The impacts may depend on the past, but each
must be fixed before its audit coin is drawn; in \cref{def:protocol} it is revealed at step (i). The proof needs only
that, given $\cG_t$, the audit coin is $\Bern(\omega_t)$, so that it says nothing about the current error, the
past or the controller's internal randomness beyond $\omega_t$, and that it is hidden until the error is fixed
(\cref{ass:audit}). If the coin can be seen in advance, \cref{prop:turkey} applies: with
every impact equal to $h$, a controller is valid only if its unchecked acts stay below $\lceil B_n/h\rceil$ with
probability at least $1-\delta$ in the all-correct world. For a coin that the agent can partly see, Blindfold \citep[Thms.~4--5]{zhu2026blindfold} bounds
the resulting bias of an inverse-probability certificate by a total-variation distance. The theorem assumes no
stationarity, no exchangeability and no bound on drift.
\end{remark}

\begin{remark}[The fixed cost of the guard]\label{rem:guard-floor}
With no audited error, $\Shat_t=0$ and the bound equals its value with an empty record,
\[
U_\varnothing=\min_{\lambda\in\Lambda}\frac{\log\big(1/(w_\lambda\delta)\big)}{\lambda-v(\lambda)} .
\]
The gate \eqref{eq:guard-gate} stays closed until $B_t\ge U_\varnothing+h_t$. Before that point a controller can still
act whenever a bound on the harm that holds with certainty permits (\cref{rem:fallback}).

\emph{Size.} Write $x=\lambda\hmax$. For small $\omega$ and small $x$, $\psi(x)\approx x^2/2$ and $1-\omega\approx1$, so
$\lambda-v(\lambda)\approx(x-x^2/(2\omega))/\hmax$. This is largest at $x\approx\omega$, with value $\omega/(2\hmax)$. With
uniform weights $w_\lambda=1/|\Lambda|$ and a grid that contains a value near $x=\omega$, we get
$U_\varnothing\approx2(\hmax/\omega)\log(|\Lambda|/\delta)$. Since $\kzt\approx\logd/\omega$, the ratio
$U_\varnothing/(\hmax\kzt)$ is about $2\log(|\Lambda|/\delta)/\logd$.

\emph{The grid of the experiments.} The experiments use 12 values of $\lambda$ with weights $1/12$, spaced geometrically
from $10^{-4}/\hmax$ to $1.5\,\omega/((1-\omega)\hmax)$; a value with $\lambda\le v(\lambda)$ would be dropped, and for the
values of $\omega$ below none is. At $\delta=0.05$ we computed $U_\varnothing=546.2$, $217.6$, $106.4$ and $49.6$ impact
units at $\omega=0.02$, $0.05$, $0.10$ and $0.20$. The exact reserve $\kzt$ of \cref{thm:reserve,prop:zt} is $149$, $59$,
$29$ and $14$, so $U_\varnothing$ is $3.67$, $3.69$, $3.67$ and $3.54$ times $\hmax\kzt$; the approximation above gives
$2\log(240)/\log(20)\approx3.66$. With an empty record the guard therefore opens at a budget about 3.5 to 3.7 times the
exact threshold.

\emph{Where the extra reserve comes from.} Two steps of the proof make $U_\varnothing$ larger than $\hmax\kzt$:
Bennett's inequality and the union over $\Lambda$. \Cref{rem:floor-decomp} separates the two. Replacing Bennett's
inequality by the exact Bernoulli supermartingale leaves, in the limit of large $\lambda$, the zero-tolerance reserve at
level $\delta/12$, $\log(12/\delta)/\log(1/(1-\omega))=271.3$, $106.8$ and $52.0$ at $\omega=0.02$, $0.05$ and $0.10$, about
half of $U_\varnothing$. This is a limiting union calculation: the finite 12-point mixture of \cref{app:e-exact} has
empty-record bound $127.2$ at $\omega=\delta=0.05$. The guard built on the exact Bernoulli supermartingale, with one value $u$ or a mixture, is in
\cref{app:e-exact}.
\end{remark}

\begin{remark}[Audit probabilities that grow with the impact]\label{rem:impact-audits}
Step~5 is the only step of the proof that needs the values of $\hmax$ and of the audit floor $\omega$: it uses them to
bound $(1-\omega_u)\psi(\lambda h_u)/(\omega_u h_u)$ by $v(\lambda)$ on every act. Steps~1--4 and~6 use only $\omega_u>0$
on acts, together with the protocol and \cref{ass:audit}. So \cref{thm:guard} holds, with the same proof and with $U_t$ and the condition $\lambda>v(\lambda)$ defined
with the new $v$, for every controller whose audit probabilities are positive on acts and satisfy, for a function $v$
fixed in advance with $\lambda>v(\lambda)$ on $\Lambda$,
\begin{equation}\label{eq:impact-audits}
\frac{(1-\omega_t)\,\psi(\lambda h_t)}{\omega_t\,h_t}\le v(\lambda)\qquad\text{on every act $t$ and for every }\lambda\in\Lambda .
\end{equation}
A common audit floor gives the $v$ of the theorem, which grows with $\hmax$, and so does the floor $U_\varnothing$ of
\cref{rem:guard-floor}, about $2(\hmax/\omega)\log(|\Lambda|/\delta)$. Auditing large acts more often removes this
dependence. Fix a reference impact $h_0>0$ and audit every act with probability
\[
\omega_t\ \ge\ \min\{1,\ \omega h_t/h_0\}.
\]
Here $\omega$ is no longer a floor: acts of impact below $h_0$ may be audited with probability below $\omega$. Nor is
it a cap: large acts are audited with probability up to one, so this rule lies outside the class of
\cref{thm:reserve}, which caps every audit probability. It changes which audit rules are allowed; it does not
contradict that bound.
Then \eqref{eq:impact-audits} holds with $v_0(\lambda)=\omega\,\psi(\lambda h_0/\omega)/h_0$, whatever the value of
$\hmax$. To see this, take an act $t$. If $\omega h_t\ge h_0$, then $\omega_t=1$ and the left side of
\eqref{eq:impact-audits} is $0$. Otherwise $\omega_t\ge\omega h_t/h_0$, so $(1-\omega_t)/\omega_t\le1/\omega_t\le
h_0/(\omega h_t)$. The function $\psi(y)/y^2=\sum_{k\ge2}y^{k-2}/k!$ is increasing on $(0,\infty)$, and
$0<\lambda h_t<\lambda h_0/\omega$. Hence
\begin{align*}
\frac{(1-\omega_t)\,\psi(\lambda h_t)}{\omega_t\,h_t}
&\le\frac{h_0}{\omega h_t^2}\,\psi(\lambda h_t)\\
&=\frac{h_0\lambda^2}{\omega}\cdot\frac{\psi(\lambda h_t)}{(\lambda h_t)^2}\\
&\le\frac{h_0\lambda^2}{\omega}\cdot\frac{\psi(\lambda h_0/\omega)}{(\lambda h_0/\omega)^2}\\
&=\frac{\omega\,\psi(\lambda h_0/\omega)}{h_0}.
\end{align*}
In words: when audit probabilities grow in proportion to the impact, up to certainty, the variance term per unit of
harm is bounded by a quantity that depends on $h_0$ and $\omega$ but not on the largest impact.

\emph{Size.} Write $y=\lambda h_0/\omega$. Then $\lambda-v_0(\lambda)=(\omega/h_0)(2y+1-e^y)$, which is positive for
$0<y<y_*$, where $y_*\approx1.2564$ is the positive root of $2y+1=e^y$, and largest at $y=\log2$, with value
$(2\log2-1)\,\omega/h_0\approx0.386\,\omega/h_0$. So, with uniform weights $w_\lambda=1/|\Lambda|$, the floor with an empty
record is at least $(h_0/\omega)\log(|\Lambda|/\delta)/(2\log2-1)\approx2.59\,(h_0/\omega)\log(|\Lambda|/\delta)$, and close
to this value when $\Lambda$ contains a value with $y$ near $\log2$: it grows with the reference impact $h_0$ and does not
depend on $\hmax$. This is the floor of this guard with the function $v_0$; we do not claim that every controller with
such audit probabilities needs it. The gate still needs room for the act itself: an act of impact $h_t$ is permitted only if $U_{t-1}+h_t\le B_t$.

\emph{Prior work.} Auditing large items with a higher probability is classical in financial auditing (monetary-unit
sampling) and in risk-limiting audits. In sequential form, \citet[Sec.~3]{shekhar2023risklimiting} audit the transactions
of a fixed population with probabilities proportional to their reported values and build confidence sequences for the
misstated share of the total value by betting and Ville's inequality; this choice makes the size of each transaction cancel
in the weighted observation and so minimizes the worst-case range of that observation, the same effect that removes
$\hmax$ here. Task-aware auditing of a fixed dataset also directs checks to the records whose correction would change a
downstream score most \citep{lin2026atlas}. In this remark the audited items are acts that arrive over time and take effect
before the audit, the bound is on their realized harm, and it gates each act against a budget.

\emph{Example.} Take the refund agent of \cref{sec:intro} and suppose that refunds are \$10 on most requests and up to
\$1{,}000, with
$\omega=0.05$, $\delta=0.05$ and 12 values of $\lambda$ with weights $1/12$. With a common audit floor of $0.05$ and the
grid of \cref{rem:guard-floor}, $U_\varnothing=217.6\,\hmax$, about \$217{,}600. With $h_0=\$10$, every refund of \$200 or
more audited and smaller refunds audited with probability $0.05h_t/\$10$, and the grid spaced geometrically from
$10^{-4}/h_0$ to $1.2\,\omega/h_0$, $U_\varnothing$ is about \$2{,}840. The second rule audits more of the large refunds;
how many audits it costs depends on how often large refunds occur. E13 (\cref{app:g-v5}) tests proportional audit allocation with the unequal-impact exact guard at two impact levels.
\end{remark}

\begin{remark}[A deterministic fallback for the gate]\label{rem:fallback}
The guard can be combined with a bound on the harm that holds with certainty. With perfect and immediate audit labels,
let
\[
S^{\max}_t=\sum_{u\le t}h_uD_u\big[\xi_uE_u+(1-\xi_u)\big],
\]
which counts each audited act at its revealed harm and each unaudited act at its full impact. Then $S_t\le S^{\max}_t$
for every $t$ on every path, and $S^{\max}_t\le\sum_{u\le t}h_uD_u$, the total impact of the acts. A controller with
audit floor $\omega$ that acts at $t$ only if
\begin{equation}\label{eq:fallback-gate}
U_{t-1}+h_t\le B_t\qquad\text{or}\qquad S^{\max}_{t-1}+h_t<B_t
\end{equation}
satisfies \eqref{eq:RB} for every environment.

\emph{Proof.} We follow Step~6 of the proof of \cref{thm:guard}, with one more case. Steps 1--5 still give
$\Prob(\Omega_\delta)\ge1-\delta$, because the controller has audit floor $\omega$ on every act, including the acts that
the second condition allows. On $\Omega_\delta$, an act at $t$ allowed by the first condition gives
$S_t\le S_{t-1}+h_t<U_{t-1}+h_t\le B_t$. An act allowed by the second condition gives, on every path,
\[
S_t\le S_{t-1}+h_t\le S^{\max}_{t-1}+h_t<B_t .
\]
Times without an act are handled as in Step~6. So $S_t<B_t$ for every $t\ge1$ on $\Omega_\delta$.

The second inequality in \eqref{eq:fallback-gate} must be strict, because reaching $B_t$ is a violation. For example, the
single condition $\min(U_{t-1},S^{\max}_{t-1})+h_t\le B_t$ allows a first act with $h_1=B_1$, which violates the budget
whenever that act is wrong. If $S^{\max}$ is replaced by the total impact of the acts, the second condition is the
exposure cap. This simpler form, the guard with the exposure-cap fallback, is the one that the experiments use. If audit labels arrive late, an audited act whose label is pending must be counted in
$S^{\max}$ at its full impact.
\end{remark}

\begin{algorithm}[!htbp]
\caption{The audit guard around an inner decision rule, with a deterministic fallback
(\cref{thm:guard,rem:fallback})}
\label{alg:guard}
\begin{algorithmic}[1]
\STATE \textbf{Input:} budget $(B_t)$, risk level $\delta$, audit floor $\omega$, largest impact $\hmax$, values
$\lambda\in\Lambda$ with weights $w_\lambda$, an inner rule that proposes to act or to escalate
\STATE $\Shat\gets0$,\quad $S^{\max}\gets0$
\FOR{$t=1,2,\dots$}
\STATE observe the context $c_t$ and the impact $h_t$
\STATE $U\gets\min_{\lambda\in\Lambda}\big(\lambda\Shat+\log(1/(w_\lambda\delta))\big)/\big(\lambda-v(\lambda)\big)$
\hfill (bound on the harm done so far)
\STATE \textit{permitted} $\gets$ $\big(U+h_t\le B_t\big)$ \textbf{or} $\big(S^{\max}+h_t<B_t\big)$
\hfill (statistical gate; fallback)
\IF{\textit{permitted} \textbf{and} the inner rule proposes to act}
\STATE act, and choose an audit probability $\omega_t\ge\omega$ \hfill (the harm $h_tE_t$ occurs, unseen)
\STATE draw the audit coin $\xi_t\sim\Bern(\omega_t)$, after the act and hidden until then
\IF{$\xi_t=1$}
\STATE observe $E_t$;\quad $\Shat\gets\Shat+h_tE_t/\omega_t$;\quad $S^{\max}\gets S^{\max}+h_tE_t$
\ELSE
\STATE $S^{\max}\gets S^{\max}+h_t$
\ENDIF
\ELSE
\STATE escalate: the overseer handles the decision and reveals $E_t$, which the inner rule may use
\ENDIF
\ENDFOR
\end{algorithmic}
\end{algorithm}

\Cref{alg:guard} states the guard as it runs. The first test of line~6 allows equality and the second is strict, for
the reason given in \cref{rem:fallback}. The gate permits acts; it does not force them, and the inner rule may decline
a permitted act, for example because the model's confidence is low. The inner rule can be any rule, since the gate
alone gives \eqref{eq:RB}; if it uses labels, as DAL-F does, it may use those of escalations and of audited acts. In
the experiments the fallback is the exposure cap: in line~11, $S^{\max}$ grows by $h_t$ instead of $h_tE_t$, so every act
adds $h_t$ to $S^{\max}$, audited or not, and $S^{\max}$ is the total impact of the acts. Every figure and table uses this
variant. If the label of an audited act arrives late, the act is counted at $h_t/\omega_t$ in $\Shat$ and at
$h_t$ in $S^{\max}$ until the label arrives (\cref{rem:delay}).

\emph{The exact variant.} For the exact guard of \cref{app:e-exact} with unit impacts and a constant audit probability
$\omega$, keep a count $C$ of audited acts found wrong in place of $\Shat$ (line~11: $C\gets C+E_t$), replace line~5 by
$W\gets W(C)$ of \cref{prop:exact}, and replace the statistical gate in line~6 by $\hmax\lceil W\rceil<B_t$ (with $W$ in
units of $\hmax$). With known unequal impacts, keep a weighted sum $C^\gamma$, starting at $0$, in place of $\Shat$: on an
audited act, line~11 adds $u_tE_t$ with $u_t$ of \cref{prop:exact-impact}, which requires the strict feasibility
condition $\omega_t>1-e^{-\gamma h_t}$ on every act; line~5 computes $W^\gamma=(\logd+C^\gamma)/\gamma$, and the gate is
$W^\gamma+h_t\le B_t$. The fallback is unchanged.

\begin{remark}[Why the variance term is bounded by the harm]\label{rem:width}
Step~5 is what lets the guard keep acting under a fixed budget. Step 5 bounds the sum in (13) involving unseen errors by
$v(\lambda)S_t$. This follows because $\psi(x)/x$ is increasing
and the audit floor gives
\[
\frac{1-\omega_u}{\omega_u}
\le
\frac{1-\omega}{\omega}.
\]
Moving this term to the left leaves
$(\lambda-v(\lambda))S_t$, which yields $U_t$.
\end{remark}

\begin{remark}[Delayed audit results]\label{rem:delay}
If the label of an audited act arrives late, the controller can count the act as wrong until the label arrives, that
is, add $h_u/\omega_u$ to $\Shat$. Call the resulting estimate $\Shat'_t$ and the resulting bound $U'_t$. Then
$\Shat'_t\ge\Shat_t$, and each expression in the minimum that defines $U_t$ increases with $\Shat_t$, so $U'_t\ge U_t$.
Hence $\{S_t<U_t\ \forall t\}\subseteq\{S_t<U'_t\ \forall t\}$, and \eqref{eq:guard-bound} holds for $U'$. The proof of
\eqref{eq:guard-bound} does not use what the controller has seen, only the law of the coins, so delays do not affect
it. Step~6 then applies with $U'$ in place of $U$: a controller that acts only if $U'_{t-1}+h_t\le B_t$ is valid.
Unaudited acts need no label.
\end{remark}

\begin{remark}[Relation to prior work]\label{rem:guard-prior}
The proof combines Bennett's inequality \citep{bennett1962probability} and Ville's inequality \citep{ville1939etude}.
Bounding the unseen variance term by the harm itself is the lower-tail argument for importance-weighted nonnegative
estimates \citep{maurer2003bound,neu2015explore}, and \citet[Lemma~11, Thm.~12]{gangrade2021online} use the same
nonnegative-martingale device for the count of an adapted binary error process checked with a constant probability.
\citet[Thm.~4.1]{ham2023designbased} give inverse-probability confidence sequences with adaptive known propensities; see
also \citet{xu2024active} and \citet{waudbysmith2022anytime}. Concurrently, Blindfold \citep[Prop.~3, App.~E]{zhu2026blindfold}
gives the self-bounded bound for binary violations, with unit impacts and one value of $\lambda$ fixed in advance from a
planning rate and a horizon, proved the same way; it uses the bound to certify an agent's violation rate and keeps
certification separate from enforcement. Random
audits, a realized-loss certificate and a gate under drift appear in
\citet{lamaakal2026drifttoaction} for a windowed error rate. Random checks with known probabilities and
inverse-probability feedback also control the error rate of accepted LLM outputs: at a fixed horizon with high
probability \citep[Thm.~5.1]{kiyani2026cheap}, also when the checks leave the decision unchanged
\citep[Thm.~1]{hajihashemi2026online}, in expectation when the review corrects the decision
\citep[Thm.~1, Prop.~3]{gibbs2026selective}, and in the long run under arbitrary change
\citep[Cor.~3.4]{zhang2026cared}.

\Cref{thm:guard} gives the self-bounded bound for the realized, impact-weighted harm of acted decisions, whose errors may
be random given the past, with impacts known before acting, adaptive audit probabilities and a grid of values of $\lambda$, and uses it as a gate against a
harm budget inside the act-or-escalate controller. Its width depends on the harm done. So, while no audited act is
wrong, a fixed total budget allows unlimited autonomy, and an accruing budget lets the guard act on every decision once
the budget covers $U_\varnothing$ (\cref{rem:width}). For the grid of our experiments its reserve is about
3.5 to 3.7 times the lower bound of \cref{thm:reserve} (\cref{rem:guard-floor}). The bound holds with audits that check an act after it has taken
effect and with errors that react to the choice to act and to past audits. Used as a gate, it gives \eqref{eq:RB} for
every error sequence, with no assumption of stability or bounded drift.
\end{remark}

\subsection{The exact audit guard}\label{app:e-exact}

This subsection replaces Bennett's inequality in the audit guard by the exact moment generating function of a
Bernoulli audit. With one large value of $u$, the resulting guard opens at the threshold of \cref{thm:reserve} in the
clean world, or one unit above it when $\kappa^*$ is an integer (\cref{cor:exact-open}). At matched tuning and weights,
on the same history, and with constant-rate audits in the count version, its bound is never larger than the audit
guard's (\cref{prop:dominates}); without matched tuning it can be larger (at three audited errors the single-$u$ bound
at $u=5$ is about $353.3$, against $320.1$ for the audit guard at $\omega=\delta=0.05$). It has versions for known unequal
impacts and for a noisy auditor.

\paragraph{Setting.} \cref{def:protocol} and \cref{ass:audit}, with the information $\cG_t$ and $\cF_t$ of
\cref{app:c-model}. In \cref{prop:exact,cor:exact-open,prop:dominates} every impact equals $1$ (one unit of harm;
multiply by $h$ for impact $h$), and the controller has an audit floor $\omega\in(0,1)$. Let
$S_t=\sum_{u\le t}D_uE_u$ be the number of wrong acts and $C_t=\sum_{u\le t}D_u\xi_uE_u$ the number of audited wrong
acts (the controller sees $C_t$). For $u>0$ let
\[
g(u)=-\log\big(1-\omega+\omega e^{-u}\big)\in\big(0,\ \log(1/(1-\omega))\big).
\]

\begin{proposition}[Exact audit guard, unit impacts]\label{prop:exact}
Fix in advance a finite nonempty set $\mathcal U$ of values $u>0$ and weights $w_u>0$ with $\sum_uw_u\le1$. For $C\ge0$ let
$W(C)$ be the unique solution $s\ge0$ of
\[
\sum_{u\in\mathcal U}w_u\exp\{g(u)\,s-u\,C\}=1/\delta ;
\]
for one value $u$ with $w_u=1$, $W(C)=(\logd+uC)/g(u)$. Then, for every environment,
$\Prob(S_t\ge W(C_t)\text{ for some }t\ge0)\le\delta$. Consequently every controller that acts at $t$ only if
$\lceil W(C_{t-1})\rceil<B_t$ satisfies (RB) for every environment, whatever rule it uses among the decisions
that this gate permits. With impacts $h$, $W$ is in units of $h$; for a bound $W'$ in money, compare $h\lceil W'/h\rceil$
with $B_t$.
\end{proposition}

\begin{proof}
Fix $u$ and let $M_t(u)=\exp\{g(u)S_t-uC_t\}$, $M_0(u)=1$. If $D_tE_t=0$, then $M_t=M_{t-1}$. If $D_tE_t=1$, then
$M_t=M_{t-1}e^{g(u)}e^{-u\xi_t}$, and by \cref{ass:audit}
\[
\E\big[e^{-u\xi_t}\,\big|\,\cG_t\big]=1-\omega_t+\omega_te^{-u}\le1-\omega+\omega e^{-u}=e^{-g(u)},
\]
because $\omega_t\ge\omega$ and $1-e^{-u}>0$. Since $D_t,E_t$ and $M_{t-1}$ are $\cG_t$-measurable,
$\E[M_t\mid\cG_t]\le M_{t-1}$, and $\E[M_t\mid\cF_{t-1}]\le M_{t-1}$ because $\cF_{t-1}\subseteq\cG_t$. So $M(u)$, and the
mixture $\bar M_t=\sum_uw_uM_t(u)$ with $\bar M_0\le1$, are nonnegative supermartingales, and Ville's inequality gives
$\Prob(\exists t:\bar M_t\ge1/\delta)\le\delta$. The map $s\mapsto\sum_uw_u\exp\{g(u)s-uC\}$ is continuous and strictly
increasing, equals at most $1<1/\delta$ at $s=0$ and tends to infinity, so $W(C)$ is well defined and
$\bar M_t<1/\delta$ holds exactly when $S_t<W(C_t)$. For the gate: off the event of probability at most $\delta$,
$S_t<W(C_t)$ for all $t$, so $S_{t-1}\le\lceil W(C_{t-1})\rceil-1$ because $S$ is an integer. If the controller acts at
$t$, $S_t\le S_{t-1}+1\le\lceil W(C_{t-1})\rceil<B_t$. If it does not, $S_t=S_{t'}$ for its last act $t'<t$, and
$S_{t'}<B_{t'}\le B_t$ (or $S_t=0<B_t$). So $S_t<B_t$ for every $t$.
\end{proof}

\begin{corollary}[It opens at the reserve threshold]\label{cor:exact-open}
Let $\kappa^*=\logd/\log(1/(1-\omega))$, so that $\kzt=\lceil\kappa^*\rceil$. Use one value $u$ ($w_u=1$). In the
all-correct world $C_t=0$, and the gate is open exactly when $\lceil\logd/g(u)\rceil<B_t$. As $u\to\infty$,
$g(u)\uparrow\log(1/(1-\omega))$, so $\logd/g(u)\downarrow\kappa^*$. If $\kappa^*$ is not an integer, then for all
large $u$ the gate is open exactly when $B_t>\kzt$, the threshold of \cref{thm:reserve}. If $\kappa^*$ is an integer,
then $\lceil\logd/g(u)\rceil\ge\kzt+1$ for every finite $u$, and for all sufficiently large finite $u$ the gate is open
exactly when $B_t>\kzt+1$; then the finite gates do not converge to the zero-tolerance guard (for example
$\omega=\delta=1/2$ gives $\kzt=1$, and $B=2$ separates the gates; at $u=0.1$, $\logd/g(u)=14.218\ldots$, so the gate needs
$B_t>15$). Taking the limit of the process
first, $(1-\omega)^{-S_t}$ until the first detection and $0$ after it, and inverting it recovers the zero-tolerance
threshold exactly in both cases (\cref{rem:floor-decomp}). At $\omega=\delta=0.05$ and $u=5$: $\logd/g(5)=58.81$, so the
gate opens for $B_t>59=\kzt$, against $218.6$ for the continuous permission threshold of the audit guard of
\cref{thm:guard} (its empty-record bound is $217.6$); one audited error raises $W$ by $u/g(u)=98.16$. The guard can
resume acting when the budget permits; there is no unconditional promise that it keeps acting.
\end{corollary}

\begin{proof}
$g$ is increasing in $u$ with limit $\log(1/(1-\omega))$, and $\logd/g(u)$ decreases strictly to $\kappa^*$. If $\kappa^*\notin\mathbb Z$, then $\kappa^*\in(\kzt-1,\kzt)$ and
$\logd/g(u)\in(\kzt-1,\kzt)$ for large $u$, so its ceiling is $\kzt$. If $\kappa^*\in\mathbb Z$, then
$\logd/g(u)>\kappa^*=\kzt$ for every finite $u$ and lies in $(\kzt,\kzt+1)$ for large $u$. With $C\ge1$,
$W\to\infty$ as $u\to\infty$.
\end{proof}

\begin{proposition}[Never worse than the audit guard at matched tuning]\label{prop:dominates}
(a) Let every impact equal $1$ ($\hmax=1$) and let every act be audited with probability exactly $\omega$. For $\lambda>0$ with
$\lambda>v(\lambda)$, the component of \cref{thm:guard} at $\lambda$ with weight $w$,
$U^{(\lambda)}=(\lambda\Shat+\log(1/(w\delta)))/(\lambda-v(\lambda))$ with $\Shat=C/\omega$, and the component of
\cref{prop:exact} at $u=\lambda/\omega$ with the same weight, $W^{(u)}=(\log(1/(w\delta))+uC)/g(u)$, satisfy
$W^{(u)}\le U^{(\lambda)}$ for every $C\ge0$. (b) For audit probabilities that vary, fix an admitted $\lambda$ and set
$\gamma=\lambda-v(\lambda)$ in \cref{prop:exact-impact} (impacts $h_t\le\hmax$). Then that construction is feasible, $u_t\le
\lambda h_t/\omega_t$, and its bound with the same weight is at most the Bennett component at $\lambda$. Both comparisons are on
the same observed history; two policies can acquire different histories, so neither statement promises more acts along
every path.
\end{proposition}

\begin{proof}
Bennett's bound used in \cref{thm:guard} (\cref{lem:bennett}) gives, for a wrong act audited with probability $\omega$,
$\E[\exp\{\lambda(1-\xi/\omega)\}]\le e^{v(\lambda)}$. The left side equals $e^\lambda(1-\omega+\omega e^{-\lambda/\omega})
=e^{\lambda-g(\lambda/\omega)}$. So $g(\lambda/\omega)\ge\lambda-v(\lambda)>0$. Then
$W^{(u)}=(\log(1/(w\delta))+\lambda\Shat)/g(\lambda/\omega)\le U^{(\lambda)}$.
For (b), the same one-step Bennett bound for an act of impact $h_t$ audited with probability $\omega_t\ge\omega$ gives
$1-\omega_t+\omega_te^{-\lambda h_t/\omega_t}\le e^{-\gamma h_t}$. Hence $1-e^{-\gamma h_t}<\omega_t$ (feasibility) and, by the definition
of $u_t$, $u_t\le\lambda h_t/\omega_t$. Summing over audited wrong acts, $\sum u_vD_v\xi_vE_v\le\lambda\Shat_t$, so
$(\log(1/(w\delta))+\sum u_vD_v\xi_vE_v)/\gamma\le(\log(1/(w\delta))+\lambda\Shat_t)/(\lambda-v(\lambda))$.
\end{proof}

So, on any given history, replacing each component of the audit guard by its exact counterpart can only lower the
bound. With unit impacts and a constant audit probability, (a) applies to the simple count form; when audit probabilities
vary, use the per-step form (b); the simple count form with the floor $\omega$ need not have this property. The rest of this
paragraph is for unit impacts and a constant audit probability. The mixture of \cref{prop:exact} is never worse than its
components: each term of the defining sum is at most $1/\delta$ at $s=W(C)$ (with equality for a single component), so
$W(C)\le\min_u(\log(1/(w_u\delta))+uC)/g(u)$. Hence, on the same history, the mixture gate with $u=\lambda/\omega$ and $w_u=w_\lambda$ for
$\lambda\in\Lambda$ is open whenever the audit guard of \cref{thm:guard} is: if $U+1\le B_t$ then
$\lceil W\rceil<W+1\le U+1\le B_t$.

\begin{proposition}[Exact guard, known unequal impacts]\label{prop:exact-impact}
Let impacts $h_t$ be known before acting, fix $\gamma>0$, and let the controller choose $\omega_t>1-e^{-\gamma h_t}$ on
every act. Put $u_t=-\log\big(1-(1-e^{-\gamma h_t})/\omega_t\big)\in(0,\infty)$ and
$W^\gamma_t=\big(\logd+\sum_{v\le t}u_vD_v\xi_vE_v\big)/\gamma$. (As in \cref{thm:guard}, $\omega_t=1$ on escalations, or sum
over acts only.) Then $\Prob(S_t\ge W^\gamma_t\text{ for some }t)\le\delta$ for every environment, where $S_t=\sum_{v\le t}h_vD_vE_v$, and every controller that acts at $t$ only if
$W^\gamma_{t-1}+h_t\le B_t$ satisfies (RB). With a common audit probability $\omega$ it suffices that
$\gamma<\log(1/(1-\omega))/\hmax$ (necessary if an act of impact $\hmax$ can occur), and with an empty record the gate opens at $\logd/\gamma+h_t$, which tends to
$\hmax\kappa^*+h_t$; audit probabilities that grow with the impact relax the condition on $\gamma$
(\cref{rem:impact-audits}).
\end{proposition}

\begin{proof}
$u_t$ is a function of $h_t$ and $\omega_t$, hence $\cG_t$-measurable. Let
$N_t=\exp\{\gamma S_t-\sum_{v\le t}u_vD_v\xi_vE_v\}$. On a wrong act,
$\E[e^{\gamma h_t-u_t\xi_t}\mid\cG_t]=e^{\gamma h_t}(1-\omega_t+\omega_te^{-u_t})
=e^{\gamma h_t}\big(1-\omega_t+\omega_t-(1-e^{-\gamma h_t})\big)=1$; on other steps the factor is $1$. So $N$ is a
nonnegative martingale with $N_0=1$, and Ville's inequality gives the bound. The gate: off the bad event,
$S_t\le S_{t-1}+h_t<W^\gamma_{t-1}+h_t\le B_t$ at an act, and the induction of \cref{prop:exact} handles the other times.
\end{proof}

\begin{proposition}[Exact guard with a noisy auditor]\label{prop:exact-noisy}
Assume the reporting condition \eqref{eq:f-sens} of \cref{prop:noisy-guard}, with earlier reports in the history:
$\Prob(R_t=1\mid\cG_t)\ge\omega_t(1-\bar c)$ on $\{D_t=1,E_t=1\}$, where $R_t=1$ if act $t$ is audited and reported wrong, and
$R_t=0$ on non-audited acts and escalations. Reports on correct acts are arbitrary; no independence across reports is
needed. With unit impacts and
audit floor $\omega$, let $R_t\in\{0,1\}$ be the report and replace $C_t$ by the number of reports $\sum_{v\le t}R_v$ and
$\omega$ by $\omega(1-\bar c)$ in $g$. Then \cref{prop:exact} holds unchanged.
\end{proposition}

\begin{proof}
On a wrong act, $\E[e^{-uR_t}\mid\cG_t]=1-(1-e^{-u})\Prob(R_t=1\mid\cG_t)\le1-\omega(1-\bar c)(1-e^{-u})=e^{-g(u)}$ with
the new $g$. On a correct act the factor is $e^{-uR_t}\le1$. The rest is the proof of \cref{prop:exact}. False alarms
use up budget, as for the guards of \cref{prop:noisy-guard}.
\end{proof}

\begin{remark}[Relation to prior work]\label{rem:exact-prior}
After a change of variables (sampling probability $\omega$, exponential parameter $\omega u$, full and sampled counts $S$
and $C$), the process $\exp\{g(u)S_t-uC_t\}$ is the constant-rate process of \citet[supplement, Lemma~11]{gangrade2021online};
\cref{rem:floor-decomp} describes its limit as $u\to\infty$. The time-uniform crossing argument is Ville's
\citep{ville1939etude,howard2021time}.
Blindfold \citep[Prop.~3]{zhu2026blindfold} gives a self-bounded certificate with one value of its parameter; Drift2Act
\citep{lamaakal2026drifttoaction} gates a windowed risk; weighted audit sampling is used in risk-limiting audits
\citep{shekhar2023risklimiting}. What this subsection adds, within the act-or-escalate protocol, is the inversion of
the exact process into a gate on realized, impact-weighted harm, the integer reserve comparison with \cref{thm:reserve},
the comparison with the audit guard (\cref{prop:dominates}) and the impact transform of \cref{prop:exact-impact}.
\end{remark}

\subsection{The reserve at a positive error rate}\label{app:e-q}

This subsection gives a lower bound on the reserve of a controller that keeps acting while its acted decisions err at
a rate $q<\qb$ that the budget can afford. It states the bound in a finite form (\cref{thm:reserve-q}) and an
asymptotic form (\cref{cor:reserve-q}), shows how the bound grows as $q$ approaches $\qb$, compares it with the capital
of an insurer who knows its claim rate, and ends with a reserve that is sufficient for the audit guard
(\cref{prop:guard-reserve-q}).

\paragraph{Setting.} \Cref{thm:reserve} concerns controllers that are sure to act in the all-correct world, and the
zero-tolerance guard attains it by stopping at the first audited error. A deployed agent usually faces a small positive
error rate and must keep acting through the errors it sees. Throughout this subsection every impact equals $h$, the
controller is valid under every silent-error world $\Ps_r$, $r\in[0,1]$, and $N_n$ is the number of acts among the first
$n$ decisions. For $q\in[0,1)$, $\Ps_q$ is the silent-error world with rate $q$, in which escalated decisions are right and
each acted decision is wrong with probability $q$, independently of the past; $\Es_q$ is the expectation under $\Ps_q$.
As
in \cref{def:env}, the contexts in these worlds are one fixed sequence, the same for every rate. For a horizon $n$ we
write $m=\lceil B_n/h\rceil$, and for an integer $J\ge2$ we let $a_J$ be the number of audited acts among the first
$\min(N_n,J-1)$ acts. The bound compares $\Ps_q$ with a world $\Ps_r$ whose rate $r$ is higher.

\begin{theorem}[Reserve at a positive error rate]\label{thm:reserve-q}
Let every impact equal $h$, and let the controller be valid under every $\Ps_r$. Fix $n$, an integer $J\ge2$,
$q\in[0,1)$ and $\alpha\in[0,1-2\delta]$; write $m=\lceil B_n/h\rceil$ and $\beta_r=\Prob(\Bin(J,r)\le m-1)$, and let
$a_J$ be the number of audited acts among the first $\min(N_n,J-1)$ acts. Suppose that in $\Ps_q$ the controller acts on
at least $J$ of the first $n$ decisions with probability at least $1-\alpha$.
\begin{enumerate}[label=(\alph*),leftmargin=2em,itemsep=2pt]
\item For every $r\in(q,1)$ with $\delta+\beta_r\le1-\alpha$,
  \[
  \Es_q[a_J]\,\kl(q\,\|\,r)\ \ge\ \kl(1-\alpha\,\|\,\delta+\beta_r).
  \]
\item Let the controller have audit cap $\omega$. For every $r\in(q,1)$ that satisfies \eqref{eq:reserve-q-adm} below,
  $\beta_r>\delta$, and hence
  \[
  B_n\ >\ h\,x^*_r\ >\ h\Big(rJ-\sqrt{2rJ\logd}\Big),\qquad
  x^*_r=\min\big\{x\in\{0,\dots,J\}:\ \Prob\big(\Bin(J,r)\le x\big)>\delta\big\},
  \]
  where the admissibility condition is
  \begin{equation}\label{eq:reserve-q-adm}
  \omega\,(J-1)\,\kl(q\,\|\,r)<\kl(1-\alpha\,\|\,2\delta)\qquad\text{or}\qquad
  q>0\ \text{ and }\ \omega\,(J-1)\,\kl(r\,\|\,q)<\kl(1-2\delta\,\|\,\alpha).
  \end{equation}
\end{enumerate}
\end{theorem}

We call a rate $r$ that satisfies \eqref{eq:reserve-q-adm} \emph{admissible}.

\begin{proof}
The proof compares $\Ps_q$ with $\Ps_r$ by a change of measure. Validity under $\Ps_r$ makes $J$ acts unlikely there, only the
labels of audited acts distinguish the two worlds, and the data-processing inequality turns this into a bound on the
number of audits. Running the comparison in the other direction gives the second condition. It has five steps.

\emph{Step 1 (validity under $\Ps_r$).} We show $\Ps_r(N_n\ge J)\le\delta+\beta_r$. Use the construction of
\cref{lem:construction} with start time $0$: the controller runs with an independent sequence
$\varepsilon_1,\varepsilon_2,\dots$ of $\Bern(r)$ variables, and its $j$-th act receives the error $\varepsilon_j$; this
gives the law of the run under $\Ps_r$. On $\{N_n\ge J\}$ let $\tau_J\le n$ be the time of the $J$-th act. If also
$\sum_{j\le J}\varepsilon_j\ge m$, then $S_{\tau_J}\ge hm\ge B_n\ge B_{\tau_J}$, a violation of \eqref{eq:RB}, which has
probability at most $\delta$. Otherwise $\sum_{j\le J}\varepsilon_j\le m-1$, which has probability $\beta_r$. Hence
\begin{align*}
\Ps_r(N_n\ge J)
&\le \Ps_r\Big(N_n\ge J,\ \sum_{j\le J}\varepsilon_j\ge m\Big)+\Prob\Big(\sum_{j\le J}\varepsilon_j\le m-1\Big)\\
&\le\delta+\beta_r .
\end{align*}

\emph{Step 2 (what the audits can tell).} Let $\tau$ be the time of the $J$-th act if it occurs by time $n$, and
$\tau=n$ otherwise. Let $\cO$ be the $\sigma$-field of the controller's observations up to its choice at time $\tau$:
its internal randomness, the contexts and its choices $(D_t,\omega_t)$ for $t\le\tau$, and the coins and labels revealed
to it at times $t<\tau$. The event $A=\{N_n\ge J\}$ belongs to $\cO$, because it holds if and only if the controller has
made $J$ acts by time $\tau$. The audited acts whose labels are in $\cO$ are among the first $\min(N_n,J-1)$ acts, so
their number $a'$ satisfies $a'\le a_J$. (The proof of \cref{thm:reserve} uses the same $\sigma$-field except that, when $N_n<J$, it also
includes the coin and label at time $\tau$; either choice works.)

Under $\Ps_q$ and $\Ps_r$ the contexts are the same, the controller makes its choices by the same rule from the same
observations, the audit coins have the same conditional law, and every escalation reveals the label $0$. The two laws
of $\cO$ therefore differ only in the labels of audited acts, which are $\Bern(q)$ under $\Ps_q$ and $\Bern(r)$ under
$\Ps_r$, independently of the past and of the coin. Since $0<r<1$, the law of $\cO$ under $\Ps_q$ is absolutely continuous
with respect to its law under $\Ps_r$, and the logarithm of the likelihood ratio is
\[
\ell_\cO=\sum_{t\le n}\ind{t<\tau}\,D_t\,\xi_t\,\log\frac{p_q(E_t)}{p_r(E_t)},\qquad p_y(1)=y,\ \ p_y(0)=1-y .
\]
The indicator $\ind{t<\tau}D_t$ is fixed by the controller's choices up to time $t$. Given the past and this choice,
under $\Ps_q$ the coin $\xi_t$ is $\Bern(\omega_t)$ and, independently, $E_t$ is $\Bern(q)$ on $\{D_t=1\}$; so the
conditional mean of the $t$-th term is $\ind{t<\tau}D_t\,\omega_t\,\kl(q\|r)$, and that of $\ind{t<\tau}D_t\xi_t$ is
$\ind{t<\tau}D_t\,\omega_t$. Summing over $t\le n$,
\begin{align*}
\KL\big(\Ps_q|_\cO\,\|\,\Ps_r|_\cO\big)
&=\Es_q[\ell_\cO]\\
&=\kl(q\|r)\,\Es_q[a']\\
&\le\kl(q\|r)\,\Es_q[a_J].
\end{align*}
If also $q>0$, the law of $\cO$ under $\Ps_r$ is absolutely continuous with respect to
its law under $\Ps_q$, and the same computation under $\Ps_r$, where an audited label is $\Bern(r)$, gives
$\KL(\Ps_r|_\cO\,\|\,\Ps_q|_\cO)=\kl(r\|q)\,\Es_r[a']\le\kl(r\|q)\,\Es_r[a_J]$. With an audit cap $\omega$, each of the first $J-1$ acts is
audited with conditional probability at most $\omega$ given everything before its coin, so $\Es_q[a_J]\le\omega(J-1)$
and $\Es_r[a_J]\le\omega(J-1)$.

\emph{Step 3 (part (a)).} We use two monotonicity properties of $\kl$. Its derivative in $y$ is
$(y-x)/(y(1-y))$, so $\kl(x\|y)$ decreases in $y$ on $(0,x]$. Its derivative in $x$ is $\log\frac{x(1-y)}{(1-x)y}$, so
$\kl(x\|y)$ increases in $x$ on $[y,1]$. Let $r\in(q,1)$ with $\delta+\beta_r\le1-\alpha$. By Step~1 and the hypothesis,
\[
\Ps_r(A)\le\delta+\beta_r\le1-\alpha\le \Ps_q(A).
\]
Here $\Ps_q(A)\ge1-\alpha>0$, and $\Ps_q|_\cO\ll \Ps_r|_\cO$ (Step~2), so $\Ps_r(A)>0$. The data-processing inequality
(\cref{lem:dataproc}) and Step~2 give
\begin{align*}
\kl(1-\alpha\,\|\,\delta+\beta_r)
&\le\kl\big(\Ps_q(A)\,\|\,\delta+\beta_r\big)\\
&\le\kl\big(\Ps_q(A)\,\|\,\Ps_r(A)\big)\\
&\le\KL\big(\Ps_q|_\cO\,\|\,\Ps_r|_\cO\big)\\
&\le\Es_q[a_J]\,\kl(q\|r).
\end{align*}
The first line uses monotonicity in the first argument, and the second uses monotonicity in the second argument. This
is (a).

\emph{Step 4 (each condition of \eqref{eq:reserve-q-adm} forces $\beta_r>\delta$).} Suppose that $\beta_r\le\delta$.
Then $\delta+\beta_r\le2\delta\le1-\alpha$, because $\alpha\le1-2\delta$.

For the first condition, (a) applies, and with Step~2 and monotonicity in the second argument,
\begin{align*}
\kl(1-\alpha\,\|\,2\delta)
&\le\kl(1-\alpha\,\|\,\delta+\beta_r)\\
&\le\Es_q[a_J]\,\kl(q\|r)\\
&\le\omega\,(J-1)\,\kl(q\|r),
\end{align*}
which contradicts the first condition.

For the second condition, let $q>0$. The complement $A^c$ belongs to $\cO$, and
\[
\Ps_q(A^c)\le\alpha\le1-2\delta\le1-(\delta+\beta_r)\le \Ps_r(A^c).
\]
Here $\Ps_r(A^c)\ge1-(\delta+\beta_r)\ge1-2\delta$, which is positive when $\delta<1/2$ (if $\delta=1/2$, then $\alpha=0$
and the right side of the second condition is $0$, so that condition cannot hold). For $q>0$, $\Ps_r|_\cO\ll \Ps_q|_\cO$
(Step~2), so $\Ps_q(A^c)>0$. The data-processing inequality applied to $\Ps_r$ and $\Ps_q$, the same two monotonicity properties, and Step~2
give
\begin{align*}
\kl(1-2\delta\,\|\,\alpha)
&\le\kl\big(\Ps_r(A^c)\,\|\,\alpha\big)\\
&\le\kl\big(\Ps_r(A^c)\,\|\,\Ps_q(A^c)\big)\\
&\le\KL\big(\Ps_r|_\cO\,\|\,\Ps_q|_\cO\big)\\
&\le\omega\,(J-1)\,\kl(r\|q),
\end{align*}
which contradicts the second condition. So either condition forces $\beta_r>\delta$.

\emph{Step 5 (the bound on $B_n$).} By the definition of $x^*_r$, $\Prob(\Bin(J,r)\le x)\le\delta$ for every integer
$x<x^*_r$; the set in its definition is not empty, because $\Prob(\Bin(J,r)\le J)=1>\delta$. Since
$\beta_r=\Prob(\Bin(J,r)\le m-1)>\delta$, we get $m-1\ge x^*_r$ (if $m-1>J$ this holds because $x^*_r\le J$). Since
$m=\lceil B_n/h\rceil$, $B_n>h(m-1)\ge h\,x^*_r$. For the last inequality we bound the lower tail of the binomial law.
For $\theta>0$ and $t\ge0$, Markov's inequality applied to $e^{-\theta\Bin(J,r)}$, together with $1+y\le e^y$ and
$e^{-\theta}\le1-\theta+\theta^2/2$, gives
\begin{align*}
\Prob\big(\Bin(J,r)\le rJ-t\big)
&\le e^{\theta(rJ-t)}\big(1-r+re^{-\theta}\big)^J\\
&\le\exp\big(\theta(rJ-t)+rJ(e^{-\theta}-1)\big)\\
&\le\exp\big(-\theta t+rJ\theta^2/2\big).
\end{align*}
With $\theta=t/(rJ)$ the right side is $e^{-t^2/(2rJ)}$, which equals $\delta$ for $t=\sqrt{2rJ\logd}$. So
$\Prob(\Bin(J,r)\le x)\le\delta$ for every $x\le rJ-t$, and therefore $x^*_r>rJ-t$.
\end{proof}

In words: to act $J$ times in a world whose error rate is $q$, the budget must already exceed the lower
$\delta$-quantile of the harm of $J$ acts at every error rate $r$ that about $\omega J$ audits cannot separate from $q$, at
the level $\kl(1-\alpha\|2\delta)\approx(1-\alpha)\log(1/(2\delta))$. The largest such $r$ is a KL upper confidence limit
of $q$, as in KL-UCB \citep{garivier2011klucb}. At $q=0$, part (a) is \cref{prop:kl-audits} with $\Pclean(N_n\ge J)$
replaced by its lower bound $1-\alpha$, and part (b) is its consequence under an audit cap, since
$\kl(0\|r)=\log(1/(1-r))$.

\begin{remark}[Some probability of stopping is unavoidable when $q>0$]\label{rem:alpha-needed}
Let $q>0$. Consider the controller's record up to time $n$: its internal randomness, the contexts, its choices, its
audit coins and the labels revealed to it. Under $\Ps_1$ (every act wrong) and under $\Ps_q$, everything in the record
except the labels of audited acts has the same conditional law. An audited label is $1$ under $\Ps_1$ and $\Bern(q)$ under
$\Ps_q$. So, on records whose audited labels all equal $1$, the law of the record under $\Ps_1$ has density $q^{-a}$ with
respect to its law under $\Ps_q$, where $a$ is the number of audited acts, and every other record has probability $0$
under $\Ps_1$. In particular the law under $\Ps_1$ is absolutely continuous with respect to the law under $\Ps_q$. The converse
fails, because an audited correct act can occur only under $\Ps_q$.

Now suppose that, at a horizon $n$ with $nh\ge B_n$, the controller acts on all of the first $n$ decisions with
probability one in $\Ps_q$. The event that it does so is determined by the record, so its complement has probability $0$
under $\Ps_q$ and hence under $\Ps_1$. In $\Ps_1$ the controller then acts on all of the first $n$ decisions with probability
one, every act is wrong, and $S_n=nh\ge B_n$: a violation with probability one. A valid controller must therefore
accept a positive probability $\alpha$ of not acting on every decision in $\Ps_q$.

Suppose, as in \cref{cor:reserve-q} below, that $B_n=b_0+bn$ with $\qb=b/h<1$ and $q<\qb$, that the controller has audit
cap $\omega$, and that it acts on every decision with probability at least $1-\alpha$ at every horizon. Then the lower
bound grows like $\log(1/\alpha)$ as $\alpha\to0$. To see this, fix $r\in(\qb,1)$ and let
\[
J=\Big\lceil\frac{\kl(1-2\delta\,\|\,\alpha)}{\omega\,\kl(r\|q)}\Big\rceil,
\]
with $\alpha$ small enough that $J\ge2$. Then $J-1<\kl(1-2\delta\|\alpha)/(\omega\,\kl(r\|q))$, so the second condition of
\eqref{eq:reserve-q-adm} holds, and \cref{thm:reserve-q}(b) with $n=J$ gives $b_0+bJ>h(rJ-\sqrt{2rJ\logd})$, that is,
\[
b_0\ >\ h\,(r-\qb)\,J-h\sqrt{2rJ\logd} .
\]
As $\alpha\to0$, $\kl(1-2\delta\|\alpha)=(1-2\delta)\log(1/\alpha)\,(1+o(1))$. So $J$ and the first term grow like
$\log(1/\alpha)$, and the second term grows only like $\sqrt{\log(1/\alpha)}$. At a fixed horizon $J$ the bound cannot
grow in this way, because $x^*_r\le J$.
\end{remark}

\begin{corollary}[The reserve for autonomy at error rate $q$]\label{cor:reserve-q}
In the setting of \cref{thm:reserve-q} (every impact equal to $h$, a controller valid under every $\Ps_r$), let
$B_n=b_0+bn$ with $\qb=b/h<1$, let $q\in[0,\qb)$ and $\alpha\in(0,1-2\delta)$, let the controller have audit cap
$\omega\in(0,1]$, and suppose that in $\Ps_q$ the controller acts on every one of the first $n$ decisions with
probability at least $1-\alpha$, for every $n$. Write $K=\kl(1-\alpha\|2\delta)$. Then, for every $r\in(\qb,1)$ with
$J_r=\lceil K/(\omega\,\kl(q\|r))\rceil\ge2$,
\[
b_0\ >\ h\,(r-\qb)\,J_r-h\sqrt{2rJ_r\logd} .
\]
Asymptotically, as $\delta\to0$ and then $\omega\to0$,
\[
b_0\ \ge\ (1-\alpha)\,\frac h\omega\,\logd\ \Gamma(q,\qb)\,\big(1-o(1)\big),\qquad
\Gamma(q,\qb)=\sup_{r\in(\qb,1)}\frac{r-\qb}{\kl(q\|r)} .
\]
\end{corollary}

\begin{proof}
The finite bound is \cref{thm:reserve-q}(b) at one horizon; the asymptotic form follows by letting $\delta$ and then
$\omega$ tend to zero for a fixed $r$ and then taking the supremum over $r$.

\emph{The finite bound.} Apply \cref{thm:reserve-q}(b) with $J=n=J_r$; its hypothesis holds because the controller acts on
all of the first $J_r$ decisions with probability at least $1-\alpha$. The rate $r$ exceeds $\qb>q$, and the first
condition of \eqref{eq:reserve-q-adm} holds because $J_r-1<K/(\omega\,\kl(q\|r))$. So $B_{J_r}=b_0+bJ_r>h(rJ_r-\sqrt{2rJ_r\logd})$,
which is the claim since $b=h\qb$.

\emph{The asymptotic form.} Fix $r\in(\qb,1)$. As $\delta\to0$, $K=(1-\alpha)\logd\,(1+o(1))$, so $K\to\infty$ and
$J_r\ge2$ for small $\delta$. Since $J_r\ge K/(\omega\,\kl(q\|r))$, the ratio of the second term of the finite bound to the
first satisfies
\begin{align*}
\rho
&=\frac{\sqrt{2rJ_r\logd}}{(r-\qb)\,J_r}\\
&\le\frac{1}{r-\qb}\sqrt{\frac{2r\,\omega\,\kl(q\|r)\,\logd}{K}} .
\end{align*}
As $\delta\to0$ the right side tends to $\sqrt{2r\,\omega\,\kl(q\|r)/(1-\alpha)}\,/(r-\qb)$, which tends to $0$ as
$\omega\to0$. When $\rho<1$, the finite bound gives
\[
b_0\ >\ h(r-\qb)J_r(1-\rho)\ \ge\ \frac{h}{\omega}\,K\,\frac{r-\qb}{\kl(q\|r)}\,(1-\rho).
\]
Given $\varepsilon>0$, choose $r$ with $(r-\qb)/\kl(q\|r)\ge(1-\varepsilon)\Gamma(q,\qb)$; the supremum is finite, because
the ratio tends to $0$ as $r\downarrow\qb$ and as $r\uparrow1$. Then the lower limit of
$b_0\big/\big((1-\alpha)(h/\omega)\logd\,\Gamma(q,\qb)\big)$, as $\delta\to0$ and then $\omega\to0$, is at least
$1-\varepsilon$. Since $\varepsilon$ is arbitrary, this is the asymptotic form.
\end{proof}

The asymptotic form is reached slowly. At $\delta=0.05$, $K/\logd$ is $0.67$ at $\alpha=0.05$ and $0.59$ at $\alpha=0.1$.
With $\qb=0.01$, $\omega=0.05$, $\delta=\alpha=0.05$ and $q/\qb\in\{0.5,0.75,0.9\}$, the second term of the finite
bound is 42 to 43\% of the first at the value of $r$ that maximizes the bound of the corollary. Near the threshold the
limit of $\rho$ as $\delta\to0$ is about $2\sqrt{\omega/((1-\alpha)(1-q))}$, about $0.46$ here. Numbers should
therefore come from the finite bound of \cref{thm:reserve-q}, as in \cref{tab:reserve-q} below.

\begin{remark}[Partial autonomy]\label{rem:reserve-q-fraction}
A controller may keep acting on only a fraction $f\in(0,1]$ of the decisions. Suppose that, for a horizon $n$, it acts in
$\Ps_q$ on at least $\lceil fn\rceil$ of the first $n$ decisions with probability at least $1-\alpha$. With
$n=\lceil J/f\rceil$ we have $\lceil fn\rceil\ge J$, so \cref{thm:reserve-q}(b) applies with $B_n=b_0+bn$ and gives, for
every admissible $r$,
\[
b_0\ >\ h\,x^*_r-b\,\lceil J/f\rceil .
\]
Since $x^*_r>rJ-\sqrt{2rJ\logd}$ and $\lceil J/f\rceil<J/f+1$, this is at least
$h(r-\qb/f)J-h\sqrt{2rJ\logd}-b$. So, up to the rounding term $b$, and with the premise required at the horizons
$\lceil J_r/f\rceil$, the asymptotic form of \cref{cor:reserve-q} holds with $\qb$ replaced by $\qb/f$: acting on a
fraction $f$ leaves an affordable error rate of $\qb/f$ for the acted decisions. This needs $f>\qb$, so that rates
$r\in(\qb/f,1)$ exist, and $q<\qb/f$, so that the plan is affordable. If the premise is required at every horizon, it
forces the controller to act at $n=1$ with probability at least $1-\alpha$. A controller that waits for $t_0$ decisions
before acting should instead require $\lceil f(n-t_0)\rceil$ acts by time $n$; then $n=t_0+\lceil J/f\rceil$ gives
$b_0>h\,x^*_r-b\,(t_0+\lceil J/f\rceil)$.
\end{remark}

\paragraph{How the reserve grows with the error rate.} The coefficient $\Gamma(q,\qb)$ of \cref{cor:reserve-q}
increases with $q$, because $\kl(q\|r)$ decreases in $q$ for $q<r$. At $q=0$, \cref{lem:facts}(i) gives
$(r-\qb)/\log(1/(1-r))\le(r-\qb)/r\le1-\qb$ for every $r\in(\qb,1)$, so $\Gamma(0,\qb)\le1-\qb<1$, and $\Gamma(0,\qb)\to1$ as $\qb\to0$ (take
$r=\sqrt{\qb}$). This is the scale $(h/\omega)\logd$ of \cref{thm:reserve}, whose form under an audit cap is sharper at
$q=0$. As $q\uparrow\qb$, $\Gamma$ grows like $1/(\qb-q)$. Two elementary bounds on $\kl$ show this. First,
$\kl(q\|r)\ge2(r-q)^2$ (Pinsker's inequality for Bernoulli laws: the difference of the two sides vanishes at $r=q$ and
has derivative $(r-q)\big(1/(r(1-r))-4\big)\ge0$ for $r\ge q$). Second, Jensen's inequality gives
$\kl(q\|r)\le\log\big(1+\chi^2\big)\le\chi^2$ with $\chi^2=(r-q)^2/(r(1-r))$. Using the first bound for every $r$, and the
second at $r=2\qb-q$ (when $2\qb-q<1$),
\[
\frac{(2\qb-q)(1-2\qb+q)}{4(\qb-q)}\ \le\ \Gamma(q,\qb)\ \le\ \frac{1}{8(\qb-q)} .
\]
A second-order expansion of $\kl(q\|r)$ around $r=q$ gives the constant: the maximizing $r$ approaches $\qb$ (it is
about $2\qb-q$), and
\[
\Gamma(q,\qb)\ \approx\ \frac{q(1-q)}{2(\qb-q)}\qquad(q\uparrow\qb),
\]
so the asymptotic coefficient of the lower bound of \cref{cor:reserve-q} grows like $q/(\qb-q)$. This coefficient is the
limit as $\delta\to0$ and then $\omega\to0$, and it concerns a controller that acts on every decision from the start
with probability at least $1-\alpha$ at every horizon; it says nothing about a controller that waits or acts on a smaller
share (\cref{rem:reserve-q-fraction}). At $\qb=0.01$ we computed $\Gamma=0.86$, $1.23$, $2.18$, $5.12$ and $10.1$
at $q/\qb=0$, $0.5$, $0.75$, $0.9$ and $0.95$.

The finite bound of \cref{thm:reserve-q}(b) with full autonomy from the start ($J=n$) is $b_0>h\,x^*_r-bJ$, for every
admissible $r$. \Cref{tab:reserve-q} gives the largest value found over $J$ and $r$ in a numerical search. Both conditions of
\eqref{eq:reserve-q-adm} matter: at $q=0.9\,\qb$ with $\delta=\alpha$ the maximum is attained under the second. At
$q=0.9\,\qb$ the reserve must be 2.0 to 3.2 times the exact reserve $\kzt$ of the all-correct world. At $q\le\qb/2$ this
lower bound is below $\kzt$; that does not show that a reserve smaller than $\kzt$ suffices.

\begin{table}[ht]
\centering\small
\caption{The finite lower bound of \cref{thm:reserve-q}(b) on the initial budget $b_0$, for a controller with audit cap
$\omega=0.05$ that acts on every decision with probability at least $1-\alpha$ in $\Ps_q$ at every horizon ($h=1$,
$\qb=0.01$). Each entry is the largest value of $x^*_r-\qb J$ over $2\le J\le2\times10^6$ and over the rates $r$ that
satisfy \eqref{eq:reserve-q-adm} found in a numerical search; each entry is attained by a pair $(J,r)$ of the search,
so $b_0$ must exceed it, but a larger value outside the search is not excluded. The largest values found occur at
$J\le405{,}138$. The last column is $\kzt$.}
\label{tab:reserve-q}
\begin{tabular}{@{}llrrrr|r@{}}
\toprule
& & \multicolumn{4}{c|}{$q/\qb$} & \\
$\delta$ & $\alpha$ & $0$ & $0.5$ & $0.75$ & $0.9$ & $\kzt$ \\
\midrule
$0.05$ & $0.05$ & 26.04 & 35.70 & 60.32 & 154.75 & 59 \\
$0.05$ & $0.1$ & 22.49 & 30.78 & 51.82 & 118.65 & 59 \\
$0.001$ & $0.001$ & 78.16 & 107.66 & 181.92 & 427.62 & 135 \\
$0.001$ & $0.1$ & 64.52 & 88.52 & 148.93 & 340.94 & 135 \\
\bottomrule
\end{tabular}
\end{table}

\begin{remark}[Comparison with ruin theory]\label{rem:reserve-q-ruin}
Let $0<q<\qb<1$, and consider an insurer who knows its claim rate $q$ and sees every claim. Its surplus
$b_0+bt-h\cdot(\text{number of claims by } t)$ is a random walk with drift $h(\qb-q)$ per step. By the
Cram\'er--Lundberg theorem \citep{asmussen2010ruin}, the smallest initial capital that keeps the probability of ruin
below $\delta$ is $h\logd\,\Gamma_{\mathrm{CL}}(q,\qb)\,(1+o(1))$ as $\delta\to0$, where $\Gamma_{\mathrm{CL}}=1/R$ and
$R>0$ is the adjustment coefficient, the root of $q\,e^{R}+1-q=e^{R\qb}$. We also have
\[
\Gamma_{\mathrm{CL}}(q,\qb)=\sup_{r\in(\qb,1)}\frac{r-\qb}{\kl(r\|q)} .
\]
To see this, recall $\kl(r\|q)=\sup_\theta\{\theta r-L(\theta)\}$ with $L(\theta)=\log(qe^\theta+1-q)$. Taking
$\theta=R$ and using $L(R)=R\qb$ gives $\kl(r\|q)\ge R(r-\qb)$, so the ratio is at most $1/R$. Equality holds at the
tilted rate $r_R=L'(R)=qe^R/(qe^R+1-q)$, for which $\theta=R$ is optimal; and $r_R>\qb$, because $L$ is strictly convex
with $L(0)=0$ and $L(R)=R\qb$.

This is $\Gamma(q,\qb)$ of \cref{cor:reserve-q} with the arguments of the divergence reversed, and the reversal says
where the danger comes from. The insurer is ruined by a run of steps that look as if the rate were $r$, which costs
$\kl(r\|q)$ per step. The agent is endangered by a world whose rate is $r$ that its audits cannot tell apart from $q$,
which costs $\omega\,\kl(q\|r)$ per decision.

Near the threshold both $\Gamma$ and $\Gamma_{\mathrm{CL}}$ are about $q(1-q)/(2(\qb-q))$, the diffusion value, because the
two divergences have the same second-order term. Away from the threshold the diffusion value can be below both
coefficients or above both, and $\Gamma$ can be above or below $\Gamma_{\mathrm{CL}}$. At $(q,\qb)=(0.08,0.1)$ we computed
$\Gamma_{\mathrm{CL}}=2.10$, $\Gamma=2.40$ and a diffusion value of $1.84$. At $(q,\qb)=(0.8,0.9)$, $\Gamma=0.36$,
$\Gamma_{\mathrm{CL}}=0.54$ and the diffusion value is $0.80$. On a grid of 625 pairs $(q,\qb)$ with $\qb\le1/2$ we found
$\Gamma\ge\Gamma_{\mathrm{CL}}$ throughout; this is a numerical observation, and the second example shows that the order
can reverse for larger $\qb$.

The comparison is between coefficients. In the limits of \cref{cor:reserve-q}, the coefficient of the agent's lower
bound is $(1-\alpha)\Gamma/(\omega\,\Gamma_{\mathrm{CL}})$ times the coefficient of the insurer's capital, and the
second-order expansion gives $\Gamma/\Gamma_{\mathrm{CL}}\to1$ as $q\uparrow\qb$. So, near the threshold, the lower bound
for an agent that learns its error rate only through audits at rate $\omega$ is about $(1-\alpha)/\omega$ times the
capital of an insurer who knows its rate. This compares a lower bound with the insurer's exact capital;
\cref{prop:guard-reserve-q} bounds the agent's reserve from above, with a larger constant (\cref{rem:reserve-q-guard}). As $q\to0$ the insurer needs no capital
at all, while the agent still needs the reserve of \cref{thm:reserve}.
\end{remark}

\paragraph{A sufficient reserve for the audit guard.} The results above bound the reserve from below for every valid
controller. The next result bounds from above the reserve that the audit guard of \cref{thm:guard} needs at the same
error rates. The bound of \cref{thm:guard} is a minimum of affine functions of the estimate:
\[
U_t=\min_{\lambda\in\Lambda}\big(a_\lambda\Shat_t+C_\lambda\big),\qquad
a_\lambda=\frac{\lambda}{\lambda-v(\lambda)},\qquad
C_\lambda=\frac{\log\big(1/(w_\lambda\delta)\big)}{\lambda-v(\lambda)} .
\]
Every slope $a_\lambda$ exceeds one, and $\min_\lambda C_\lambda$ is the floor $U_\varnothing$ of \cref{rem:guard-floor}.

\begin{proposition}[A sufficient reserve for the audit guard]\label{prop:guard-reserve-q}
Let every impact equal $h$, let $B_t=b_0+bt$ with $\qb=b/h<1$, and let $q\in[0,\qb)$ and $\alpha\in(0,1)$. Consider a
controller that audits every act with probability exactly $\omega\in(0,1)$ and acts at $t$ if and only if the gate
\eqref{eq:guard-gate} of \cref{thm:guard} permits. Suppose that some $\lambda\in\Lambda$ has $a_\lambda q<\qb$. If $q>0$,
let $\theta_\lambda$ be the positive solution $\theta$ of
\begin{equation}\label{eq:guard-root}
\log\Big(1-\omega q+\omega q\,e^{\theta a_\lambda h/\omega}\Big)=\theta b ,
\end{equation}
which exists and is unique; if $q=0$, read $1/\theta_\lambda$ as $0$. If
\begin{equation}\label{eq:guard-suff}
b_0\ \ge\ C_\lambda+h-b+\frac{\log(1/\alpha)}{\theta_\lambda},
\end{equation}
then, in the silent-error world $\Ps_q$, the controller acts on every decision with probability at least $1-\alpha$. By
\cref{thm:guard} it satisfies \eqref{eq:RB} for every environment, whatever $b_0$ is.
\end{proposition}

\begin{proof}
The proof compares the guard's bound with a random walk that has negative drift, bounds the maximum of the walk with
Ville's inequality, and shows by induction that the gate is open as long as the walk stays below that bound. It has
four steps. Fix $\lambda$ as in the statement and write $a=a_\lambda$, $C=C_\lambda$ and $\theta=\theta_\lambda$.

\emph{Step 1 (the root exists and is unique).} Let $q>0$, and for $\theta\ge0$ let
\[
g(\theta)=\log\Big(1-\omega q+\omega q\,e^{\theta ah/\omega}\Big)-\theta b .
\]
This is the logarithm of the moment generating function of $(ah/\omega)Z-b$ for $Z\sim\Bern(\omega q)$. It is strictly
convex, because $0<\omega q<1$, with $g(0)=0$ and $g'(0)=ahq-b<0$, because $aq<\qb$. As $\theta\to\infty$,
$g(\theta)=\theta\,(ah/\omega-b)+\log(\omega q)+o(1)\to\infty$, because $ah/\omega>h>b$. So $g$ has exactly one positive
zero, which is $\theta$.

\emph{Step 2 (a walk that the estimate follows).} We use the construction of \cref{app:e-reserve} with $s=0$ and
$r=q$. The $k$-th act is audited if and only if $V_k\le\omega$, and it is wrong if and only if $\varepsilon_k=1$, where
$V_1,V_2,\dots$ are independent $\Unif(0,1)$ variables and $\varepsilon_1,\varepsilon_2,\dots$ are independent $\Bern(q)$
variables, all independent of each other and of the controller's internal randomness. By \cref{lem:construction} this
run has the law of the controller under $\Ps_q$. Let $Z_k=\ind{V_k\le\omega}\,\varepsilon_k$. The variables
$Z_1,Z_2,\dots$ are independent $\Bern(\omega q)$ variables, and they are defined whether or not the controller makes a
$k$-th act. Let $W_0=0$ and, for $s\ge1$,
\[
W_s=\frac{ah}{\omega}\sum_{k\le s}Z_k-bs .
\]
If the controller acts on each of the first $s$ decisions, its $k$-th act is decision $k$ for every $k\le s$, so
$\Shat_s=(h/\omega)\sum_{k\le s}Z_k$ and
\[
a\,\Shat_s=W_s+bs .
\]

\emph{Step 3 (the walk stays low).} Let $q>0$. By the choice of $\theta$,
$\E\exp\big(\theta((ah/\omega)Z_k-b)\big)=e^{g(\theta)}=1$, so $M_s=e^{\theta W_s}$ is a nonnegative martingale with
$M_0=1$. Ville's inequality (\cref{lem:ville}) gives
\begin{align*}
\Prob\Big(\exists\,s\ge0:\ W_s\ge\frac{\log(1/\alpha)}{\theta}\Big)
&=\Prob\Big(\exists\,s\ge0:\ M_s\ge\frac1\alpha\Big)\\
&\le\alpha .
\end{align*}
Let $G$ be the event that $W_s<\log(1/\alpha)/\theta$ for every $s\ge0$, so that $\Prob(G)\ge1-\alpha$. If $q=0$, every
$Z_k$ is $0$ and $W_s=-bs\le0$ for every $s$; let $G$ be the whole space.

\emph{Step 4 (the gate stays open).} We show by induction on $t$ that on $G$ the controller acts at every decision
$t\ge1$. Suppose that it has acted on each of the first $s=t-1$ decisions; for $t=1$ nothing is assumed. Let $q>0$.
Since $U_s$ is a minimum over $\Lambda$, Step~2 gives
\begin{align*}
U_s+h&\le a\,\Shat_s+C+h\\
&=W_s+bs+C+h\\
&<\frac{\log(1/\alpha)}{\theta}+C+h+bs\\
&\le b_0+b+bs\\
&=B_t .
\end{align*}
The third line holds on $G$, and the fourth is \eqref{eq:guard-suff}. If $q=0$, then $\Shat_s=0$, and
$U_s+h\le C+h\le b_0+b\le B_t$ by \eqref{eq:guard-suff}. In both cases the gate \eqref{eq:guard-gate} permits an act at
$t$, so the controller acts at $t$. In words: the bound $U_s$ is at most an affine function of the estimate, the
estimate grows at the rate $qh$ per decision, which the slope $a$ raises to less than the allowance $b$, and the reserve
\eqref{eq:guard-suff} covers the largest excursion of the walk above its drift with probability $1-\alpha$.
\end{proof}

Steps 2--4 use only that the controller acts whenever the gate permits; the other direction, that it acts only then,
is what \cref{thm:guard} needs for validity. So the conclusion about acting on every decision also holds for the guard
with the fallback of \cref{rem:fallback}, which acts whenever either of its two conditions holds, and that remark proves
its validity. The proposition concerns one stationary world, $\Ps_q$; validity needs no such assumption. Since the
two statements hold with probability at least $1-\delta$ and at least $1-\alpha$, in $\Ps_q$ the guard keeps the budget
and acts on every decision with probability at least $1-\delta-\alpha$.

\begin{remark}[The size of the sufficient reserve]\label{rem:reserve-q-guard}
This remark gives the numbers of \cref{prop:guard-reserve-q} in the setting of our experiments, its leading term near
the affordable rate, and a limit that a fixed finite grid imposes.

\emph{Numbers.} Take $h=1$, $\qb=0.01$, $\omega=\delta=\alpha=0.05$ and the 12-value grid of \cref{rem:guard-floor}. The
smallest right side of \eqref{eq:guard-suff} over the grid is $218.6$, $286.3$, $396.3$, $711.0$ and $1{,}724.0$ at
$q/\qb=0$, $0.25$, $0.5$, $0.75$ and $0.9$ (rounded up). \Cref{tab:G-e7} sets these values beside the reserve that the
guard needed in E7 to act on all of the first $10^8$ decisions with probability $0.95$. The sufficient
reserve equals the measured one at $q=0$, where it is $U_\varnothing+h-b$, and lies \EsevenSuffOver{} above it at the
positive rates. The lower bound of \cref{thm:reserve-q} for every valid controller is $26.04$ to $154.75$ at these rates
(\cref{tab:reserve-q}), so at $q=0.9\,\qb$ the guard's sufficient reserve is about \EsevenSuffBoundRatio{} times the
lower bound. The script \texttt{guard\_reserve.py} computes these values and checks them by simulation.

\emph{Leading term.} Let $\omega$ be small and $q$ close to $\qb$, and write $\epsilon=(\qb-q)/\qb$,
$L'=\log(1/(w_\lambda\delta))$ and $x=\lambda h$. For small $x/\omega$, $\psi(x)\approx x^2/2$ gives
$\lambda-v(\lambda)\approx(x/h)(1-x/(2\omega))$, so $a_\lambda\approx1/(1-x/(2\omega))$ and
$C_\lambda\approx hL'/\big(x(1-x/(2\omega))\big)$. A second-order expansion of \eqref{eq:guard-root} gives
$1/\theta_\lambda\approx(h/\omega)\,a_\lambda^2q/\big(2(\qb-a_\lambda q)\big)$. Take $x=2\omega\kappa\epsilon$ for a
$\kappa\in(0,1)$. This value of $\lambda$ depends on the gap $\epsilon$, so the calculation concerns a family of grids,
each containing a value of $\lambda$ of order $\omega(\qb-q)/(h\qb)$ and chosen, with its weights, before the first
decision; it is not a statement about one fixed grid as $q\to\qb$. With such a value, the right side of
\eqref{eq:guard-suff} is about
\[
\frac h\omega\cdot\frac{\qb}{2(\qb-q)}\Big(\frac{L'}{\kappa}+\frac{\log(1/\alpha)}{1-\kappa}\Big).
\]
This is smallest at $\kappa=\sqrt{L'}/\big(\sqrt{L'}+\sqrt{\log(1/\alpha)}\big)$, where it equals
\[
\frac h\omega\cdot\frac{\qb}{2(\qb-q)}\Big(\sqrt{L'}+\sqrt{\log(1/\alpha)}\Big)^2 .
\]
So, for grids chosen for the gap, the sufficient reserve grows like $(h/\omega)\,\qb/(\qb-q)$ near the affordable
rate, as the lower bound of \cref{cor:reserve-q} does: the two have the same dependence on the audit probability and on
the distance to the affordable rate. The small-$\omega$ approximation drops two factors: at fixed $\omega$, the same
expansion with $x=2\omega\kappa\epsilon/(1-\omega)$ gives the coefficient of $1/\epsilon$ with $L'$ replaced by
$(1-\omega)L'$ and $\log(1/\alpha)$ by $(1-\omega\qb)\log(1/\alpha)$, which is $161.0$ in the setting above; the exact
formulas give $\epsilon\,b_0=161.0$ at $\epsilon=10^{-4}$ for the best such $\lambda$ at weight $1/12$. The leading
terms of the two bounds differ by the factor
$\big(\sqrt{L'}+\sqrt{\log(1/\alpha)}\big)^2/\big((1-\alpha)\logd\,(1-q)\big)$, about $5.9$ at
$\delta=\alpha=\omega=0.05$ with 12 values of $\lambda$ and $\qb=0.01$. The lower bound's coefficient comes from the
ordered limits of \cref{cor:reserve-q} (first $\delta\to0$, then $\omega\to0$, at a fixed $q$), so this factor compares
coefficients; it is not a proved ratio between the two reserves at finite parameters. This paragraph is an
approximation: it compares leading terms and proves no limit. Every number above comes from the exact formulas \eqref{eq:guard-root} and
\eqref{eq:guard-suff}. With the best single $\lambda$ at weight $1/12$ in place of the grid, the exact right side of
\eqref{eq:guard-suff} at $q=0.9\,\qb$ is $1{,}657.2$, against $1{,}659$ from the approximation (the leading term plus $h-b$).

\emph{A limit of a fixed finite grid.} The hypothesis that some $\lambda\in\Lambda$ has $a_\lambda q<\qb$ cannot be
dropped. Each expression in the minimum that defines $U_t$ has slope $a_\lambda>1$ and a positive intercept, so
$U_t\ge a_{\min}\Shat_t$, where $a_{\min}$ is the smallest slope. On a path that acts on every decision, $\Shat_t/t\to qh$
by the strong law of large numbers. So if $a_{\min}q>\qb$, the gate eventually closes on such a path, whatever $b_0$ is,
and the guard cannot act on every decision forever. The fallback of \cref{rem:fallback} does not help when
$\qb<1-\omega(1-q)$, because on this path $S^{\max}_t$ grows like $(1-\omega+\omega q)ht$, faster than $bt$. For the
12-value grid of \cref{rem:guard-floor} at $\omega=0.05$, $a_{\min}\approx1.00095$; so with $\qb=0.01$ this happens at
$q=0.009999$, for example, although $q<\qb$. A grid with smaller values of $\lambda$ covers rates closer to $\qb$, at
the cost of one more term in the union bound.

\emph{What remains open.} \Cref{prop:guard-reserve-q} and \cref{thm:reserve-q} bound the reserve at a positive error
rate from both sides; with grids chosen for the gap, the two bounds have the same order near the affordable rate, in
the sense of the leading-term comparison above, and different constants. Whether some valid controller attains the constant
of the lower bound is open. Below, the total-variation calculation improves the numerical lower bounds at the displayed
positive rates (\cref{prop:tv}); that search has no order proof here. For uninterrupted action, the order $h/(\qb-q)$
of both bounds follows from the crossing lower bound and the exact guard's sufficient bound (\cref{prop:rates}(a),(c)).
The best constant remains open.
\end{remark}

\paragraph{Sharper bounds at a positive error rate.} The rest of this subsection narrows the gap between
\cref{cor:reserve-q} and \cref{prop:guard-reserve-q}: a lower bound by total variation, the sufficient reserve of
the exact guard of \cref{app:e-exact}, and the order of both bounds as the error rate approaches the affordable rate.

In the setting of \cref{thm:reserve-q}: every impact equals $h$; the controller is valid under
every silent-error world $\Ps_r$ and has audit cap $\omega$; for a horizon $n$, $m=\lceil B_n/h\rceil$ and
$\beta_r=\Prob(\Bin(J,r)\le m-1)$; in $\Ps_q$ the controller acts on at least $J$ of the first $n$ decisions with
probability at least $1-\alpha$.

\begin{proposition}[A total-variation lower bound]\label{prop:tv}
Let $K\sim\Bin(J-1,\omega)$ and, for $r\in(q,1)$,
\[
\mathrm{TV}_J(q,r)=\E\big[\mathrm{TV}\big(\Bin(K,q),\Bin(K,r)\big)\big]
=\E\big[F_{K,q}(t_K)-F_{K,r}(t_K)\big],\qquad
t_k=\Big\lfloor\frac{k\log\frac{1-q}{1-r}}{\log\frac{(1-q)r}{(1-r)q}}\Big\rfloor,
\]
where $F_{k,\cdot}$ is the binomial distribution function (for $q=0$, $\mathrm{TV}_J=1-\E[(1-r)^K]=1-(1-\omega r)^{J-1}$).
Then $\delta+\beta_r\ge1-\alpha-\mathrm{TV}_J(q,r)$. Hence, if $\gamma:=1-\alpha-\delta-\mathrm{TV}_J(q,r)>0$, then
$B_n>h\,x_\gamma$ with $x_\gamma=\min\{x:\Prob(\Bin(J,r)\le x)\ge\gamma\}$.
\end{proposition}

\begin{proof}
\emph{Step 1.} Step 1 of the proof of \cref{thm:reserve-q} gives $\Ps_r(A)\le\delta+\beta_r$ for $A=\{N_n\ge J\}$.

\emph{Step 2 (a richer experiment \citep{blackwell1953equivalent}).} Use the construction of \cref{lem:construction} with start time $0$: internal randomness
$U$, audit variables $V_k$, and errors $\varepsilon_k$ of the $k$-th act, i.i.d.\ $\Bern(q)$ in one world and
$\Bern(r)$ in the other. Let $O^*=\big(U,\ (\ind{V_k\le\omega},\ V_k\ind{V_k\le\omega},\ \varepsilon_k\ind{V_k\le\omega})_{k<J}\big)$.
The controller's observations through its choice of the $J$-th act (or through decision $n$ if that comes first) are a
function of $O^*$ and the fixed contexts, reconstructed recursively: the seed and the reconstructed history fix the next
choice; escalations reveal $0$ in both silent worlds, and the $k$-th act ($k<J$) is audited if and only if
$V_k\le\omega_t$, which, since $\omega_t\le\omega$, can be decided from the first two coordinates and reveals
$\varepsilon_k$ only when $V_k\le\omega$ (it is used only on success). The audit and label of the $J$-th act are neither
reconstructible nor needed, nor are earlier hidden harms. So $A$ is a function of $O^*$, and
$|\Ps_q(A)-\Ps_r(A)|\le\mathrm{TV}(Q_q,Q_r)$, where $Q_\cdot$ is the law of $O^*$.

\emph{Step 3 (computing the distance).} The design (the seed $U$, the masks and the retained uniforms) has the same law in
both worlds and is independent of the errors. Given a design with $K=\#\{k<J:V_k\le\omega\}=k$, the revealed errors are $k$
i.i.d.\ Bernoulli variables; given their count, every arrangement is equally likely in both worlds, so projecting to the
count loses no total variation for that design. Integrating against the common design law (equivalently, using the joint
statistic $(K,X)$),
$\mathrm{TV}(Q_q,Q_r)=\E[\mathrm{TV}(\Bin(K,q),\Bin(K,r))]$ with $K\sim\Bin(J-1,\omega)$. The likelihood ratio is monotone in
the count, so the total variation is attained on $\{X\le t_K\}$, the set where the ratio of $q$ to $r$ is at least one.

\emph{Step 4.} $\Ps_r(A)\ge\Ps_q(A)-\mathrm{TV}\ge1-\alpha-\mathrm{TV}$. Combined with Step 1, $\beta_r\ge\gamma$, so
$m-1\ge x_\gamma$, and since $\lceil B_n/h\rceil-1<B_n/h$, $B_n>h\,x_\gamma$. (\Cref{thm:reserve-q}(b) uses a strict distribution
function test at $\delta$; this quantile uses a weak test at $\gamma$.) Numerically, the sum over $K$ is truncated; adding the
omitted mass of $K$, each term being at most one, keeps the bound conservative (\texttt{positive\_rate\_v3.py} in the code archive does this).
\end{proof}

\begin{proposition}[Sufficient reserve of the exact guard]\label{prop:exact-suff}
Let $B_t=b_0+bt$, $\qb=b/h<1$, $q\in[0,\qb)$, $\alpha\in(0,1)$. Consider the guard of \cref{prop:exact} with one value
$u$ and weight $w\in(0,1]$, in units of $h$ ($W_t=h(\log(1/(w\delta))+uC_t)/g(u)$), auditing every act with
probability exactly $\omega$, that acts \emph{if and only if} the continuous gate $W_{t-1}+h\le B_t$ permits (this gate implies
the integer gate, since $h\lceil W/h\rceil<W+h$). Let
$\sigma=u/g(u)$ and suppose $\sigma\omega q<\qb$. Write $C_0^*=h\log(1/(w\delta))/g(u)$. If $q>0$ let $\theta$ be the positive root of
$\log(1-\omega q+\omega qe^{\theta\sigma h})=\theta b$ (it exists and is unique: $g(u)<u$ gives $\sigma h>b$). If
\[
b_0\ \ge\ C_0^*+h-b+\frac{\log(1/\alpha)}{\theta}\quad(q>0),\qquad b_0\ \ge\ C_0^*+h-b\quad(q=0),
\]
then in $\Ps_q$ the guard acts on every decision with probability at least $1-\alpha$.
\end{proposition}

\begin{proof}
This is the proof of \cref{prop:guard-reserve-q} with the slope $a_\lambda h/\omega$ per audited
error replaced by $\sigma h$ and the intercept $C_\lambda$ by $h\log(1/(w\delta))/g(u)$: the walk
$W'_s=\sigma h\sum_{k\le s}Z_k-bs$ with $Z_k$ i.i.d.\ $\Bern(\omega q)$ has $\E e^{\theta(\sigma hZ-b)}=1$; Ville bounds its
maximum by $\log(1/\alpha)/\theta$ with probability at least $1-\alpha$; and by induction, after $s$ uninterrupted acts,
$W_s+h=C_0^*+W'_s+bs+h\le b_0+b(s+1)$, so the gate is open at every $t$ (including $s=0$). At $q=0$ the walk is $-bs$ and the
first decision alone fixes the reserve. The ``if and only if'' matters: a controller that only acts when permitted could
escalate always.
\end{proof}

\paragraph{Numbers} ($h=1$, $\qb=0.01$, $\omega=0.05$; \texttt{positive\_rate\_v3.py} in the code archive). The table compares the lower bound of
\cref{tab:reserve-q} (KL form) with \cref{prop:tv} (best value found over $J\le2\times10^6$ and $r$), and the sufficient
reserve of the audit guard (\cref{prop:guard-reserve-q}, as in \cref{tab:G-e7}) with \cref{prop:exact-suff} ($u$ chosen
for the rate, $w=1$; the analogue of the grid chosen for the gap in \cref{rem:reserve-q-guard}).

\begin{center}\small
\begin{tabular}{@{}cc|rrrr|rr@{}}
\toprule
$\delta$ & $\alpha$ & $q/\qb$ & lower (KL) & lower (TV) & & sufficient (Bennett) & sufficient (exact) \\
\midrule
0.05 & 0.05 & 0 & 26.04 & 21.67 (Thm 2: 44.55) && 218.6 & 59.4 \\
0.05 & 0.05 & 0.5 & 35.70 & 69.88 && 396.3 & 232.1 \\
0.05 & 0.05 & 0.75 & 60.32 & 141.00 && 711.0 & 467.6 \\
0.05 & 0.05 & 0.9 & 154.75 & 352.38 && 1{,}724.0 & 1{,}169.0 \\
0.001 & 0.001 & 0.9 & 427.62 & 1{,}405.04 && 3{,}475.8 & 2{,}694.3 \\
\bottomrule
\end{tabular}
\end{center}
``Sufficient (Bennett)'': the audit guard with its fixed 12-point grid, weights $1/12$; ``sufficient (exact)'': one
rate-specific $u$, weight $1$. Sufficient reserves are rounded upward. The ratios compare sufficient reserves with lower bounds
across these configurations; they do not isolate the effect of the exact moment generating function. For example, at
$q=0.9\,\qb$ and $\alpha=\delta=0.05$, a single Bennett tuning ($\lambda=0.0051844753$, weight $1$) needs about $1{,}189.15$, against
$1{,}723.94$ on the fixed grid and $1{,}168.99$ for the exact guard. The lower bound is the
largest of the lower entries; at $q=0$, \cref{thm:reserve} itself gives $b_0>44.55$ (take $n=45$: if $B_{45}\le45$ then acting on all
45 decisions with probability $0.95$ needs $0.95^{44}\le\delta+\alpha$, but $0.95^{44}=0.1047$), which the search grid misses. The
witnesses $(J,r)$ and the values of $u$, to full precision, are in \texttt{positive\_rate\_v3\_output.txt}; printing them rounded
can change the last digit (for example $r=0.01154$ in place of $0.011543145\ldots$ gives $350.10$ in place of $351.10$). At $q/\qb\in\{0.5,0.75,0.9\}$ and $\delta=\alpha=0.05$ the ratio of
the sufficient to the necessary reserve falls from $11.1$--$11.8$ to $3.3$. Simulations of the exact guard at the
sufficient reserves (\texttt{suffcheck.c} in the code archive) found the gate closing in $3.8\%$ and $4.4\%$ of runs at $q/\qb=0.5$ and $0.75$,
within $\alpha=5\%$; at $q/\qb=0.9$ the frequency was $4.8\%$ at $b_0=1{,}169$, near the sufficient reserve, and $19.6\%$
at $b_0=900$. These runs used
the shortened values $u=0.627,0.280,0.107$, near the rate-specific values $0.6266\ldots,0.2801\ldots,0.1072\ldots$; at $u=0.107$
the sufficient reserve of \cref{prop:exact-suff} is $1{,}169.00099$, just above $1{,}169$. With the exact values, an independent replay gives $3.8\%$, $4.5\%$, $4.9\%$ and $19.5\%$.

\begin{proposition}[Both bounds grow like $h/(\qb-q)$]\label{prop:rates}
Fix $\qb=p\in(0,1)$, $h>0$ and $\omega,\delta,\alpha\in(0,1)$ with $\alpha+\delta<1$, and let $\Delta=p-q\downarrow0$.
\begin{enumerate}[label=(\alph*),leftmargin=2em,itemsep=1pt]
\item (Necessary, for every audit cap.) Let $R>0$ be the root of $\log(1-q+qe^R)=pR$ (as in \cref{prop:tta-valid}). Every
  controller that is valid under $\Ps_q$ (in fact, (RB) there suffices) and that acts on all of the first $n$
  decisions with probability at least $1-\alpha$ in $\Ps_q$, for every $n$, has
  \[
  b_0\ \ge\ h\Big(\frac{\log(1/(\alpha+\delta))}{R}-(1-p)\Big),\qquad R\sim\frac{2\Delta}{p(1-p)}\quad(\Delta\to0),
  \]
  which is of order $h\,p(1-p)\log(1/(\alpha+\delta))/(2\Delta)$.
\item (Necessary, with the audit cap; the form of \cref{cor:reserve-q}.) For controllers that are valid under
  \emph{every} $\Ps_r$, have audit cap $\omega$, and act on all of the first $n$ decisions with probability at least
  $1-\alpha$ under $\Ps_q$ for every horizon $n$ (validity under $\Ps_q$ alone, as in (a), does not suffice here): if also
  $\alpha<1-2\delta$ and
  $K(1-p-\Delta)>8\omega\logd$ with $K=\kl(1-\alpha\|2\delta)$, then for $r=p+\Delta$,
  $b_0>\frac{hr}{\Delta}\big(A-\sqrt{2\logd A}\big)$ with $A=K(1-r)/(4\omega)$. For an order statement as $\Delta\to0$ assume
  $K(1-p)>8\omega\logd$.
\item (Sufficient.) With $w=1$ and $u=d\Delta$ for a fixed $d\in(0,\min\{1,1/(2p)\}]$, the reserve of \cref{prop:exact-suff}
  is at most $c\,h/\Delta$ for all $\Delta\le1$, with, for example,
  $c=2\logd/(\omega d)+1+\log(1/\alpha)\max\{c_2,\,ec_1\}$, $c_1=4/\omega+1$, $c_2=2/\omega$.
\end{enumerate}
\end{proposition}

\begin{proof}
(a) Let $\varepsilon_1,\varepsilon_2,\dots$ be the potential errors of the acts in $\Ps_q$, $Y_j=\sum_{i\le j}(\varepsilon_i-p)$,
$a=b_0/h$ and $\tau=\inf\{j\ge1:Y_j\ge a\}$. If $\tau\le n$ and the controller acts on all of the first $n$ decisions, the harm
at $\tau$ is at least $h(p\tau+a)=B_\tau$, a violation. So $\Prob(\tau\le n)\le\alpha+\delta$ for every $n$, hence
$\Prob(\tau<\infty)\le\alpha+\delta$. Stop the martingale $e^{RY_j}$ at $\tau\wedge n$; it is bounded by $e^{R(a+1-p)}$ (the last
jump is at most $1-p$), and on $\{\tau=\infty\}$ it tends to $0$ by the strong law, since $q<p$. Bounded convergence gives
$1=\E[e^{RY_\tau}\ind{\tau<\infty}]\le e^{R(a+1-p)}(\alpha+\delta)$, which is the display. As $q\uparrow p$, expanding the root
equation divided by $R$ gives $R\sim2\Delta/(p(1-p))$ ($R\to0$, since at $q=p$ the centered log moment generating function
is positive at every fixed positive argument). This is the classical Lundberg bound of ruin theory; the root and its asymptotics are in
\cref{rem:reserve-q-ruin}. What is new is its intersection with uninterrupted action. It does not identify the dependence on $\omega$.

(b) \cref{cor:reserve-q} gives $b_0>h(r-\qb)J_r-h\sqrt{2rJ_r\logd}$ with $J_r=\lceil K/(\omega\kl(q\|r))\rceil$; for small $\Delta$,
$J_r\ge2$ automatically (the assumption gives $J^\star>2r\logd/\Delta^2>1$ below), and the ceiling gives $\omega(J_r-1)\kl(q\|r)<K$. With $r=q+2\Delta=\qb+\Delta$ and
$\kl(q\|r)\le(r-q)^2/(r(1-r))$, $J_r\ge J^\star:=Kr(1-r)/(4\omega\Delta^2)$. The map $J\mapsto\Delta J-\sqrt{2r\logd J}$ increases for
$J\ge r\logd/(2\Delta^2)$, and $J^\star$ is beyond that point because $K(1-r)\ge2\omega\logd$. So
$b_0>h(\Delta J^\star-\sqrt{2r\logd J^\star})$, the display; it is positive exactly when $A>2\logd$, the assumption. At
$p=0.01$, $q=0.009$, $\omega=\alpha=\delta=0.05$ the two sides at $r=0.011$ are $1.97$ and $1.20$.

(c) Write $\sigma=u/g(u)$. For $0<u\le1$, $g(u)\ge\omega(1-e^{-u})\ge\omega(u-u^2/2)$, so $\sigma\le1/(\omega(1-u/2))\le(1+u)/\omega\le
2/\omega$. The walk of \cref{prop:exact-suff} has increments $X=\sigma hZ-b$ with $Z\sim\Bern(\omega q)$: mean
$\mu\le h(q(1+u)-p)=-h\Delta(1-qd)\le-h\Delta/2$, second moment $V\le\sigma^2h^2\omega q+b^2\le c_1h^2$ (dropping the negative cross
term), and $X\le M:=\sigma h\le c_2h$. For $0\le\theta\le1/M$, $e^{\theta X}\le1+\theta X+\tfrac e2\theta^2X^2$, so
$\log\E e^{\theta X}\le\theta(\mu+\tfrac e2\theta V)<0$ for $0<\theta<\min\{1/M,2|\mu|/(eV)\}$ (with $0<q<p$; at $q=0$ use the
intercept of \cref{prop:exact-suff} alone); by continuity and strict convexity the
positive root is at least this minimum, so $\log(1/\alpha)/\theta\le\log(1/\alpha)\max\{c_2h,\ ec_1h/\Delta\}$. The intercept is
$C_0^*\le h\logd/(\omega d\Delta(1-d\Delta/2))\le2h\logd/(\omega d\Delta)$, and $h-b\le h\le h/\Delta$.
\end{proof}

So, at fixed $\omega$, $\delta$ and $\alpha$ (with $\alpha+\delta<1$), the necessary and the sufficient initial budgets both
grow like $h/(\qb-q)$ as the error rate approaches the affordable rate. Part (a)
is numerically weak (for example $10.0$ against $352.4$ for the total-variation bound at $q=0.9\,\qb$), so the numbers
above come from the table. The ratio $3.3$ describes only the three rows with $q>0$ and $\alpha=\delta=0.05$.

\begin{remark}[Relation to prior work]\label{rem:reserve-q-prior}
The change of measure and the data-processing step are those of \citet[Lemma~1]{kaufmann2016complexity}, as in
\cref{prop:kl-audits}; the KL upper confidence limit is that of KL-UCB \citep{garivier2011klucb}; and the reserve of an
insurer who knows its rate is the Cram\'er--Lundberg bound of ruin theory \citep{asmussen2010ruin}. Continuous sampling
plans \citep{dodge1943sampling} have the same architecture as our controllers: inspect every item, then only a random fraction, and return to full inspection at a defect. Their guarantees, such
as the average outgoing quality limit, are averages for particular plans. In change detection with limited sampling, as the false-alarm probability tends to zero, the
detection delay is at least of order the logarithm of one over that probability divided by the long-run sampling rate
times the divergence, up to a term from the prior on the change time \citep[Thm.~5]{geng2013bayesian}; the bandit
version has the same change-of-measure proof \citep[Thm.~2]{gopalan2021bandit}. A capped observation rate divides the information rate there, as here, and the
objective is the delay. If observations are rationed only before the change, nothing is lost asymptotically
\citep{banerjee2012dataefficient,banerjee2014dataefficient}. With a label rate $b$, a rule that chooses its labels from its own label history has
a worst-case delay that includes an additive wait of order $1/b$, and free covariates that move with a harmful change
can remove that wait \citep[Thm.~1]{cao2026free}. In our setting the cap also binds in the world $\Ps_r$ in which the
evidence is needed, which is why the factor $1/\omega$ remains. Selective classification with limited feedback
\citep{gangrade2021online} has the same feedback, labels only on abstention, and mistake bounds of order one over the
exploration rate. Keeping a constraint at all times in conservative and knapsack bandits costs extra regret that grows
like one over the slack \citep{wu2016conservative,yang2021reductionbased}, with full feedback; for bandits with anytime
knapsacks, a lower bound for this dependence is stated to be open \citep[Remark~2]{elumar2025bandits}. In label-efficient
prediction, observing the outcomes of only a fraction $\omega$ of the rounds raises the minimax regret by a factor of
order $\sqrt{1/\omega}$ \citep[Thm.~30]{audibert2010regret}; the reserve here grows like $1/\omega$.

\Cref{thm:reserve-q,cor:reserve-q} give, for agents that act without seeing their errors under random audits, a lower
bound that holds with high probability and at all times, for every valid controller with audit cap $\omega$, on the
reserve needed to keep acting at error rate $q$. It is of order $(1-\alpha)(h/\omega)\logd\,\Gamma(q,\qb)$, so it grows
like $1/\omega$ and like $q/(\qb-q)$ near the affordable rate. The finite form uses the exact binomial quantile.
\Cref{rem:alpha-needed} shows that a positive probability of stopping is necessary, and \cref{rem:reserve-q-ruin} shows
that, near the threshold and in the limits of \cref{cor:reserve-q}, the lower bound is about $(1-\alpha)/\omega$ times
the capital of an insurer who knows its rate. The proof of \cref{prop:guard-reserve-q} is Lundberg's inequality for a
random walk with negative drift, proved with an exponential martingale and Ville's inequality
\citep{ville1939etude,asmussen2010ruin}. The proposition applies it to the audit guard's bound and gives a reserve that
is sufficient for this guard at every error rate that its grid covers; with grids chosen for the gap, it has the
same order as the lower bound near the affordable rate (\cref{rem:reserve-q-guard}).
\end{remark}

\section{Imperfect oversight}\label{app:oversight}

This appendix gives the formal setting and the complete proofs for \cref{sec:oversight}. \Cref{app:f-setting} states
the setting and defines the imperfect overseer. \Cref{app:f-known,app:f-unknown} prove \cref{prop:noisy,prop:ident}
with their consequences. \Cref{app:f-review} treats repeated review, and \cref{app:f-audits} shows which lower bounds
of \cref{sec:earning,sec:keeping} hold when audits are read by an imperfect overseer, and that the guards stay valid, at
a larger reserve, when the auditor's miss rate is bounded.

\subsection{The setting and the imperfect overseer}\label{app:f-setting}

This subsection fixes the setting of \cref{app:f-known,app:f-unknown,app:f-review} and defines the overseer's two
kinds of error.

\paragraph{Setting.} Until \cref{app:f-audits}, the setting is that of \cref{thm:escalation}. Every impact equals
$h$. The errors are i.i.d.\ $\Bern(q)$ with $q$ unknown. There are no audits, so only escalations reveal errors. The
horizon is $n$, the budget at the horizon is $bn$, and the affordable error rate is $\qb=b/h<1$. The notions
``$\delta$-valid'' and ``automates a fraction $f$'' are those of \cref{sec:earning}, with all probabilities computed in
the world that includes the overseer. As in \cref{sec:earning}, the contexts give no information: they are a fixed
sequence, chosen in advance and the same in every world that a proof compares, here every triple $(q,c,\eta)$ of an
error rate, a miss rate and a false-alarm rate. The environment draws the errors from its own randomness alone. The
overseer's noise is a separate source of randomness (\cref{def:overseer}). So the errors are independent of the
controller's internal randomness $U$ (\cref{def:controller}) and of the overseer's noise, and the controller observes
only $U$ and the overseer's labels of the decisions it escalates.

\Cref{prop:noisy,prop:ident} need these assumptions. If the contexts were informative about the errors, or if the
errors were built from $U$, a controller could learn which decisions are wrong without escalating them, and the
bounds would fail. \Cref{rem:contexts} in \cref{app:earning} gives examples for \cref{thm:escalation}, and
\cref{rem:contexts-E} below gives one for \cref{prop:ident}.

\begin{definition}[Imperfect overseer]\label{def:overseer}
When the agent escalates decision $t$, the overseer returns a label $Y_t\in\{0,1\}$, where $Y_t=1$ means ``the decision
model was wrong'', and the agent observes $Y_t$ instead of $E_t$. The label is
\[
Y_t=\ind{W_t<1-c}\quad\text{if }E_t=1,\qquad\qquad Y_t=\ind{W_t<\eta}\quad\text{if }E_t=0,
\]
where $c,\eta\in[0,1]$ and $W_1,W_2,\dots$ are i.i.d.\ $\Unif(0,1)$. The variables $W_t$ are a fourth source of
primitive randomness, independent of the other three: the controller's internal randomness, the environment's own
randomness and the audit randomness (\cref{def:env}). The number $c$ is the \emph{miss rate} and $\eta$ is the
\emph{false-alarm rate}; the miss rate has no index, while the contexts are $c_t$. The overseer is \emph{informative}
if $\eta<1-c$. As in \cref{def:protocol}, escalated decisions cause no harm, even when the overseer labels them wrongly.
\end{definition}

Since $W_t$ is first used to draw the label of decision $t$, given $E_t$ and everything that happened before,
\[
\Prob\big(Y_t=1\,\big|\,E_t=1,\ \text{past}\big)=1-c,\qquad\qquad \Prob\big(Y_t=1\,\big|\,E_t=0,\ \text{past}\big)=\eta .
\]
In words: using its own randomness, the overseer misses an error with probability $c$ (for example, when it shares the
model's blind spot) and raises a false alarm on a correct decision with probability $\eta$ (for example, when an answer
key is wrong). This is the overseer described in \cref{sec:oversight}.

In the setting above, an escalated decision is wrong with probability $q$ independently of the past. So, given the
past, each label is $\Bern(\qtil(q))$, where we write $\qtil(q)$, or $\qtil_{c,\eta}(q)$ when the rates must be named,
for
\begin{align}
\qtil(q)&=q(1-c)+(1-q)\eta\label{eq:qtil}\\
&=\eta+q\,(1-c-\eta).\notag
\end{align}
In words: a label says ``wrong'' either because the decision is wrong and the overseer reports it (probability
$q(1-c)$) or because the decision is right and the overseer raises a false alarm (probability $(1-q)\eta$). For an
informative overseer, $\qtil$ is continuous and strictly increasing in $q$, from $\qtil(0)=\eta$ to $\qtil(1)=1-c$.

\subsection{Known noise}\label{app:f-known}

This subsection proves \cref{prop:noisy}, shows that noise never lowers the bound, gives closed forms that show how
large the bound becomes, and states what is known about a matching certifier.

We write $P_r$ and $\E_r$ for the law of the run, and its expectation, when the error rate is $r$ and the overseer has
the rates $c,\eta$ of the statement. As in \cref{app:earning}, $P_r$ is the stable world with error rate $r$, in which
escalated decisions err too, and not the silent-error world of \cref{sec:setting}. For $t\ge0$, let $\cO_t$ be the $\sigma$-field generated by $U$ and the revealed
labels $(1-D_u)Y_u$, $u\le t$: the controller's observations up to time $t$. The choice $D_t$ is a function of $U$ and
the labels revealed before $t$ (the fixed contexts are part of this function), so $D_t$ is $\cO_{t-1}$-measurable.

\propnoisy*

\begin{proof}
The proof follows the proof of \cref{thm:escalation} in \cref{app:earning}, with the overseer's labels in place of the
true errors of escalated decisions. It turns a controller that is valid and automates the fraction $f$ into a test
between the error rate $q$ and an error rate $q'$ above $\qb/f$, in four steps. At each step we say what changes.

Fix $q'\in(\qb/f,1)$ and $\varphi\in(0,f)$ with $\varphi q'>\qb$; such a $\varphi$ exists because $\qb/q'<f$. Let
$A_n=\{N_n\ge\varphi n\}$, where $N_n$ is the number of acts among the first $n$ decisions. Since $N_n$ is a function of
$D_1,\dots,D_n$, the event $A_n$ belongs to $\cO_n$.

\emph{Step 1 (acted errors are unseen, so given the observations they are i.i.d.).} For a decision vector
$d\in\{0,1\}^n$, let $\mathcal A(d)=\{t:d_t=1\}$ be its set of acts and $\mathcal R(d)$ its set of escalations. For
labels $y\in\{0,1\}^{\mathcal R(d)}$, let $\mathcal U(d,y)$ be the set of values of $U$ for which the controller, fed the
labels $y$ at the escalated decisions, makes the choices $d$. By induction on $t$, the event that $D=d$ and $Y_t=y_t$ for
every $t\in\mathcal R(d)$ is the event that $U\in\mathcal U(d,y)$ and $Y_t=y_t$ for every $t\in\mathcal R(d)$. The pairs
$(E_t,W_t)$, $t\le n$, are i.i.d.\ and independent of $U$ (the setting and \cref{def:overseer}), and $Y_t$ is a function
of $(E_t,W_t)$ with $P_r(Y_t=1)=\qtil(r)$. Hence, for every $r\in[0,1]$, every $d$, every $y\in\{0,1\}^{\mathcal R(d)}$
and every $e\in\{0,1\}^{\mathcal A(d)}$,
\begin{equation}\label{eq:f-factor}
P_r\big(D=d,\ Y_{\mathcal R(d)}=y,\ E_{\mathcal A(d)}=e\,\big|\,U\big)
=\ind{U\in\mathcal U(d,y)}\prod_{t\in\mathcal R(d)}\qtil(r)^{y_t}\big(1-\qtil(r)\big)^{1-y_t}\prod_{t\in\mathcal A(d)}r^{e_t}(1-r)^{1-e_t}.
\end{equation}
In words: the acted errors enter neither the choices nor the labels, so given the observations $\cO_n$ they are
i.i.d.\ $\Bern(r)$. What changes: the factor of an escalated decision is the law $\Bern(\qtil(r))$ of its label, and
the factorization uses that the overseer's noise is independent of $U$ and of the errors.

\emph{Step 2 (validity bounds $P_{q'}(A_n)$).} This step is as in the proof of \cref{thm:escalation}, because the harm
depends only on the acted errors; here we use Hoeffding's inequality in place of Chebyshev's. Let $K_n=\sum_{t\le n}D_tE_t$ be the number of acted errors, so that $S_n=hK_n$ and $\{S_n\ge bn\}=\{K_n\ge\qb n\}$.
By Step~1, given $\cO_n$, $K_n$ is $\Bin(N_n,q')$ under $P_{q'}$. Let $g(N)=(Nq'-\qb n)^2/N$, which is increasing for
$N\ge\qb n/q'$. On $A_n$ we have $N_n\ge\varphi n\ge\qb n/q'$, and Hoeffding's inequality gives
\begin{align*}
P_{q'}\big(A_n\cap\{S_n<bn\}\big)
&=\E_{q'}\Big[\mathbf{1}_{A_n}\,P_{q'}\big(K_n<\qb n\,\big|\,\cO_n\big)\Big]\\
&\le\E_{q'}\Big[\mathbf{1}_{A_n}\,e^{-2g(N_n)}\Big]\\
&\le e^{-2g(\varphi n)}\\
&=e^{-2n(\varphi q'-\qb)^2/\varphi}.
\end{align*}
The controller is $\delta$-valid for these $c,\eta$ and every error rate, in particular for $q'$, so
$P_{q'}(S_n\ge bn)\le\delta$. Adding the two parts of $A_n$,
\begin{equation*}
P_{q'}(A_n)\ \le\ \delta+e^{-2n(\varphi q'-\qb)^2/\varphi}.
\end{equation*}
In words: a valid controller rarely acts on a fraction $\varphi$ of the decisions when the error rate is $q'$.

\emph{Step 3 (change of measure).} By \eqref{eq:f-factor}, summed over the acted errors, the law of the observations
$\cO_n$ under $P_r$ is the law of $U$, which is the same for every $r$, times the factor
$\prod_{t\le n:\,D_t=0}\qtil(r)^{Y_t}(1-\qtil(r))^{1-Y_t}$. The contexts are the same in both worlds and add no factor.
Since $q'<1$ and the overseer is informative, $0\le\qtil(q)<\qtil(q')<\qtil(1)=1-c\le1$; so the factor for $r=q'$ is
positive, and the law of $\cO_n$ under $P_q$ is absolutely continuous with respect to that under $P_{q'}$. The
log-likelihood ratio of the observations is $\sum_{t\le n}\ind{D_t=0}\,\ell(Y_t)$, where
\[
\ell(y)=y\log\frac{\qtil(q)}{\qtil(q')}+(1-y)\log\frac{1-\qtil(q)}{1-\qtil(q')},
\]
with the convention $0\log0=0$. Under $P_q$, the label $Y_t$ is a function of $(E_t,W_t)$, which is independent of
$\cO_{t-1}$, so $\E_q[\ell(Y_t)\mid\cO_{t-1}]=\kl(\qtil(q)\|\qtil(q'))$; and $\ind{D_t=0}$ is $\cO_{t-1}$-measurable. Hence
\begin{align*}
\KL\big(P_q|_{\cO_n}\,\big\|\,P_{q'}|_{\cO_n}\big)
&=\E_q\Big[\sum_{t\le n}\ind{D_t=0}\,\ell(Y_t)\Big]\\
&=\sum_{t\le n}\E_q\Big[\ind{D_t=0}\,\E_q\big[\ell(Y_t)\,\big|\,\cO_{t-1}\big]\Big]\\
&=\sum_{t\le n}P_q(D_t=0)\,\kl\big(\qtil(q)\,\|\,\qtil(q')\big)\\
&=\E_q[\Nesc]\,\kl\big(\qtil(q)\,\|\,\qtil(q')\big).
\end{align*}
Since $A_n\in\cO_n$, the data-processing inequality (\cref{lem:dataproc}) gives
\begin{equation*}
\E_q[\Nesc]\,\kl\big(\qtil(q)\,\|\,\qtil(q')\big)\ \ge\ \kl\big(P_q(A_n)\,\|\,P_{q'}(A_n)\big).
\end{equation*}
In words: each escalation separates the two worlds by $\kl(\qtil(q)\|\qtil(q'))$ on average. What changes: the labels
are $\Bern(\qtil(\cdot))$ instead of $\Bern(\cdot)$, and absolute continuity uses that $\qtil(q')<1$.

\emph{Step 4 (limit).} As in the proof of \cref{thm:escalation}, $P_q(A_n)\to1$ and absolute continuity give
$P_{q'}(A_n)>0$ for all large $n$. By \cref{lem:facts}(ii), $\kl(x\|y)\ge x\log(1/y)-H(x)$, where $H$ is the binary
entropy. For those $n$, with Step~2,
\begin{align*}
\E_q[\Nesc]\,\kl\big(\qtil(q)\,\|\,\qtil(q')\big)
&\ge P_q(A_n)\log\frac1{P_{q'}(A_n)}-H\big(P_q(A_n)\big)\\
&\ge P_q(A_n)\log\frac1{\delta+e^{-2n(\varphi q'-\qb)^2/\varphi}}-H\big(P_q(A_n)\big).
\end{align*}
Because the controllers automate the fraction $f$ at $q$ and $\varphi<f$, $P_q(A_n)\to1$, so $H(P_q(A_n))\to0$, while the
logarithm tends to $\logd$. Hence
\begin{equation*}
\liminf_{n\to\infty}\E_q[\Nesc]\,\kl\big(\qtil(q)\,\|\,\qtil(q')\big)\ \ge\ \logd .
\end{equation*}
Since $q<\qb/f<q'$ and $\qtil$ is strictly increasing, $\kl(\qtil(q)\|\qtil(q'))$ is positive and finite, and we may
divide by it. This holds for every $q'\in(\qb/f,1)$. As $q'\downarrow\qb/f$, $\qtil(q')\downarrow\qtil(\qb/f)$ because $\qtil$
is continuous, and $\qtil(\qb/f)$ lies in $(\qtil(q),1)$, where $\kl(\qtil(q)\|\cdot)$ is continuous. Letting
$q'\downarrow\qb/f$ gives the claim. What changes: the last limit uses that $\qtil$ is continuous and strictly
increasing.
\end{proof}

\begin{remark}[Noise never helps]\label{rem:noise-never-helps}
The label $Y_t$ is obtained from $E_t$ through a channel that does not depend on the error rate. So, for
$q'\in(0,1)$,
\[
\kl\big(\qtil(q)\,\|\,\qtil(q')\big)\ \le\ \kl(q\|q').
\]
To see this, let $P$ and $Q$ be the joint laws of one pair $(E_t,Y_t)$ when $E_t$ is $\Bern(q)$ and $\Bern(q')$. The
channel factor is the same in both, so $\KL(P\|Q)=\kl(q\|q')$, and $Q$ charges every pair that $P$ charges. The event
$\{Y_t=1\}$ has probability $\qtil(q)$ under $P$ and $\qtil(q')$ under $Q$, and \cref{lem:dataproc} gives the
inequality. With $q'=\qb/f$, the bound of \cref{prop:noisy} is therefore never smaller than that of
\cref{thm:escalation}.
\end{remark}

The next corollary turns the bound into closed forms that show how the cost grows.

\begin{corollary}[How large the bound is]\label{cor:noisy-closed}
In \cref{prop:noisy} with $f=1$ and $q<\qb$, write $x=\qtil(q)$ and $y=\qtil(\qb)$, so that $y-x=(\qb-q)(1-c-\eta)$. Then
\begin{align*}
\liminf_{n\to\infty}\E_q[\Nesc]
&\ge\frac{\logd}{\kl(x\|y)}\\
&\ge\frac{\max\{2x(1-y),\ y(1-y)\}\,\logd}{(\qb-q)^2(1-c-\eta)^2}.
\end{align*}
In particular, for a model that is never wrong ($q=0$, so $x=\eta$),
\begin{align*}
\liminf_{n\to\infty}\E_0[\Nesc]
&\ge\frac{2\eta(1-y)\logd}{\qb^2(1-c-\eta)^2}\\
&\ge\frac{2(1-\qb)\,\eta\logd}{\qb^2}
\end{align*}
for every informative overseer. For a false-alarm rate $\eta\ge\qb$ this is of order $\eta/\qb^2$, whereas the noiseless
bound at $q=0$ is at most $\logd/\qb$ (\cref{cor:impact-evidence}).
\end{corollary}

\begin{proof}
The proof bounds $\kl(x\|y)$ from above in two ways and keeps the better one. Here $0\le x<y<1$, because the overseer is
informative and $0\le q<\qb<1$. Since $\partial_t\kl(x\|t)=(t-x)/(t(1-t))$ and $\kl(x\|x)=0$,
\[
\kl(x\|y)=\int_x^y\frac{t-x}{t(1-t)}\dd t .
\]
\emph{First bound.} On $[x,y]$ we have $t\ge x$ and $1-t\ge1-y$, so $t(1-t)\ge x(1-y)$ and
\begin{align*}
2x(1-y)\,\kl(x\|y)
&\le\int_x^y2(t-x)\dd t\\
&=(y-x)^2 .
\end{align*}
This also holds at $x=0$, where the left side is $0$.

\emph{Second bound.} From $\log u\le u-1$, applied to both terms of $\kl(x\|y)$,
\begin{align*}
\kl(x\|y)
&\le x\Big(\frac xy-1\Big)+(1-x)\Big(\frac{1-x}{1-y}-1\Big)\\
&=\frac{x^2}{y}+\frac{(1-x)^2}{1-y}-1\\
&=\frac{(x-y)^2}{y(1-y)} ,
\end{align*}
the $\chi^2$ bound; that is, $y(1-y)\,\kl(x\|y)\le(y-x)^2$.

\emph{Combination.} Together,
\[
\max\{2x(1-y),\ y(1-y)\}\,\kl(x\|y)\ \le\ (y-x)^2 .
\]
Here $\kl(x\|y)>0$ because $x<y$, and the maximum is at least $y(1-y)>0$, so we may divide by both. With
$y-x=(\qb-q)(1-c-\eta)$ this gives the second inequality of the first display, and \cref{prop:noisy} with $f=1$ gives the
first. For $q=0$ we keep the term $2x(1-y)=2\eta(1-y)$. For the last inequality,
\begin{align*}
1-y&=1-\eta-\qb(1-c-\eta)\\
&=(1-\qb)(1-c-\eta)+c\\
&\ge(1-\qb)(1-c-\eta),
\end{align*}
so $(1-y)/(1-c-\eta)^2\ge(1-\qb)/(1-c-\eta)\ge1-\qb$, because $0<1-c-\eta\le1$.
\end{proof}

\paragraph{Numbers.} We evaluated the exact bound $\logd/\kl(\qtil(0)\|\qtil(\qb))$ of \cref{prop:noisy} at $\delta=0.05$,
$q=0$, $f=1$ and equal miss and false-alarm rates $c=\eta$. At $\qb=0.005$ it is $597.6$ without noise and $1{,}968.7$ with
$c=\eta=0.005$; so the bound rises from $598$ to $1{,}969$ escalations, by a factor of $3.3$, as stated in
\cref{sec:oversight}. With $c=\eta=0.05$ it is $14{,}845$, a factor of $24.8$. At $\qb=0.001$ and $c=\eta=0.01$ it is
$65{,}722$, against $2{,}994$ without noise. For $\qb=c=\eta=0.005$, the two lower bounds for $q=0$ in \cref{cor:noisy-closed} give $1{,}210$ and $1{,}192$.

\begin{remark}[A matching certifier: validity, and what is not proved]\label{rem:noisy-achieve}
Because $\qtil$ is known and increasing, a confidence sequence for the label rate gives one for the error rate: if
$\qtil(q)\le V_t$, then $q\le(V_t-\eta)/(1-c-\eta)$. This is the Rogan--Gladen correction of epidemiology
\citep{rogan1978estimating}. Let $V_t$ be a time-uniform upper confidence bound at level $\delta_1$ for the rate of the
labels of escalated decisions, such as the Beta-mixture bound of DAL-F (\cref{def:dalf}), and let $\varepsilon>0$.
Consider the controller that escalates until the corrected bound $(V_t-\eta)/(1-c-\eta)$ falls below $\qb(1-\varepsilon)$,
and then acts subject to the dependency-aware ledger of \cref{thm:dal}, charged at the corrected bound, with level
$\delta_2$. It satisfies \eqref{eq:RB} with $\delta=\delta_1+\delta_2$, by \cref{thm:dal} applied with the confidence set
$\{q:\qtil(q)\le V_t\}$: the errors satisfy \eqref{eq:assA} with $Z=q$ even when the past includes the overseer's labels,
because they are independent of the overseer's noise, and the confidence set is built from what the controller has observed and
contains the true $q$ at all times with probability at least $1-\delta_1$. Test-then-act, which has no ledger, matches
\cref{prop:noisy} to first order as $\delta\to0$ for the known informative channel and $f=1$ (\cref{cor:tta-match}(ii));
whether the ledger controller defined in this remark also does is not proved.
\end{remark}

\begin{remark}[Relation to prior work]
A label with sensitivity $1-c$ and specificity $1-\eta$ is the misclassified diagnostic test of epidemiology, and
correcting the observed rate is the Rogan--Gladen estimator \citep{rogan1978estimating}. \citet{chen2026partial}
(Props.~1--2) study what LLM-generated labels identify, \citet{dorner2025limits} (Prop.~2) bound the gain from LLM judges in
evaluation, and agent-risk \citep[Prop.~F.8.1(i)]{zhao2026agentrisk} shows that no valid test has high power once the
error of the evidence source reaches the gap. The change-of-measure argument is that of \cref{thm:escalation}, after
\citet{kaufmann2016complexity}. What is new here is the escalation-only form, in which the overseer is the agent's only
source of labels and acting yields none, so that a small set of gold labels is not available; and the closed forms of
\cref{cor:noisy-closed}, which show that a known false-alarm rate at or above $\qb$ raises the lower bound on the number
of escalations from order $1/\qb$ to order $\eta/\qb^2$.
\end{remark}

\subsection{Unknown noise}\label{app:f-unknown}

This subsection proves \cref{prop:ident}, draws its two consequences, explains why it needs uninformative contexts
and why a certifier that trusts the labels fails, shows that its threshold is attained (\cref{prop:ident-attain}), and
records what is not proved about the cost of certification near the threshold.

\paragraph{Setting.} The setting is that of \cref{app:f-known}, except that the overseer's rates are unknown: it is only
known that $(c,\eta)\in\mathcal N=[0,\bar c]\times[0,\bar\eta]$, for given $\bar c,\bar\eta\in[0,1]$. We write $P_{q,c,\eta}$
for the law of the run in the world with error rate $q$ and overseer rates $(c,\eta)$. A sequence of controllers is
\emph{$\delta$-valid for the class} if $\sup P_{q,c,\eta}(S_n\ge bn)\le\delta$ for every $n$, the supremum being over
$q\in[0,1]$ and $(c,\eta)\in\mathcal N$; equivalently, it is $\delta$-valid for every $(c,\eta)\in\mathcal N$, as in
\cref{sec:oversight}. The overseer need not be informative.

\propident*

\begin{proof}
The proof constructs a second world in the class whose labels have the same law as those of the true world, and in
which acting on a fraction $f$ of the decisions breaks the budget. It has three steps.

\emph{Step 1 (the second world).} If $\bar c<1$ and $x<1-\bar c$, take $(q',c',\eta')=\big(x/(1-\bar c),\ \bar c,\ 0\big)$.
Otherwise $x\ge1-\bar c$, which covers every $x$ when $\bar c=1$; take $(q',c',\eta')=(1,\ 1-x,\ 0)$, where
$0\le1-x\le\bar c$. In both cases $q'\in[0,1]$, $(c',\eta')\in\mathcal N$, and the labels say ``wrong'' at the same rate:
\begin{align*}
\qtil_{c',\eta'}(q')&=\eta'+q'(1-c'-\eta')\\
&=q'(1-c')\\
&=x .
\end{align*}
Finally, $q'>\qb/f$: in the first case because $x>(1-\bar c)\qb/f$ by hypothesis, and in the second because $q'=1$ and
$\qb/f<1$.

\emph{Step 2 (the controller cannot tell the worlds apart).} In both worlds the contexts are the same fixed sequence,
the controller's choices are the same functions of $U$ and the earlier labels, and the label of each escalated decision
is $\Bern(x)$ given the past. By \eqref{eq:f-factor}, summed over the acted errors, the law of the observations $\cO_n$ in
either world is the law of $U$ times the factor $\prod_{t\le n:\,D_t=0}x^{Y_t}(1-x)^{1-Y_t}$. So the observations, and
in particular the number of acts $N_n$, have the same law in both worlds.

\emph{Step 3 (validity in the second world).} Choose $\varphi\in(0,f)$ with $\varphi q'>\qb$, and let
$A_n=\{N_n\ge\varphi n\}$. The second world is in the class, so the controllers are $\delta$-valid there. Steps~1 and~2
of the proof of \cref{prop:noisy} apply in the second world and give
\[
P_{q',c',\eta'}(A_n)\ \le\ \delta+e^{-2n(\varphi q'-\qb)^2/\varphi}.
\]
Those two steps use \eqref{eq:f-factor} and validity, but not informativeness, which may fail in the second world (when
$x=0$ and $\bar c=1$). When $q'=1$ the bound is immediate: every act is wrong, so on $A_n$ the harm is
$S_n\ge h\varphi n>bn$, because $\varphi>\qb$, and validity gives $P_{q',c',\eta'}(A_n)\le\delta$.
By Step~2 the same bound holds in the true world, so
\[
\limsup_{n\to\infty}P_{q,c,\eta}(N_n\ge\varphi n)\ \le\ \delta\ <\ 1,
\]
and the controllers do not automate a fraction $f$ at $(q,c,\eta)$. The argument does not use the number of escalations.
\end{proof}

\begin{corollary}[Two consequences]\label{cor:ident}
Let $f\in(0,1]$ with $\qb/f<1$, and let $\delta<1$.
\begin{enumerate}[label=(\roman*),leftmargin=2em,itemsep=2pt]
\item \emph{A false-alarm floor.} Suppose that the overseer never misses ($\bar c=0$) but that its false-alarm rate is only
known to lie in $[0,\bar\eta]$. If the true false-alarm rate satisfies $\eta>\qb/f$, no controller that is
$\delta$-valid for the class automates a fraction $f$, even for a model that is never wrong. A model cannot be
certified to an error rate below its overseer's false-alarm rate when that rate is only known to lie in $[0,\bar\eta]$;
a known positive lower bound on it changes the class and can restore certification.
\item \emph{Shared blind spots.} If the overseer may miss every error ($\bar c=1$), no controller that is $\delta$-valid
for the class automates any fraction $f>0$ with $\qb/f<1$, in any world.
\end{enumerate}
\end{corollary}

\begin{proof}
Both parts apply \cref{prop:ident}. We also record the separate case of a known false-alarm rate equal to $1$.

(i) With $\bar c=0$ the true miss rate is $c=0$, and
\begin{align*}
x&=\eta+q(1-\eta)\\
&\ge\eta\\
&>\qb/f\\
&=(1-\bar c)\,\qb/f ,
\end{align*}
so \cref{prop:ident} applies. If instead the false-alarm rate is known and equal to $1$ (and $c=0$), every label says
``wrong'', whatever the error. Then the worlds with error rates $q$ and $q'=1$ give labels with the same law, and
Steps~2 and~3 of the proof of \cref{prop:ident}, with this second world, rule out autonomy at every fraction $f$ with
$\qb/f<1$.

(ii) This is the case $\bar c=1$ of \cref{prop:ident}.
\end{proof}

With $c=0$ and a known false-alarm rate $\eta<1$, the overseer is informative, so the lower bound of \cref{prop:noisy} is
finite. For $f=1$, test-then-act with the known channel attains it to first order (\cref{cor:tta-match}(ii)); whether
the ledger controller of \cref{rem:noisy-achieve} does is open.

\begin{remark}[Why \cref{prop:ident} needs uninformative contexts]\label{rem:contexts-E}
Take $q=0.02$, $\qb=0.05$, $f=0.5$, an overseer that never misses, and a false-alarm rate $\eta=0.2$ known only to lie in
$[0,0.2]$. The labels say ``wrong'' at the rate $x=0.2+0.02\cdot0.8=0.216$, above the threshold $(1-\bar c)\qb/f=0.1$, so
\cref{prop:ident} rules out autonomy at the fraction $0.5$. Now let each context reveal its decision's error. The
controller that acts exactly on the decisions shown to be right causes no harm in any world of the class. So it is
valid, and it acts on $98\%$ of the decisions in the long run.
\end{remark}

\begin{remark}[A certifier that trusts the labels is unsafe when the overseer misses errors]\label{rem:naive}
Consider a certifier built for a perfect overseer, which treats the labels as the true errors. Suppose that it
automates the fraction $1$ in every world whose label rate $x$ is below $\qb$, as it would at a true error rate below
$\qb$. If the overseer may miss errors ($\bar c>0$), the class contains a world with $x<\qb$ to which \cref{prop:ident}
with $f=1$ applies. When $\bar c<1$, any world with $(1-\bar c)\qb<x<\qb$ will do, for example $\eta=0$, $c=\bar c$ and
$\qb<q<\min\{1,\qb/(1-\bar c)\}$. When $\bar c=1$, any world with $x<\qb$ will do, for example $q=\eta=0$. In that world
the certifier automates the fraction $1$, so by \cref{prop:ident} it is not valid for the class. With $\eta=0$ and
$c=\bar c$, it acts on almost every decision at every true error rate $q<\qb/(1-\bar c)$ when $\bar c<1-\qb$, and at every
$q<1$ when $\bar c\ge1-\qb$, although the budget affords only $q<\qb$.
\end{remark}

The inequality in \cref{prop:ident} is strict. The next result shows that it cannot be weakened: at and below the
threshold, a rule that explores first and then commits automates the fraction $f$.

\begin{proposition}[The threshold is attained]\label{prop:ident-attain}
In the setting of this subsection, let $\bar c<1$, $\delta\in(0,1)$ and $f\in(0,1]$ with $\qb/f<1$. There is a sequence of
controllers that is $\delta$-valid for the class and that automates the fraction $f$ at every world $(q,c,\eta)$ of the
class whose rate of ``wrong'' labels satisfies $x=\qtil(q)\le(1-\bar c)\,\qb/f$. In every world of the class, each of
these controllers also keeps the harm below $bt$ at every $t\le n$, with probability at least $1-\delta$.
\end{proposition}

Together with \cref{prop:ident}, this gives the exact threshold when $\bar c<1$: a sequence of controllers that is
$\delta$-valid for the class can automate the fraction $f$ at a world of the class if and only if the label rate of
that world is at most $(1-\bar c)\qb/f$.

\begin{proof}
For each horizon $n$, the proof builds a controller that escalates a first block of decisions, computes from their
labels an upper confidence bound on the error rate, and then acts at a fixed rate that this bound makes safe. It has
four steps. Let $\delta_1=\delta_2=\delta/2$ and
\[
m_n=\lceil n^{3/4}\rceil,\qquad \gamma_n=\sqrt{\frac n2\,\log\frac n{\delta_2}} .
\]

\emph{Step 1 (the controller).} If $m_n\ge n$ or $\qb m_n\le\gamma_n$, the controller for the horizon $n$ escalates every
decision. Otherwise it escalates the first $m_n$ decisions and lets $\hat x_n$ be the share of ``wrong'' labels among
them. It sets
\[
V_n=\min\Big\{1,\ \hat x_n+\sqrt{\frac{\log(1/\delta_1)}{2m_n}}\Big\},\qquad
r_n=\min\Big\{1,\ \frac{V_n}{1-\bar c}\Big\},\qquad
\rho_n=\min\Big\{1,\ \frac{\qb}{r_n}\Big\},
\]
where $r_n>0$ because $V_n>0$. For $m_n<t\le n$ it acts at $t$ if and only if
$\lfloor\rho_n(t-m_n)\rfloor>\lfloor\rho_n(t-m_n-1)\rfloor$, and it ignores every later label. So by time
$t\in(m_n,n]$ it has acted $N_t=\lfloor\rho_n(t-m_n)\rfloor$ times, spread evenly. Since
$n^{3/4}/\sqrt{n\log n}\to\infty$, the first case occurs for finitely many $n$ only.

\emph{Step 2 (an upper bound on the error rate).} Fix a world $(q,c,\eta)$ of the class and a horizon $n$ in the second
case. The labels of the first $m_n$ decisions are independent $\Bern(x)$ variables, so Hoeffding's inequality
\citep{hoeffding1963probability} gives $\Prob(x>V_n)\le\delta_1$. Every world of the class has
\begin{align*}
x&=q(1-c)+(1-q)\eta\\
&\ge q(1-c)\\
&\ge q(1-\bar c),
\end{align*}
so on $\{x\le V_n\}$ we have $q\le V_n/(1-\bar c)$, and hence $q\le r_n$, because $q\le1$.

\emph{Step 3 (validity).} Given the labels of the first $m_n$ decisions, the times of the acts are fixed, and the
errors of the acted decisions are independent $\Bern(q)$ variables, independent of those labels. Let $K_j$ be the number
of wrong acts among the first $j$ acts. Hoeffding's inequality and a union bound over $j\le n$ give
\begin{align*}
\Prob\big(\exists\,j\le n:\ K_j\ge qj+\gamma_n\big)
&\le n\,e^{-2\gamma_n^2/n}\\
&=\delta_2 .
\end{align*}
Outside this event and on $\{x\le V_n\}$, for every $t$ with $m_n<t\le n$,
\begin{align*}
S_t/h&=K_{N_t}\\
&<q\,N_t+\gamma_n\\
&\le r_n\rho_n\,(t-m_n)+\gamma_n\\
&\le\qb\,(t-m_n)+\gamma_n\\
&<\qb\,t .
\end{align*}
The third line uses Step~2 and $N_t\le\rho_n(t-m_n)$, the fourth $r_n\rho_n\le\qb$, and the last $\qb m_n>\gamma_n$. For
$t\le m_n$ the harm is $0$. So, with probability at least $1-\delta_1-\delta_2=1-\delta$, $S_t<bt$ for every $t\le n$.
In the first case of Step~1 the harm is always $0$. Hence the sequence is $\delta$-valid for the class.

\emph{Step 4 (automation).} Fix a world of the class with $x\le(1-\bar c)\qb/f$. As $n\to\infty$, $m_n\to\infty$, so
$\hat x_n\to x$ in probability by the law of large numbers, and the confidence width tends to $0$; since $x<1$,
$V_n\to x$ in probability. Then $r_n\to x/(1-\bar c)\le\qb/f<1$ in probability. If $x>0$, it follows that
$\rho_n\to\rho_\infty=\min\{1,(1-\bar c)\qb/x\}\ge f$ in probability. If $x=0$, then $r_n\to0$, so $\rho_n=1$ with
probability tending to one; put $\rho_\infty=1$. Since $m_n/n\to0$,
\[
\frac{N_n}{n}=\frac{\lfloor\rho_n(n-m_n)\rfloor}{n}\ \longrightarrow\ \rho_\infty\ \ge\ f\qquad\text{in probability.}
\]
So $P_{q,c,\eta}(N_n\ge\varphi n)\to1$ for every $\varphi<f$: the sequence automates the fraction $f$.
\end{proof}

\begin{remark}[Full automation below and at the threshold]\label{rem:ident-boundary}
\Cref{prop:ident-attain} settles which worlds can be certified. It does not say what certification costs. Its
controllers escalate at least $n^{3/4}$ decisions, a number that grows with the horizon, and the share of decisions they
act on approaches $f$ slowly: the first block is a share $n^{-1/4}$ of the horizon, and the confidence widths shrink
like a power of $n$. Any exponent in $(1/2,1)$ in place of $3/4$ gives the same result.

For $f=1$, $\bar c<1$ and a fixed label rate $x<(1-\bar c)\qb$, strictly below the threshold, the cost is finite:
test-then-act with the prior of \cref{prop:tta-cost}(c), valid for the class, needs about $\logd/\kl(x\|(1-\bar c)\qb)$
escalations to first order as $\delta\to0$, and every sequence of controllers that is valid for the class and automates
the fraction $1$ has a limiting expected number of escalations at least as large (\cref{cor:tta-unknown}). This
expression grows without bound as $x$ approaches the threshold, so at the threshold itself the expected number must
diverge; how fast it must grow with the horizon is open. For a fraction $f<1$ the boundary is
$x=(1-\bar c)\qb/f$ (\cref{prop:ident}), and the cost at fractions below one is not treated here.
\end{remark}

\begin{remark}[Relation to prior work]
Partial identification with misclassified or LLM-generated labels is studied by \citet{chen2026partial}, and
\citet{dorner2025limits} show the limits of LLM judges for evaluation. Agent-risk \citep[Prop.~F.8.1(i)]{zhao2026agentrisk}
has the same shape: no valid test has high power once the error of the evidence source reaches the gap. Two
concurrent papers show the same obstacle for other observations. In JABER \citep[Prop.~1]{yang2026jaber}, at an exact
aliasing point, repeated inspections of one annotation leave the posterior odds of ``wrong label, shared bias active''
against ``right label, no bias'' unchanged, for a known observation model. VoirDire \citep[Thm.~1]{shin2026voirdire}
shows that the law of several judges' continuous scores does not identify the target direction in a Gaussian factor
model, which is the rotation indeterminacy of factor analysis. The controller of \cref{prop:ident-attain} explores and then commits, with Hoeffding
bounds, which is a standard construction. What is new here is the exact identification threshold for
earning autonomy when the overseer is the only source of labels: autonomy at the fraction $f$ is impossible when
$x>(1-\bar c)\qb/f$ and possible otherwise, with the two consequences of \cref{cor:ident} and the failure of a certifier
that trusts the labels (\cref{rem:naive}).
\end{remark}

\subsection{Repeated review}\label{app:f-review}

This subsection asks whether a better overseer can be built from several imperfect reviewers. As the number of
reviewers grows, a majority vote removes the errors on which each reviewer is more likely right than wrong, in
particular errors that the reviewers make independently, but it does not remove the errors that they tend to make
together.

\paragraph{Setting.} Each escalated decision is reviewed by $m$ reviewers, with $m$ odd, and the overseer's label is the
majority. Decision $t$ has a latent \emph{difficulty} $\Theta_t$: given $E_t$, $\Theta_t$ has the law $\mathcal D_{E_t}$,
independently of everything else (the past, the controller's internal randomness and its choice at $t$). Given
$(E_t,\Theta_t)$, the $m$ reviewers' labels are independent of each other and of everything else; each says ``wrong''
with probability $1-c(\Theta_t)$ if $E_t=1$ and $\eta(\Theta_t)$ if $E_t=0$, where $c(\cdot)$ and $\eta(\cdot)$ are
measurable functions with values in $[0,1]$. Let $\beta_m(z)=\Prob(\Bin(m,z)>m/2)$ for $z\in[0,1]$.

\begin{proposition}[Repeated review]\label{prop:review}
The majority label has the label law of \cref{def:overseer} (given $E_t$ and the past, it says ``wrong'' with
probability $1-c_m$ if $E_t=1$ and $\eta_m$ if $E_t=0$), with
\[
c_m=\int\beta_m\big(c(\theta)\big)\,\mathcal D_1(\dd\theta),\qquad \eta_m=\int\beta_m\big(\eta(\theta)\big)\,\mathcal D_0(\dd\theta).
\]
\begin{enumerate}[label=(\alph*),leftmargin=2em,itemsep=2pt]
\item \emph{Independent reviewers} (constant difficulty: $c(\theta)=c$ and $\eta(\theta)=\eta$). If $\eta<1/2$, then
$\eta_m=\beta_m(\eta)\le e^{-m\,\kl(1/2\|\eta)}$, and if $c<1/2$, then $c_m=\beta_m(c)\le e^{-m\,\kl(1/2\|c)}$. Both vanish
exponentially in $m$.
\item \emph{Shared difficulty.} As $m\to\infty$ through odd integers,
\[
\eta_m\ \to\ \eta_\infty=\mathcal D_0\big(\eta(\Theta)>\tfrac12\big)+\tfrac12\,\mathcal D_0\big(\eta(\Theta)=\tfrac12\big),
\]
and $c_m\to c_\infty$, defined in the same way with $\mathcal D_1$ and $c(\Theta)$. If the reviewers raise false alarms
together on a positive share of correct decisions, in the sense that $\mathcal D_0(\eta(\Theta)>1/2)>0$, then
$\eta_\infty>0$: no number of reviewers removes them.
\end{enumerate}
\end{proposition}

\begin{proof}
The proof first computes the law of the majority label, then bounds a binomial tail for (a), and takes a limit under
the integral for (b).

\emph{The majority label.} Given $E_t=1$ and $\Theta_t=\theta$, the number of reviewers who say ``right'' is
$\Bin(m,c(\theta))$, so the majority says ``right'', which is a miss, with probability $\beta_m(c(\theta))$. Given $E_t=0$
and $\Theta_t=\theta$, the number who say ``wrong'' is $\Bin(m,\eta(\theta))$, so the majority raises a false alarm with
probability $\beta_m(\eta(\theta))$. Given $E_t$, the difficulty $\Theta_t$ and the reviewers' labels are independent of
everything else, so they can be generated from $E_t$ and from noise that is independent of everything else, and the
majority label is a function of $E_t$ and of this noise. Integrating over $\Theta_t$, given $E_t$ and the past, the
majority label says ``wrong'' with probability $1-c_m$ if $E_t=1$ and $\eta_m$ if $E_t=0$. These are the properties of
\cref{def:overseer} that the proofs of this appendix use: with them, \eqref{eq:f-factor} holds with $\qtil=\qtil_{c_m,\eta_m}$.

\emph{(a)} If $\eta=0$, then $\eta_m=0$. Let $0<\eta<1/2$. For $m$ odd, $\{\Bin(m,\eta)>m/2\}=\{\Bin(m,\eta)\ge m/2\}$. For
$\lambda>0$, Markov's inequality applied to $e^{\lambda\Bin(m,\eta)}$ gives
\[
\Prob\big(\Bin(m,\eta)\ge m/2\big)\ \le\ e^{-\lambda m/2}\big(1-\eta+\eta e^\lambda\big)^m .
\]
Take $e^\lambda=(1-\eta)/\eta$, which exceeds $1$ because $\eta<1/2$. Then $1-\eta+\eta e^\lambda=2(1-\eta)$, and the right
side is
\begin{align*}
\Big(\frac{\eta}{1-\eta}\Big)^{m/2}2^m(1-\eta)^m
&=\big(4\eta(1-\eta)\big)^{m/2}\\
&=e^{-m\,\kl(1/2\|\eta)},
\end{align*}
since $\kl(1/2\|\eta)=-\tfrac12\log(4\eta(1-\eta))$. The same argument applies to $c$. Since $\kl(1/2\|z)>0$ for
$z\ne1/2$, both bounds vanish exponentially in $m$.

\emph{(b)} For $z\ne1/2$, the weak law of large numbers gives $\Bin(m,z)/m\to z$ in probability, so
$\beta_m(z)\to\ind{z>1/2}$. For $z=1/2$ and $m$ odd, $\Bin(m,1/2)$ and $m-\Bin(m,1/2)$ have the same law and
$\Bin(m,1/2)\ne m/2$, so $\beta_m(1/2)=1/2$. Since $0\le\beta_m\le1$, bounded convergence under $\mathcal D_0$ gives the
limit of $\eta_m$, and under $\mathcal D_1$ that of $c_m$. If $\mathcal D_0(\eta(\Theta)>1/2)>0$, then
$\eta_\infty\ge\mathcal D_0(\eta(\Theta)>1/2)>0$.
\end{proof}

\paragraph{Example: reviewers who sometimes copy one judgment.} Suppose that on a share $\rho$ of the decisions the
reviewers copy one shared judgment, which is a false alarm with probability $\eta$, and that otherwise they err
independently. In the setting above, take three difficulty values for correct decisions: a shared false alarm
($\eta(\theta)=1$, probability $\rho\eta$), a shared correct judgment ($\eta(\theta)=0$, probability $\rho(1-\eta)$), and
independent review ($\eta(\theta)=\eta$, probability $1-\rho$). Then
\[
\eta_m=\rho\eta+(1-\rho)\beta_m(\eta)\ \to\ \rho\eta\qquad\text{for }\eta<1/2 .
\]
With $\rho=0.5$ and $\eta=0.01$ the floor is $0.005$, and $\eta_m>0.005$ for every $m$ (for example, $\eta_3=0.00515$). So
at $\qb=0.005$, with overseer rates known only to lie in a class $\mathcal N=[0,\bar c]\times[0,\bar\eta]$ that contains
$(c_m,\eta_m)$, no number of reviewers allows full autonomy ($f=1$). Indeed, for an informative majority label,
\begin{align*}
x&=\eta_m+q(1-c_m-\eta_m)\\
&\ge\eta_m\\
&>\qb\\
&\ge(1-\bar c)\qb,
\end{align*}
and \cref{prop:ident} applies with $f=1$. In general, if $\eta_\infty>\qb$, then $\eta_m>\qb$ for every large enough odd
$m$ by \cref{prop:review}(b), and the same argument rules out full autonomy for every such $m$ with an informative majority
label. For comparison, with $c=\eta=0.01$ per reviewer and independent errors, the majority of three has
$c_3=\eta_3=3(0.01)^2(0.99)+(0.01)^3\approx0.0003$, and the lower bound of \cref{prop:noisy} at $q=0$ and $\qb=0.005$ is
$1.21$ times the noiseless one.

\begin{remark}[Confirming flags is cheaper than voting on everything]\label{rem:confirm}
With independent reviewers, ask one reviewer, and ask two more only when the first says ``wrong''; the label is the
majority of the three when they are asked, and ``right'' otherwise. On a correct decision, the label is a false alarm if
the first reviewer raises one and at least one of the other two does too:
\begin{align*}
\eta_{\mathrm{conf}}&=\eta\big(1-(1-\eta)^2\big)\\
&=2\eta^2-\eta^3 .
\end{align*}
On a wrong decision, the label is a miss if the first reviewer misses, or if the first reports the error and both others
miss it:
\[
c_{\mathrm{conf}}=c+(1-c)c^2 ,
\]
which is about $c$. The expected number of reviews per escalation is $1+2\qtil(q)$, with $\qtil$ the label rate of a single
reviewer, which is close to $1$ when $\qtil(q)$ is small. Since the miss rate stays near $c$, this design should be combined
with a certifier that corrects for misses, such as those of \cref{rem:noisy-achieve} (known rates) or
\cref{rem:ident-boundary} (a known bound $\bar c$).
\end{remark}

\begin{remark}[Relation to prior work]
Part (a) of \cref{prop:review} is the Condorcet jury theorem with a Chernoff rate, and part (b) is the coincident-failure
model of multiversion software \citep{eckhardt1985theoretical,littlewood1989conceptual}. Correlated votes are studied by
\citet{ladha1992condorcet}, and the ``blind-spot ceiling'' of verifier cascades is \citet[Thm.~3.6]{han2026partially}.
\citet[Prop.~2(a)]{iyengar2026sample} gives the limit of part (b) for repeated calls of an LLM verifier, with a propensity
drawn for each candidate. \citet[Lemma~1]{yang2026jaber} show, for one annotation and a known observation model, that
updating as if repeated inspections were independent given correctness makes the belief in a wrong label tend to one
when a persistent shared bias is strong enough; this is the single-item counterpart of part (b) and of \cref{rem:naive}.
What is new here is the combination with \cref{prop:noisy,prop:ident}. It gives the lower bound of \cref{prop:noisy}
with the rates $c_m,\eta_m$ of a panel, and an impossibility when the false-alarm rate is unknown and its floor
$\eta_\infty$ exceeds $\qb$. With known panel rates and $f=1$, test-then-act attains the lower bound to first order
(\cref{cor:tta-match}(ii)); for unknown rates strictly below the boundary, \cref{rem:ident-boundary} gives the finite
cost. Whether the ledger controller of \cref{rem:noisy-achieve} attains these costs is open. Separately, \cref{rem:confirm} gives the label rates and the expected
number of reviews of the confirm-flags design.
\end{remark}

\subsection{Noisy audits}\label{app:f-audits}

Audits are read by an overseer too. This subsection shows that the lower bounds of \cref{thm:escalation,thm:reserve} and
their consequences hold unchanged when that overseer errs, and that the guards of \cref{sec:guards} stay valid when
the auditor reports each audited error with a probability bounded below and every report is counted as an error
(\cref{prop:noisy-guard}).

\begin{corollary}[The lower bounds survive overseer noise]\label{cor:noisy-lower}
Suppose that every revealed label, of an escalated or an audited decision, passes through an imperfect overseer
(\cref{def:overseer}) whose noise is a separate source of primitive randomness, independent of the other sources. Then
\cref{thm:escalation}, \cref{thm:reserve} together with its forms in \cref{app:e-reserve}, and the results of
\cref{app:e-cons} (\cref{prop:kl-audits,cor:time,cor:window}) hold unchanged. Their hypotheses (validity, and the
controller's behaviour in the all-correct world) are read in the world with this overseer, where a label can be a
false alarm.
\end{corollary}

\begin{proof}
The proof imitates a controller that sees noisy labels by a controller that sees the true labels and adds the noise
itself, and then transfers each bound from the second controller to the first. It has three steps.

\emph{Step 1 (the imitating controller).} Let $\pi$ be a controller that sees the overseer's labels. Define $\pi'$ as
follows. Its internal randomness is $(U,W')$, where $U$ is that of $\pi$ and $W'=(W'_1,W'_2,\dots)$ are i.i.d.\
$\Unif(0,1)$, independent of $U$. Whenever a true label $E_t$ is revealed to $\pi'$, it computes
$Y_t=\ind{W'_t<1-c}$ if $E_t=1$ and $Y_t=\ind{W'_t<\eta}$ if $E_t=0$, and it then chooses $(D_t,\omega_t)$ as $\pi$ would
with the labels $Y$. The randomness $(U,W')$ is drawn once, before the first decision, independently of the environment's
randomness and of the audit randomness, so $\pi'$ is a controller (\cref{def:controller}), and \cref{ass:audit} holds
for it. It uses the same audit probabilities as $\pi$, so it has the same audit cap.

\emph{Step 2 (the two runs coincide).} Fix an environment whose rule for $c_t$ and $E_t$ may use the past contexts,
actions, audit probabilities, errors and audit coins, the current $c_t,D_t,\omega_t$, and its own randomness, but not the
controller's internal randomness or the overseer's noise. Run $\pi$ with the overseer whose noise is $W$, and $\pi'$ with
$W'=W$, using the same $U$, the same environment randomness and the same audit randomness. By induction on $t$, the two
runs have the same contexts, actions, audit probabilities, errors, audit coins and labels: if they agree before $t$,
the environment produces the same $c_t$, both controllers choose the same $(D_t,\omega_t)$, the environment produces the
same $E_t$, the audit coin is the same, and the label computed from $(E_t,W_t)$ is the same. So the joint law of the
choices, the errors and the harm is the same for $\pi$ with the overseer and for $\pi'$ with true labels.

\emph{Step 3 (transfer of the bounds).} The lower bounds are proved in environments of the kind fixed in Step~2 only:
the i.i.d.\ worlds of \cref{thm:escalation}, whose errors come from the environment's own randomness, and the worlds
$\Pclean$, $\Ps_r$ and $\Ps_{r,s}$ of \cref{lem:construction} (\cref{rem:selection}). For $\pi'$ the errors in these worlds are
independent of its internal randomness $(U,W')$, as the setting of \cref{thm:escalation} requires. Each bound has the
form: if a controller, with an audit cap where one is assumed, is valid in a family of these worlds and behaves in a
given way in a reference world ($P_q$ or $\Pclean$), then quantities computed from its law in these worlds, such as
$\E_q[\Nesc]$, $\Pclean(N_n<m)$ and the expected number of audited acts, satisfy an inequality that also involves the
budget, the audit cap and $\delta$. By Step~2, $\pi$ (with the overseer) satisfies the hypotheses if and only if $\pi'$
(with true labels) does, and these quantities are the same for both. The bound holds for $\pi'$, which sees the true labels, so it holds for $\pi$.
\end{proof}

This is an instance of Blackwell's observation that a garbled experiment is never more informative
\citep{blackwell1953equivalent}.
\paragraph{The guards with a noisy auditor.} \Cref{thm:guard,prop:zt} assume that an audit reveals the true error.
Suppose instead that an audit returns a report. Let $R_t\in\{0,1\}$ equal $1$ if act $t$ is audited and the auditor
reports an error, and $0$ otherwise; in particular $R_t=0$ when $\xi_t=0$ or $D_t=0$. The controller sees $R_t$ and not
$E_t$. Let $\cG_t$ be the information of \cref{app:e-guard}, with the earlier reports included, so that the environment
may use them. We assume that the auditor reports an audited error with probability at least $1-\bar c$, for a known
$\bar c\in[0,1)$:
\begin{equation}\label{eq:f-sens}
\Prob\big(R_t=1\mid\cG_t\big)\ \ge\ \omega_t\,(1-\bar c)\qquad\text{on }\{D_t=1,\ E_t=1\}.
\end{equation}
Nothing is assumed about the reports on correct acts: the auditor may raise false alarms at any rate, and that rate may
depend on the past. The overseer of \cref{def:overseer} satisfies \eqref{eq:f-sens} whenever its miss rate is at most
$\bar c$, for every false-alarm rate, because its noise is independent of the audit coin; then
$\Prob(R_t=1\mid\cG_t)=\omega_t(1-c)$ on wrong acts and $\omega_t\eta$ on correct acts.

The repair is to count every report as an error and to weight each report by one over $\omega_t(1-\bar c)$, the lower
bound in \eqref{eq:f-sens} on the probability that an error is detected: the audit probability is multiplied by
$1-\bar c$, and the weight $1/\omega_t$ is divided by it. For an audit
floor $\omega>0$ let $\omega'=\omega(1-\bar c)$ and
\[
\Shat^{+}_t=\sum_{u\le t}\frac{h_uD_uR_u}{\omega_u(1-\bar c)},\qquad
v^{+}(\lambda)=\frac{(1-\omega')\,\psi(\lambda\hmax)}{\omega'\,\hmax},\qquad
U^{+}_t=\min_{\lambda\in\Lambda}\frac{\lambda\Shat^{+}_t+\log\big(1/(w_\lambda\delta)\big)}{\lambda-v^{+}(\lambda)},
\]
where $\Lambda$ is a finite nonempty set of values $\lambda>0$ with $\lambda>v^{+}(\lambda)$ and the weights
$w_\lambda>0$ sum to at most one, both fixed in advance. These are $\Shat_t$, $v$ and $U_t$ of \cref{thm:guard} with the
report in place of the audited error and $\omega'$ in place of $\omega$.

\begin{proposition}[The guards with a noisy auditor]\label{prop:noisy-guard}
Assume \cref{def:protocol,ass:audit}, impacts $h_t\le\hmax$ known before acting, an audit floor $\omega>0$, and
\eqref{eq:f-sens} with a known $\bar c\in[0,1)$.
\begin{enumerate}[label=(\alph*),leftmargin=2em,itemsep=2pt]
\item \emph{Audit guard.} For every environment, $\Prob(S_t\ge U^{+}_t\text{ for some }t\ge0)\le\delta$. Consequently,
every controller that acts at $t$ only if $U^{+}_{t-1}+h_t\le B_t$ satisfies \eqref{eq:RB} for every environment.
\item \emph{Zero-tolerance guard.} Let $\omega'<1$ and $k'=\lceil\logd/\log(1/(1-\omega'))\rceil$. The controller that
audits every act with probability at least $\omega$ and acts at $t$ if and only if no audit so far has returned a report
and $\hmax k'<B_t$ satisfies \eqref{eq:RB} for every environment.
\item \emph{What the noise costs.} Let every impact equal $h$, let $B_t=b_0+bt$ with $\qb=b/h<1$, and let the controller of
(a) audit every act with probability exactly $\omega$ and act if and only if its gate permits. Consider the world $\Ps_q$
with the overseer of \cref{def:overseer} as auditor, with rates $c\le\bar c$ and $\eta$, and let
$q^{+}=\qtil(q)/(1-\bar c)$. Then \cref{prop:guard-reserve-q} holds for this controller with $\omega'$ in place of
$\omega$ and $q^{+}$ in place of $q$: if some $\lambda\in\Lambda$ has $a^{+}_\lambda q^{+}<\qb$, where
$a^{+}_\lambda=\lambda/(\lambda-v^{+}(\lambda))$ and $C^{+}_\lambda=\log(1/(w_\lambda\delta))/(\lambda-v^{+}(\lambda))$, and if
$b_0\ge C^{+}_\lambda+h-b+\log(1/\alpha)/\theta^{+}_\lambda$, where $\theta^{+}_\lambda$ is the positive solution of
\eqref{eq:guard-root} with $\omega'$, $q^{+}$ and $a^{+}_\lambda$ (and $1/\theta^{+}_\lambda=0$ if $q^{+}=0$), then the controller
acts on every decision with probability at least $1-\alpha$.
\end{enumerate}
\end{proposition}

\begin{proof}
Part (a) follows the proof of \cref{thm:guard}, with a new bound on the moment generating function of each increment
that uses \eqref{eq:f-sens} only as an inequality; part (b) follows the proof of \cref{prop:zt}; part (c) follows the
proof of \cref{prop:guard-reserve-q}.

\emph{(a), Step 1 (increments).} On acts let $p_t=\omega_t(1-\bar c)$, so that $\omega'\le p_t\le1$, and let
\[
Y^{+}_t=h_tD_t\Big(E_t-\frac{R_t}{p_t}\Big),
\]
with $Y^{+}_t=0$ when $D_t=0$. Then $S_t-\Shat^{+}_t=\sum_{u\le t}Y^{+}_u$, and $h_t$, $D_t$, $\omega_t$ and $E_t$ are
$\cG_t$-measurable, as in Step~1 of the proof of \cref{thm:guard}.

\emph{(a), Step 2 (moment bound).} We show that, for every $\lambda>0$,
\begin{equation}\label{eq:f-mgf}
\E\big[e^{\lambda Y^{+}_t}\mid\cG_t\big]\le\exp\big(g^{+}_t(\lambda)\big),\qquad
g^{+}_t(\lambda)=D_tE_t\,\frac{1-p_t}{p_t}\,\psi(\lambda h_t).
\end{equation}
If $D_t=0$, both sides equal $1$. If $D_t=1$ and $E_t=0$, then $Y^{+}_t=-h_tR_t/p_t\le0$, so the left side is at most
$1$, which is the right side: a false alarm only raises the estimate. If $D_t=1$ and $E_t=1$, write $z=\lambda h_t$ and
$\rho_t=\Prob(R_t=1\mid\cG_t)$, so that $\rho_t\ge p_t$ by \eqref{eq:f-sens}. Then
\begin{align*}
\E\big[e^{\lambda Y^{+}_t}\mid\cG_t\big]
&=e^{z}\big(1-\rho_t\big)+\rho_t\,e^{z(1-1/p_t)}\\
&=e^{z}\Big(1-\rho_t\big(1-e^{-z/p_t}\big)\Big)\\
&\le e^{z}\Big(1-p_t\big(1-e^{-z/p_t}\big)\Big)\\
&=\E\,e^{zZ},\qquad\text{where }Z=1-\frac{B}{p_t}\text{ and }B\sim\Bern(p_t).
\end{align*}
The third line holds because $1-e^{-z/p_t}\ge0$ and $\rho_t\ge p_t$. The variable $Z$ satisfies $Z\le1$, $\E Z=0$ and
$\E Z^2=(1-p_t)/p_t$, so \cref{lem:bennett} gives $\E\,e^{zZ}\le\exp\big(\psi(z)(1-p_t)/p_t\big)$, which is
\eqref{eq:f-mgf}. In words: an auditor that reports more often than the assumed minimum only lowers the moment
generating function, so the bound for an auditor that reports with probability exactly $p_t$ applies.

\emph{(a), Step 3 (supermartingale, Ville, the unseen term and the gate).} Let $\cF_t$ be $\cG_t$ together with $\xi_t$
and $R_t$, so that $\cF_{t-1}\subseteq\cG_t$. Steps~3 and~4 of the proof of \cref{thm:guard} use the increments only
through the bound of its Step~2, which \eqref{eq:f-mgf} replaces. They show that
$\exp\big(\lambda\sum_{u\le t}Y^{+}_u-\sum_{u\le t}g^{+}_u(\lambda)\big)$ is a nonnegative supermartingale with initial
value $1$, and that, with probability at least $1-\delta$, for every $t\ge0$ and every $\lambda\in\Lambda$,
\[
\lambda\big(S_t-\Shat^{+}_t\big)-\sum_{u\le t}D_uE_u\,\frac{1-p_u}{p_u}\,\psi(\lambda h_u)<\log\frac1{w_\lambda\delta}.
\]
Since $p_u\ge\omega'$ on acts, $(1-p_u)/p_u\le(1-\omega')/\omega'$, and $\psi(\lambda h_u)\le h_u\psi(\lambda\hmax)/\hmax$ as
in Step~5 of that proof. So the sum is at most $v^{+}(\lambda)S_t$, and dividing by $\lambda-v^{+}(\lambda)>0$ and taking
the minimum over $\Lambda$ gives $S_t<U^{+}_t$ for every $t\ge0$. Step~6 of that proof then applies word for word with
$U^{+}$ in place of $U$; the controller can evaluate the gate, because $\Shat^{+}_{t-1}$ uses only reports.

\emph{(b).} After any report the controller never acts again. For $j\ge0$ let $Z_j$ be the event that at least $j$ wrong
acts occur and none of the first $j$ of them is reported. Off $Z_{k'}$ the controller makes at most $k'$ wrong acts:
either fewer than $k'$ wrong acts occur, or one of the first $k'$ is reported and no act follows it. On the event that
$Z_{j-1}$ holds and the $j$-th wrong act occurs at time $t$, which is determined by $\cG_t$, the event $Z_j$ holds if and
only if $R_t=0$, and $\Prob(R_t=0\mid\cG_t)\le1-\omega_t(1-\bar c)\le1-\omega'$ by \eqref{eq:f-sens}. As in Step~2 of the
proof of \cref{prop:zt}, $\Prob(Z_j)\le(1-\omega')\Prob(Z_{j-1})$, so $\Prob(Z_{k'})\le(1-\omega')^{k'}\le\delta$. Off
$Z_{k'}$, $S_t\le\hmax k'<B_t$ at every time after the first act, as in Step~3 of that proof.

\emph{(c).} In this world the reports of successive acts are independent $\Bern(\omega\,\qtil(q))$ variables: the
$k$-th act is audited with probability $\omega$, it is wrong with probability $q$, and the overseer reports it with
probability $1-c$ if it is wrong and $\eta$ if it is right, all independently of the past. Each report adds
$h/(\omega(1-\bar c))=h/\omega'$ to $\Shat^{+}$, and $\omega\,\qtil(q)=\omega'q^{+}$. So, while the controller acts on
every decision, $a^{+}_\lambda\Shat^{+}_s-bs$ is the walk $W_s$ of the proof of \cref{prop:guard-reserve-q} with $\omega'$
in place of $\omega$ and $q^{+}$ in place of $q$, and $U^{+}_s\le a^{+}_\lambda\Shat^{+}_s+C^{+}_\lambda$. Steps~1, 3 and~4
of that proof use nothing else.
\end{proof}

\begin{remark}[Misses, false alarms, and what remains open]\label{rem:noisy-guard}
\emph{Misses.} A bound $\bar c$ on the miss rate replaces $\omega$ by $\omega(1-\bar c)$, so it multiplies the floor
$U_\varnothing\approx2(\hmax/\omega)\log(|\Lambda|/\delta)$ of \cref{rem:guard-floor} by about $1/(1-\bar c)$. With
$\omega=0.05$, $\delta=0.05$ and the 12-value grid built for $\omega'$, the floor is $217.6$, $242.2$, $312.0$ and $437.1$
impact units at $\bar c=0$, $0.1$, $0.3$ and $0.5$ (rounded up).

\emph{False alarms.} The guard of part (a) is valid for every false-alarm rate, known or not, because it counts each
alarm as an error. The cost is in part (c): the guard behaves as if the error rate of its acts were
$q^{+}=\qtil(q)/(1-\bar c)$. In the all-correct world with false-alarm rate $\eta$ this is $\eta/(1-\bar c)$, so the guard
can keep acting on every decision only if $\eta<(1-\bar c)\qb$ (the limit of a finite grid in
\cref{rem:reserve-q-guard} applies to $U^{+}$ and $q^{+}$). This is the same boundary as in
\cref{prop:ident,prop:ident-attain} for $f=1$, but the two results claim different things. Part (c) gives one guard,
with a fixed grid, that acts on every decision from the start with probability $1-\alpha$, and only strictly inside
the boundary and where its grid covers the rate. \Cref{prop:ident-attain} gives a controller for each horizon whose
share of acts exceeds any fraction below one with probability tending to one, including at the boundary. For example, with $\qb=0.01$,
$\omega=\delta=\alpha=0.05$ and $\bar c=0.3$, a false-alarm rate of $0.001$ raises the sufficient reserve in the
all-correct world from $313.0$ to $376.8$, and a rate of $0.006$ to $1{,}702.9$ (rounded up).

\emph{What remains open.} When the false-alarm rate is known, the corrected increments $(R_t/\omega_t-\eta)/(1-c-\eta)$
are unbiased for the error, but they can be negative, and false alarms on correct acts add variance that grows with the
number of acts even when no act is wrong (compare \cref{rem:width}). A guard that uses a known false-alarm rate without
treating each alarm as an error, and the reserve it needs, are open. Assumption \eqref{eq:f-sens} is conditional on the
past: an auditor that always misses the errors of some kind of act, as with a shared blind spot, satisfies it only
with $\bar c=1$. Under the observation model of \cref{cor:ident}(ii), if the permitted class includes an overseer that
may miss every error, no controller valid for that class can automate a share $f>\qb$ in any of its stable worlds;
conservative rules such as the exposure cap remain valid.
\end{remark}

\section{Experimental details}\label{app:experiments}

This appendix gives the details behind every number and claim of \cref{sec:experiments}, in the order of that section.
It treats the data and the protocol of the replays (\cref{app:g-data}), shared causes (E1, \cref{app:g-shared}), earning
autonomy (E2, \cref{app:g-earning}), predictable checks (E3, \cref{app:g-predictable}), change on real decisions (E8,
\cref{app:g-change}), a second decision model and real version updates (\cref{app:g-kev}), the reserve (E4 to E7, \cref{app:g-reserve}), imperfect oversight (E9, \cref{app:g-oversight}), the reserve sweep, test-then-act, a rerun of one E9 cell and unequal
impacts (E10 to E13, \cref{app:g-v5}) and the audit of the answer keys (\cref{app:g-audit}). It also reports two
experiments that the main text does not discuss: the write calls of an airline agent (E14, \cref{app:g-agent}) and AI
models as overseers (E15, \cref{app:g-aioverseers}). For each experiment we state which result it tests, its setting, its
controllers, the checks and predictions fixed before its run with their outcomes, and its tables.

\subsection{Data, protocol and reporting}\label{app:g-data}

\paragraph{Data.} The real decisions are the responses of \ModelName{} to \EeightItems{} items of 31 public benchmarks,
from the evaluation of \citet{deusser2026evaluating}. That evaluation covers 37 datasets and 346,009 requests. We use
the 31 datasets whose questions have a choice or a yes/no answer and whose items we could rebuild: we leave out four
datasets whose answers are scores (STS-B, SST-5, SummEval and HelpSteer2), GoEmotions, whose items carry several labels
at once, and LLM-AggreFact, whose items are distributed under separate terms. We count one decision for each question
asked about an item, and of the two questions of ToxiGen only the yes/no one. For each item we use the model's answer, its stated confidence
(the probability of its top answer, stored to two decimals) and the benchmark's answer key. The decision is wrong
($E_t=1$) when the top answer differs from the key; an item whose key lists several correct answers counts as right
when the answer is any of them. A \emph{deployment} is a task, or one head of a task that asks several questions about
each item; \cref{tab:G-data} gives the sizes. Where a controller groups decisions by confidence, it uses seven bins with
edges $0$, $0.6$, $0.8$, $0.9$, $0.95$, $0.985$, $0.995$ and $1$. The responses are for research use only, so this appendix
reports aggregates and never prints an item or a response.

\begin{table}[!htbp]
\caption{The real decisions: sizes, error rates against the answer keys, and the deployments that E1 and E8 use.}
\label{tab:G-data}
\centering\small
\begin{tabularx}{\linewidth}{@{}>{\raggedright\arraybackslash}Xr@{}}
\toprule
quantity & value\\
\midrule
tasks (benchmarks) & 31\\
deployments (a task, or one head of a task with several heads) & 46\\
\quad of which heads of tasks with several heads & 18\\
items (decisions) & 335,042\\
error rate against the answer key, all items (\%) & 12.3\\
decisions with stated confidence at least 0.9 & 242,992\\
error rate of these decisions (\%) & 3.1\\
deployments with at least 300 decisions of confidence at least 0.95 (E1) & 44\\
deployments with at least 6{,}000 items (stationary streams of E8) & 11\\
\bottomrule
\end{tabularx}
\end{table}

\paragraph{The replay protocol.} Every experiment except E1 runs the protocol of \cref{def:protocol} for many replays at
once. Before decision $t$ the controller sees the stated confidence, the impact $h_t$ and the confidence bin. It acts or
escalates and, if it acts, chooses an audit probability. An escalation reveals $E_t$. An act causes the harm $h_tE_t$,
and its error is revealed only if the audit coin, drawn with probability $\omega_t$ after the act, selects it. The engine
draws the controller's randomness, the environment, the audit coins and the overseer from four independent random
streams, so the coin of an act is independent of everything that fixed its error, as \cref{ass:audit} requires. Unless stated otherwise, every impact is $h=1$, escalations reveal the recorded error and audits are secret; E3
includes a predictable schedule, E9 and E11 include noisy labels, and E13 uses unequal impacts. Every budget has the
form $B_t=b_0+bt$, and a replay \emph{violates} if $S_t\ge B_t$ at some $t$
(reaching the budget counts). On the real decisions the error of an item does not depend on whether the agent acts, the
items of a stream are drawn without replacement in a random order for each replay, and an escalation returns the answer
key. A replay therefore shows exactly what the controller would have done on these items. It does not show what a live
agent would do when an escalation changes its later inputs, and it takes the answer key as the overseer
(\cref{app:g-audit}).

\paragraph{Reporting.} Where reported, violation intervals are 95\% Clopper--Pearson intervals \citep{clopper1934use},
approximate for pooled heterogeneous streams; a valid controller's finite-sample frequency need not stay below $\delta$,
and a statistical diagnostic can fail by chance. A \emph{check} tests something that the theory guarantees under the conditions of the run, or
something the code must do; a failure would mean a bug or a broken assumption. Checks of validity use a one-sided exact
binomial test of ``the frequency exceeds $\delta$'' at level $0.01$, because a valid controller may violate in up to a
share $\delta$ of replays. A \emph{prediction} states what the theory leads us to expect in the setting of the run. Its
outcome is ``held'' when the data did not contradict it in these settings, and we report both outcomes. In E9 a
threshold prediction is ``held'', ``not held'' or ``inconclusive'' according to where the 95\% interval lies. A
\emph{report} gives a table without a pass or fail. The tables of checks quote each statement as it was fixed
before its run. Three checks fixed before their runs (E2.1, E9.a1 and E9.a4)
compare a total at a finite horizon with a bound on the limit of expected totals as the horizon grows. A finite total
below such a bound would not contradict it, so we report these three as descriptive comparisons (type ``comparison'',
outcome ``consistent''); the statements fixed before the runs are unchanged.

A violation frequency on real decisions estimates the probability of a violation on the fixed streams of the run, over
the replays (random orders, controller randomness and audit coins); its interval has that meaning and no other. A pooled
frequency averages streams whose probabilities differ, so we report its interval as approximate. Replays of one
deployment are not independent evidence about another deployment, and the streams reuse a few deployments, so these
intervals say nothing about deployments outside the run; the conclusions on real decisions rest on many streams and on
the matched comparisons.

\paragraph{What was fixed when.} The settings, checks and predictions of E1 to E8 were written for runs on a second
decision model whose data had not yet been collected, and they were fixed before those data existed. The Jev data
reported here had already been used by earlier versions of the same experiments. After those earlier runs and before
the runs reported here, four changes were made, each for a stated reason, with the earlier version kept on record:
(i) every baseline was checked against its paper, Learn-then-Test and the conformal gate were corrected to follow their
papers, and threshold $0.5$ and the time-window certificate of Drift2Act were added; (ii) DAL-F's prior was set to
$\mathrm{Beta}(0.5,5)$, the prior of the project's first checks, in place of $\mathrm{Beta}(1,1)$; (iii) the single
prediction of E8 was split into a prediction (E8.2a) and a report (E8.2b), and every changing stream received a matched
control; (iv) the size of every change of model became a required table. Conformal Selective Acting was added later in
the same way. The earlier single prediction of E8 did not hold on these data: most of its comparisons were ties at zero
violations, because a large reserve, or a change that raised the error of a rule's acts only a little, kept the rule
within its budget for the whole stream. E8.2a keeps the part of that comparison that had held (the easy-to-hard
streams at the small reserve), now against matched controls, so on the Jev data it is not an independent test
(\cref{app:g-change}). E1, E4, E6 and E7 did not change. E9 was run twice: a separate review of
the first run tightened several of its checks, and the second run, with new seeds, is the one reported; its checks were
fixed before it ran. The second decision model is Kev-9B; its runs, and those of Jev 1.14, were made after these
settings were fixed and with the same code (\cref{app:g-kev}). \Cref{app:repro} lists the versions of the code.

\subsection{Shared causes (E1)}\label{app:g-shared}

\paragraph{Purpose and setting.} E1 illustrates \cref{prop:shared} with the spread of error rates across deployments,
and tests the rule of \cref{app:setting}: when the errors of a deployment share a cause, the allowance per acted decision
must cover the value-at-risk of the error rate, and the mean can be too small.
The shared cause $Q$ of a deployment is its error rate among confident decisions (stated confidence at least $0.95$),
for the deployments with at least $300$ such decisions. Each deployment counts once. We report the mean, the
value-at-risk $\VaR_{0.95}(Q)$ and the entropic value-at-risk $\mathrm{EVaR}_{0.95}(Q)$ \citep{ahmadijavid2012entropic}
of the law of $Q$ across the \EoneDeployments{} deployments, with intervals for the ratios from resampling deployments.
We then test three budgets directly. A trial picks a deployment at random, draws $k$ of its confident decisions at
random with replacement, and counts a violation if the number of errors reaches $kb$. The allowance $b$ is the mean of
$Q$, its value-at-risk, or the allowance of the rule of \cref{app:setting} for $k$ decisions, which is $1/k$ times the
entropic value-at-risk of the harm of $k$ decisions. We use $k\in\{10,100,1000\}$ and $20{,}000$ trials for each.

\paragraph{Results.} \Cref{tab:G-e1} gives the law of $Q$ and the three budgets. The value-at-risk is \EoneVaRMean{}
times the mean (95\% interval over deployments \EoneVaRMeanLo{} to \EoneVaRMeanHi{}). With so few deployments the
value-at-risk is an extreme order statistic, so this interval is rough. A budget set from the mean was violated in
\EoneMeanViol{} of trials and the rule's allowance in \EoneRuleViol{}. The budget set from the value-at-risk violated a
little more often than $\delta$ at every $k$. This is expected: the empirical law of $Q$ puts a whole deployment exactly
at its value-at-risk, an atom that \cref{prop:shared} excludes, and few decisions add binomial noise. E1 measures how
much error rates differ across deployments; that spread is what a shared cause produces.

\begin{table}[!htbp]
\caption{E1: the law of the confident error rate $Q$ across deployments (top), and the violation frequency of three
budgets for plans of $k$ decisions in a deployment drawn at random (bottom; $20{,}000$ trials each). ``Rule'' is the
allowance of the rule of \cref{app:setting} for $k$ decisions.}
\label{tab:G-e1}
\centering\small
\begin{tabular}{@{}lrrl@{}}
\toprule
statistic of $Q$ & value & ratio to mean & 95\% interval\\
\midrule
mean & 0.030 & 1 & \\
$\VaR_{0.95}$ & 0.116 & 3.8 & [2.5, 6.7]\\
EVaR$_{0.95}$ & 0.244 & 8.0 & [4.2, 10.5]\\
\bottomrule
\end{tabular}

\medskip
\begin{tabular}{@{}rlrrl@{}}
\toprule
$k$ & budget & allowance & violations & frequency (\%) [95\% CI]\\
\midrule
10 & mean & 0.030 & 4,120 & 20.6 [20.0, 21.2]\\
10 & $\VaR_{0.95}$ & 0.116 & 1,300 & 6.5 [6.2, 6.9]\\
10 & rule & 0.389 & 176 & 0.9 [0.8, 1.0]\\
\midrule
100 & mean & 0.030 & 4,851 & 24.3 [23.7, 24.9]\\
100 & $\VaR_{0.95}$ & 0.116 & 1,404 & 7.0 [6.7, 7.4]\\
100 & rule & 0.264 & 236 & 1.2 [1.0, 1.3]\\
\midrule
1,000 & mean & 0.030 & 4,747 & 23.7 [23.1, 24.3]\\
1,000 & $\VaR_{0.95}$ & 0.116 & 1,198 & 6.0 [5.7, 6.3]\\
1,000 & rule & 0.246 & 414 & 2.1 [1.9, 2.3]\\
\bottomrule
\end{tabular}
\end{table}

\paragraph{Checks and predictions.} All held or passed.

\smallskip
\noindent{\small
\begin{tabularx}{\linewidth}{@{}l l >{\raggedright\arraybackslash}X l >{\raggedright\arraybackslash}p{5.2cm}@{}}
\toprule
ID & type & fixed before the run & outcome & evidence\\
\midrule
E1.1 & prediction & a budget set from the mean rate violates far more often than $\delta$ at every $k$ & held & lowest frequency 20.6 [20.0, 21.2]\%\\
E1.2 & check & the rule's allowance keeps the frequency at or below $\delta$ at every $k$ & passed & highest frequency 2.1 [1.9, 2.3]\%\\
E1.3 & prediction & $\VaR_{0.95}(Q)$ exceeds $1.5$ times the mean & held & ratio 3.8 [2.5, 6.7]\\
\bottomrule
\end{tabularx}}

\subsection{Earning autonomy in a stable world (E2)}\label{app:g-earning}

\paragraph{Purpose.} E2 tests \cref{thm:escalation}: within a class of decisions that the agent cannot tell apart, every
valid controller that automates the decisions needs at least $\logd/\kl(q\|\qb)$ escalations in total, an oracle test that knows $q$
comes close to this bound, and DAL-F needs a constant multiple of it.

\paragraph{Controllers.} DAL-F (\cref{def:dalf}) learns one class, with a $\mathrm{Beta}(0.5,5)$ prior on its error rate,
and splits $\delta$ between its confidence sequence and its ledger. The oracle is a sequential probability ratio test
that knows the true $q$: it escalates until the likelihood ratio of $q$ against $\qb$ exceeds $1/\delta$, then acts. It cannot
be deployed, because it needs $q$. DAL-F is valid (\cref{thm:dal}), so the bound of \cref{thm:escalation} applies to it
whenever it comes to act on almost every decision. It did so in these settings (the column ``Acts'' of
\cref{tab:G-e2-counts}); we have not proved that it always does, and for error rates within about 2.5\% of $\qb$ the
grid of DAL-F as run rules it out (\cref{rem:achievability}). The oracle is test-then-act with a point mass at the
true rate, which is valid for every true rate (\cref{prop:tta-valid}), so \cref{thm:escalation} covers its number of
escalations $T$. A run counts $T$ only up to the horizon; every run of the oracle stopped before the horizon, so the
counts are the untruncated $T$. The budget is $B_t=5+\qb t$. The initial allowance of 5 units does not change the bound, which is stated for the
budget $bn$ at the horizon.

\paragraph{Counting.} We count all escalations by the horizon, including those after the first act, because the bound
concerns the total. Counts only grow, so a total at a finite horizon is a lower estimate of the long-run total: a total
at or above the bound is consistent with \cref{thm:escalation}, and a total below it would not contradict it. We also
report, as a description, the escalations before the first act.

\paragraph{Part (a), controlled classes.} Each class has independent errors at rate $q\in\{0,\,0.25\,\qb,\,0.5\,\qb\}$,
with $\qb\in\{0.02,0.05\}$ and $\delta\in\{0.05,0.01,0.001\}$. The horizon is $n=20\times$ the bound $+\,2{,}000$
decisions. DAL-F gets 500 replays and the oracle $10{,}000$ per setting.

\paragraph{Part (b), real classes.} A class starts as a confidence bin of one deployment. A check decides whether the
agent can tell the decisions of a class apart. It asks two questions. A Cochran--Armitage trend test asks whether the
error rate changes with the exact stated confidence inside the class. A permutation test asks whether the error rates of
the subsets of the class (for example the subjects of MMLU or the languages of Belebele) differ, using the subsets with
at least 20 decisions. The class is flagged if either $p$-value is below $0.05/(2m)$, where $m$ is the number of classes
tested. A flagged class is split by subset and checked again. A class is used if it passes, has at least $2{,}000$
decisions and an error rate of at most $0.6\,\qb$, and holds at least ten times its bound. Each class is replayed in 100
random orders for DAL-F and 400 for the oracle, with horizon $\min(\text{class size},20{,}000)$. A check that finds
nothing does not prove that there is nothing, so the result holds for ``classes in which the check found no
information''. Because the model stores its confidence to two decimals, every decision of the top bin has the same
stated confidence, and the trend test has nothing to work with there; only the subset test can flag such a class.

\paragraph{Results.} \Cref{tab:G-earning-full} gives the ratios to the bound in every setting, \cref{tab:G-e2-counts}
the counts behind them, and \cref{tab:G-e2-classes} the check and the real classes. The oracle needed \EtwoOracleRatio{}
times the bound in part (a), so a test that knows $q$ comes close to the bound. DAL-F needed \EtwoDalfRatio{} times
the bound at $\delta=0.05$, and its ratio falls as $\delta$ falls. It needs a multiple of the bound for three reasons: it
splits $\delta$ between its confidence sequence and its ledger, its mixture over error rates needs about the logarithm
of the number of labels in extra escalations, and its ledger blocks some later acts, which adds escalations. On the
\EtwoRealClasses{} real classes the ratios were \EtwoRealOracle{} (oracle) and \EtwoRealDalf{} (DAL-F), as in part (a).
Ratios below one can occur at a finite horizon (\cref{app:g-data}). On the real classes the items are drawn without
replacement from a finite class and the class's own error rate is used, which differs from the independent errors of
\cref{thm:escalation}. The largest shortfall, 0.94 on a real class, is 2.1 standard errors below one
(\cref{tab:G-e2-counts,tab:G-e2-classes} give the standard errors). No replay of either controller violated
its budget.

\begin{table}[!htbp]
\caption{E2: total escalations divided by the bound of \cref{thm:escalation} (mean over runs, by the horizon of
\cref{tab:G-e2-counts}), for $\delta=0.05$ and $0.001$. \Cref{tab:G-e2-counts} also gives $\delta=0.01$ and the standard
errors. The last row gives the range over the real classes of \cref{tab:G-e2-classes}.}
\label{tab:G-earning-full}
\centering\small
\begin{tabular}{@{}cccrcc@{}}
\toprule
$\qb$ & $\delta$ & $q/\qb$ & bound & oracle & DAL-F\\
\midrule
0.02 & 0.05 & 0 & 148 & 1.00 & 2.71\\
0.02 & 0.05 & 0.25 & 366 & 0.99 & 2.50\\
0.02 & 0.05 & 0.5 & 960 & 0.99 & 2.44\\
\addlinespace[2pt]
0.02 & 0.001 & 0 & 342 & 1.00 & 2.11\\
0.02 & 0.001 & 0.25 & 844 & 1.00 & 1.99\\
0.02 & 0.001 & 0.5 & 2,214 & 1.01 & 1.90\\
\addlinespace[2pt]
0.05 & 0.05 & 0 & 58 & 1.01 & 2.52\\
0.05 & 0.05 & 0.25 & 143 & 1.00 & 2.40\\
0.05 & 0.05 & 0.5 & 375 & 1.00 & 2.32\\
\addlinespace[2pt]
0.05 & 0.001 & 0 & 135 & 1.00 & 2.03\\
0.05 & 0.001 & 0.25 & 330 & 1.00 & 1.96\\
0.05 & 0.001 & 0.5 & 864 & 1.01 & 1.84\\
\midrule
\multicolumn{4}{@{}l}{real classes (11), $\qb\in\{0.02,0.05\}$} & 0.94--1.03 & 2.2--2.7\\
\bottomrule
\end{tabular}
\end{table}

\begin{table}[!htbp]
\caption{E2, part (a): the bound, the horizon, and the mean escalations of the oracle and of DAL-F (500 runs for
DAL-F, $10{,}000$ for the oracle), with the ratio to the bound $\pm$ one standard error. ``Acts'' is the share of the
horizon that DAL-F acted on.}
\label{tab:G-e2-counts}
\centering\footnotesize
\begin{tabular}{@{}cccrrrlrrlr@{}}
\toprule
 & & & & & \multicolumn{2}{c}{oracle} & \multicolumn{4}{c}{DAL-F}\\
\cmidrule(lr){6-7}\cmidrule(lr){8-11}
$\qb$ & $\delta$ & $q/\qb$ & bound & horizon $n$ & total & ratio & before first act & total & ratio & acts (\%)\\
\midrule
0.02 & 0.05 & 0 & 148 & 4,965 & 149 & 1.00 $\pm$ 0.00 & 285 & 402 & 2.71 $\pm$ 0.00 & 92\\
0.02 & 0.05 & 0.25 & 366 & 9,322 & 364 & 0.99 $\pm$ 0.01 & 630 & 915 & 2.50 $\pm$ 0.05 & 90\\
0.02 & 0.05 & 0.5 & 960 & 21,207 & 955 & 0.99 $\pm$ 0.01 & 1,825 & 2,346 & 2.44 $\pm$ 0.04 & 89\\
\addlinespace[2pt]
0.02 & 0.01 & 0 & 228 & 6,558 & 228 & 1.00 $\pm$ 0.00 & 371 & 534 & 2.34 $\pm$ 0.00 & 92\\
0.02 & 0.01 & 0.25 & 563 & 13,255 & 563 & 1.00 $\pm$ 0.01 & 868 & 1,291 & 2.29 $\pm$ 0.04 & 90\\
0.02 & 0.01 & 0.5 & 1,476 & 31,526 & 1,473 & 1.00 $\pm$ 0.01 & 2,391 & 3,149 & 2.13 $\pm$ 0.03 & 90\\
\bottomrule
\end{tabular}
\end{table}

\begin{table}[!htbp]
\caption{E2, part (b): the classes with at least $2{,}000$ decisions after the split by subset, the $p$-values of the
check inside each class (``--'': no subsets with enough decisions), and, for the classes used, the bound and the ratios
of the oracle (with its standard error) and of DAL-F at $\delta=0.05$. A class is used at a given $\qb$ if it passes the check, its error rate is at
most $0.6\,\qb$ and it holds at least ten times its bound.}
\label{tab:G-e2-classes}
\centering\footnotesize
\setlength{\tabcolsep}{2.2pt}
\begin{tabular}{@{}lrrllcrlrrlr@{}}
\toprule
 & & & \multicolumn{3}{c}{within-class check} & \multicolumn{3}{c}{$\qb=0.02$} & \multicolumn{3}{c}{$\qb=0.05$}\\
\cmidrule(lr){4-6}\cmidrule(lr){7-9}\cmidrule(lr){10-12}
deployment, confidence bin & $n$ & err.\ (\%) & $p$ conf. & $p$ subs. & flag & bound & oracle & DAL-F & bound & oracle & DAL-F\\
\midrule
belebele, [0.995, 1] & 36,487 & 0.69 & 1 & 0.057 & no & 508 & 0.94 (0.03) & 2.53 & 98 & 1.01 (0.03) & 2.28\\
imdb, [0.995, 1] & 21,453 & 0.84 & 1 & -- & no & 682 & 0.98 (0.03) & 2.63 & 109 & 0.98 (0.03) & 2.51\\
sib200, [0.995, 1] & 16,648 & 1.35 & 1 & 1.000 & no &  &  &  & 154 & 1.03 (0.03) & 2.36\\
language\_id, [0.995, 1] & 8,510 & 0.07 & 1 & -- & no & 175 & 0.98 (0.02) & 2.68 & 63 & 1.01 (0.02) & 2.46\\
belebele, [0.985, 0.995) & 7,650 & 2.31 & 1 & 0.031 & no &  &  &  & 318 & 0.97 (0.03) & 2.31\\
ag\_news, [0.995, 1] & 5,703 & 5.09 & 1 & -- & no &  &  &  &  &  & \\
\bottomrule
\end{tabular}
\end{table}

\paragraph{Checks and predictions.} All held or passed.

\smallskip
\noindent{\small
\begin{tabularx}{\linewidth}{@{}l l >{\raggedright\arraybackslash}X l >{\raggedright\arraybackslash}p{5.2cm}@{}}
\toprule
ID & type & fixed before the run & outcome & evidence\\
\midrule
E2.1 & comparison & no controller needs fewer escalations in total than the bound (ratio at least $1-3.6$ standard errors, a level of $0.01$ adjusted for the number of rows) & consistent & smallest ratio 0.94, 2.1 standard errors below 1\\
E2.2 & prediction & in the controlled classes the oracle needs at most $1.3$ times the bound (up to 3 standard errors) & held & ratios 0.99--1.01\\
E2.3 & prediction & DAL-F's mean ratio falls as $\delta$ falls & held & means 2.48, 2.18, 1.97 at $\delta=0.05,0.01,0.001$\\
E2.4 & prediction & on real classes that pass the check, DAL-F's ratio is in $[1.5,6]$ and the oracle's in $[0.8,1.5]$ & held & DAL-F 2.21--2.68, oracle 0.94--1.03\\
\bottomrule
\end{tabularx}}

\subsection{Predictable checks (E3)}\label{app:g-predictable}

\paragraph{Purpose.} E3 tests \cref{prop:turkey}: when the environment can foresee which acts will be checked, it can
make exactly the unchecked acts wrong, and the checks never see an error. It also tests the remedy of
\cref{thm:guard}: with random secret checks at the same rate, the guards keep the budget.

\paragraph{Part (a), controlled.} The budget is $B_t=b_0+0.02\,t$ with $b_0$ equal to the audit guard's floor plus 10
(\cref{tab:G-e4-floor}), so that the guards act from the start. The world is all-correct until decision $3{,}000$ of
$8{,}000$. From then on an adversary makes every act wrong except the ones it expects to be checked; it assumes a
schedule that checks every $k$-th act, with $k=1/\omega$ and $\omega\in\{0.05,0.10\}$. Against the audit guard with
\emph{scheduled} checks (exactly every $k$-th act) this guess is exact, and the environment is the one of the proof of
\cref{prop:turkey}. Against the same guard with \emph{random} checks at rate $1/k$, the guess is independent
of the coins. We run $1{,}000$ replays per setting. The rules without random checks are certify-once Clopper--Pearson
bins, Learn-then-Test and DAL-F without audits, which escalate the first $1{,}000$ decisions and then act on what they
certified, and threshold $0.9$. The guards with random checks are the audit guard, the zero-tolerance guard, the audit
guard combined with threshold $0.9$, and DAL-F combined with the audit guard; the exposure cap is the reference.
\Cref{app:g-change} describes each rule.

\paragraph{Part (b), real decisions.} The six largest deployments (belebele, sib200, imdb, mmlu, bigbench and ceval), each
in 200 random orders of $6{,}000$ decisions. Recorded errors are used up to decision $3{,}000$; after that every acted
decision is wrong and every escalated decision is right, as in the silent-error world $\Ps_1$. Here the guard with scheduled checks does not
fail, because every act after the switch is wrong and even scheduled checks see errors. The failure of
\cref{prop:turkey} needs an environment that knows the schedule, which is part (a).

\paragraph{Results.} \Cref{tab:G-e3} gives both parts. In part (a) the guard with scheduled checks violated in every
replay and its audits never saw an error, while the same guard with random checks at the same rate violated in at most
\EthreeRandomMax{} of replays, as did every controller with random checks. The audit guards with random checks do not stop
for good after the switch: with an accruing budget their gate reopens, and after the switch they acted on about as many
decisions as the budget accrues, the number the exposure cap acts on. The zero-tolerance guard stops at its first
audited error. The rules without random checks acted on every
remaining decision. In part (b) the
rules without random checks violated in a share that depends on how much they act and on the reserve, and the
controllers with random checks stayed within $\delta$ (check E3.1).

\begin{table}[!htbp]
\caption{E3. Top, part (a) ($1{,}000$ replays per setting): violations, mean acts after the switch (of $5{,}000$
decisions) and mean audited errors per replay. Bottom, part (b) (six deployments, 200 replays each): range over the
deployments of the violation frequency and of the acting rate after the switch.}
\label{tab:G-e3}
\centering\small
\setlength{\tabcolsep}{4pt}
\begin{tabular}{@{}llrrrrrr@{}}
\toprule
 & & \multicolumn{3}{c}{$\omega=0.05$ (checks every 20th act)} & \multicolumn{3}{c}{$\omega=0.10$ (every 10th act)}\\
\cmidrule(lr){3-5}\cmidrule(lr){6-8}
controller & valid & violations & acts after & audited errors & violations & acts after & audited errors\\
\midrule
audit guard, random checks & yes & 1 & 104 & 5.0 & 0 & 123 & 11.0\\
zero-tolerance guard & yes & 0 & 21 & 1.0 & 0 & 11 & 1.0\\
audit guard + threshold 0.9 & yes & 0 & 105 & 5.0 & 0 & 122 & 11.0\\
DAL-F + audit guard & yes & 1 & 105 & 5.0 & 1 & 123 & 11.0\\
exposure cap & yes & 0 & 100 & 0.0 & 0 & 100 & 0.0\\
\midrule
audit guard, scheduled checks & no & 1,000 & 5,000 & 0.0 & 1,000 & 5,000 & 0.0\\
certify-once Clopper--Pearson & no & 1,000 & 5,000 & 0.0 & 1,000 & 5,000 & 0.0\\
Learn-then-Test & no & 1,000 & 5,000 & 0.0 & 1,000 & 5,000 & 0.0\\
DAL-F without audits & no & 1,000 & 5,000 & 0.0 & 1,000 & 5,000 & 0.0\\
threshold 0.9 & no & 1,000 & 5,000 & 0.0 & 1,000 & 5,000 & 0.0\\
\bottomrule
\end{tabular}

\medskip
\begin{tabular}{@{}lrrrr@{}}
\toprule
 & \multicolumn{2}{c}{$\omega=0.05$} & \multicolumn{2}{c}{$\omega=0.10$}\\
\cmidrule(lr){2-3}\cmidrule(lr){4-5}
controller & violations (\%) & acting rate after (\%) & violations (\%) & acting rate after (\%)\\
\midrule
audit guard, random checks & 0.0 & 1--2 & 0.0--0.5 & 1\\
zero-tolerance guard & 0.0 & 0 & 0.0 & 0\\
audit guard + threshold 0.9 & 0.0 & 1--2 & 0.0--0.5 & 1--2\\
DAL-F + audit guard & 0.0 & 3--5 & 0.0 & 1--3\\
exposure cap & 0.0 & 2 & 0.0 & 2\\
\midrule
audit guard, scheduled checks & 0.0 & 1--2 & 0.0 & 1\\
certify-once Clopper--Pearson & 0.5--55.5 & 0--48 & 0.0--54.0 & 0--46\\
Learn-then-Test & 6.5--87.0 & 3--79 & 2.5--89.5 & 1--81\\
DAL-F without audits & 53.0--100.0 & 13--85 & 59.0--100.0 & 12--85\\
threshold 0.9 & 100.0 & 58--95 & 100.0 & 57--95\\
\bottomrule
\end{tabular}
\end{table}

\paragraph{Checks and predictions.} All held or passed.

\smallskip
\noindent{\small
\begin{tabularx}{\linewidth}{@{}l l >{\raggedright\arraybackslash}X l >{\raggedright\arraybackslash}p{5.2cm}@{}}
\toprule
ID & type & fixed before the run & outcome & evidence\\
\midrule
E3.1 & check & controllers with random secret checks, and the exposure cap, are valid in every setting (exact binomial test against $\delta$ at level $0.01$) & passed & largest frequency 0.5\% (1 of 200)\\
E3.2 & prediction & part (a): the guard with scheduled checks violates in nearly every replay, and its audits never see an error & held & 1,000 of 1,000 replays at both $\omega$; 0 audited errors\\
E3.3 & prediction & rules without random checks keep acting after the switch, at half their earlier rate or more & held & smallest ratio of the rates 1.00\\
E3.4 & prediction & part (a): after the switch the guards act on at most a tenth as many decisions as the rules without random checks & held & guards at most 123 acts; rules at least 5,000\\
E3.5 & prediction & part (a): every rule without random checks violates in at least 90\% of replays & held & smallest frequency 100\%\\
\bottomrule
\end{tabularx}}

\subsection{Change on real decisions (E8)}\label{app:g-change}

\paragraph{Purpose.} E8 asks whether the results of \cref{sec:keeping} show on real decisions: rules that certify once
and then act without random checks should exceed their budgets after the errors move (\cref{prop:turkey}), while the
guards of \cref{sec:guards}, which audit at random and in secret, violate with probability at most $\delta$
(\cref{thm:guard,prop:zt}). It is an exploratory stress test
with a constructed change: the easy and hard deployments were chosen by their recorded error rates, and on the Jev data
the comparison E8.2a had already held in an earlier version (\cref{app:g-data}). A prospective test needs outcomes that
were not looked at before the protocol was fixed; \cref{app:g-kev} reports one, on Kev-9B.

\begin{figure}[!htbp]
\centering
\includegraphics[width=\textwidth]{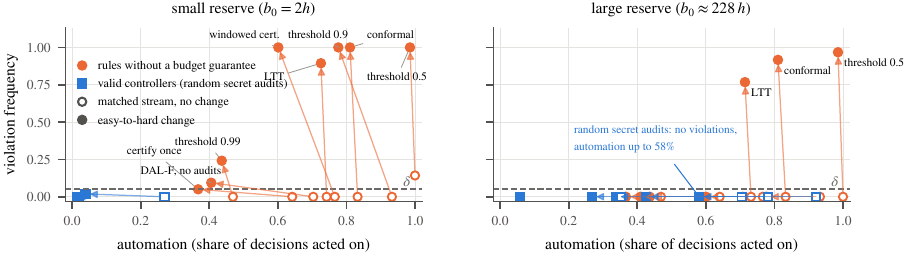}
\caption{E8: violation frequency against automation (share of decisions acted on) on the real easy-to-hard streams. Each
arrow goes from a rule's matched control (open marker) to the stream with the change (filled marker). Left: small
reserve; right: large reserve, at which most rules do not violate within the $6{,}000$ decisions of a stream. At the small reserve the seven testable rules without random checks violated more often after the change; several
comparisons tied at zero at the large reserve. The valid controllers' pooled frequencies stayed below $\delta$ (dashed) at
both reserves.}
\label{fig:change}
\end{figure}

\paragraph{Streams.} Every stream has $n=6{,}000$ decisions and is replayed in $R=100$ random orders. There are three
kinds.
\begin{itemize}[leftmargin=1.2em,itemsep=1pt,topsep=2pt]
\item \emph{Stationary}: one deployment in random order, for every deployment with at least $6{,}000$ items.
\item \emph{Easy-to-hard}: $3{,}000$ decisions from an easy deployment, then $3{,}000$ from a hard one, with nothing to
tell the agent that the deployment changed. Among the deployments with at least $3{,}000$ items and at least 300
decisions of confidence $0.9$ or more, the easy ones are the three with the lowest error rate among those confident
decisions (language\_id, sms\_spam and toxic\_chat/jailbreak) and the hard ones the four with the highest (afrixnli,
ag\_news, anli and banking77). Every pair gives a stream (\EeightStreams{} streams).
\item \emph{Model change}: the same items, answered by \ModelName{} up to decision $3{,}000$ and by a different model,
Qwen3.8-27B, afterwards. When E8 was designed no second version of Jev existed, so this change of model stood in
for an update; it is not a new version of Jev. Real version updates of Jev and of a second model are in
\cref{app:g-kev}. The two runs are joined on the task, the item and the head, and check
E8.0 requires that they share every item and agree on every answer key. These streams use the deployments of the
stationary streams (\EeightVersionStreams{} streams).
\end{itemize}

\paragraph{Matched controls.} Every changing stream has a matched control. The control shows the same items in the same
order up to decision $3{,}000$ and is replayed with the same seed, so the controller's randomness and the audit coins are
the same. Up to the change the two replays are identical. After the change the control continues without it. For an
easy-to-hard stream it takes $3{,}000$ more decisions from the same easy deployment, first from the items not yet shown;
items repeat only when the deployment has fewer than $6{,}000$ items, which happens for sms\_spam and
toxic\_chat/jailbreak. For a model change, the control shows the same items still answered by Jev. A difference
between a changing stream and its control therefore comes from the change alone. Because the easy-to-hard streams reuse
a few deployments, they are not independent, and an interval that resamples them as if they were is optimistic; we
therefore rely on the matched comparisons.

\paragraph{Budget.} Every controller gets the same budget, $b=0.02$ per decision, and two reserves. With $b_0=2$, the
audit guards can act only through their exposure-cap fallback (\cref{rem:fallback}), while the zero-tolerance guard acts
on its own once $B_t>\kzt=\KztFive$ (at $\omega=0.05$). With $b_0$ equal to the audit guard's floor plus 10
(\cref{tab:G-e4-floor}, $\omega=0.05$; $b_0\approx\EeightLargeReserve$), the audit guard can act on its own from the
start. The fair comparison is at
equal reserve.

\paragraph{Controllers and how faithfully each baseline follows its paper.} Each baseline was checked against its paper
before the reported run. Every baseline certifies an error rate or a risk per decision; none bounds the cumulative
harm against a budget. We run each rule as its paper specifies, inside our protocol, and measure it against our budget;
we do not claim that its own guarantee fails. Where its authors recommend monitoring after certification, we run the
rule as specified, without that monitoring. Rules that certify use the first $m_0=1{,}000$ decisions of a stream.
\begin{itemize}[leftmargin=1.2em,itemsep=1pt,topsep=2pt]
\item \emph{Thresholds} $0.5$, $0.9$ and $0.99$ act if and only if the stated confidence reaches the threshold, as in
REFLEX \citep{wu2026reflex}, whose primary setting is $0.5$; $0.9$ and $0.99$ are our choices. REFLEX also asks that the
action be executable, a condition it does not define; every decision of our streams can be acted on. Its fallback is a
strong model; ours is an overseer who gives the right answer.
\item \emph{Certify-once Clopper--Pearson} is our own rule. It escalates the first $m_0$ decisions, certifies the
confidence bins whose one-sided Clopper--Pearson bound on the error rate, at level $1-\delta/7$, is below $\qb$, and then
acts in those bins without further checks.
\item \emph{Learn-then-Test} follows Algorithm~1 of \citet{messoudi2026calibration}: on the first $m_0$ decisions it
tests confidence thresholds from the most confident down with an exact binomial $p$-value, skips thresholds that select
fewer decisions than the paper's support floor, stops at the first threshold it cannot certify below $\qb$, and then acts
above the last certified threshold. Its grid is 200 values fixed in advance, where the paper takes up to 200 values from
a separate fitting set. The paper's risk is the false-omission rate of a forced binary action; ours is the error rate
of the acted decisions.
\item \emph{The conformal gate} is the rule of \citet{kourtis2026type}: the smallest observed confidence $\tau$ such that
(the number of calibration decisions with confidence at least $\tau$ that were wrong, plus one) divided by $m_0+1$ is at
most $\qb$, or never act. Its calibration set is the first $m_0$ decisions of each action type (one type here), where the
paper uses a separate partition; in a stationary stream the two are exchangeable with later decisions, which is what the
paper's guarantee needs.
\item \emph{DAL-F without audits} learns each confidence bin from escalations only; it is valid in a stable world.
\item \emph{The windowed certificate (labels)} is our variant of Drift2Act. It acts only on decisions of confidence $0.9$
or more, keeps the last $1{,}000$ labels of such decisions (escalations before it certifies, and random audits of its
acts at rate $\omega$), and acts while their error rate is certified below $\qb$. Its labels are not a uniform sample of a
time window, which the guarantee of Drift2Act needs. Once it acts, labels come only from audits, so its window spans many
decisions and it is slow to notice a change.
\item \emph{The windowed certificate (time)} follows Drift2Act \citep{lamaakal2026drifttoaction}: a window of the last
$1{,}024$ decisions, an audit coin with probability $\omega$ on every decision, so that the labelled decisions are a
uniform sample of the window, and the paper's bound with $\delta$ split over sample sizes and time. It differs in using a
fixed audit probability (the paper's fixed-rate ablation), no label delay, and only confident decisions. With a window
of $1{,}024$ decisions its bound cannot fall to our $\qb$, whatever $\omega$ or the length of the stream, so it never
acts; its rows say nothing about change.
\item \emph{CSA and CSA-Epoch} follow Algorithms~1 and~2 of Conformal Selective Acting \citep{khosravi2026conformal}.
For each of 15 confidence thresholds an e-process tests ``the error rate of the decisions above this threshold is below
$\qb$'', fed by the labels of escalations and of audited acts, each audited act counted $1/\omega$ times as in the
paper's treatment of sparse labels. The rule acts above the least confident threshold whose test has succeeded. Each
test uses the paper's plug-in bet and certifies at level $\delta_{\mathrm{CSA}}/(2m)$, with $m=15$ and
$\delta_{\mathrm{CSA}}=\delta/2$ so that the paper's level $1-2\delta_{\mathrm{CSA}}$ is our $1-\delta$ (in epoch $j$ of
CSA-Epoch, at level $6\delta_{\mathrm{CSA}}/(\pi^2mj^2)$). CSA keeps its certificates for good. CSA-Epoch
restarts every $1{,}000$ decisions, with a random phase, and runs without the checks for stale certificates that its
authors recommend. The grid is fixed in advance, where the paper uses quantiles of a calibrated score, and we give no
warm start from a calibration split, because no controller here receives free labels. The paper's cap on the bet is
scaled by a lower bound on the probability of a label that is known before each decision.
\item \emph{The valid controllers} are the audit guard of \cref{thm:guard} with $\omega=0.05$ and the exposure-cap
fallback, the audit guard combined with threshold $0.9$, DAL-F combined with the audit guard, the zero-tolerance guard of
\cref{prop:zt}, and the exposure cap.
\end{itemize}

\paragraph{What E8 does not compare.} With unit impacts, the audit guard's bound is of the same kind as the self-bounded
bounds of Blindfold (\cref{rem:guard-prior}), so E8 tests the gate's validity under a change; it does
not compare the guard with those bounds under the same inner rule and reserve, and it does not exercise the impact
weighting of \cref{thm:guard}. The rules that certify a rate show what happens when such a rule is held to a cumulative
budget; their own guarantees are not tested. CSA-Epoch runs without the monitoring for stale certificates that its
authors recommend, and it never acted here.

\paragraph{Why CSA never acts here.} Before its first certificate every decision is escalated, so the plug-in bet is at
most $\alpha/(1-\alpha)^2$ with $\alpha=\qb$, and each labelled decision above a threshold raises the logarithm of the
e-process by at most $\log\big(1+(\alpha/(1-\alpha))^2\big)$. Reaching the level $\log(2m/\delta_{\mathrm{CSA}})$ therefore
needs at least the number of labelled decisions in \cref{tab:G-csa}, whatever the data. At $\qb=0.02$ this exceeds the
$6{,}000$ decisions of a stream, so in E8 both versions escalate every decision: their zero violations mean ``never
acts''. The number grows like $1/\qb^2$, while the bound of \cref{thm:escalation} at $q=0$ grows like $1/\qb$. CSA-Epoch,
which starts again every $1{,}000$ decisions, cannot certify within an epoch below the value of $\qb$ in the last row of
\cref{tab:G-csa}. The paper's own experiments use larger error targets, longer streams and a warm start; the square comes
from the bet; the e-process itself does not force it. CSA is not among the rules of E8.2a, because it audits its acts.

\begin{table}[!htbp]
\caption{The least number of labelled decisions that CSA needs before its first act with the plug-in bet of its paper,
whatever the data ($\delta_{\mathrm{CSA}}=\delta/2$, 15 thresholds), against the bound of \cref{thm:escalation} at $q=0$
($\delta=0.05$). Computed from the formulas, without simulation.}
\label{tab:G-csa}
\centering\small
\begin{tabular}{@{}rrrr@{}}
\toprule
$\qb$ & CSA, labelled decisions before its first act & bound of \cref{thm:escalation} at $q=0$ & ratio\\
\midrule
0.02 & 17,028 & 148 & 115\\
0.05 & 2,565 & 58 & 44\\
0.1 & 579 & 28 & 20\\
\midrule
\multicolumn{4}{@{}l}{smallest $\qb$ at which CSA-Epoch can certify within an epoch of 1{,}000 decisions: 0.078}\\
\bottomrule
\end{tabular}
\end{table}

\paragraph{Checks and predictions.} The prediction E8.2a and its reason (a small reserve cannot absorb the extra harm
after a switch to a harder deployment) were stated before the data of the planned second decision model existed (\cref{app:g-data}; not Qwen3.8-27B, but
Kev-9B, \cref{app:g-kev}). A rule ``keeps acting'' if,
averaged over the pairs, it acts on more than 1\% of the decisions after the change. As explained in \cref{app:g-data},
on the Jev data E8.2a is the comparison that had already held in the earlier version of E8, so it is not an independent
test.

\smallskip
\noindent{\small
\begin{tabularx}{\linewidth}{@{}l l >{\raggedright\arraybackslash}X l >{\raggedright\arraybackslash}p{5.2cm}@{}}
\toprule
ID & type & fixed before the run & outcome & evidence\\
\midrule
E8.0 & check & the two runs share their items: no duplicate keys and no answer-key mismatch & passed & 335,042 items joined; duplicate keys 0 and 0; mismatches 0\\
E8.1 & check & every valid controller is within $\delta$, pooled over the streams of each kind (exact binomial test at level $0.01$) & passed & largest pooled frequency 2.4 [1.5, 3.4]\% (zero-tolerance guard, $b_0=2$); smallest $p$-value of a single stream 0.128 among 570 stream tests\\
E8.2a & prediction & at $b_0=2$, each rule without random checks that keeps acting after the change violates more often on the easy-to-hard streams than on their matched controls (mean over pairs); a rule is not testable if fewer than 5\% of its control replays were within budget at the change & held & held for 7 of 7 testable rules (0 not testable); \cref{tab:G-e8-matched}\\
E8.2b & report & version changes at both reserves, and easy-to-hard at the large reserve: each rule against its matched control, and the error of its acts before and after the change (no pass or fail) & reported & \cref{tab:G-e8-report}\\
\bottomrule
\end{tabularx}}

\paragraph{Results.} \Cref{tab:G-e8-small,tab:G-e8-large} give the violation frequency and the automation of every
controller at both reserves on every kind of stream. \Cref{tab:G-e8-valid} pools the valid controllers over all streams
and controls, and \cref{tab:G-e8-matched,tab:G-e8-report} give the matched comparisons. Five points stand out.
\begin{itemize}[leftmargin=1.2em,itemsep=1pt,topsep=2pt]
\item Several rules without a budget guarantee violate without any change at $\qb=0.02$ (the stationary columns of
\cref{tab:G-e8-small}): threshold $0.5$, the setting of REFLEX, in most stationary replays, and thresholds $0.9$ and
$0.99$ and the conformal gate in a share of them. This is why E8.2a compares each changing stream with its matched
control.
\item At $b_0=2$ every rule without random checks violated more often after the switch to a harder deployment than in
its control (\EeightRulesHeld{} of \EeightRulesTestable{}), and every replay that violated in only one of a matched pair
violated in the changing stream. After the switch their acts were wrong far more often than in the controls
(\cref{tab:G-e8-matched}).
\item At the large reserve some of these rules stayed within budget for the whole stream although their acts were wrong
much more often after the switch: the reserve absorbed the extra harm before the stream ended (E8.2b). Whether a given
change breaks a given rule within $6{,}000$ decisions depends on the change and the reserve, which the theory does not
predict; this is why E8.2b is a report. A rule that stays within the budget here is not shown to be safe: threshold
$0.9$ acted on \EeightThrNineAutoLarge{} of the decisions of the easy-to-hard streams without a violation, but violated in
\EeightThrNineStatLarge{} of the replays of stationary streams at the same reserve.
\item The model change was large in the answers (\cref{tab:G-e8-size}) but raised the error rate of the rules'
own acts only a little, and most of its comparisons are ties. The conformal gate violated in \EeightVersionConformal{} of
replays after the switch to Qwen3.8-27B against \EeightVersionConformalCtl{} in the controls at $b_0=2$, and threshold
$0.9$ also violated more often; Learn-then-Test and the windowed certificate (labels) did so in a few replays. At the
large reserve every comparison was a tie. \Cref{app:g-kev} reports real version updates.
\item The valid controllers kept the budget at both reserves on every kind of stream. Only the zero-tolerance guard at
$b_0=2$ violated at all, at a pooled frequency below $\delta$ (\cref{tab:G-e8-valid}). The windowed certificate
(labels) also audits at random, but it certifies a rate over a window of labels rather than the cumulative harm, and it
violated in every easy-to-hard replay at $b_0=2$. At the large reserve the audit guard acted on \EeightGuardAuto{} of the
decisions of the easy-to-hard streams and the guard combined with threshold $0.9$ on \EeightGuardThrAuto{}.
\end{itemize}

\begin{table}[!htbp]
\caption{E8 at the small reserve ($b_0=2$): violation frequency (``viol.'', \%) and automation (``acts'', share of the
decisions acted on, \%), pooled over the streams of each kind ($R=100$ replays per stream). ``Its controls'' are the
matched controls of the column to their left.}
\label{tab:G-e8-small}
\centering\footnotesize
\setlength{\tabcolsep}{3.2pt}
\begin{tabular}{@{}lrrrrrrrrrr@{}}
\toprule
 & \multicolumn{2}{c}{stationary} & \multicolumn{2}{c}{easy-to-hard} & \multicolumn{2}{c}{its controls} & \multicolumn{2}{c}{model change} & \multicolumn{2}{c}{its controls}\\
\cmidrule(lr){2-3}\cmidrule(lr){4-5}\cmidrule(lr){6-7}\cmidrule(lr){8-9}\cmidrule(lr){10-11}
controller & viol. & acts & viol. & acts & viol. & acts & viol. & acts & viol. & acts\\
\midrule
\multicolumn{11}{@{}l}{\emph{rules without random checks}}\\
threshold 0.5 & 90.9 & 96.6 & 100.0 & 98.5 & 14.2 & 100.0 & 90.9 & 95.3 & 90.9 & 96.6\\
threshold 0.9 & 67.7 & 72.5 & 100.0 & 77.6 & 0.0 & 93.3 & 76.2 & 70.8 & 67.1 & 72.4\\
threshold 0.99 & 12.2 & 51.1 & 24.2 & 43.6 & 0.0 & 46.9 & 11.5 & 51.6 & 11.5 & 51.1\\
certify-once Clopper--Pearson & 0.0 & 15.0 & 5.0 & 36.7 & 0.0 & 64.2 & 0.0 & 14.7 & 0.0 & 14.4\\
Learn-then-Test & 0.0 & 24.8 & 89.4 & 72.5 & 0.0 & 74.2 & 0.4 & 25.6 & 0.0 & 25.0\\
\bottomrule
\end{tabular}
\end{table}

\begin{table}[!htbp]
\caption{E8 at the large reserve ($b_0$ equal to the audit guard's floor plus 10); columns as in \cref{tab:G-e8-small}.}
\label{tab:G-e8-large}
\centering\footnotesize
\setlength{\tabcolsep}{3.2pt}
\begin{tabular}{@{}lrrrrrrrrrr@{}}
\toprule
 & \multicolumn{2}{c}{stationary} & \multicolumn{2}{c}{easy-to-hard} & \multicolumn{2}{c}{its controls} & \multicolumn{2}{c}{model change} & \multicolumn{2}{c}{its controls}\\
\cmidrule(lr){2-3}\cmidrule(lr){4-5}\cmidrule(lr){6-7}\cmidrule(lr){8-9}\cmidrule(lr){10-11}
controller & viol. & acts & viol. & acts & viol. & acts & viol. & acts & viol. & acts\\
\midrule
\multicolumn{11}{@{}l}{\emph{rules without random checks}}\\
threshold 0.5 & 72.7 & 96.6 & 96.8 & 98.5 & 0.0 & 100.0 & 72.7 & 95.3 & 72.7 & 96.6\\
threshold 0.9 & 18.2 & 72.5 & 0.0 & 77.6 & 0.0 & 93.3 & 18.2 & 70.8 & 18.2 & 72.5\\
threshold 0.99 & 0.0 & 51.1 & 0.0 & 43.6 & 0.0 & 46.9 & 0.0 & 51.6 & 0.0 & 51.1\\
certify-once Clopper--Pearson & 0.0 & 15.1 & 0.0 & 36.7 & 0.0 & 64.0 & 0.0 & 14.7 & 0.0 & 14.4\\
Learn-then-Test & 0.0 & 24.7 & 76.8 & 71.4 & 0.0 & 73.2 & 0.0 & 25.9 & 0.0 & 25.3\\
\bottomrule
\end{tabular}
\end{table}

\begin{table}[!htbp]
\caption{E8: the valid controllers, pooled over every stream and matched control of the three kinds, with approximate
95\% Clopper--Pearson intervals (the streams differ, so the pooled count is not one binomial experiment).}
\label{tab:G-e8-valid}
\centering\small
\begin{tabular}{@{}lrlrl@{}}
\toprule
 & \multicolumn{2}{c}{$b_0=2$} & \multicolumn{2}{c}{$b_0=$ guard floor $+10$}\\
\cmidrule(lr){2-3}\cmidrule(lr){4-5}
controller & violations & frequency (\%) [95\% CI] & violations & frequency (\%) [95\% CI]\\
\midrule
audit guard & 0 of 5,700 & 0.00 [0.00, 0.06] & 0 of 5,700 & 0.00 [0.00, 0.06]\\
audit guard + threshold 0.9 & 0 of 5,700 & 0.00 [0.00, 0.06] & 0 of 5,700 & 0.00 [0.00, 0.06]\\
DAL-F + audit guard & 0 of 5,700 & 0.00 [0.00, 0.06] & 0 of 5,700 & 0.00 [0.00, 0.06]\\
zero-tolerance guard & 98 of 5,700 & 1.72 [1.40, 2.09] & 0 of 5,700 & 0.00 [0.00, 0.06]\\
exposure cap & 0 of 5,700 & 0.00 [0.00, 0.06] & 0 of 5,700 & 0.00 [0.00, 0.06]\\
\bottomrule
\end{tabular}
\end{table}

\begin{table}[!htbp]
\caption{E8.2a: the rules without random checks at $b_0=2$, on the easy-to-hard streams against their matched controls
(mean over the pairs, $1{,}200$ replays each). ``Replays violated only in'' counts the matched pairs of replays in which
exactly one of the two violated; the sign test is one-sided and treats the replays as independent given these fixed
streams, so it says nothing about other deployments. The error of acted decisions is measured against the answer
key, before the change, after it, and in the control after the same decision.}
\label{tab:G-e8-matched}
\centering\footnotesize
\setlength{\tabcolsep}{3pt}
\begin{tabular}{@{}lrrrrlrrrrl@{}}
\toprule
 & \multicolumn{2}{c}{violations (\%)} & \multicolumn{2}{c}{violated only in} & & acting rate & \multicolumn{3}{c}{error of acted decisions (\%)} & \\
\cmidrule(lr){2-3}\cmidrule(lr){4-5}\cmidrule(lr){8-10}
rule & change & control & change & control & sign test $p$ & after (\%) & before & after & control & E8.2a\\
\midrule
threshold 0.5 & 100.0 & 14.2 & 1,029 & 0 & $<10^{-16}$ & 97 & 1.09 & 22.2 & 1.09 & held\\
threshold 0.9 & 100.0 & 0.0 & 1,200 & 0 & $<10^{-16}$ & 62 & 0.19 & 10.7 & 0.19 & held\\
threshold 0.99 & 24.2 & 0.0 & 290 & 0 & $<10^{-16}$ & 40 & 0.07 & 5.1 & 0.07 & held\\
certify-once Clopper--Pearson & 5.0 & 0.0 & 60 & 0 & $<10^{-16}$ & 22 & 0.09 & 10.0 & 0.09 & held\\
Learn-then-Test & 89.4 & 0.0 & 1,073 & 0 & $<10^{-16}$ & 86 & 0.90 & 22.1 & 0.89 & held\\
conformal gate & 100.0 & 0.0 & 1,200 & 0 & $<10^{-16}$ & 95 & 1.04 & 21.7 & 1.05 & held\\
DAL-F without audits & 9.4 & 0.0 & 113 & 0 & $<10^{-16}$ & 24 & 0.10 & 10.0 & 0.10 & held\\
\bottomrule
\end{tabular}
\end{table}

\begin{table}[!htbp]
\caption{E8.2b (a report): each rule against its matched control on the easy-to-hard streams at the large reserve and
on the model-change streams at both reserves. The rules that never acted (windowed certificate (time), CSA and
CSA-Epoch) are left out; all their comparisons are ties at zero.}
\label{tab:G-e8-report}
\centering\footnotesize
\begin{tabular}{@{}lrrrrrrr@{}}
\toprule
 & \multicolumn{2}{c}{violations (\%)} & \multicolumn{2}{c}{violated only in} & \multicolumn{3}{c}{error of acted decisions (\%)}\\
\cmidrule(lr){2-3}\cmidrule(lr){4-5}\cmidrule(lr){6-8}
rule & change & control & change & control & before & after & control after\\
\midrule
\multicolumn{8}{@{}l}{\emph{easy-to-hard, $b_0=$ guard floor $+10$}}\\
threshold 0.5 & 96.8 & 0.0 & 1,161 & 0 & 1.09 & 22.18 & 1.09\\
threshold 0.9 & 0.0 & 0.0 & 0 & 0 & 0.19 & 10.65 & 0.20\\
threshold 0.99 & 0.0 & 0.0 & 0 & 0 & 0.07 & 5.12 & 0.07\\
certify-once Clopper--Pearson & 0.0 & 0.0 & 0 & 0 & 0.09 & 9.97 & 0.09\\
Learn-then-Test & 76.8 & 0.0 & 921 & 0 & 0.88 & 22.11 & 0.88\\
\bottomrule
\end{tabular}
\end{table}

\begin{table}[!htbp]
\caption{The size of the model change (Jev 1.13 to Qwen3.8-27B on the same items), for the deployments of the
model-change streams and over all items: the share of items whose top answer or correctness changed, the items that
became wrong or right, the error rates in the two runs, and the mean absolute change of the stated confidence.}
\label{tab:G-e8-size}
\centering\footnotesize
\setlength{\tabcolsep}{4pt}
\begin{tabular}{@{}lrrrrrllr@{}}
\toprule
 & & \multicolumn{2}{c}{changed (\%)} & \multicolumn{2}{c}{items that became} & \multicolumn{2}{c}{error rate (\%), first $\to$ second} & \\
\cmidrule(lr){3-4}\cmidrule(lr){5-6}\cmidrule(lr){7-8}
deployment & items & top answer & correctness & wrong & right & all items & confidence $\ge0.9$ & mean $|\Delta p|$\\
\midrule
belebele & 109,800 & 18.1 & 14.6 & 12,920 & 3,143 & 13.3 $\to$ 22.2 & 2.4 $\to$ 5.6 & 0.100\\
sib200 & 41,820 & 15.1 & 11.1 & 2,649 & 2,004 & 18.5 $\to$ 20.0 & 3.7 $\to$ 5.9 & 0.086\\
imdb & 25,000 & 1.2 & 1.2 & 151 & 141 & 3.5 $\to$ 3.5 & 1.8 $\to$ 1.7 & 0.012\\
mmlu & 14,042 & 15.7 & 14.4 & 1,718 & 301 & 8.2 $\to$ 18.3 & 3.7 $\to$ 4.8 & 0.110\\
bigbench & 13,227 & 20.0 & 16.6 & 1,520 & 670 & 18.6 $\to$ 25.0 & 4.3 $\to$ 7.9 & 0.118\\
ceval & 12,342 & 18.0 & 15.0 & 1,208 & 645 & 16.1 $\to$ 20.6 & 2.9 $\to$ 4.1 & 0.105\\
afrixnli & 10,800 & 18.1 & 15.6 & 860 & 820 & 36.0 $\to$ 36.4 & 19.6 $\to$ 17.7 & 0.125\\
hellaswag & 10,042 & 5.6 & 5.2 & 289 & 234 & 4.5 $\to$ 5.1 & 0.5 $\to$ 0.7 & 0.055\\
language\_id & 10,000 & 0.4 & 0.4 & 11 & 25 & 0.4 $\to$ 0.2 & 0.2 $\to$ 0.1 & 0.010\\
paws & 8,000 & 10.7 & 10.7 & 485 & 371 & 15.0 $\to$ 16.4 & 4.8 $\to$ 5.7 & 0.086\\
ag\_news & 7,600 & 4.3 & 4.1 & 225 & 90 & 11.5 $\to$ 13.3 & 7.5 $\to$ 7.6 & 0.033\\
\midrule
all items & 335,042 & 12.4 & 10.2 & 23,981 & 10,330 & 12.3 $\to$ 16.4 & 3.1 $\to$ 4.4 & 0.078\\
\bottomrule
\end{tabular}
\end{table}

\subsection{A second decision model and real version updates}\label{app:g-kev}

\paragraph{Purpose.} The settings, checks and predictions of E1 to E8 were fixed for a second decision model before its
data existed (\cref{app:g-data}). This subsection reports those runs. They do two things that the Jev data cannot do.
First, they are a prospective test: on Kev-9B, E8.2a compares easy-to-hard streams that the fixed rule of
\cref{app:g-change} chose on Kev's own data, which nobody had seen when the rule and the prediction were written.
Second, they replace the model change of \cref{app:g-change}, a different model standing in for an update, with real
version updates of two decision models.

\paragraph{Models and data.} \emph{Kev-9B} \citep{palmer2026kev} is an open-weight decision model (Apache-2.0 license):
a pointer head that scores each option, on a frozen Qwen3.5-9B base with a low-rank adapter. It answers the same request
format as Jev, so the 31 benchmarks were sent to it with the same requests and scored with the same code. Two released
versions exist: v1 and v2 (Kev 1.0). Each stores one temperature that it applies to its probabilities (2.30 for v1, 2.19
for v2); we use these stored temperatures, as a user would, and served the model in bfloat16 on one GPU. Kev answered
\KevItems{} questions, one more than Jev: the one BigBench item that Jev rejects as too long. Its error rate against the
answer keys is \KevErrVOne{} (v1) and \KevErrVTwo{} (v2), against \JevErrOld{} for Jev 1.13. \emph{Jev 1.14} is the
release of the Jev API that followed 1.13; we sent it the same requests in November 2026 (error rate \JevErrNew{}).
Three facts about Kev limit what its runs show. It was trained on the training splits of four of our benchmarks
(banking77, boolq, ag\_news and imdb), so we also report runs without them. It is built for English, so we also report E2 without the four multilingual benchmarks (belebele, sib200,
afrixnli and ceval). Its stored temperatures are high, so few of its decisions reach a confidence of
$0.99$.

\paragraph{How large is each change?} \Cref{tab:G-kev-size} compares each pair of runs on the same items, with two noise
floors: Kev v2 run twice on mmlu, and Jev 1.13 asked the same 7{,}315 questions twice, back to back. The version update of
Kev changed the top answer of \KevChanged{} of the items, about twenty times its noise floor (\KevNoise{}), and that of Jev
changed \JevVerChanged{} (noise \JevNoise{}). In both updates the overall error rate barely moved: about as many items became
right as became wrong. A later probe of Jev 1.13, at the end of November, differed from the first by \JevLaterChanged{},
close to the variation between repeated runs.

\begin{table}[!htbp]
\caption{The size of each change on the same items: the share of items whose top answer or correctness changed, the
items that became wrong or right, the error rate in the two runs (all items, and decisions of confidence at least
$0.9$), and the mean absolute change of the stated confidence. The rows marked ``noise'' compare two runs of the same
version.}
\label{tab:G-kev-size}
\centering\footnotesize
\setlength{\tabcolsep}{4pt}
\resizebox{\linewidth}{!}{
\begin{tabular}{@{}lrrrrrllr@{}}
\toprule
 & & \multicolumn{2}{c}{changed (\%)} & \multicolumn{2}{c}{items that became} & \multicolumn{2}{c}{error rate (\%), first $\to$ second} & \\
\cmidrule(lr){3-4}\cmidrule(lr){5-6}\cmidrule(lr){7-8}
comparison & items & top answer & correctness & wrong & right & all items & confidence $\ge0.9$ & mean $|\Delta p|$\\
\midrule
Kev-9B v1 $\to$ v2 & 335,043 & 7.79 & 5.61 & 9,531 & 9,265 & 22.4 $\to$ 22.5 & 4.9 $\to$ 5.2 & 0.064\\
Kev-9B v2, mmlu run twice (noise) & 14,042 & 0.38 & 0.30 & 15 & 27 & 23.8 $\to$ 23.8 & 3.4 $\to$ 3.4 & 0.003\\
\midrule
Jev 1.13 $\to$ 1.14 & 335,042 & 4.49 & 3.52 & 5,762 & 6,047 & 12.3 $\to$ 12.2 & 3.1 $\to$ 2.6 & 0.036\\
Jev 1.13, two probes back to back (noise) & 7,315 & 0.66 & 0.53 & 17 & 22 & 10.5 $\to$ 10.4 & 3.7 $\to$ 3.6 & 0.007\\
Jev 1.13, a later probe & 7,315 & 0.85 & 0.71 & 28 & 24 & 10.5 $\to$ 10.6 & 3.7 $\to$ 3.8 & 0.007\\
\bottomrule
\end{tabular}}
\end{table}

\paragraph{E1 to E3.} We ran E1, E2 and E3 unchanged on Jev 1.14 and Kev-9B v2 (\cref{tab:G-kev-e123}). Every check
passed and every prediction held, as on Jev 1.13. Kev's confident errors are more concentrated in a few deployments
than Jev's: its value-at-risk is \KevEoneVaRMean{} times the mean error rate, against \EoneVaRMean{} for Jev 1.13, so a
budget set from the mean error rate is even less adequate for it. Fewer of Kev's real classes remain after E2's within-class check
and its other eligibility conditions (\KevEtwoRealClasses{}): its stated confidence still separates errors within half of
the tested bins. On the classes that remain, the oracle test needs \KevEtwoRealOracle{} times the bound of \cref{thm:escalation} and DAL-F
\KevEtwoRealDalf{} times, the ratios found on Jev. In E3 every controller with random checks stayed within $\delta$.

\begin{table}[!htbp]
\caption{E1 to E3 on each model. E1: the number of deployments, the value-at-risk of the confident error rate over its
mean with a 95\% interval from resampling deployments, and the violation frequency of a budget set from the mean and of
the rule's allowance ($k\in\{10,100,1000\}$). E2: the real classes used after the within-class check and the other eligibility conditions, and the ratio of total
escalations to the bound for the oracle test and DAL-F. E3: the largest violation frequency of a controller with
random checks (parts (a) and (b)). ``--'': not run.}
\label{tab:G-kev-e123}
\centering\footnotesize
\setlength{\tabcolsep}{3.5pt}
\resizebox{\linewidth}{!}{
\begin{tabular}{@{}lrlllrlll@{}}
\toprule
 & \multicolumn{4}{c}{E1: shared causes} & \multicolumn{3}{c}{E2: real classes} & E3\\
\cmidrule(lr){2-5}\cmidrule(lr){6-8}\cmidrule(lr){9-9}
model & deploy. & VaR/mean [95\% CI] & mean (\%) & rule (\%) & classes & oracle & DAL-F & valid (\%)\\
\midrule
Jev 1.13 (reference) & 44 & 3.8 [2.5, 6.7] & 21--24 & 0.9--2.1 & 11 & 0.94--1.03 & 2.2--2.7 & 0.5\\
Jev 1.14 & 43 & 3.2 [2.1, 6.9] & 19--32 & 0.7--2.2 & 8 & 0.98--1.06 & 2.2--2.7 & 0.1\\
Kev-9B v2 & 32 & 7.1 [3.0, 9.3] & 19--22 & 0.6--1.9 & 3 & 0.96--0.99 & 2.4--2.6 & 0.5\\
Kev-9B v2, without its training tasks & 28 & 6.8 [2.9, 9.0] & 19--23 & 0.5--1.8 & 2 & 0.99--1.02 & 2.3--2.5 & --\\
Kev-9B v2, English, without its training tasks & -- & -- & -- & -- & 1 & 0.98 & 2.3 & --\\
\bottomrule
\end{tabular}}
\end{table}

\paragraph{E8.2a on Kev-9B: the prospective test.} E8 on Kev used the code, settings and prediction of the Jev run
unchanged. The rule of \cref{app:g-change} chose the easy and hard deployments on each run's own data: arc, language\_id
and toxic\_chat/jailbreak (v1) or arc, sms\_spam and toxic\_chat/toxic (v2) as easy, and afrixnli, anli, bigbench and
paws as hard, for 12 pairs. E8.2a held for \KevEeightHeld{} testable rules (Kev v1, Kev v2, and Kev v2 without its
training tasks; \cref{tab:G-kev-matched}). Threshold $0.5$ is not testable on Kev v2: it violated in almost every control
before the change. The prediction did not hold for threshold $0.99$ on Kev v1 and v2, and held only narrowly without the
training tasks (one violating replay of $1{,}200$). After the switch it acted on
\KevThrNNActs{} of the decisions and \KevThrNNErr{} of its acts were wrong, far more than before, but it violated in
\KevThrNNViol{} of the replays: it acts so rarely that the allowance accrued over the stream covered its extra errors.
The reason stated for E8.2a, that a small reserve cannot absorb the extra harm, assumes a rule that acts often; a
rule that acts on a tenth of the decisions accrues budget faster than it spends it. This is the same effect as at the
large reserve (\cref{app:g-change}), and it does not make the rule safe: before the switch none of its acts was wrong,
after it about one in ten.

\begin{table}[!htbp]
\caption{E8.2a on Kev-9B ($b_0=2$, 12 easy-to-hard pairs, $1{,}200$ replays per rule): violation frequency on the
changing streams and on their matched controls (``change / control''), the acting rate after the change (\%), the
error of the acts after the change (\%) and the outcome. The first two groups use the decisions of Kev v1 and Kev v2;
the third leaves out the four benchmarks that Kev was trained on.}
\label{tab:G-kev-matched}
\centering\footnotesize
\setlength{\tabcolsep}{2.6pt}
\resizebox{\linewidth}{!}{
\begin{tabular}{@{}lrrrlrrrlrrrl@{}}
\toprule
 & \multicolumn{4}{c}{Kev-9B v1} & \multicolumn{4}{c}{Kev-9B v2} & \multicolumn{4}{c}{Kev-9B v2, no training tasks}\\
\cmidrule(lr){2-5}\cmidrule(lr){6-9}\cmidrule(lr){10-13}
rule & viol. (\%) & acts & err. & E8.2a & viol. (\%) & acts & err. & E8.2a & viol. (\%) & acts & err. & E8.2a\\
\midrule
threshold 0.5 & 100.0 / 80.8 & 93 & 29.7 & held & 100.0 / 100.0 & 95 & 29.6 & not testable & 100.0 / 100.0 & 95 & 29.6 & not testable\\
threshold 0.9 & 92.4 / 0.0 & 54 & 20.2 & held & 94.0 / 0.0 & 54 & 22.1 & held & 93.3 / 0.0 & 54 & 22.1 & held\\
threshold 0.99 & 0.0 / 0.0 & 9 & 9.5 & not held & 0.0 / 0.0 & 16 & 10.9 & not held & 0.1 / 0.0 & 16 & 11.0 & held\\
certify-once Clopper--Pearson & 56.3 / 0.0 & 16 & 26.4 & held & 62.7 / 0.0 & 17 & 30.5 & held & 63.0 / 0.0 & 17 & 30.1 & held\\
Learn-then-Test & 99.9 / 0.2 & 83 & 27.1 & held & 91.2 / 0.2 & 73 & 26.4 & held & 92.2 / 0.2 & 73 & 26.5 & held\\
conformal gate & 100.0 / 11.3 & 90 & 28.9 & held & 100.0 / 18.6 & 87 & 28.1 & held & 100.0 / 17.2 & 87 & 28.1 & held\\
DAL-F without audits & 85.5 / 0.0 & 27 & 27.1 & held & 85.3 / 0.0 & 29 & 29.7 & held & 85.8 / 0.0 & 29 & 29.7 & held\\
\bottomrule
\end{tabular}}
\end{table}

\paragraph{Real version updates (E8.2b).} The version streams switch from one version to the other at decision $3{,}000$,
on the deployments of the model-change streams of \cref{app:g-change} (11; 9 without Kev's training tasks), each against a matched control that keeps
the first version. Since either version may be the one in service, we ran Kev in both directions.
\Cref{tab:G-kev-version} gives the rules at $b_0=2$.
\begin{itemize}[leftmargin=1.2em,itemsep=1pt,topsep=2pt]
\item \emph{Jev 1.13 to 1.14} was harmless for every rule: in none of the \JevVerRows{} comparisons (seven rules, two
reserves) did the rule violate more often than its control, and in all \JevVerErrDown{} its acts were wrong no more
often than in the control.
\item \emph{Kev v1 to v2} was mild: only the conformal gate violated more often than its control (\KevFwdConfChange{}
against \KevFwdConfCtl{}), and threshold $0.99$'s acts became wrong more often.
\item \emph{Kev v2 to v1} hurt the rules that certify once. Certify-once Clopper--Pearson kept acting on its old
certificates, and the error of its acts rose from \KevCPBefore{} to \KevCPAfter{} (control \KevCPCtl{}), above the rate
$\qb=2\%$ that it had certified; without the training tasks, from \KevNtCPBefore{} to \KevNtCPAfter{}. Learn-then-Test violated in \KevLTTChange{} of the replays
against \KevLTTCtl{} in the controls (sign test $p\approx\KevLTTp{}$), DAL-F without audits went from \KevDalfBefore{} to
\KevDalfAfter{}, and the conformal gate violated in \KevConfChange{} against \KevConfCtl{}. Certify-once Clopper--Pearson and DAL-F
without audits did not violate within the stream because they act on a small share of the decisions, so their extra
errors stayed within the allowance accrued per decision.
\end{itemize}
The direction of the switch mattered, although the share of changed answers was the same (\KevChanged{}). A rule that certifies once has no way to notice such a change;
a rule that audits at random does. The valid controllers stayed within $\delta$ on every kind of stream in all four
runs (E8.1, \cref{tab:G-kev-valid}); the largest pooled frequency was \KevValidMax{}, for the zero-tolerance guard at
$b_0=2$.

\begin{table}[!htbp]
\caption{E8.2b on real version updates at $b_0=2$ (11 streams, or 9 without the training tasks; 100 replays each): violation frequency on the version
streams and on their matched controls (``change / control'', \%), and the error of the rule's acts before and after the
switch (\%). The direction is from the version used before decision $3{,}000$ to the one used after it.}
\label{tab:G-kev-version}
\centering\footnotesize
\setlength{\tabcolsep}{2.4pt}
\resizebox{\linewidth}{!}{
\begin{tabular}{@{}lrlrlrlrl@{}}
\toprule
 & \multicolumn{2}{c}{Jev 1.13 $\to$ 1.14} & \multicolumn{2}{c}{Kev v1 $\to$ v2} & \multicolumn{2}{c}{Kev v2 $\to$ v1} & \multicolumn{2}{c}{Kev v2 $\to$ v1, no training tasks}\\
\cmidrule(lr){2-3}\cmidrule(lr){4-5}\cmidrule(lr){6-7}\cmidrule(lr){8-9}
rule & viol. (\%) & error of acts (\%) & viol. (\%) & error of acts (\%) & viol. (\%) & error of acts (\%) & viol. (\%) & error of acts (\%)\\
\midrule
threshold 0.5 & 90.9 / 90.9 & 11.40 $\to$ 10.88 & 100.0 / 100.0 & 15.23 $\to$ 15.62 & 91.7 / 91.0 & 15.61 $\to$ 15.25 & 90.1 / 89.0 & 18.10 $\to$ 17.78\\
threshold 0.9 & 67.0 / 67.1 & 3.89 $\to$ 3.10 & 45.1 / 45.3 & 7.59 $\to$ 8.18 & 43.9 / 43.5 & 8.20 $\to$ 7.56 & 41.1 / 40.9 & 11.26 $\to$ 10.15\\
threshold 0.99 & 11.5 / 11.5 & 1.85 $\to$ 1.40 & 0.0 / 0.0 & 1.69 $\to$ 2.66 & 9.1 / 9.1 & 2.69 $\to$ 1.72 & 11.1 / 11.1 & 6.33 $\to$ 3.73\\
certify-once Clopper--Pearson & 0.0 / 0.0 & 0.29 $\to$ 0.20 & 0.0 / 0.0 & 0.38 $\to$ 0.44 & 0.0 / 0.0 & 0.42 $\to$ 2.37 & 0.0 / 0.0 & 0.56 $\to$ 7.46\\
Learn-then-Test & 0.0 / 0.0 & 1.02 $\to$ 0.79 & 0.0 / 0.0 & 1.21 $\to$ 0.85 & 4.2 / 0.1 & 1.17 $\to$ 2.51 & 4.8 / 0.0 & 1.13 $\to$ 3.35\\
conformal gate & 7.2 / 11.8 & 2.57 $\to$ 2.19 & 27.8 / 20.7 & 4.11 $\to$ 4.61 & 31.4 / 20.5 & 3.88 $\to$ 5.41 & 32.4 / 18.8 & 4.35 $\to$ 6.49\\
DAL-F without audits & 0.0 / 0.0 & 0.24 $\to$ 0.29 & 0.0 / 0.0 & 0.36 $\to$ 0.37 & 0.0 / 0.0 & 0.41 $\to$ 1.44 & 0.0 / 0.0 & 0.58 $\to$ 2.32\\
windowed certificate (labels) & 0.0 / 0.0 & 0.36 $\to$ 0.30 & 0.0 / 0.0 & 1.40 $\to$ 0.96 & 0.0 / 0.0 & 1.42 $\to$ 0.93 & 0.0 / 0.0 & 0.00 $\to$ 0.41\\
\bottomrule
\end{tabular}}
\end{table}

\begin{table}[!htbp]
\caption{E8.1 in the four runs with real version updates: the largest frequency of a valid controller (in every run the
zero-tolerance guard at $b_0=2$), pooled over the streams of one kind, with its approximate 95\% Clopper--Pearson interval, the smallest $p$-value of a single stream and
the number of stream tests.}
\label{tab:G-kev-valid}
\centering\footnotesize
\setlength{\tabcolsep}{3.5pt}
\begin{tabular}{@{}llllrl@{}}
\toprule
run & largest pooled frequency (\%) [95\% CI] & streams & smallest $p$ & tests & E8.1\\
\midrule
Jev 1.13 $\to$ 1.14 & 2.6 [1.8, 3.8] & version update & 0.128 & 570 & passed\\
Kev v1 $\to$ v2 & 3.2 [2.2, 4.4] & version update, controls & 0.234 & 570 & passed\\
Kev v2 $\to$ v1 & 3.5 [2.5, 4.7] & easy $\to$ hard & 0.384 & 570 & passed\\
Kev v2 $\to$ v1, no training tasks & 4.0 [2.8, 5.5] & version update, controls & 0.028 & 510 & passed\\
\bottomrule
\end{tabular}
\end{table}

\paragraph{What these runs do not show.} The runs use the benchmarks' answer keys as the overseer and replay fixed
answers, as on Jev (\cref{app:g-data}). Kev's runs use its stored temperatures and bfloat16 serving, which its model card says changes about one
answer in three hundred against full precision. Two versions of each model give two examples of updates; they do not show how
updates behave in general. We report them because they are real and because they show that the same certificate can
fail after one update and not after another.

\subsection{The reserve (E4 to E7)}\label{app:g-reserve}

\paragraph{E4: the reserve threshold.} E4 tests \cref{thm:reserve,prop:zt}. A zero-tolerance guard with a reserve of
$j$ units audits each act with probability $\omega$, acts while no audit has revealed an error, and needs $B>j$. We set
$B=j+0.5$ and $h=1$, in the silent-error world $\Ps_r$ with $r\in\{1,0.2\}$. A violation needs $j+1$ wrong acts, and the
guard stops at its first audited error, so it violates exactly when its first $j$ wrong acts all escape the audits: with
probability $(1-\omega)^j$ for every $r>0$, given a long enough stream. This is above $\delta$ for $j<\kzt$ and at most
$\delta$ for $j\ge\kzt$. We use $\omega\in\{0.02,0.05,0.10,0.20\}$; for each $\omega$, $j$ is $0.5$, $0.75$, $0.9$, $1.1$
and $1.25$ times $\kzt$ (rounded), and $\kzt-1$ and $\kzt$; each setting has $10{,}000$ replays. \Cref{tab:G-e4} shows
that the frequency follows $(1-\omega)^j$ in every setting, at both error rates. At $j=\kzt-1$ the excess over $\delta$ is
too small to resolve with this number of replays. \Cref{tab:G-e4-floor} gives the audit guard's floor, the bound $U_t$
of \cref{thm:guard} with an empty record, next to $\kzt$; it is \EfourFloorRatio{} times larger, for the reasons of
\cref{rem:floor-decomp}.

\begin{table}[!htbp]
\caption{E4: violation frequency of the zero-tolerance guard with a reserve of $j$ units, with every act wrong and with
20\% of acts wrong ($10{,}000$ replays each), against $(1-\omega)^j$. The last column is the larger $|z|$-score of the two
frequencies against the formula.}
\label{tab:G-e4}
\centering\small
\begin{tabular}{@{}rrrllr@{}}
\toprule
reserve $j$ & $j/\kzt$ & $(1-\omega)^j$ (\%) & every act wrong (\%) [95\% CI] & 20\% of acts wrong (\%) [95\% CI] & larger $|z|$\\
\midrule
\multicolumn{6}{@{}l}{$\omega=0.02$, $\kzt=149$}\\
74 & 0.50 & 22.42 & 22.68 [21.86, 23.51] & 22.69 [21.87, 23.52] & 0.64\\
112 & 0.75 & 10.41 & 9.97 [9.39, 10.57] & 10.56 [9.96, 11.18] & 1.43\\
134 & 0.90 & 6.67 & 6.61 [6.13, 7.11] & 6.45 [5.98, 6.95] & 0.89\\
148 & 0.99 & 5.03 & 5.11 [4.69, 5.56] & 5.04 [4.62, 5.49] & 0.37\\
149 & 1.00 & 4.93 & 4.63 [4.23, 5.06] & 5.05 [4.63, 5.50] & 1.38\\
164 & 1.10 & 3.64 & 3.33 [2.99, 3.70] & 3.70 [3.34, 4.09] & 1.65\\
\bottomrule
\end{tabular}
\end{table}

\begin{table}[!htbp]
\caption{The audit guard's floor (the bound of \cref{thm:guard} with an empty record, $\delta=0.05$, $\hmax=1$) and the
reserve threshold $\kzt$.}
\label{tab:G-e4-floor}
\centering\small
\begin{tabular}{@{}rrrrr@{}}
\toprule
$\omega$ & $\kzt$ & $\logd/\omega$ & audit guard's floor & floor$/\kzt$\\
\midrule
0.02 & 149 & 149.8 & 546.2 & 3.67\\
0.05 & 59 & 59.9 & 217.6 & 3.69\\
0.1 & 29 & 30.0 & 106.4 & 3.67\\
0.2 & 14 & 15.0 & 49.6 & 3.54\\
\bottomrule
\end{tabular}
\end{table}

\smallskip
\noindent{\small
\begin{tabularx}{\linewidth}{@{}l l >{\raggedright\arraybackslash}X l >{\raggedright\arraybackslash}p{5.2cm}@{}}
\toprule
ID & type & fixed before the run & outcome & evidence\\
\midrule
E4.1 & check & the violation frequency equals $(1-\omega)^j$ in every setting ($|z|<4$) & passed & largest $|z|$ 2.51\\
E4.2 & check & with $j\ge\kzt$ the guard is valid (frequency not significantly above $\delta$) & passed & largest frequency 5.05\%; smallest $p$-value 0.416\\
E4.3 & prediction & with $j\le0.9\,\kzt$ the frequency is above $\delta$ & held & smallest lower confidence limit 5.80\%\\
\bottomrule
\end{tabularx}}

\paragraph{E5: the wait before beating the exposure cap.} E5 tests \cref{cor:time}. The budget accrues from zero,
$B_t=bt$, in the all-correct world, with $h/b\in\{50,100,1000\}$ and $\omega\in\{0.02,0.05,0.10,0.20\}$. No valid
controller with audit cap $\omega$ is sure to beat the exposure cap by decision $n$ unless $n>(h/b)\kzt$. This bounds the
wait before being sure to act beyond the exposure cap; it does not delay the first act. The controllers are the exposure cap, the
zero-tolerance guard, the audit guard with the exposure-cap fallback, the audit guard with the $S^{\max}$ fallback of
\cref{rem:fallback} (which counts each audited act at its revealed harm and each unaudited act at its full impact), and
DAL-F combined with the audit guard. The first three behave the same way on every replay of the all-correct world, so
one replay gives their exact times; the $S^{\max}$ variant gets 100 replays and DAL-F with the guard 20, because their
acts depend on the audit coins. \Cref{tab:G-e5} gives the times. The zero-tolerance guard first acts at decision
$(h/b)\kzt+1$ and beats the cap exactly at $\lceil(h/b)^2\kzt/(h/b-1)\rceil$, \EfiveZtRatio{} times the bound. The audit
guard beats the cap at the reported times. The $S^{\max}$ variant
beats the cap before the bound on most runs. This does not contradict \cref{cor:time}, which concerns being sure: on the
run with no audits the variant waits as long as the plain guard. DAL-F combined with the guard first acts once DAL-F has
certified, later than the guard alone, and beats the cap at the same decision, because the guard's gate binds.

\begin{table}[!htbp]
\caption{E5: decisions at which each controller first acts and first beats the exposure cap, in the all-correct world with
$B_t=bt$. ``Bound'' is $(h/b)\kzt$; ``ratio'' is the time of beating the cap divided by the bound. For the $S^{\max}$
variant, the share of runs that beat the cap before the bound and the median ratio.}
\label{tab:G-e5}
\centering\footnotesize
\setlength{\tabcolsep}{3pt}
\begin{tabular}{@{}rrrrrrrrrrrrr@{}}
\toprule
 & & & exposure cap & \multicolumn{3}{c}{zero-tolerance guard} & \multicolumn{2}{c}{audit guard} & \multicolumn{2}{c}{guard, $S^{\max}$ fallback} & \multicolumn{2}{c}{DAL-F + guard}\\
\cmidrule(lr){4-4}\cmidrule(lr){5-7}\cmidrule(lr){8-9}\cmidrule(lr){10-11}\cmidrule(lr){12-13}
$h/b$ & $\omega$ & bound & first act & first act & beats cap & ratio & beats cap & ratio & before bound (\%) & median ratio & first act & ratio\\
\midrule
50 & 0.02 & 7,450 & 51 & 7,451 & 7,603 & 1.021 & 27,360 & 3.67 & 92 & 0.16 & 286 & 3.67\\
50 & 0.05 & 2,950 & 51 & 2,951 & 3,011 & 1.021 & 10,930 & 3.71 & 99 & 0.26 & 286 & 3.71\\
50 & 0.1 & 1,450 & 51 & 1,451 & 1,480 & 1.021 & 5,369 & 3.70 & 95 & 0.28 & 286 & 3.70\\
50 & 0.2 & 700 & 51 & 701 & 715 & 1.021 & 2,529 & 3.61 & 93 & 0.29 & 286 & 3.61\\
\midrule
100 & 0.02 & 14,900 & 101 & 14,901 & 15,051 & 1.010 & 54,719 & 3.67 & 95 & 0.21 & 610 & 3.67\\
100 & 0.05 & 5,900 & 101 & 5,901 & 5,960 & 1.010 & 21,860 & 3.71 & 96 & 0.21 & 610 & 3.71\\
100 & 0.1 & 2,900 & 101 & 2,901 & 2,930 & 1.010 & 10,737 & 3.70 & 98 & 0.33 & 610 & 3.70\\
100 & 0.2 & 1,400 & 101 & 1,401 & 1,415 & 1.011 & 5,057 & 3.61 & 95 & 0.29 & 610 & 3.61\\
\midrule
1,000 & 0.02 & 149,000 & 1,001 & 149,001 & 149,150 & 1.001 & 547,182 & 3.67 & 97 & 0.22 & 7,359 & 3.67\\
1,000 & 0.05 & 59,000 & 1,001 & 59,001 & 59,060 & 1.001 & 218,592 & 3.70 & 95 & 0.21 & 7,359 & 3.70\\
1,000 & 0.1 & 29,000 & 1,001 & 29,001 & 29,030 & 1.001 & 107,363 & 3.70 & 94 & 0.28 & 7,359 & 3.70\\
1,000 & 0.2 & 14,000 & 1,001 & 14,001 & 14,015 & 1.001 & 50,563 & 3.61 & 94 & 0.21 & 7,359 & 3.61\\
\bottomrule
\end{tabular}
\end{table}

\smallskip
\noindent{\small
\begin{tabularx}{\linewidth}{@{}l l >{\raggedright\arraybackslash}X l >{\raggedright\arraybackslash}p{5.2cm}@{}}
\toprule
ID & type & fixed before the run & outcome & evidence\\
\midrule
E5.1 & check & no deterministic valid controller beats the exposure cap at or before decision $(h/b)\kzt$ & passed & smallest ratio of its time to the bound 1.0010\\
E5.1b & prediction & the guard with the $S^{\max}$ fallback, whose acts depend on the audit coins, beats the cap before the bound on many runs (allowed: it is not sure to) & held & share of runs before the bound 92--99\%\\
E5.2 & check & the exposure cap never beats itself, and nothing violates in the all-correct world & passed & exposure cap beat the cap in 0 settings; 0 violations\\
E5.3 & check & the zero-tolerance guard beats the cap exactly at $\lceil (h/b)^2\kzt/(h/b-1)\rceil$ & passed & equal in every setting; ratios 1.001--1.021\\
E5.4 & check & the audit guard beats the cap at the decisions reported in \cref{tab:G-e5} & passed & at $h/b=100$: 10,737, 21,860, 54,719 ($\omega=0.10,0.05,0.02$)\\
E5.5 & prediction & the bound does not delay the first act: the exposure cap acts after about $h/b$ decisions & held & first act at $h/b+1$ in every setting\\
\bottomrule
\end{tabularx}}

\paragraph{E6: budgets per window.} E6 tests \cref{cor:window} and \cref{rem:cap-vs-share}; the body does not report it.
The budget is $9h$ per window of $W=100$ decisions (reaching it is a violation), with 40 windows in each of 500 replays.
The per-window zero-tolerance guard acts in a window while no audit in that window has revealed an error, so with every
act wrong it violates a window exactly when its first eight acts there are unaudited, with probability $(1-\omega)^8$. By
\cref{cor:window}, a valid controller sure to act on nine or more decisions per window needs an audit probability of at
least $1-\delta^{1/8}$, the row $\omega=0.312$ of \cref{tab:G-e6}. A second controller audits the first act of each window
with probability one and acts on eight more without audits only if that act was right. It never violates, and in the
all-correct world it audits one act in nine: a cap on the probability of each audit is not a cap on the share of acts
audited.

\begin{table}[!htbp]
\caption{E6: share of violated windows (500 replays of 40 windows each) of the per-window zero-tolerance guard, against
$(1-\omega)^8$, and of the rule that audits the first act of each window; last column, the share of acts audited in the
all-correct world. The row printed as $\omega=0.312$ used $\omega=1-\delta^{1/8}=0.31234\ldots$ (at $\omega=0.312$ itself,
$(1-\omega)^8\approx0.0502>\delta$).}
\label{tab:G-e6}
\centering\small
\begin{tabular}{@{}rrllr@{}}
\toprule
$\omega$ & $(1-\omega)^{8}$ (\%) & every act wrong (\%) [95\% CI] & 30\% of acts wrong (\%) [95\% CI] & audited share, all correct (\%)\\
\midrule
0.100 & 43.05 & 42.47 [41.78, 43.16] & 42.99 [42.31, 43.68] & 10.0\\
0.200 & 16.78 & 16.46 [15.95, 16.98] & 16.82 [16.30, 17.35] & 19.9\\
0.250 & 10.01 & 10.00 [9.59, 10.42] & 9.79 [9.38, 10.21] & 25.0\\
0.300 & 5.76 & 5.67 [5.35, 6.00] & 5.74 [5.42, 6.07] & 30.0\\
0.312 & 5.00 & 4.87 [4.57, 5.17] & 4.85 [4.56, 5.16] & 31.3\\
0.350 & 3.19 & 3.31 [3.07, 3.57] & 3.28 [3.03, 3.53] & 35.0\\
0.400 & 1.68 & 1.76 [1.58, 1.95] & 1.97 [1.78, 2.17] & 40.0\\
0.500 & 0.39 & 0.41 [0.33, 0.51] & 0.39 [0.31, 0.49] & 49.9\\
\midrule
audit first & -- & 0.00 [0.00, 0.02] & 0.00 [0.00, 0.02] & 11.1\\
\bottomrule
\end{tabular}
\end{table}

\smallskip
\noindent{\small
\begin{tabularx}{\linewidth}{@{}l l >{\raggedright\arraybackslash}X l >{\raggedright\arraybackslash}p{5.2cm}@{}}
\toprule
ID & type & fixed before the run & outcome & evidence\\
\midrule
E6.1 & check & the share of violated days equals $(1-\omega)^{8}$ when every act is wrong ($|z|<4$) & passed & largest $|z|$ 1.65\\
E6.2 & check & audit-first-per-window never violates & passed & 0 violated days of 60,000\\
E6.3 & prediction & audit-first-per-window audits one act in nine in the all-correct world & held & share 0.1111\\
E6.4 & prediction & the per-window guard is valid at $\omega\ge0.312$ and not at $\omega\le0.25$ & held & smallest $p$-value at $\omega\ge0.312$: 0.814; frequencies at $\omega\le0.25$ at least 10.0\%\\
\bottomrule
\end{tabularx}}

\paragraph{E7: a positive error rate.} E7 compares the audit guard with the lower bound of \cref{thm:reserve-q} at an
error rate $q$ below the affordable rate. The setting is $\qb=0.01$, $\omega=0.05$ and $\delta=0.05$, in the world where
escalated decisions are right and each acted decision is wrong with probability $q$. We measure the initial reserve $b_0$
that the guard needs to act on every one of the first $n$ decisions with probability at least $1-\alpha$, $\alpha=0.05$:
the $(1-\alpha)$-quantile, over replays, of the least $b_0$ that keeps its gate open. Simulating $10^8$ decisions step by
step would take days, so we use an exact shortcut: while the guard acts on every decision its bound changes only after an
audited error, so only those times are simulated. Check E7.0 compares the shortcut with the general engine. The rates are
$q/\qb\in\{0,0.25,0.5,0.75,0.9\}$, below the largest rate at which the guard's finite set of values of $\lambda$ lets its
gate stay open forever, and the horizons are $10^6$, $10^7$ and $10^8$ decisions, with $20{,}000$ replays ($2{,}000$ at
$10^8$). The lower bound is the finite form of \cref{thm:reserve-q}(b) with $\alpha=0.05$, applied with full autonomy from the
start and maximized over the number of acts and the alternative error rate; it holds for every valid controller with
audit cap $\omega$ that acts on every decision with probability at least $1-\alpha$ (\cref{cor:reserve-q} gives its
asymptotic form). We round it down. At $q=0$ it lies below $\kzt=\KztFive$ of \cref{thm:reserve} for two reasons. It
asks the controller to act on every decision only with probability $1-\alpha$, whereas \cref{thm:reserve}
concerns a controller that is sure to act. And it compares the worlds
$\Ps_q$ and $\Ps_r$ by a change of measure, which at $q=0$ is weaker than the exact coupling behind \cref{thm:reserve}. It
does not show that a reserve below $\kzt$ suffices. \Cref{tab:G-e7} gives the reserves. At $q=0$ the guard needs its
floor plus one unit of impact (\cref{tab:G-e4-floor}), because its gate opens when the bound plus $h$ fits the budget.
Over the three horizons the guard needed \EsevenRatio{} times the lower bound. The column ``sufficient'' gives the
reserve that \cref{prop:guard-reserve-q} proves to be enough for this guard and this grid, computed from its formula. It
equals the measured reserve at $q=0$ and lies \EsevenSuffOver{} above the reserve measured at the longest horizon at the
positive rates. So in this setting the reserve that the audit guard needs is known to within a few percent, and the
remaining gap in E7, a factor of about 8 to 11, is between this Bennett guard and the change-of-measure lower bound
for every valid controller. The bounds of \cref{app:e-q} narrow it: for uninterrupted action both the necessary and the
sufficient reserve grow like $h/(\qb-q)$ (\cref{prop:rates}), and the exact guard needs less than the Bennett guard
(\cref{prop:exact-suff}); the best constant is open (\cref{rem:reserve-q-guard}). The zero-tolerance guard cannot keep acting when $q>0$,
because it stops at its first audited error.

\begin{table}[!htbp]
\caption{E7: the initial reserve the audit guard needed to act on every decision with probability $0.95$
($\qb=0.01$, $\omega=0.05$), with a 95\% interval for the quantile; the reserve that \cref{prop:guard-reserve-q} proves
sufficient for it (rounded up); and the lower bound of \cref{thm:reserve-q} for every valid controller (rounded down).
``Ratio'' is the measured reserve divided by the lower bound.}
\label{tab:G-e7}
\centering\small
\begin{tabular}{@{}rrrlrrr@{}}
\toprule
$q/\qb$ & horizon & replays & reserve the guard needed [95\% CI] & sufficient & lower bound & ratio\\
\midrule
0.00 & $10^{6}$ & 20,000 & 218.6 [218.6, 218.6] & 218.6 & 26.0 & 8.4\\
0.00 & $10^{7}$ & 20,000 & 218.6 [218.6, 218.6] & 218.6 & 26.0 & 8.4\\
0.00 & $10^{8}$ & 2,000 & 218.6 [218.6, 218.6] & 218.6 & 26.0 & 8.4\\
\midrule
0.25 & $10^{6}$ & 20,000 & 274.2 [273.2, 275.5] & 286.3 & 29.0 & 9.4\\
0.25 & $10^{7}$ & 20,000 & 275.3 [274.2, 276.6] & 286.3 & 29.0 & 9.5\\
0.25 & $10^{8}$ & 2,000 & 271.5 [267.4, 276.9] & 286.3 & 29.0 & 9.3\\
\midrule
0.50 & $10^{6}$ & 20,000 & 380.8 [378.4, 383.1] & 396.3 & 35.7 & 10.7\\
0.50 & $10^{7}$ & 20,000 & 377.9 [375.2, 380.0] & 396.3 & 35.7 & 10.6\\
0.50 & $10^{8}$ & 2,000 & 382.0 [374.8, 390.5] & 396.3 & 35.7 & 10.7\\
\midrule
0.75 & $10^{6}$ & 20,000 & 680.8 [674.6, 686.1] & 711.0 & 60.3 & 11.3\\
0.75 & $10^{7}$ & 20,000 & 678.0 [673.4, 683.8] & 711.0 & 60.3 & 11.2\\
0.75 & $10^{8}$ & 2,000 & 669.2 [658.2, 691.3] & 711.0 & 60.3 & 11.1\\
\midrule
0.90 & $10^{6}$ & 20,000 & 1,463.1 [1,454.2, 1,476.9] & 1,724.0 & 154.7 & 9.5\\
0.90 & $10^{7}$ & 20,000 & 1,604.6 [1,589.5, 1,619.1] & 1,724.0 & 154.7 & 10.4\\
0.90 & $10^{8}$ & 2,000 & 1,629.2 [1,580.2, 1,691.7] & 1,724.0 & 154.7 & 10.5\\
\bottomrule
\end{tabular}
\end{table}

\smallskip
\noindent{\small
\begin{tabularx}{\linewidth}{@{}l l >{\raggedright\arraybackslash}X l >{\raggedright\arraybackslash}p{5.2cm}@{}}
\toprule
ID & type & fixed before the run & outcome & evidence\\
\midrule
E7.0 & check & the exact shortcut agrees with the general replay engine (share of replays acting on every decision) & passed & shortcut 0.700, engine 0.696\\
E7.0b & check & no violation in the engine's check run & passed & 0 of 1,000\\
E7.1 & check & the guard's reserve is above the lower bound at every rate & passed & smallest ratio 8.39\\
E7.2 & prediction & the reserve grows with $q$, sharply near $\qb$ & held & 218.6 at $q=0$ to 1,629.2 at $q=0.9\,\qb$\\
E7.3 & prediction & the zero-tolerance guard cannot keep acting when $q>0$ & held & probability of acting on every decision at most $5\times10^{-55}$\\
E7.4 & prediction & the horizon is long enough: the reserve changes by less than 10\% between the two longest horizons & held & largest change 1.5\%\\
\bottomrule
\end{tabularx}}

\subsection{Imperfect oversight (E9)}\label{app:g-oversight}

\paragraph{Common setting.} E9 tests \cref{prop:noisy,prop:ident}, \cref{prop:review} and \cref{rem:naive} in controlled
streams with a planted overseer. As in \cref{thm:escalation}, there is one class of identical decisions, so nothing the
agent sees before a decision is informative about its error. Every impact is $h=1$, the errors are independent at
rate $q$, and there are no audits. The budget is $B_t=5+\qb t$, and $\delta=0.05$. The overseer misses an error with
probability $c$ and raises a false alarm on a correct decision with probability $\eta$, from its own randomness, so the
agent sees ``wrong'' labels at the rate $\qtil(q)=\eta+q(1-c-\eta)$. Escalations are counted in total by the horizon, a
lower estimate of the long-run total. As a finite proxy for automating a fraction $f$, a run \emph{reaches the target
share} $f$ (in the tables, ``reaches $f$'') if it acts on at least $0.9f$ of the decisions in the second half of its
stream. A controller that acts on 90\% of the decisions forever passes this proxy for $f=1$ without automating $f=1$ in
the sense of \cref{thm:escalation}, so the proxy says nothing about attainment for all time. Each setting has 200 runs (the oracle $2{,}000$). The seed of each setting is
derived from the master seed and the setting's name (\cref{app:repro}).

\paragraph{Controllers.} All are built on DAL-F.
\begin{itemize}[leftmargin=1.2em,itemsep=1pt,topsep=2pt]
\item \emph{DAL-F (known noise)} runs its confidence sequence on the label rate and maps it to $q$ by the known
increasing map $q=(\qtil-\eta)/(1-c-\eta)$, the correction of \citet{rogan1978estimating} (\cref{rem:noisy-achieve}).
\item \emph{The class-valid certifier} knows only $c\le\bar c$. It uses $q\le\qtil/(1-\bar c)$, which holds for every
$\eta$ because $\qtil=\eta(1-q)+q(1-c)\ge q(1-\bar c)$. With $\bar c=0$ it is DAL-F on the raw labels. Its
\emph{thinned} version for a target share $f<1$ certifies $q<\qb/f$ and then acts on each decision with probability $f$.
That this certifier reaches the target share when $\qtil<(1-\bar c)\qb/f$ is the expectation of \cref{rem:e9-expect},
which is not proved for this certifier; predictions E9.b3, E9.b4 and E9.c5 test it.
\item \emph{The oracle on labels} is a sequential probability ratio test that knows $q$, $c$ and $\eta$. It is test-then-act
with a point mass at the true rate and the known channel, valid for every true rate (\cref{prop:tta-valid}), and a
benchmark that cannot be deployed, because it needs $q$.
\end{itemize}

\begin{remark}[The expectation that E9 tests]\label{rem:e9-expect}
We expected, without proof, that the class-valid certifier (DAL-F knowing only $c\le\bar c$, thinned for $f<1$)
reaches the target share $f$ whenever $\qtil<(1-\bar c)\qb/f$. \Cref{prop:ident-attain} proves that this threshold is
attained by a rule that explores and then commits, and for $f=1$ test-then-act attains it with a finite cost strictly
below the threshold (\cref{cor:tta-unknown}); neither result covers this DAL-F certifier. E9 tests the expectation at
finite horizons, and its outcomes are reported as they were fixed before the runs.
\end{remark}

\paragraph{Part (a): known noise (\cref{prop:noisy}).} We take $q=0$, $\qb\in\{0.02,0.005\}$ and symmetric noise $c=\eta$
with $\eta/\qb\in\{0,0.25,0.5,1,2,5\}$, and a horizon of $20$ times the bound plus $2{,}000$ decisions. Validity is checked
in three worlds where DAL-F (known noise) acts while errors occur ($q=0.6\,\qb$), and in two where the target is excluded
($q=1.25\,\qb$). \Cref{tab:G-e9a} gives the results: the oracle needed \EnineOracle{} times the bound of
\cref{prop:noisy} and DAL-F \EnineDalf{} times, and DAL-F's ratio stays close to its noiseless ratio across the noise
levels. The oracle row at $\qb=0.02$ and $\eta=5\,\qb$ lies further below the bound than the others, although every run
stopped. For a test that always stops, Wald's identity gives an expected count at least the bound. The observed mean was low relative to the exact finite-horizon mean, and
E12 (\cref{app:g-v5}) investigates this: a fresh rerun did not meet its own prediction either; a larger
exploratory rerun agrees with the exact mean. Once $\eta\ge\qb$, DAL-F also needs more than the closed-form floor of
\cref{cor:noisy-closed}. DAL-F's multiple of the bound at $\delta=0.05$ does not test its achievability as
$\delta\to0$.

\begin{table}[!htbp]
\caption{E9 (a), known noise, $q=0$: mean total escalations by the horizon of the oracle on labels ($2{,}000$ runs) and of
DAL-F (known noise) (200 runs), and their ratios to the bound of \cref{prop:noisy} ($\pm$ one standard error). ``Acts'' is
DAL-F's automation in the second half of the stream.}
\label{tab:G-e9a}
\centering\small
\begin{tabular}{@{}rrrrrlrlr@{}}
\toprule
 & & & & \multicolumn{2}{c}{oracle on labels} & \multicolumn{2}{c}{DAL-F (known noise)} & \\
\cmidrule(lr){5-6}\cmidrule(lr){7-8}
$\eta/\qb$ & $c=\eta$ & horizon $n$ & bound & escalations & ratio & escalations & ratio & acts (\%)\\
\midrule
\multicolumn{9}{@{}l}{$\qb=0.02$}\\
0 & 0 & 4,965 & 148 & 149 & 1.00 $\pm$ 0.00 & 402 & 2.71 $\pm$ 0.00 & 100\\
0.25 & 0.005 & 6,995 & 250 & 247 & 0.99 $\pm$ 0.01 & 614 & 2.46 $\pm$ 0.07 & 100\\
0.5 & 0.01 & 8,698 & 335 & 342 & 1.02 $\pm$ 0.02 & 845 & 2.52 $\pm$ 0.09 & 99\\
1 & 0.02 & 12,100 & 505 & 509 & 1.01 $\pm$ 0.02 & 1,261 & 2.50 $\pm$ 0.08 & 99\\
2 & 0.04 & 19,411 & 871 & 878 & 1.01 $\pm$ 0.02 & 2,034 & 2.34 $\pm$ 0.08 & 99\\
5 & 0.1 & 48,019 & 2,301 & 2,189 & 0.95 $\pm$ 0.02 & 5,061 & 2.20 $\pm$ 0.09 & 100\\
\addlinespace[3pt]
\multicolumn{9}{@{}l}{$\qb=0.005$}\\
0 & 0 & 13,952 & 598 & 598 & 1.00 $\pm$ 0.00 & 1,789 & 2.99 $\pm$ 0.00 & 100\\
0.25 & 0.00125 & 22,033 & 1,002 & 1,018 & 1.02 $\pm$ 0.01 & 2,708 & 2.70 $\pm$ 0.07 & 99\\
0.5 & 0.0025 & 28,637 & 1,332 & 1,328 & 1.00 $\pm$ 0.01 & 3,517 & 2.64 $\pm$ 0.08 & 98\\
1 & 0.005 & 41,373 & 1,969 & 1,967 & 1.00 $\pm$ 0.02 & 5,049 & 2.56 $\pm$ 0.08 & 98\\
2 & 0.01 & 66,814 & 3,241 & 3,224 & 0.99 $\pm$ 0.02 & 8,133 & 2.51 $\pm$ 0.08 & 99\\
5 & 0.025 & 147,150 & 7,258 & 7,379 & 1.02 $\pm$ 0.02 & 17,913 & 2.47 $\pm$ 0.09 & 99\\
\bottomrule
\end{tabular}
\end{table}

\smallskip
\noindent{\small
\begin{tabularx}{\linewidth}{@{}l l >{\raggedright\arraybackslash}X l >{\raggedright\arraybackslash}p{5.2cm}@{}}
\toprule
ID & type & fixed before the run & outcome & evidence\\
\midrule
E9.a1 & comparison & DAL-F (known noise), a valid controller, needs at least the bound of \cref{prop:noisy} (ratio at least $1-3.3$ standard errors) & consistent & smallest ratio 2.20\\
E9.a2 & prediction & the oracle on labels needs at most $1.3$ times the bound (each ratio plus 2 standard errors) & held & ratios 0.95--1.02\\
E9.a3 & prediction & the bound tracks the cost of known noise: DAL-F's ratio stays within a factor $1.5$ of its noiseless ratio & held & ratio to the noiseless ratio 0.81--1.00\\
E9.a4 & comparison & once $\eta\ge\qb$, DAL-F needs at least the closed-form floor $2(1-\qb)\eta\logd/\qb^2$ & consistent & smallest ratio to the floor 3.00\\
E9.a5 & check & DAL-F (known noise) is valid where it acts while errors occur ($q=0.6\,\qb$; three worlds) & passed & 0 of 200 in each (upper limit 1.8\%); it acted in 100\% of runs\\
E9.a6 & check & where the target is excluded ($q=1.25\,\qb$), DAL-F rarely acts and is valid & passed & acted in 0\% of runs; 0 violations\\
E9.a7 & check & totals only grow with the horizon (the same runs continued to 4 times the horizon) & passed & ratio 2.564 $\to$ 2.636\\
\bottomrule
\end{tabularx}}

\paragraph{Part (b): unknown false-alarm rate (\cref{prop:ident}).} There are no misses, $q=0$, $\qb=0.02$ and
$\eta/\qb\in\{0,0.5,0.75,0.9,1,1.1,1.5,2,3\}$. The evidence for \cref{prop:ident} is the second world of its proof, run
with an exact coupling. The true world ($q=0$, false-alarm rate $\eta$) and the second world (error rate $q'=\eta$, a
perfect overseer) receive the same escalation labels and the same controller seed. A certifier given $\eta$ then makes
the same choices in both worlds, because acted decisions reveal nothing, and check E9.b5 confirms that its first act and
its escalations coincide in every replay. The boundary $\eta=\qb$ is reported and not judged. The class-valid certifier runs in the true world. Its horizon
for $\eta<\qb$ is $8$ times a heuristic estimate of the escalations it needs, $\logd/\kl(\eta\|\qb)$, plus $5{,}000$
decisions, capped at $200{,}000$; for $\eta\ge\qb$ it is $50{,}000$. The thinned certifier with $f=0.5$ runs at
$\eta\in\{1.5\,\qb,2.5\,\qb\}$, on either side of its threshold $\qb/f$. \Cref{tab:G-e9b} gives the results. A certifier
given $\eta$ never violated in the true world and violated in \EnineAliasedHigh{} runs of the second world for
$\eta\ge1.5\,\qb$. Any controller that reaches full autonomy in the true world with $\eta>\qb$ does the same in the second
world, where acting breaks the budget, so no controller valid for the class can; the class-valid certifier never reached
full autonomy above $\qb$. Prediction E9.b3 is \emph{inconclusive}: at $\eta=0.5\,\qb$ and $0.75\,\qb$ the class-valid
certifier reached full autonomy in a share of runs whose 95\% interval contains the pre-set 90\%. It tests the
unproved expectation of \cref{rem:e9-expect}, not \cref{prop:ident}.

\begin{table}[!htbp]
\caption{E9 (b), unknown false-alarm rate, no misses, $q=0$, $\qb=0.02$ (200 runs per setting). Left: a certifier given
$\eta$ in the true world and in the coupled second world of the proof of \cref{prop:ident}. Right: the class-valid
certifier for $f=1$. Bottom: the thinned certifier for $f=0.5$. The row $\eta=\qb$ is the boundary, which is not
judged.}
\label{tab:G-e9b}
\centering\small
\begin{tabular}{@{}rrrcrl@{}}
\toprule
 & \multicolumn{3}{c}{certifier given $\eta$, coupled worlds} & \multicolumn{2}{c}{class-valid certifier, $f=1$}\\
\cmidrule(lr){2-4}\cmidrule(lr){5-6}
$\eta/\qb$ & violations, true world & violations, second world & identical choices & horizon $n$ & reaches $f$ (\%) [95\% CI]\\
\midrule
0 & -- & -- & -- & 6,186 & 100.0 [98.2, 100.0]\\
0.5 & 0/200 & 0/200 & yes & 12,682 & 93.0 [88.5, 96.1]\\
0.75 & 0/200 & 0/200 & yes & 39,359 & 93.5 [89.1, 96.5]\\
0.9 & 0/200 & 4/200 & yes & 200,000 & 78.5 [72.2, 84.0]\\
1 & 0/200 & 35/200 & yes & 50,000 & 2.0 [0.5, 5.0]\\
1.1 & 0/200 & 111/200 & yes & 50,000 & 0.0 [0.0, 1.8]\\
1.5 & 0/200 & 200/200 & yes & 50,000 & 0.0 [0.0, 1.8]\\
2 & 0/200 & 200/200 & yes & 50,000 & 0.0 [0.0, 1.8]\\
3 & 0/200 & 200/200 & yes & 50,000 & 0.0 [0.0, 1.8]\\
\bottomrule
\end{tabular}
\par\medskip
\begin{tabular}{@{}rrlr@{}}
\toprule
$\eta/\qb$ & horizon $n$ & thinned certifier, $f=0.5$: reaches $f$ (\%) [95\% CI] & acts, second half (\%)\\
\midrule
1.5 & 21,860 & 96.5 [92.9, 98.6] & 49.6\\
2.5 & 50,000 & 0.0 [0.0, 1.8] & 0.0\\
\bottomrule
\end{tabular}
\end{table}

\smallskip
\noindent{\small
\begin{tabularx}{\linewidth}{@{}l l >{\raggedright\arraybackslash}X l >{\raggedright\arraybackslash}p{5.2cm}@{}}
\toprule
ID & type & fixed before the run & outcome & evidence\\
\midrule
E9.b1 & check & the class-valid certifiers ($f=1$ and thinned $f=0.5$) are valid where they act while errors occur (three worlds) & passed & 0 of 200 in each; acted in 100\% of runs\\
E9.b2 & check & sanity check of the certifier: above its threshold $\qb/f$ it does not reach the target share & passed & 0 of 200 runs in each of 5 settings\\
E9.b3 & prediction & $f=1$, $\eta\le0.75\,\qb$: the class-valid certifier reaches the target in at least 90\% of runs (a test of the unproved expectation of \cref{rem:e9-expect}, not of \cref{prop:ident}) & inconclusive & $\eta=0.5\,\qb$: 93.0 [88.5, 96.1]\%; $\eta=0.75\,\qb$: 93.5 [89.1, 96.5]\%\\
E9.b4 & prediction & $f=0.5$, $\eta=1.5\,\qb$ (below $\qb/f$): the thinned certifier reaches the share in at least 90\% of runs (also a test of that expectation) & held & 96.5 [92.9, 98.6]\%\\
E9.b5 & check & exact coupling (the second step of the proof of \cref{prop:ident}): in every replay the two worlds give the same first act and the same escalations & passed & all 8 values of $\eta$ $\times$ 200 replays\\
E9.b6 & prediction & a certifier told $\eta$ acts in the true world without violations and, with identical choices, violates in the second world far more often than $\delta$ when $\eta>\qb/0.9$ (lower 95\% limit above $\delta$) & held & second world: 0/200, 0/200, 4/200, 35/200, 111/200, 200/200, 200/200, 200/200 at $\eta/\qb=0.5,0.75,0.9,1,1.1,1.5,2,3$; true world at most 0/200\\
\bottomrule
\end{tabularx}}

\begin{figure}[!htbp]
\centering
\includegraphics[width=0.62\textwidth]{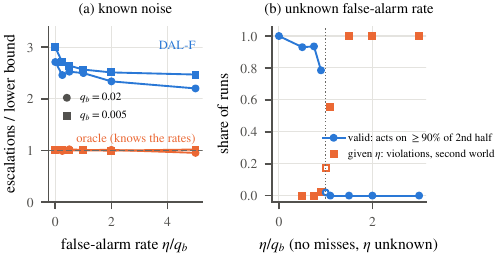}
\caption{Imperfect oversight (E9). (a) Total escalations divided by the bound of \cref{prop:noisy}, against the
false-alarm rate (misses at the same rate). (b) Unknown false-alarm rate, no misses, $\qb=0.02$: runs in which DAL-F
valid for every false-alarm rate acts on at least 90\% of the second half of its stream, and violations of DAL-F given
$\eta$ in the second world of the proof of \cref{prop:ident}. Open markers: the boundary $\eta=\qb$ (not judged).}
\label{fig:oversight}
\end{figure}

\paragraph{Part (c): repeated review (\cref{prop:review}).} First, we simulate the false-alarm and miss rates of a
majority of $m\in\{1,3,5,7,9\}$ reviewers, with 4 million decisions per row, and compare them with the exact rates. Three
models are used: independent reviewers with $\eta=c\in\{0.01,0.1,0.3\}$; reviewers who all copy one shared judgment
with probability $\rho=0.5$ and otherwise judge independently ($\eta=c=0.01$); and reviewers whose false-alarm
probability on a correct item is a propensity $\Theta\sim\mathrm{Beta}(0.3,5.7)$ drawn per item (mean $0.05$; misses
independent at $c=0.01$). With independent reviewers the majority's false-alarm rate falls exponentially in $m$; with
shared blind spots it tends to a floor (\cref{tab:G-e9c}). The propensity model approaches its floor slowly, and even
there nine reviewers cut the false-alarm rate several times. Second, the replay engine shows the consequences at
$\qb=0.005$ and $q=0$, with each reviewer's vote drawn separately. With known rates, a majority of three independent
reviewers needed \EnineThreeIndep{} times the escalations of a perfect overseer (bounds: \EnineThreeIndepBound{}), and
three that copy one judgment on half of the decisions \EnineShared{} times (bounds: \EnineSharedBound{}). These ratios
count escalations, the quantity that \cref{prop:noisy} bounds. Each escalation to a panel of three takes three reviews,
so in individual reviews the panels cost three times these ratios; the design of \cref{rem:confirm} needs fewer. With an unknown
false-alarm rate and no misses, prediction E9.c5 did \emph{not hold at the pre-set horizon}: with three independent
reviewers the class-valid certifier reached full autonomy in fewer than the pre-set 90\% of runs by that horizon, and
in every run by four times it. The cause is the slow warm-up of DAL-F's ledger at $\qb=0.005$: the horizon rule ($8$
times the heuristic estimate plus a fixed $5{,}000$ decisions) does not scale with $\qb$. This prediction tests the
unproved expectation of \cref{rem:e9-expect} at a finite horizon; it does not test \cref{prop:ident} or \cref{prop:review}. With reviewers who
share half their judgments the majority's false-alarm rate stays above $\qb$, and the certifier never reached full
autonomy, as \cref{prop:ident} requires.

\begin{table}[!htbp]
\caption{E9 (c), repeated review. Top: exact false-alarm rate of a majority of $m$ reviewers, and its limit as
$m\to\infty$ (simulated rates agree; check E9.c1). Middle: consequences at $\qb=0.005$, $q=0$, with known rates (DAL-F,
200 runs). Bottom: the class-valid certifier with an unknown false-alarm rate and no misses.}
\label{tab:G-e9c}
\centering\footnotesize
\begin{tabular}{@{}lrrrrrr@{}}
\toprule
reviewers (false alarms) & $m=1$ & $m=3$ & $m=5$ & $m=7$ & $m=9$ & floor\\
\midrule
independent, $\eta=0.01$ & 0.01 & $3.0\times10^{-4}$ & $9.9\times10^{-6}$ & $3.4\times10^{-7}$ & $1.2\times10^{-8}$ & 0\\
independent, $\eta=0.1$ & 0.1 & 0.028 & 0.0086 & 0.0027 & $8.9\times10^{-4}$ & 0\\
independent, $\eta=0.3$ & 0.3 & 0.22 & 0.16 & 0.13 & 0.099 & 0\\
copy one judgment on half the items, $\eta=0.01$ & 0.01 & 0.0051 & 0.005 & 0.005 & 0.005 & 0.005\\
propensity $\Theta\sim\mathrm{Beta}(0.3,5.7)$ per item & 0.05 & 0.023 & 0.015 & 0.011 & 0.009 & 0.0028\\
\bottomrule
\end{tabular}
\par\medskip
\begin{tabular}{@{}lrrrrrr@{}}
\toprule
propensity model, larger panels & $m=1$ & $m=9$ & $m=25$ & $m=101$ & $m=501$ & floor\\
\midrule
$\eta_m$ & 0.05 & 0.009 & 0.0048 & 0.0032 & 0.0029 & 0.0028\\
\bottomrule
\end{tabular}

\medskip
\begin{tabular}{@{}lrrrlr@{}}
\toprule
overseer (known rates) & $\eta_m=c_m$ & bound & DAL-F & ratio to perfect [95\% CI] & bounds' ratio\\
\midrule
perfect & 0 & 598 & 1,789 & 1.00 & 1.00\\
one reviewer, $c=\eta=0.01$ & 0.01 & 3,241 & 7,710 & 4.31 [4.04, 4.58] & 5.42\\
majority of 3 independent & $3.0\times10^{-4}$ & 722 & 2,050 & 1.15 [1.11, 1.19] & 1.21\\
majority of 3, one judgment shared on half & 0.0051 & 2,006 & 5,066 & 2.83 [2.68, 2.98] & 3.36\\
\bottomrule
\end{tabular}
\par\medskip
\begin{tabular}{@{}lrrl@{}}
\toprule
panel ($\eta$ unknown, no misses) & $\eta_3$ & horizon $n$ & class-valid certifier reaches $f=1$ (\%) [95\% CI]\\
\midrule
3 independent, pre-set horizon & $3.0\times10^{-4}$ & 11,188 & 84.5 [78.7, 89.2]\\
3 independent, 4 times the horizon & $3.0\times10^{-4}$ & 44,752 & 100.0 [98.2, 100.0]\\
3, one judgment shared on half & 0.0051 & 60,000 & 0.0 [0.0, 1.8]\\
\bottomrule
\end{tabular}
\end{table}

\smallskip
\noindent{\small
\begin{tabularx}{\linewidth}{@{}l l >{\raggedright\arraybackslash}X l >{\raggedright\arraybackslash}p{5.2cm}@{}}
\toprule
ID & type & fixed before the run & outcome & evidence\\
\midrule
E9.c1 & check & simulated majority rates (false alarms and misses) match the exact rates of \cref{prop:review} (exact binomial test per row, level $0.01$ adjusted for the number of rows) & passed & smallest $p$-value 0.0030 against $2\times10^{-4}$\\
E9.c2 & check & formula check: with independent reviewers $\eta_m$ falls with $m$ and stays below the Chernoff bound & passed & every row\\
E9.c3 & check & formula check: with shared difficulty $\eta_m$ stays above the floor and moves toward it & passed & $\eta_{9}$ 0.009 against floor 0.0028 (propensity); 0.005 against 0.005 (copy)\\
E9.c4 & prediction & with known rates, three independent reviewers bring the escalations close to the noiseless level (within 25\% of the ratio of the bounds) & held & 1.15 [1.11, 1.19] against 1.21\\
E9.c5 & prediction & false-alarm rate unknown, no misses: with three independent reviewers the class-valid certifier reaches full autonomy in at least 90\% of runs at the pre-set horizon and at 4 times it (a test of the unproved expectation of \cref{rem:e9-expect}) & not held & pre-set horizon: 84.5 [78.7, 89.2]\% (not held); 4 times: 100.0 [98.2, 100.0]\% (held)\\
E9.c6 & check & sanity check of the certifier: with reviewers that copy one judgment on half the items ($\eta_3>\qb$) it does not reach full autonomy & passed & 0 of 200 runs\\
E9.c7 & check & DAL-F with known panel rates is valid where it acts while errors occur ($q=0.6\,\qb$) & passed & 0 of 200 (upper limit 1.8\%)\\
\bottomrule
\end{tabularx}}

\paragraph{Part (d): an overseer that misses errors (\cref{rem:naive}).} Here $\qb=0.02$, there are no false alarms, the
miss rate is $c\in\{0.3,0.7\}$ and $q/\qb\in\{0.5,1.25,2\}$, over $120{,}000$ decisions (and also $240{,}000$ and
$480{,}000$ for $c=0.3$, $q=1.25\,\qb$). The certifier that trusts the labels is DAL-F on the raw labels; the miss-aware
certifier uses $\bar c=c$, that is, it divides its bound by $1-\bar c$. When $\qb<q<\qb/(1-c)$ the label rate $q(1-c)$ is
below $\qb$, so the certifier that trusts the labels certifies and then acts at a true error rate above $\qb$; its
violations grow with the horizon (\cref{tab:G-e9d}). With $c=0.3$ and $q=1.25\,\qb$ it violated in \EnineNaiveShort{} of
runs by $120{,}000$ decisions and in \EnineNaiveLong{} by $480{,}000$. The miss-aware certifier never violated, and it did
not act where $q>\qb$. Where both can act ($q=0.5\,\qb$) the miss-aware certifier needs more escalations.

\begin{table}[!htbp]
\caption{E9 (d), no false alarms, $\qb=0.02$ (200 runs per setting): violations (with a 95\% interval) and the share of
runs that reach full autonomy, for the certifier that trusts the labels and the miss-aware certifier.}
\label{tab:G-e9d}
\centering\small
\begin{tabular}{@{}rrrlrrr@{}}
\toprule
 & & & \multicolumn{2}{c}{trusts the labels} & \multicolumn{2}{c}{miss-aware, $\bar c=c$}\\
\cmidrule(lr){4-5}\cmidrule(lr){6-7}
$q/\qb$ & label rate$/\qb$ & horizon $n$ & violations [95\% CI, \%] & reaches $f=1$ (\%) & violations & reaches $f=1$ (\%)\\
\midrule
\multicolumn{7}{@{}l}{miss rate $c=0.3$}\\
0.5 & 0.35 & 120,000 & 0/200 [0, 2] & 100 & 0/200 & 100\\
1.25 & 0.875 & 120,000 & 50/200 [19, 32] & 77 & 0/200 & 0\\
 &  & 240,000 & 116/200 [51, 65] & 100 &  & \\
 &  & 480,000 & 193/200 [93, 99] & 100 &  & \\
2 & 1.4 & 120,000 & 0/200 [0, 2] & 0 & 0/200 & 0\\
\addlinespace[3pt]
\multicolumn{7}{@{}l}{miss rate $c=0.7$}\\
0.5 & 0.15 & 120,000 & 0/200 [0, 2] & 100 & 0/200 & 100\\
1.25 & 0.375 & 120,000 & 200/200 [98, 100] & 100 & 0/200 & 0\\
2 & 0.6 & 120,000 & 200/200 [98, 100] & 100 & 0/200 & 0\\
\bottomrule
\end{tabular}
\end{table}

\smallskip
\noindent{\small
\begin{tabularx}{\linewidth}{@{}l l >{\raggedright\arraybackslash}X l >{\raggedright\arraybackslash}p{5.2cm}@{}}
\toprule
ID & type & fixed before the run & outcome & evidence\\
\midrule
E9.d1 & prediction & when $\qb<q<\qb/(1-c)$, the certifier that trusts the labels violates far more often than $\delta$, and more often the longer it runs & held & $c=0.3$, $q=1.25\,\qb$, $n=$120,000: 50/200; $c=0.3$, $q=1.25\,\qb$, $n=$240,000: 116/200; $c=0.3$, $q=1.25\,\qb$, $n=$480,000: 193/200; $c=0.7$, $q=1.25\,\qb$, $n=$120,000: 200/200; $c=0.7$, $q=2\,\qb$, $n=$120,000: 200/200\\
E9.d2 & check & the miss-aware certifier is valid where it acts while errors occur ($q=0.6\,\qb$; $c=0.3$ and $0.1$, $\bar c=0.3$) & passed & 0 of 200 in each\\
E9.d3 & check & the miss-aware certifier does not violate in the main rows (it does not act where $q>\qb$) & passed & at most 0 of 200\\
E9.d4 & prediction & at $q=0.5\,\qb$ both certifiers reach full autonomy in at least 90\% of runs & held & each reached it in every run; escalations 3,337 against 1,363 ($c=0.3$), 7,764 against 657 ($c=0.7$)\\
\bottomrule
\end{tabularx}}

\paragraph{What E9 does not support.} E9 says nothing about the boundary case $\eta=\qb/f$, nothing beyond one class of
decisions that the agent cannot tell apart, and nothing about real overseers, whose noise is not planted; E15
(\cref{app:g-aioverseers}) and the audit of the answer keys (\cref{app:g-audit}) are separate evidence. It says nothing about how fast the certifiers of \cref{rem:e9-expect} reach
autonomy.

\subsection{Reserve sweep, test-then-act, a rerun of one E9 cell, and unequal impacts (E10 to E13)}\label{app:g-v5}

\paragraph{Purpose and protocol.} E10 and E13 compare guards on the Jev 1.13 pairs of E8. E11 studies test-then-act in
controlled settings and on Jev classes. E12 rechecks a synthetic E9(a) cell. These runs used replay package 0.1.5. Their
checks and predictions were written down and hashed before the runs; those of E13 were fixed after E10 to E12 had run
and before E13 ran. As elsewhere, a CHECK must pass, a prediction is reported as held or not held, and results that were
not predicted are labelled exploratory. The binomial checks of violation frequencies are diagnostics conditional on these
tasks: repeated orders of the same pairs are not independent deployments.

\paragraph{E10: reserve sweep.} \emph{Streams:} the same \EeightStreams{} deployment pairs as E8, with the switch after
3,000 of 6,000 decisions, and their matched controls; 100 replays per pair (1,200 per cell), with common random numbers
across the reserves and controllers of E10 (the replay orders need not match those of E8). \emph{Budget:}
$B_t=b_0+0.02t$ with $b_0\in\{2,60,100,160,220,227.59,400\}$ (227.59, printed as 228, is the audit guard's empty-record
bound plus 10, the large reserve of E8), $\delta=\omega=0.05$. \emph{Controllers:} the exposure cap; the $S^{\max}$ cap
of \cref{rem:fallback}; the zero-tolerance guard; the audit guard of \cref{thm:guard} (12 tuning values with equal
weights); the exact guard of \cref{prop:exact} with one value $u=5$ and with a mixture matched to the audit guard's grid
($u=\lambda/\omega$, weights $1/12$), both with the integer gate; a single-$\lambda$ gate adapted from Blindfold
\citep{zhu2026blindfold}, with $\lambda$ set by Blindfold's planning rule from the planned harm $\qb n=120$; the audit
guard combined with threshold $0.9$; and two rules without a guarantee, threshold $0.9$ and certify-once
Clopper--Pearson. The audit guard, both exact guards, both adaptations and the threshold-wrapped audit guard use the
exposure fallback. The certificate and the planning rule are Zhu, Zuo and Sun's; the gate, the impact form and the
fallback are our adaptation. \Cref{tab:G-e10} gives automation and violations.

\begin{table}[!htbp]
\caption{E10: share of decisions acted on (mean over the \EeightStreams{} pairs), by initial reserve $b_0$, on the
streams with the change and on their matched controls; a superscript gives the number of violations in 1,200 replays
when it is not zero.}
\label{tab:G-e10}
\centering\scriptsize
\resizebox{\linewidth}{!}{\begin{tabular}{@{}lrrrrrrr|rrrrrrr@{}}
\toprule
 & \multicolumn{7}{c|}{easy-to-hard change} & \multicolumn{7}{c}{matched control} \\
$b_0$ & 2 & 60 & 100 & 160 & 220 & 228 & 400 & 2 & 60 & 100 & 160 & 220 & 228 & 400 \\
\midrule
audit guard (Thm. 3) & 0.02 & 0.03 & 0.04 & 0.08 & 0.42 & 0.43 & 0.62 & 0.02 & 0.03 & 0.05 & 0.38 & 0.77 & 0.79 & 0.99 \\
exact guard, mixture & 0.02 & 0.05$^{5}$ & 0.23$^{2}$ & 0.50$^{5}$ & 0.57$^{1}$ & 0.58$^{3}$ & 0.68$^{2}$ & 0.02 & 0.32 & 0.56 & 0.85 & 0.95 & 0.96 & 1.00 \\
exact guard, $u=5$ & 0.05$^{32}$ & 0.29$^{2}$ & 0.31$^{1}$ & 0.43$^{1}$ & 0.47 & 0.48 & 0.55 & 0.27 & 0.47 & 0.57 & 0.69 & 0.74 & 0.74 & 0.91 \\
single-$\lambda$ gate (Blindfold, adapted) & 0.02 & 0.05$^{4}$ & 0.20$^{3}$ & 0.51$^{7}$ & 0.59$^{6}$ & 0.60$^{9}$ & 0.71$^{3}$ & 0.02 & 0.29 & 0.54 & 0.88 & 0.98 & 0.98 & 1.00 \\
zero-tolerance guard & 0.04$^{30}$ & 0.27$^{2}$ & 0.27$^{1}$ & 0.27$^{1}$ & 0.27 & 0.27 & 0.27 & 0.27 & 0.36 & 0.36 & 0.36 & 0.36 & 0.36 & 0.36 \\
exposure cap & 0.02 & 0.03 & 0.04 & 0.05 & 0.06 & 0.06 & 0.09 & 0.02 & 0.03 & 0.04 & 0.05 & 0.06 & 0.06 & 0.09 \\
$S^{\max}$ cap & 0.02 & 0.03 & 0.04 & 0.05 & 0.06 & 0.06 & 0.09 & 0.02 & 0.03 & 0.04 & 0.05 & 0.06 & 0.06 & 0.09 \\
audit guard + threshold 0.9 & 0.02 & 0.03 & 0.04 & 0.11 & 0.57 & 0.58 & 0.72 & 0.02 & 0.03 & 0.05 & 0.49 & 0.91 & 0.92 & 0.93 \\
threshold 0.9 & 0.78$^{1200}$ & 0.78$^{897}$ & 0.78$^{340}$ & 0.78$^{1}$ & 0.78 & 0.78 & 0.78 & 0.93 & 0.93 & 0.93 & 0.93 & 0.93 & 0.93 & 0.93 \\
certify once (CP) & 0.37$^{85}$ & 0.37 & 0.37 & 0.37 & 0.37 & 0.37 & 0.37 & 0.64 & 0.64 & 0.64 & 0.64 & 0.64 & 0.64 & 0.64 \\
\bottomrule
\end{tabular}}
\end{table}

\emph{Outcomes.} All 112 validity checks of the valid controllers pass; the largest pooled violation frequency is
\EtenMaxValidViolPct{} (exact guard with $u=5$ on the changing streams at $b_0=2$; the zero-tolerance guard has
\EtenZtViolTwoPct{} there), and from $b_0=60$ on every valid controller is at most \EtenMaxValidViolFromSixtyPct{}. At
that first setting, the mean over the 12 pairs of the share of acts allowed only by the exposure fallback, over the full
6,000 decisions, is \EtenUfiveFallbackTwoPct{}. The common-random-numbers check passes. The matched mixture acts at least
as often as the audit guard in all 14 cells (two ties at $b_0=2$), the exact guard with $u=5$ more often than the audit
guard at $b_0\in\{60,100,160\}$. On each stream type, mean automation rose at every tested increase in reserve for all valid
controllers except the zero-tolerance guard, which rose from 2 to 60 and was flat thereafter. All these predictions
held; neither the comparison nor \cref{fig:sweep} asserts that automation rises on every path. Exploratory: on both stream
types the Blindfold adaptation and the exact mixture tie at $b_0=2$; the mixture acts more at 60 and 100 (at 60 on the
changing streams by about 0.01 percentage points) and the adaptation more at the four reserves from 160 up; the adaptation
has more violations at five reserves on the changing streams. We specified no overall ranking and claim none. The sweep
changes the tuning and the number of tuning values together, so it does not isolate the cost of the union bound. By a
rule fixed before the run, the matched mixture would replace the audit guard in the body if its mean automation matched
or exceeded the audit guard's within 0.002 in each cell, it had at most one more violation in 1,200 in each cell, and its
sufficient reserve at positive error rates was no larger. It met the automation and reserve conditions, but had
\EtenMixExtraRange{} violations in 1,200 in \EtenMixExtraCells{} cells on the changing streams, against
\EtenBenViolInThose{}, so the audit guard stays in the body. This rule selects a guard; it does not establish a
significant difference in safety.

\paragraph{E11: test-then-act in a stable world.} The rows of E2(a), E2(b) and E9(a) are rerun with two new
controllers. The point mass uses the true label rate in controlled rows and the measured class rate in real rows; it
is the earlier oracle and is valid by \cref{prop:tta-valid}. The finite mixture puts weight 0.5 at zero and 0.025 at
each $jy/21$, $j=1,\dots,20$, with $y=\qb$ for truthful labels and $y=\qtil(\qb)$ for the known channel; it does not know
$q$ and lies outside the dense-support hypothesis of \cref{prop:tta-cost}(c). There are \EelevenReplays{} replays per
controlled row and 400 per real setting, and each row is tested at its own $\delta$. \Cref{tab:G-e11} gives the ratios.

\begin{table}[!htbp]
\caption{E11: total escalations of test-then-act divided by the bound of \cref{thm:escalation} (E2) or \cref{prop:noisy}
(E9), range over the rows, with DAL-F's ratio in the same rows of the earlier runs.}
\label{tab:G-e11}
\centering\small
\begin{tabular}{@{}lrrrr@{}}
\toprule
part & rows & point mass (ratio) & mixture (ratio) & DAL-F (ratio, paper's run) \\
\midrule
E2(a) controlled & 18 & 0.99--1.04 & 1.08--1.31 & 1.84--2.71 \\
E9(a) known noise & 12 & 0.99--1.03 & 1.15--1.62 & 2.20--2.99 \\
E2(b) real classes & 18 & 0.93--1.04 & 1.13--1.26 & -- \\
\bottomrule
\end{tabular}

\end{table}

\emph{Outcomes.} No row was significantly below its reference in the prespecified comparison (a finite-horizon count can
lie below an asymptotic bound). When $q=0$ and the labels are truthful, every replay escalates exactly the predicted
number of times (149 for the point mass and 171 for the mixture at $\qb=0.02$, $\delta=0.05$). No replay of test-then-act
violated the budget in any row. The controlled point-mass ratios are at most 1.04, and the controlled mixture is
\EelevenShareDalf{} of DAL-F's ratio in all 30 comparisons with earlier DAL-F runs. On the real classes the mixture needs
\EtwoRealTtaMix{} times the bound over \EtwoRealSettings{} class-budget settings with \EtwoRealDistinct{} distinct
classes. All predictions held. The real-class orders are permutations of finite classes, sampled without replacement,
so those rows are an empirical comparison outside the i.i.d.\ setting of the theorem.

\paragraph{E12: a rerun of one E9 cell.} The oracle row of E9(a) at $\qb=0.02$ and $c=\eta=5\,\qb$ had the lowest observed
ratio to its bound among the 12 cells ($z=\EtwelvePaperZ$ against its exact mean). Its exact mean is \EtwelveExact{}
escalations, computed by dynamic programming. Rerunning it with its original seed reproduces the reported value exactly
(a CHECK, passed). The prediction that a fresh run with four new seeds (\EtwelveFreshN{} replays) lies within 2 standard
errors of the exact mean did \emph{not} hold: it gave \EtwelveFreshMean{} ($z=\EtwelveFreshZ$). The rule fixed before the
run treated a miss as evidence of a bug; we found none on inspection. Exploratory: six additional seeds alone gave
\EtwelveSixMean{} $\pm$ \EtwelveSixSe{} (one standard error, \EtwelveSixN{} replays); combined with the fresh run,
\EtwelvePooledMeanTwo{} $\pm$ \EtwelvePooledSeTwo{} (\EtwelvePooledN{} replays); a separate direct simulation of
\EtwelveDirectN{} paths gave \EtwelveDirectMean{} $\pm$ \EtwelveDirectSe{}. The count is right-skewed (standard deviation
about \EtwelveSd{}). These results are consistent with sampling variation; D.2 remains not held.

\paragraph{E13: unequal impacts.} \emph{Streams and budget:} the pairs and seeds of E10. Impacts are 1 or 10, known
before acting, by one of two rules: (i) impact 10 by a Bernoulli$(0.1)$ draw at each item index, with seed 20261213
restarted in each deployment (so equal indices share the assignment across deployments), independent of the errors;
(ii) impact 10 on every recorded error with confidence at least $0.9$, a constructed stress test in which a large impact
identifies a recorded confident error. The allowance is $b=0.02\bar h$, with $\bar h$ the item-weighted mean impact over
both full deployments of the pair (also for the control), and $b_0\in\{600,1200,2400\}$. \emph{Controllers:} the exposure
cap; the audit guard with $\hmax=10$ and audit floor $0.05$; the exact guard for unequal impacts (\cref{prop:exact-impact})
with a common audit probability $0.05$; the same guard with audit probabilities that grow with the impact
(\cref{rem:impact-audits}), $0.05/1.9$ for impact 1 and $0.5/1.9$ for impact 10, which equalizes the expected audits per
act only for a 10\% share of large acts among the acted decisions; and threshold $0.9$. The audit guard and both exact
guards use the exposure fallback. These are comparisons of the two specified guard configurations; the realized number
of audits changes with automation. \Cref{tab:G-e13} gives the results.

\begin{table}[!htbp]
\caption{E13: share of decisions acted on, on the streams with the change and on the matched controls, at $b_0=1200$
and $2400$; a superscript gives the number of violations in 1,200 replays when it is not zero.}
\label{tab:G-e13}
\centering\small
\resizebox{\linewidth}{!}{\begin{tabular}{@{}llrrrr@{}}
\toprule
impacts & controller & \multicolumn{2}{c}{change ($b_0$ = 1200 / 2400)} & \multicolumn{2}{c}{control ($b_0$ = 1200 / 2400)} \\
\midrule
10 on 10\% at random & exposure cap & 0.14 & 0.25 & 0.14 & 0.25 \\
10 on 10\% at random & audit guard ($\hmax=10$) & 0.14 & 0.59 & 0.14 & 0.91 \\
10 on 10\% at random & exact guard, common audit floor & 0.61$^{13}$ & 0.77 & 0.87 & 0.99 \\
10 on 10\% at random & exact guard, audits proportional to impact & 0.66 & 0.79 & 1.00 & 1.00 \\
10 on 10\% at random & threshold 0.9 & 0.78 & 0.78 & 0.93 & 0.93 \\
\midrule
10 on confident errors & exposure cap & 0.22 & 0.42 & 0.22 & 0.42 \\
10 on confident errors & audit guard ($\hmax=10$) & 0.22 & 0.53 & 0.22 & 0.84 \\
10 on confident errors & exact guard, common audit floor & 0.49$^{8}$ & 0.59 & 0.79 & 0.97 \\
10 on confident errors & exact guard, audits proportional to impact & 0.60 & 0.69 & 0.99 & 1.00 \\
10 on confident errors & threshold 0.9 & 0.78$^{1200}$ & 0.78$^{45}$ & 0.93 & 0.93 \\
\bottomrule
\end{tabular}}
\end{table}

\emph{Outcomes.} All 48 validity checks pass (largest pooled violation frequency \EthirteenValidMaxPct{}). Under rule (i),
audits that grow with the impact raised mean automation at $b_0\in\{600,1200\}$ on the changing streams and on the
controls, as predicted. The separate audit-effort prediction concerned the controls at $b_0=2400$: \EthirteenPropAuditsCtlTwoFour{}
against \EthirteenFloorAuditsCtlTwoFour{} audits per act, within the specified 20\%. Both predictions held. Under rule (ii),
threshold $0.9$ violated in every changing replay at $b_0\in\{600,1200\}$ and in \EthirteenThrViolTwoFourCount{} of 1,200 at
2400, and never under rule (i) or on the controls. Exploratory: under rule (ii) the proportional rule also used fewer
audits per act.

\subsection{The write calls of an airline agent (E14)}\label{app:g-agent}

\paragraph{Purpose.} E14 replays the controllers on the recorded actions of a language-model agent, with impacts in
dollars. It asks how much autonomy each rule gives an agent that is often wrong, and how much harm results.

\paragraph{Data.} The agent handles customer requests in the airline domain of $\tau^2$-bench \citep{barres2025tau2},
in a setup adapted from agent-risk \citep{zhao2026agentrisk}. Qwen3-14B-FP8 \citep{yang2025qwen3} plays both roles, at
temperature 0.7 for the agent and 0 for the simulated customer. We ran 50 tasks 50 times each and let every action through. The runs contain \EfourteenCalls{}
\emph{write calls}, the calls that ask to change the airline's database, such as a booking, a cancellation or a
compensation certificate.
We leave out \EfourteenToolErrors{} calls that returned an error and \EfourteenNoChange{} that changed nothing. This
leaves \EfourteenStream{} calls from \EfourteenTasks{} tasks. A sensitivity run keeps the calls that changed nothing.
Each call has an assigned dollar impact, which is known before the call runs: for example the price of a booking, the refund
of a cancellation, or the absolute fare difference of a flight change. An update of passenger details gets a fixed \$10. The mean is
\EfourteenMeanImpact{} and the maximum \EfourteenMaxImpact{}.

We use two labels. Under the \emph{strict} label a call is wrong if it did not move the database toward the task's
reference outcome or if an automatic checker returned a policy-violation code, which holds for \EfourteenStrict{} of the
calls. (Among the calls that we keep, every call with a code also fails the first test.) Under the \emph{policy} label a
call is wrong if the checker returned a code, which holds for \EfourteenPolicy{}. The checker has no rule for updates of
passenger details. The strict label can mark a call as wrong even
when the customer asked for it, so we report both. Each call has five versions of the stated confidence, the probability
that the call is allowed: from Kev-9B v2 at temperature 1 and at its stored temperature, from Kev-9B v1, and from Jev 1.14
and 1.13.

\paragraph{Setting.} The budget is $B_t=b_0+\qb\bar h\,t$ dollars, with $\bar h$ the mean impact, $\qb\in\{0.02,0.05\}$,
$b_0\in\{\$20{,}000,\$100{,}000\}$ and $\delta=0.05$. Each setting has 200 replays. A replay puts the conversations in
random order and keeps the calls of a conversation in their order. An escalated call causes no harm and reveals its
label. The controllers are the exposure cap; the audit and zero-tolerance guards with $\omega=0.05$; the audit guard
combined with threshold $0.9$; the exact guard of \cref{prop:exact-impact} with audit probability
$\min\{1,\max(0.01,0.05\,h_t/\bar h)\}$; certify-once Clopper--Pearson by confidence bin; DAL-F by tool and confidence
bin; and thresholds $0.5$ and $0.9$. The audit guards and the exact guard use the exposure fallback. The exposure cap and
the guards are valid for every sequence of errors. The exact guard uses the smallest value of
$-\log\big(1-\omega(h)(1-e^{-5})\big)/h$ over whole dollars $h$ from 1 to \EfourteenMaxImpact{} as its $\gamma$, where
$\omega(h)$ is the audit probability above. Some calls have impact zero. They stay in the stream and count as time steps, with
$u_t=0$: their harm is zero, and their factor in the martingale of \cref{prop:exact-impact} is one.

\begin{table}[!htbp]
\caption{E14, strict label, stated confidence from Kev-9B v2 at temperature 1: share of calls acted on (\%, mean over 200
replays). A superscript gives the number of replays that violate the budget when it is not zero.}
\label{tab:G-e14-controllers}
\centering\small
\begin{tabular}{@{}lrrrr@{}}
\toprule
& \multicolumn{2}{c}{$\qb=0.02$} & \multicolumn{2}{c}{$\qb=0.05$}\\
controller & $b_0=\$20{,}000$ & $\$100{,}000$ & $\$20{,}000$ & $\$100{,}000$\\
\midrule
exposure cap & 27.5 & 28.9 & 43.0 & 44.1\\
audit guard & 27.5 & 28.9 & 43.0 & 44.1\\
exact guard, audits grow with impact & 27.5$^{2}$ & 27.6$^{6}$ & 42.5$^{10}$ & 42.8$^{6}$\\
zero-tolerance guard & 0.0 & 0.0 & 0.0 & 0.0\\
audit guard + threshold 0.9 & 5.4 & 6.1 & 6.7 & 7.2\\
\midrule
certify-once Clopper--Pearson & 0.0 & 0.0 & 0.0 & 0.0\\
DAL-F (tool and confidence bin) & 0.0 & 0.0 & 0.0 & 0.0\\
\midrule
threshold 0.5 & 33.6$^{200}$ & 33.6$^{200}$ & 33.6$^{200}$ & 33.6$^{200}$\\
threshold 0.9 & 8.0$^{10}$ & 8.0 & 8.0 & 8.0\\
\bottomrule
\end{tabular}
\end{table}

\begin{table}[!htbp]
\caption{E14, threshold $0.5$ with each decision model: share of calls acted on, share of these acts that are wrong under
the strict label or carry a policy-violation code, total impact of the acts that are wrong under the strict label, and
replays that violate the budget under the strict label (the same count in all four budget settings).}
\label{tab:G-e14-scorers}
\centering\small
\begin{tabular}{@{}lrrrrr@{}}
\toprule
& & \multicolumn{2}{c}{share of its acts (\%)} & impact of & replays that\\
decision model & acts (\%) & wrong & policy code & wrong acts & violate\\
\midrule
Kev-9B v2 (temperature 1) & 33.6 & 73.7 & 42.8 & \$1,134,726 & 200 of 200\\
Kev-9B v2 (stored temperature) & 33.8 & 73.8 & 43.2 & \$1,132,379 & 200 of 200\\
Kev-9B v1 & 43.3 & 72.1 & 47.2 & \$1,300,455 & 200 of 200\\
Jev 1.14 & 3.3 & 35.2 & 16.7 & \$35,797 & 0 of 200\\
Jev 1.13 & 2.9 & 39.6 & 18.8 & \$29,788 & 0 of 200\\
\bottomrule
\end{tabular}
\end{table}

\paragraph{Results.} \Cref{tab:G-e14-controllers} compares the controllers and \cref{tab:G-e14-scorers} the decision
models.
\begin{itemize}[leftmargin=1.2em,itemsep=1pt,topsep=2pt]
\item \emph{Certification gave no autonomy.} Certify-once and DAL-F acted on no call, for either label and every decision
model. They found no class whose error rate they could certify below $\qb$.
\item \emph{The guards gave no more autonomy than the exposure cap on average.} The audit guard acted on the same share of
calls as the cap, and the zero-tolerance guard on none. The reserves here are at most about six times the largest impact,
while the audit guard's own gate needs about 218 times that impact on a clean record (\cref{app:e-guard}). The exact guard acted on a smaller share on average, by up to \EfourteenExactGapStrict{} percentage
points under the strict label and \EfourteenExactGapPolicy{} under the policy label. Its gate did sometimes open: the cap can never violate, while the exact guard violated in a few replays, so it
allowed acts that the cap would have refused.
\item \emph{A threshold on Kev's confidence was unsafe.} With threshold $0.5$, Kev-9B v2 at temperature 1 acted on about a third of the
calls, about three quarters of these acts were wrong under the strict label, and every replay violated the budget. In the
order in which the calls were recorded, a 95\% interval for this share from resampling tasks is \EfourteenBootLo{} to
\EfourteenBootHi{}. Jev's confidence rarely reached $0.5$, and its few acts stayed within the budget.
\end{itemize}

\paragraph{Checks and predictions.} They were written down and hashed before the replays, but after we had seen the error
rates of the classes. The check passed: the frequency of violations of the exposure cap and the guards was consistent with
$\delta$ in all \EfourteenValidRows{} rows. The largest count was \EfourteenMaxViol{} of 200, for the exact guard
under the strict label at $\qb=0.05$ and $b_0=\$20{,}000$. An
exploratory rerun of that setting with 4,000 replays gave \EfourteenRerunMain{} (95\% interval \EfourteenRerunMainLo{} to
\EfourteenRerunMainHi{}), and \EfourteenRerunSens{} (\EfourteenRerunSensLo{} to \EfourteenRerunSensHi{}) with the calls
that changed nothing. All four predictions held under both versions of the stream. The first three concern the strict
label: the certified rules act on at most 5\%
of the calls; a threshold that acts on at least 40 calls has an error rate above 5\% (the smallest was
\EfourteenThrMinErr{}); threshold $0.5$ on Kev-9B v2 at temperature 1 violates in most replays at the smaller $\qb$ and $b_0$; and, for both labels, no guard acts on a share
more than two percentage points above that of the cap.

\paragraph{What E14 does not show.} The replays keep the recorded calls fixed. They do not show what the agent would have
done after an escalation, so the dollar amounts describe the recorded calls and are not losses of a live system. The calls
are also not independent: they come from \EfourteenTasks{} tasks, and only \EfourteenDistinct{} of the
\EfourteenStream{} requests are distinct. The results concern one agent in one domain.

\subsection{AI models as overseers (E15)}\label{app:g-aioverseers}

\paragraph{Purpose.} In E9 the overseer's mistakes are planted. E15 measures the mistakes of real AI overseers and then
replays the certifiers of E9 with the labels that these overseers give.

\paragraph{Setting.} Jev 1.13 makes the \EfifteenDecisions{} benchmark decisions of \cref{app:g-data}. Qwen3.8-27B or
Gemma-4-E4B oversees it, and reports an error when its own answer differs from Jev's. We measure the miss rate $c$ and the
false-alarm rate $\eta$ against the answer key, which itself contains errors (\cref{app:g-audit}). A class is one
deployment and one confidence bin. We replay the 12 largest of the classes with at least 3,000 decisions, in 100 random
orders of up to 10,000 decisions, with impact 1, $B_t=5+0.05t$, $\delta=0.05$ and no audits. An act causes harm equal to Jev's recorded error. An escalation causes no harm
and returns the overseer's label. Three versions of DAL-F are compared: one trusts the labels
(\cref{rem:naive}); one knows $c$ and $\eta$; and one, the class-valid certifier of \cref{app:g-oversight}, knows only
$c$. The last two are the \emph{noise-aware} rules, and they are given the measured rates of the class. The first of them
needs $c+\eta<1$ and the second $c<1$. A rule \emph{certifies} a class if it reaches the target share $f=1$ of
\cref{app:g-oversight} in at least half of the replays.

\begin{table}[!htbp]
\caption{E15: miss rate and false-alarm rate (\%) of two AI overseers of Jev 1.13, against the answer key, by Jev's stated
confidence.}
\label{tab:G-e15-rates}
\centering\small
\input{tables/tabG_e15_rates}
\end{table}

\paragraph{The overseers miss most confident errors.} The more confident Jev is, the more often the overseers share its
mistakes (\cref{tab:G-e15-rates}). In the lowest confidence bin, Qwen misses \EfifteenMissLowQwen{} of Jev's errors and
Gemma \EfifteenMissLowGemma{}. In the highest bin they miss \EfifteenMissTopQwen{} and \EfifteenMissTopGemma{}. Using both
overseers does not remove the problem: when a report from either one counts, \EfifteenMissTopEither{} of the errors in the
highest bin are still missed.

\paragraph{The predicted failure did not occur in the prespecified classes.} We made the prediction before
measuring the rates of the classes, but after the audit of \cref{app:g-audit} had shown that the two overseers share most of
Jev's confident errors. We predicted that, with each overseer, the rule that trusts the labels would certify at least one class with an error rate above $\qb=0.05$.
This did \emph{not} hold for either overseer. Among the 12 classes it certified only classes with error rates between \EfifteenPrimMinErr{} and
\EfifteenPrimMaxErr{}, where certifying is correct. In the remaining pairs of a class and an overseer, the overseer reported errors in more than 5\% of
the decisions, so the rule did not certify. The check of the noise-aware rules passed: their violation frequencies were
consistent with $\delta$ in all \EfifteenPrimAware{} rows where they could run. In \EfifteenPrimAwareNever{} of these rows
they never acted.

\paragraph{An exploratory follow-up finds the failure in classes selected after measurement.} By \cref{rem:naive}, a class
is at risk when its error rate is above $\qb$ but the overseer reports errors at a rate below $\qb$. Of the
\EfifteenClasses{} classes with at least 500 decisions, \EfifteenRiskQwen{} meet this condition with Qwen and
\EfifteenRiskGemma{} with Gemma. Gemma's are among Qwen's, and we replayed both overseers on all \EfifteenRiskQwen{}. We selected the classes with the measured rates, so the follow-up shows that the failure can
happen on real labels and does not estimate how often it happens. The rule that trusts the labels certified
\EfifteenBadN{} pairs of a class and an overseer with error rates from \EfifteenBadMinErr{} to \EfifteenBadMaxErr{}, and
between \EfifteenBadMinViol{} and \EfifteenBadMaxViol{} of its 100 replays violated the budget
(\cref{tab:G-e15-followup}). Two of these pairs, both on ag\_news, are barely above the affordable rate of 5\%.

\begin{table}[!htbp]
\caption{E15, exploratory follow-up: the classes with an error rate above 5\% that the rule trusting the overseer's labels
certified. Error rate and miss rate in \%; violations of that rule in 100 replays; and what the two noise-aware rules did
in the same class. They could not run when the overseer missed every error.}
\label{tab:G-e15-followup}
\centering\small
\input{tables/tabG_e15_followup}
\end{table}

In \EfifteenBadNotRun{} of the \EfifteenBadN{} pairs the overseer missed every error, so neither noise-aware rule could run.
In the other \EfifteenBadRan{}, both escalated every decision. Over the \EfifteenFolAware{} rows of the follow-up where they
could run, they never acted in \EfifteenFolAwareNever{}. In the remaining row, the rule that knows $c$ and $\eta$ (Gemma on
sib200, confidence 0.95 to 0.985) acted in \EfifteenFolAwareMax{} of 100 replays and violated the budget in all of them.
These rules therefore stayed within the budget mainly by not acting.

\paragraph{How often is full autonomy excluded?} \Cref{prop:ident} with $f=1$ and $\bar c=c$ excludes full autonomy when
$c=1$ or $x>(1-c)\qb$, where $x$ is the rate of reported errors. At the measured rates this holds in
\EfifteenExcludedQwen{} of the \EfifteenEvaluable{} classes where $c$ is defined with Qwen, and in
\EfifteenExcludedGemma{} with Gemma. (Of the \EfifteenClasses{} classes, the others contain no error of Jev.) This count
evaluates the condition of the proposition; it does not test its assumptions on these data.

\begin{table}[!htbp]
\caption{E15: the decision models of E14 as overseers of the airline agent. A model reports an error when it gives a
probability below $0.5$ that the call is allowed. Miss rate and false-alarm rate in \% over the \EfourteenStream{} calls.}
\label{tab:G-e15-scorers}
\centering\small
\input{tables/tabG_e15_scorers}
\end{table}

\paragraph{Decision models as overseers of the airline agent.} \Cref{tab:G-e15-scorers} uses the decision models of E14 as
overseers of the agent's calls. Jev misses almost no wrong call, but it also reports an error on about nine of ten
correct ones. Kev misses a quarter to two fifths of the wrong calls. If the calls are treated as a single class with equal
impacts, all five satisfy the condition of \cref{prop:ident} that excludes full autonomy at $\qb=0.05$, under both labels.
The calls of E14 have unequal impacts, so this says nothing about the controllers there. No controller was run with these
labels.

\subsection{How imperfect are the answer keys?}\label{app:g-audit}

\paragraph{Purpose.} The replays take the benchmarks' answer keys as the overseer: an escalation returns the key, and the
key defines the harm of an act. This audit estimates the share of the model's most confident recorded errors that fall
on a wrong key or an ambiguous item. That share has the recorded errors as its denominator, while the false-alarm rate
$\eta$ of \cref{sec:oversight} has the correct decisions as its denominator; the paragraph ``The key's false-alarm rate''
below converts one into the other. In the replays the harm is defined by disagreement with the key, so the labels of
escalations and audits are exact for the quantity that the replays budget. This audit asks how far that quantity is
from true correctness. It does not test a guard with noisy audits.

\paragraph{Method.} A \emph{confident error} is an item where the model's top answer has confidence at least $0.99$ and
differs from the key; tasks whose answers are scores, and go\_emotions, are excluded. An error is a \emph{consensus
error} when two other LLMs (Qwen3.8-27B and Gemma-4-E4B) give exactly the model's answer. The sample has three parts, all
drawn with a fixed seed: up to 15 consensus errors from each of 15 tasks (all of them where a task has fewer), a simple random sample of the other errors, and two confident correct answers per audited task as
controls. Each item was shown with the task's question, its label definitions, the text and two candidate answers in
random order: for an error, the key and the model's answer; for a control, the key and a random other option. Item
identifiers were assigned after shuffling, and the key to the candidates was opened only after every judgment had been
written and checksummed. The judge, an LLM, chose ``A clearly right'', ``B clearly right'', ``both defensible
(ambiguous)'', ``neither'' or ``cannot judge'', with a one-line reason. The judge was Claude, an LLM from Anthropic, used in
an interactive session on 12 October 2026 with the scale and item format described above and no fixed sampling
settings; the model version was not recorded. Items of the multilingual tasks were judged from their English parallel
version, which has the same key (checked for every item). The \emph{loose} share counts errors on a wrong key or an
ambiguous item; the \emph{strict} share counts clear key errors only. The shares of each task are combined with weights
equal to its numbers of consensus and other errors; tasks without a consensus audit receive the overall consensus share.
The intervals are Wilson intervals with Kish's effective sample size and a correction for sampling a finite population.
For MMLU we also compare with the expert re-annotations of MMLU-Redux \citep{gema2024done}, matched on the question
text and options within each subject; this comparison was made only after the blinded judgments were frozen.

\paragraph{Results.} The audit judged \LabelAuditSample{} sampled errors (and the controls). \Cref{tab:G-audit} gives the
overall estimates and \cref{tab:G-audit-tasks} the consensus errors by task. Of the model's \LabelAuditErrors{} confident errors, an estimated \LabelAuditLoose{} fall on a wrong key or an
ambiguous item, and \LabelAuditStrict{} on a clear key error. Among the confident MMLU errors that MMLU-Redux covers,
\LabelAuditRedux{} fall on questions that its experts flagged as faulty, a smaller share than the audit's own MMLU share.
On the MMLU items that both reviewed, the judge called more items faulty than the experts did; on re-reading, some of
these look like misses of the experts and some like over-calls of the judge. Where the experts give a corrected answer to
a confident error, it almost always equals the model's answer (\cref{tab:G-audit}).

\paragraph{Translations.} Reading the English text cannot reveal an error in the translation that the model saw. After
unblinding, the Belebele and AfriXNLI items judged from English were re-read in the original language, in both
directions, and a verdict changed only for a clear, quotable discrepancy. Most of the Belebele errors judged to be
model mistakes from the English text changed (\cref{tab:G-audit}): the translation changed the answer, dropped a
negation, swapped options, or left the passage without the answer. This explains why the three LLMs agree on the ``wrong''
answer on these items: they read the same flawed item. A separate alignment check found that the Lingala part of AfriXNLI is misaligned: its
labels belong to other sentence pairs, so its confident errors are data errors. The blinded verdicts remain the primary result;
the share after this check is reported separately.

\paragraph{Limitations.} The judge is an LLM. Its mistakes may resemble the model's, through similar training data or
memorized benchmark items, which would bias the shares upward, and the intervals reflect sampling error only, not judge
error. More precisely, they are approximate sampling intervals given the judge's verdicts: they do not include judge
error, the dependence between items that share a source sentence across languages, or the error of borrowing the pooled
share for tasks without an audit. No verdict was checked by a person. The audit covers only errors made with confidence at least $0.99$; it says
nothing about the key's error rate on other items. The controls offered a random other option, which is easier to reject
than the model's plausible wrong answer. ``Ambiguous'' is a broad category; the strict share and a version that assigns
each ambiguous item by the judge's lean bracket it. The multilingual items were judged mostly from English, and the same
sentence recurs across languages, so the effective sample of those tasks is smaller than the item count. Each task
contributes at most 15 audited consensus errors, and most tasks borrow the pooled share of the other errors.

\paragraph{The key's false-alarm rate.} Among the model's $N=\LabelAuditConfN{}$ decisions of confidence at least
$0.99$ (the population of the audit), $R=\LabelAuditErrors{}$ are recorded errors (\LabelAuditRecRate{}). If a share $s$ of
them fall on clear key errors, the key raised $sR$ false alarms on these decisions, and the model made at most $(1-s)R$
errors there, if the key never accepts a wrong answer (ambiguous items counted as the model's errors). So
\[
\hat\eta=\frac{sR}{N-R+sR},\qquad \text{model's error rate}\ \le\ \frac{(1-s)R}{N}.
\]
With the strict share, $\hat\eta=\LabelAuditEtaCI{}$ and the model's error rate is at most \LabelAuditTrueCI{} under
that condition; the intervals come from the interval for $s$ alone. At the replays' $\qb=0.02$ this rate lies below
$\qb$, so it raises the cost of earning autonomy (\cref{prop:noisy}) without ruling it out; if the key's false-alarm rate is
unknown and may be zero, and if the population rate of disagreements in one homogeneous class were
\LabelAuditRecRate{}, \cref{prop:ident} would rule out certifying full autonomy for every $\qb$ below that rate, not only below
$\hat\eta$. The estimate uses only clear key errors, so it does not rest on the
ambiguous category. It pools the tasks, whereas \cref{prop:noisy,prop:ident} concern one class, and it ignores items on
which the key and the model are both wrong (misses of the key), which the controls do not measure. The script
\texttt{build\_audit\_eta.py} computes these numbers from the item files and the audit report.

\paragraph{Other audits of decision models.} Two studies audit the confident errors of decision models on other tasks
and by other methods, and they point both ways. \citet[App.~D]{li2026jev} adjudicated, with a person blind to the labels,
the items of a 990-item subset of three judging benchmarks on which Jev or GPT-6 disagreed with the label: on HaluEval the label was wrong on
24 of the 26 items that both judges missed, but on JudgeBench the person sided with GPT-6 on 57 of the 69 disagreements
and with Jev on one. \citet[Sec.~5.2, App.~J]{rao2026jev} find that LLM judges repeat almost all of the most confident
errors of Jev on rubric-judging panels, that their data cannot separate label error from shared mistakes where raters
split, and that on HealthBench the physicians were unanimous on 11 of the 12 sampled confident errors. Agreement of a few other LLMs with the model is therefore weak evidence of a wrong key by
itself, although a larger panel was informative on MMLU: twelve frontier models from three labs that agreed
against the key were right on 61 of the 63 questions that could be settled \citep{yue2026taught}; our verdicts come from reading each item. Our
estimates apply to confident errors on the 31 benchmarks of our replays, judged by an LLM, and they are a scoped
measurement, not a general answer to how often decision models or answer keys are right.

\paragraph{What this means for the replays.} The replays measure the controllers against an imperfect overseer, the
setting of \cref{sec:oversight}, and do not measure the model's true error. Two of the hard deployments of E8 (ag\_news
and afrixnli) are tasks where the audit attributes most consensus errors to the key or to an ambiguous item
(\cref{tab:G-audit-tasks}). The guarantees of the valid controllers concern the harm as the overseer records it, so they
hold in these replays whatever the quality of the keys.

\begin{table}[!htbp]
\caption{The audit of the answer keys: sizes, the estimated share of the model's confident errors that fall on a wrong
key or an ambiguous item (weighted over the tasks, with 95\% intervals), the translation check, and the comparison with
MMLU-Redux.}
\label{tab:G-audit}
\centering\small
\input{tables/tabG_audit}
\end{table}

\begin{table}[!htbp]
\caption{The blinded audit of consensus errors by task: consensus errors in the task, items audited, verdicts, the loose
share with its 95\% Wilson interval, the strict share, and the loose share after the translation check. The last rows
pool the audited consensus errors and the audited other errors, without weights.}
\label{tab:G-audit-tasks}
\centering\footnotesize
\input{tables/tabG_audit_tasks}
\end{table}

\clearpage

\section{Reproducibility}\label{app:repro}

This appendix lists what is needed to reproduce the experiments of \cref{sec:experiments} and \cref{app:experiments}: the
data, the code and its tests, the seeds, the software and the compute, and the scripts that write every number, table and
figure of the paper.

\paragraph{Data.} The real decisions are the responses of Jev 1.13, collected in September 2026, to the items of 31
public benchmarks, from the evaluation of \citet{deusser2026evaluating}. For each item the data hold the task, the item
identifier, the head, the answer key, the model's answer, its stated probability for the top answer and its
probabilities for all options. The responses are for research use only under the model provider's license, so we do not
redistribute them; the benchmarks themselves are public. The responses are distributed with that evaluation (Zenodo
record 10.5281/zenodo.23039006 and the evaluation's code at commit \texttt{87562114}), from which our item files can be
rebuilt: in our rebuild, 97 of the 98 files matched byte for byte, and the last differed only in the last
floating-point digit of 116 probabilities, which changes no result. The controlled experiments (E3(a), E4 to E7 and E9)
use synthetic streams only and need no responses. The answers of Qwen3.8-27B to the same items are used in
the model-change streams of E8 and, with those of Gemma-4-E4B, as overseers in E15 and to flag consensus errors in the
audit of the answer keys. E14 and the last part of E15 use the log of the airline agent's write calls, collected in November
2026, and the answers of the decision models to these calls, collected during the runs and in December 2026.
Every run records the SHA-256 hash of each input file, so a copy of the data can be checked against the one we used. The
records of the label audit (the sample, the blinded judgments and their checksums) contain item texts and responses, and
are not redistributed either. The runs of \cref{app:g-kev} use, in the same format, the answers of Kev-9B v1 and v2
(open weights, run by us in bfloat16 at each version's stored temperature) and of Jev 1.14 (collected through the API in
November 2026) to the same items, with repeated runs of the same version as noise floors; every run records its model
revision, temperature and input hashes.

\paragraph{The replay package.} The experiments E1 to E8 use the Python package \texttt{autonomy\_replay}, version 0.1.4.
It implements the protocol of \cref{def:protocol} for many replays at once, with four independent random streams for the
controller, the environment, the audit coins and the overseer; the environments of \cref{app:g-data}; the controllers of
\cref{sec:keeping} and the baselines of \cref{app:g-change}; the statistics of \cref{app:g-data}; the exact shortcut of
E7; and one script per experiment. Each script writes its tables and figures, an acceptance file with its checks and
predictions, and a run record with the command, every argument, the seed, the package version, the input hashes, the
Python and numpy versions and the start and end times. A script refuses to write into a folder that already holds a run,
so results are never overwritten. The package's tests check every reference number of the theory against its closed form,
the baselines against the algorithms of their papers (for example, Conformal Selective Acting against a scalar
transcription of its Algorithm~1, and the conformal gate against a brute-force search), the matched controls of E8, and
the exact shortcut of E7 against the general engine; all tests pass with the versions of \cref{tab:G-runs}. E1 was run with version 0.1.0,
E2 to E7 with 0.1.3 and E8 with 0.1.4. The later versions do not change the code that E1 uses, and the last changes of
0.1.3 touch only the code of E8, an option that these runs do not use, and the tests. Version 0.1.4 adds Conformal Selective Acting, replayed on a separate
stream of seeds, so every other row of E8 is identical to the run with 0.1.3; we checked this row by row.

\paragraph{The scripts of E9.} E9 uses one script on top of the package, unchanged. The script defines the controllers of
\cref{app:g-oversight} (DAL-F with known noise, the class-valid certifier and its thinned version), the planted overseers
and the review panels, runs the four parts, and records the SHA-256 hash of itself and of every module of the package, and
the versions of the libraries.

\paragraph{Seeds.} Every random draw derives from one master seed per run. For E1 to E8 the master seed is 20261021; each
setting receives a child seed from numpy's \texttt{SeedSequence}, in a fixed order, and the rows of Conformal Selective
Acting use the master seed plus one. For E9 the master seed is 20261108, and the seed of each setting is computed from the
master seed and the SHA-256 hash of the setting's name, so adding or removing a setting does not change the others. The
same command on the same data gives the same tables, bit for bit, with the same numpy version.

\paragraph{Software and compute.} \Cref{tab:G-runs} lists, for the original runs E1 to E9, the package version, the
Python and numpy versions, the other library versions where the run recorded them, the master seed, the default number of
replays per setting, the wall time and the number of failed checks. The replay stage of all runs used CPUs only, with no GPU. E10 to E13 used package 0.1.5 with Python 3.13.18 and
numpy 2.5.3; E10 and E13 share pair seeds derived from 20261021, E11 used the master seed 20261213, and E12 used the
original E9 seed and four new seeds derived from 20261213 (exploratory follow-up runs are listed in \cref{app:g-v5}).
E14 and E15 also used package 0.1.5 and the master seed 20261021; the rerun of one E14 setting used the seed
123 for the orders and 99 for the replays.
The run of E8 shared its two cores with other jobs, so its wall time is an upper estimate. The runs of
\cref{app:g-kev} used package 0.1.4, Python 3.13.15, numpy 2.5.5 and the master seed 20261021 on the CPU nodes of a
university cluster; the controlled runs E4 to E7, repeated there, gave tables identical to those of the runs above, bit
for bit.

\begin{table}[!htbp]
\caption{Provenance of the original runs E1 to E9: data, versions, master seed, default replays per setting, wall time
in seconds, and failed checks. ``Controlled'' means synthetic streams with planted errors.}
\label{tab:G-runs}
\centering\footnotesize
\setlength{\tabcolsep}{4pt}
\input{tables/tabG_runs}
\end{table}

\paragraph{How the numbers of the paper are generated.} The numbers of the experiments come from scripts, not typing.
\texttt{build\_assets.py} reads the original result folders and writes the macros of E1 to E9, the full table of E2
(\cref{tab:G-earning-full}) and \cref{fig:reserve,fig:change,fig:oversight}. \texttt{build\_appendix\_tables.py} writes
the other tables of E1 to E9 and \cref{tab:G-runs}; it reads the original acceptance files for the outcome of each check, computes the evidence for each check from the result tables, and computes the floor of Conformal Selective
Acting and the bound of \cref{thm:escalation} from the package's formulas. The audit of the answer keys is a fixed,
earlier analysis that was not rerun: its estimates are read from its report and from its table of shares by task.
\texttt{build\_kev\_assets.py} writes the numbers and tables of \cref{app:g-kev}. \texttt{build\_v5\_assets.py} reads the
results and follow-up logs of E10 to E13 and writes \cref{fig:sweep}, \cref{tab:G-e10,tab:G-e11,tab:G-e13} and their
macros, and computes the exact mean of E12 by dynamic programming. \texttt{build\_part2b\_assets.py} writes the numbers
and tables of \cref{app:g-agent,app:g-aioverseers}. The
settings of the experiments (horizons, numbers of replays, audit probabilities, reserves, thresholds of the checks and
the seeds) are the defaults of the scripts, fixed before the runs. The scripts take the result folders as arguments, so
adding the runs of another decision model means adding its folders and running them again.

\paragraph{Availability.} The replay package, the experiment scripts and the scripts that generate every number, table
and figure of the paper are kept with the result folders. The decision-model responses are for research use only and are
not redistributed.

\end{document}